\documentclass[10pt,twocolumn,letterpaper]{article}

\usepackage[pagenumbers]{cvpr} 

\usepackage[most]{tcolorbox}

\usepackage{graphicx}
\graphicspath{{imgs/imgs_qualitative_new/}}

\newlength{\gapS}      
\newlength{\gapL}      
\newlength{\rulew}     
\newlength{\imgw}
\newlength{\rowsep}    
\newlength{\maxhtwo}   
\newlength{\maxhthree} 

\newcommand{\rowtwo}[3]{%
  \begingroup\centering
  \setlength{\imgw}{\dimexpr(\columnwidth-\gapS)/2\relax}%
  \sbox0{\includegraphics[width=\imgw,height=\maxhtwo,keepaspectratio]{#1}%
         \hspace{\gapS}%
         \includegraphics[width=\imgw,height=\maxhtwo,keepaspectratio]{#2}}%
  \usebox0\par\vspace{1pt}
  \parbox{\wd0}{\scriptsize\textbf{Task:} #3}\par\vspace{\rowsep}%
  \endgroup}

\newcommand{\rowthree}[4]{%
  \begingroup\centering
  \setlength{\imgw}{\dimexpr(\textwidth-\gapL-\rulew-\gapS)/3\relax}%
  \sbox2{\includegraphics[width=\imgw,height=\maxhthree,keepaspectratio]{#1}}%
  \sbox0{\usebox2%
         \hspace{\dimexpr\gapL/2\relax}\rule{\rulew}{\ht2}\hspace{\dimexpr\gapL/2\relax}%
         \includegraphics[width=\imgw,height=\maxhthree,keepaspectratio]{#2}%
         \hspace{\gapS}%
         \includegraphics[width=\imgw,height=\maxhthree,keepaspectratio]{#3}}%
  \usebox0\par\vspace{1pt}
  \parbox{\wd0}{\scriptsize\textbf{Task:} #4}\par\vspace{\rowsep}%
  \endgroup}

\newcommand{\giou}{{\textnormal{TA-IoU}\xspace}}          

\newcommand{\qwen}{Q4B}

\let\oldparagraph\paragraph
\renewcommand{\paragraph}[1]{\noindent\textbf{#1}}
\usepackage{bibunits}
\defaultbibliographystyle{ieeenat_fullname}

\definecolor{cvprblue}{rgb}{0.21,0.49,0.74}
\usepackage[breaklinks,colorlinks,allcolors=cvprblue]{hyperref}

\usepackage{colortbl}        
\usepackage{subcaption}
\usepackage{adjustbox}
\usepackage{pifont}
\usepackage{etoc}
\usepackage{colortbl}
\usepackage{placeins}

\definecolor{oracleblue}{rgb}{0.85, 0.88, 1.0} 
\definecolor{typeimg}{rgb}{0.8, 0.3, 0.3}    
\definecolor{typevid}{rgb}{0.1, 0.4, 0.7}    

\title{TAVOS: Task-Aware Video Object Segmentation in Egocentric Vision}

\author{Julia Tomas-Barba\\
{\tt\small j.tomas@unizar.es}
\and
Alejandro Perez-Yus\\
{\tt\small alperez@unizar.es}
\and
Jesus Bermudez-Cameo\\
{\tt\small bermudez@unizar.es}
\and
University of Zaragoza (I3A)
}

\newif\ifsupplinks
\supplinkstrue
\begin{document}

\crefname{appendix}{Supp.}{Supp.}
\Crefname{appendix}{Supp.}{Supp.}
\crefname{subappendix}{Supp.}{Supp.}
\Crefname{subappendix}{Supp.}{Supp.}
\crefname{subsubappendix}{Supp.}{Supp.}
\Crefname{subsubappendix}{Supp.}{Supp.}

\let\oldcref\cref \let\oldCref\Cref
\let\oldcrefrange\crefrange \let\oldCrefrange\Crefrange
\makeatletter
\DeclareRobustCommand{\crefnolinksupp}[1]{\in@{supp}{#1}\ifin@{\NoHyper\oldcref{#1}\endNoHyper}\else\oldcref{#1}\fi}
\DeclareRobustCommand{\Crefnolinksupp}[1]{\in@{supp}{#1}\ifin@{\NoHyper\oldCref{#1}\endNoHyper}\else\oldCref{#1}\fi}
\DeclareRobustCommand{\crefrangenolinksupp}[2]{%
  \in@{supp}{#1}\ifin@{\NoHyper\oldcrefrange{#1}{#2}\endNoHyper}\else\oldcrefrange{#1}{#2}\fi
}
\DeclareRobustCommand{\Crefrangenolinksupp}[2]{%
  \in@{supp}{#1}\ifin@{\NoHyper\oldCrefrange{#1}{#2}\endNoHyper}\else\oldCrefrange{#1}{#2}\fi
}
\makeatother
\ifsupplinks\else\let\cref\crefnolinksupp \let\Cref\Crefnolinksupp
\let\crefrange\crefrangenolinksupp 
\let\Crefrange\Crefrangenolinksupp
\fi
\maketitle
\begin{bibunit}

\begin{abstract}
We introduce TAVOS (Task-Aware Video Object Segmentation), a new benchmark to evaluate a model's ability to ground objects through procedural reasoning. While current VOS benchmarks primarily focus on explicit linguistic descriptions, we argue that effective egocentric AI assistants must identify objects based on their functional relevance to high-level tasks even when those objects remain unmentioned in the instructions. 
TAVOS contributes a large set of dense, temporally-consistent, task-level mask annotations built upon HD-EPIC, organized into a novel functional taxonomy that enables distinguishing between shallow textual grounding and genuine functional reasoning.
We further introduce a new evaluation protocol that independently quantifies object-level reasoning (what to segment) and mask-level quality (how to segment), revealing critical failures in current models' task understanding.
Finally, we evaluate both existing end-to-end reasoning-segmentation models and modular pipelines that decouple MLLM-based reasoning,  segmentation and temporal propagation.
Our experiments show substantial limitations in current models' ability to recover the complete set of task-relevant objects. We further show that the flexibility of modular pipelines enables substantial improvements through appropriate component choices and prompting strategies, achieving higher task coverage while reducing false-positive predictions. Nevertheless, recovering less directly specified objects remains challenging, highlighting the gap between conventional video segmentation and task-level functional understanding.
\end{abstract}    
\section{Introduction}
\label{sec:intro}

\begin{figure}
    \centering
    \includegraphics[width=1\linewidth]{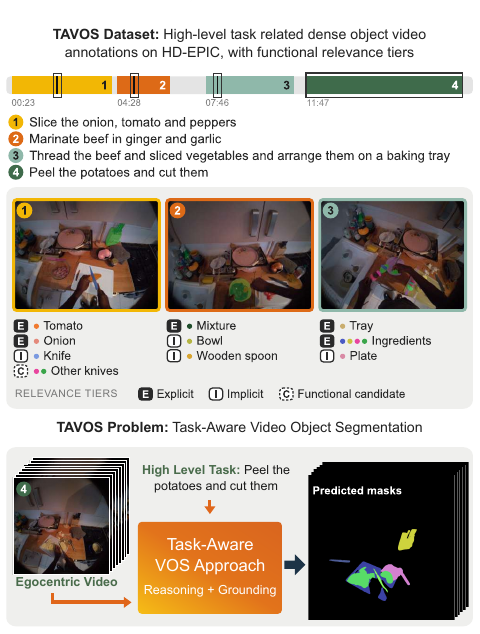}
    \caption{We present \textbf{\underline{TAVOS}}, \textbf{\underline{T}}ask-\textbf{\underline{A}}ware \textbf{\underline{V}}ideo \textbf{\underline{O}}bject \textbf{\underline{S}}egmentation: a new \textbf{problem}, \textbf{dataset}, and \textbf{benchmark}. Given a procedural video and a task description, a TAVOS model must return a set of masks for all task-relevant objects, including those explicitly mentioned, those implicit in the context, and alternative functional candidates. Built on HD-EPIC \cite{HDEPIC}, TAVOS provides dense masks categorized by our novel taxonomy, together with an evaluation protocol and task-aware metrics.}
    \label{fig:vert_teaser}
\end{figure}

Egocentric vision provides a natural setting for understanding human-environment interactions, with applications in assistive systems and robotics \cite{holoassist}. Beyond generic object detection, these applications require identifying and segmenting the objects that are functionally relevant to an ongoing task. In real-world environments, which are cluttered and dynamic, the relevant objects depend on the task, making ``reactive'' models based on explicit object queries insufficient. While open-vocabulary detectors \cite{OWL,GroundingDINO} and Multimodal Large Language Models (MLLMs) enable flexible visual grounding, existing tasks such as Referring Expression Segmentation (RES) remain limited to explicitly named objects and fail to capture the complete set of entities required for procedural tasks.

To address these limitations, we introduce a new problem domain: \textbf{\underline{TAVOS}}, \textbf{\underline{T}}ask-\textbf{\underline{A}}ware \textbf{\underline{V}}ideo \textbf{\underline{O}}bject \textbf{\underline{S}}egmentation (\cref{fig:vert_teaser}). The goal of TAVOS is to segment all objects within a video that are functionally relevant for the successful completion of a high-level task. Here, we define a ``task'' as a complex procedural goal composed of multiple sub-steps and atomic actions. For example, in the task ``mix eggs in a bowl and whisk them,'' there are several atomic actions involved: reaching for an egg, cracking it over a bowl, and using a whisk or fork. While each atomic action may only involve one or two objects at a time, a truly fluid assistive system must be ``proactive'', segmenting all functionally relevant elements the task requires, including objects not yet in use, so that missing or upcoming items can be highlighted in advance. 

The TAVOS objective differs from related vision tasks: \textit{(i)} it is not \textit{referring segmentation}, as some target objects are explicitly named in the task, but the rest must be inferred from visual context and the task instruction; \textit{(ii)} it is not \textit{hand-object segmentation} (HOS), as it extends beyond objects currently being manipulated to include those that could be necessary for future steps; \textit{(iii)} it is not \textit{action object segmentation}, as it spans a broader temporal horizon across multiple atomic actions; \textit{(iv)} it is not \textit{object anticipation}, as it does not merely predict the next interaction but provides a comprehensive set of options to the user; and \textit{(v)} it is not \textit{affordance detection}, as it identifies specific object instances required for a defined intent rather than potential actions in a scene. 

However, existing datasets do not support training or evaluating TAVOS. The closest related work, ActionVOS \cite{ActionVOS}, builds upon VISOR \cite{visor}, which is inherently tied to active interactions. While the HD-EPIC dataset \cite{HDEPIC} provides the right level of task granularity through its recipe-based sequences, it provides only sparse masks at the temporal boundaries of contacts. To address this gap, we introduce TAVOS, a benchmark for task-aware video object segmentation built on HD-EPIC. Our main contributions are:
\begin{itemize}
    \item \textbf{Dataset.}  We extend HD-EPIC with dense task-aware annotations for 406 procedural videos, each associated with a different task. Objects are labeled with a functional taxonomy of task relevance \textit{explicit}, \textit{implicit}, or \textit{candidate}, with \textit{ambiguous} cases excluded from evaluation.
    \item \textbf{Benchmark and evaluation protocol.} We introduce metrics that assess both spatial segmentation and object identification, enabling per-tier analysis across different predicting models.
    \item \textbf{An evaluation of existing approaches.} We evaluate state-of-the-art end-to-end models and modular pipelines, analyzing the role of prompting, training and temporal context.
\end{itemize}
The dataset and code will be publicly released upon acceptance.
\section{Related Work}
\label{sec:related}

\paragraph{Egocentric Datasets.} Early large-scale datasets such as EPIC-KITCHENS \cite{epickitchens,epickitchens100} and Ego4D \cite{ego4d} provided the necessary scale to develop deep learning methods. However, they primarily annotate short-term actions rather than high-level tasks. Other datasets, like MECCANO \cite{meccano2} and Assembly101  \cite{assembly101}, focus on direct interactions, without a curated set of pixel-level annotations. EgoHOS \cite{egoHOS} added pixel-level labels, but only for objects in direct contact with the user. VISOR \cite{visor}, which provides masks for EPIC-KITCHENS-100, is our closest predecessor, yet it differs in two aspects. First, it annotates hands and active objects, whereas we segment everything relevant to a high-level task regardless of the current interaction, to enable proactive assistance. Second, it benchmarks semi-supervised Video Object Segmentation (VOS), which requires the ground-truth mask of the first frame, whereas TAVOS provides only a natural-language task description and the video. Recent datasets such as CaptainCook4D \cite{captaincook4d} and HD-EPIC \cite{HDEPIC} annotate the steps of a recipe, which makes reasoning about high-level tasks possible. We build on HD-EPIC and complement its sparse masks with dense, temporally consistent masklets associated with tasks.

\paragraph{Natural-language segmentation.} Open-vocabulary detectors \cite{MDETR,OWL,OWL2,GroundingDINO,YOLOE} showed that detection scales to arbitrary textual queries. This carried over to segmentation: Referring Expression Segmentation (RES) segments the objects described by a natural-language expression \cite{RefCOCO,CRIS,LAVT,GRES}, and was extended to video (RVOS) by works such as ReferFormer \cite{ReferFormer}. In all of them, the targets are the objects that the expression describes. Another important milestone was the Segment Anything Model (SAM) \cite{SAM}, which decoupled ``where to segment'' from ``what to segment'' through promptable mask generation. SAM2 \cite{SAM2} added memory-based propagation over time, and SAM3 \cite{SAM3} added native open-vocabulary concept prompts, enabling instance segmentation directly from text. We use them as the segmentation back-end of our modular pipelines.

\paragraph{Segmentation with MLLMs.} The evolution of Multimodal Large Language Models (MLLMs) such as Qwen \cite{Qwen35} enabled spatial-temporal reasoning beyond literal object description, which gave rise to \textit{Reasoning Segmentation}: a task where the model must interpret implicit or complex queries to produce masks. LISA \cite{LISA} bridged LLM reasoning with promptable segmentation, and GLaMM \cite{GLaMM} interleaves text responses with several masks. Video extensions followed \cite{VideoLISA,VideoGLaMM,VISA}, and Sa2VA \cite{Sa2VA} unifies image and video. Other works target actions: InterRVOS \cite{InterRVOS} jointly identifies actors and their target objects, and ActionVOS \cite{ActionVOS} segments objects participating in an ongoing action, given the list of participant objects as input. Despite their sophistication, these methods remain essentially \textit{reactive}, prioritizing objects that are named or being manipulated. In contrast, TAVOS introduces a \textit{proactive} paradigm, requiring persistent awareness of all functionally relevant objects, including those not yet in use and valid alternatives. Some of these models are tested in our experiments (\cref{sec:experiments}).
\section{The TAVOS Framework: Problem Definition and Dataset}
\label{sec:framework}

\subsection{Formal Problem Formulation}
\label{sec:problem}
We formally define \textbf{Task-Aware Video Object Segmentation (TAVOS)} as the problem of identifying and segmenting objects based on their functional relevance to a procedural task $\mathcal{T}$ within a video clip $\mathcal{V}=\{f_t\}_{t=1}^T$. Given $\mathcal{V}$ and $\mathcal{T}$, the model must output, for every frame $f_t$, a binary mask $\hat{\mathbf{M}}_t\in\{0,1\}^{H\times W}$ covering the set of task-relevant entities visible in that frame. These entities may correspond to individual objects or groups of instances of the same semantic label (e.g., several onions), and each is assigned a functional relevance tier (\cref{sec:taxonomy}). The targets are not always explicitly given as a query: only some may be named in $\mathcal{T}$, and the rest must be inferred from the visual context $\mathcal{V}$ and high-level task description $\mathcal{T}$. Models may output a single mask per frame or multiple masks (per entity or per instance), whose union forms $\hat{\mathbf{M}}_t$. Multiple masks additionally enable a finer-grained analysis (\cref{sec:evaluation}).

\subsection{Taxonomy}
\label{sec:taxonomy}
\begin{figure*}
    \centering
    \includegraphics[width=1\linewidth]{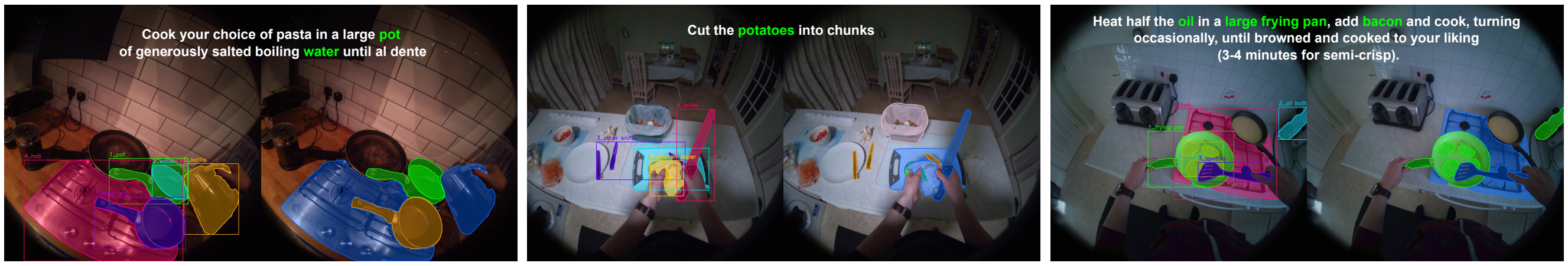}
    \caption{
    \textbf{Samples of the dataset with ground truth and taxonomy}. For each sample, the left panel shows the ground-truth masks with their semantic
labels, and the right panel shows the same masks colored by tier: \textcolor{green!70!black}{Green}$\rightarrow$ \textit{Explicit}, \textcolor{blue}{Blue}$\rightarrow$ \textit{Implicit}, \textcolor{orange}{Orange}$\rightarrow$ \textit{Candidate}, \textcolor[RGB]{214,112,150}{Pink}$\rightarrow$ \textit{Ambiguous} (ignored in evaluation). Words in the task $\mathcal{T}$ that name an entity are highlighted in \textcolor{green!70!black}{green}.}
    \label{fig:dataset}
\end{figure*}

To address the inherent complexity of real-world scenes and the limitations of purely linguistic grounding, we categorize every annotated entity into one of four functional relevance tiers. This framework allows us to disentangle a model's ability to follow literal instructions from its capacity to reason about the visual environment. Particularly, our object categories are: \textbf{Explicit (EXP)}: Entities explicitly named in the task description. For instance, if $\mathcal{T}$ is ``pour the \textit{macaroni} into the \textit{bowl},'' both the \textit{macaroni} and the \textit{bowl} are EXP. As the primary targets of the instruction, they evaluate the model's basic linguistic grounding. \textbf{Implicit (IMP)}: Entities not mentioned but functionally indispensable to perform the task. Could be \textit{action-inferred}, implied by the action  (e.g., a \textit{knife} for the verb ``chop''), or  
\textit{context-inferred}, implied by the scene (e.g., the \textit{pot} where the macaroni are in a ``pouring'' task). \textbf{Candidate (CND)}: Non-consumable objects that are available in the scene and functionally interchangeable with an object the task requires, such as \textit{other knives} when the task needs one (\cref{fig:vert_teaser}). \textbf{Ambiguous (AMB)}: Regions whose relevance cannot be reliably determined and are ignored in evaluation (see \cref{supp:guidelines} for further details and \cref{fig:dataset} for a few samples from the dataset). 

\subsection{The TAVOS Dataset: Task-Aware Annotations on HD-EPIC}
\label{sec:dataset}
TAVOS builds upon the egocentric cooking videos of HD-EPIC~\cite{HDEPIC}, which span 9 kitchens and organize recipes into high-level ``steps''. We adopt these as procedural tasks $\{\mathcal{T}\}$. 
To keep annotation tractable and favor task diversity over temporal coverage, we extract one clip per task, of up to 300 frames (approximately 20 seconds at 15 FPS) from the original HD-EPIC videos. We use \textit{clip} throughout this section to refer to these segments. 
Since HD-EPIC only provides sparse masks, we extend it with dense, temporally consistent masklets (SAM tracks) of task-related entities, labeled by relevance tier. 
Further details on the dataset and its construction are provided in \cref{supp:dataset}.

\paragraph{Semi-automatic annotation pipeline.}
The annotation of the TAVOS dataset required substantial manual effort in order to achieve high-fidelity masklets and taxonomic consistency. We developed a semi-automatic pipeline to leverage dataset's data and segmentation foundation models as much as possible. The pipeline consists of three primary stages (details in \cref{supp:annotation}): \textbf{(1) Automatic stage:} From HD-EPIC, we extract candidate object labels from task descriptions and action narrations, and spatial prompts from the sparse masks provided. Then, these prompts are grounded into masks which are propagated across the clip with SAM3. \textbf{(2) Human refinement:} Annotators remove task-irrelevant objects, add relevant objects that the previous stage missed with click prompts, and fix labels. \textbf{(3) Taxonomic classification:} Finally, each curated entity is reviewed and assigned to one of our functional tiers. This final pass served as a global consistency check.

\paragraph{Guidelines and protocols for annotation.}
To ensure consistent annotation, we establish formal guidelines (see \cref{supp:guidelines}). First, an entity is represented by a single label and a functional tier. All masklets (SAM tracks) sharing a label are merged per frame. If several instances of the same class have different tiers they receive different labels (e.g., \textit{pot} and \textit{other pot}). 
Second, entities remain annotated and with their tier assigned throughout the clip, regardless of idleness or temporary occlusion, or disappearance from field of view, and even before they are required for the task.  
Third, entities may be segmented in full even when they overlap (e.g., a container and its content as separate masks); both overlapping and non-overlapping conventions are valid and are handled at evaluation time.
Finally, to maintain a high signal-to-noise ratio, hands are excluded and fixed kitchen surfaces are segmented only when acting as primary functional elements (e.g., kneading dough on the \textit{counter}). Genuinely borderline cases (e.g., residues, or objects whose identity or availability cannot be verified) are marked as AMB and ignored in the evaluation.
All annotations were reviewed for consistency by a single annotator. Reproducibility of the protocol with three independent annotators is assessed in \cref{supp:iaa}.

\paragraph{Dataset splits and evaluation subset.} 
Since HD-EPIC contains data from 9 different subjects, we adopt a cross-subject split into training (6 participants), validation (1), and test (2), so that evaluation measures generalization to unseen kitchens rather than scene memorization. The test set comprises 75 clips.
For benchmark evaluation, we uniformly sample every tenth frame of each clip, resulting in up to 30 evaluation frames per clip, yielding 1,626 evaluation frames in total. This fixed subset enables a fair comparison across methods, including image-level approaches (operating independently on each frame) and video-level models (leveraging temporal context or mask propagation).

\begin{figure}[t]
    \centering
    \includegraphics[width=\linewidth]{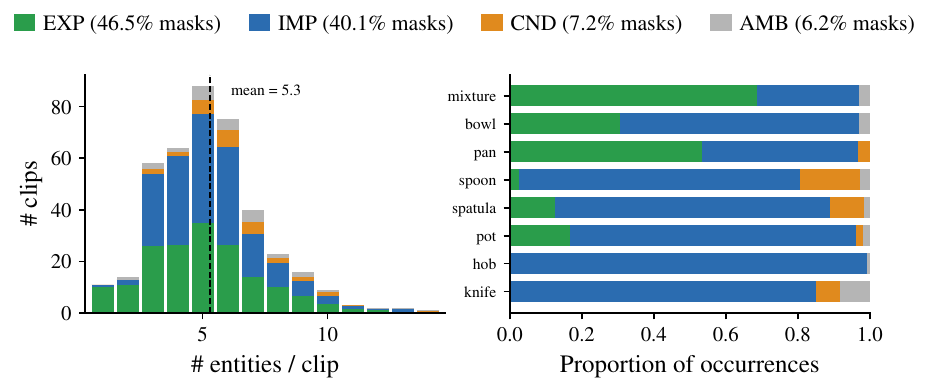}
    \caption{\textbf{Dataset statistics} \textit{Left:} Distribution of task-relevant entities per clip, stacked by relevance tier. \textit{Right:} Tier composition of the eight most frequently annotated object labels, illustrating how the same object label can be assigned different tiers depending on the task and procedural context of the clip. }
    \label{fig:stats}
\end{figure}

\paragraph{Dataset analysis and statistics.} 
TAVOS comprises 406 clips, each corresponding to a distinct task, with an average duration of $\sim$16\,s at 15 FPS. Task descriptions are highly variable, averaging 20.6 words and ranging from single-verb commands (e.g., ``Stir'') to instructions of up to 95 words. The dataset contains 98,099 annotated frames and 639,747 temporally consistent masks across 543 annotated labels. Each clip contains an average of 5.3 task-relevant entities, of which only 2.2 are explicitly named in the task description (\cref{fig:stats}), highlighting the need to identify relevant objects beyond those directly specified. Across all masks, \textit{Explicit} entities account for less than half (46.5\%), whereas \textit{Implicit}, \textit{Candidate}, and \textit{Ambiguous} represent 40.1\%, 7.2\%, and 6.2\%, respectively. Importantly, functional relevance cannot be determined from object category alone, since the same object label can take different roles depending on the task context. \cref{fig:stats} shows on the right the eight most frequently occurring object classes and their distribution across tiers (e.g., \textit{pan} appears across the \textit{Explicit}, \textit{Implicit}, and \textit{Candidate} tiers). Additional analyses are provided in \cref{supp:statistics}.

\subsection{Evaluation Protocol and Metrics}
\label{sec:evaluation}
To benchmark TAVOS, we developed an evaluation protocol and a set of metrics that accommodate methods that produce different types of output representations, e.g.: a single binary mask, multiple semantic label masks, or per-instance segmentation masks. 
%To achieve this, 
To this end, we distinguish two complementary evaluation levels: \emph{pixel-level} and \emph{entity-level}. The former compares the overall predicted mask against the ground truth and applies to both single- and multi-mask methods. The latter requires a matching procedure between predictions and ground-truth, enabling a detailed analysis of localization and identification, and applies only to multi-mask methods. All approaches are evaluated on the evaluation subset described in \cref{sec:dataset}. To support different prediction decompositions, GT masks with the same semantic label and relevance tier are merged into a single functional entity. Predicted pixels falling inside AMB regions are ignored, and predictions lying mostly within them are discarded before entity matching.

\paragraph{Pixel-level evaluation (matching-free).} We merge all predicted masks into a single binary mask and compare it against the union of non-ambiguous GT masks, without requiring object-level correspondences. Our main metric is \textbf{Task-Averaged IoU} (\giou): the IoU between both masks, averaged over frames within each clip and then across clips.
Since each clip corresponds to a single procedural task, this aggregation assigns equal importance to every task, regardless of its duration or mask area. We additionally report micro-averaged pixel Precision and Recall to help interpret results, distinguishing excessive predictions from incomplete recovery. To analyze performance across relevance tiers, we compute \textbf{tier-wise coverage} ($C_{\mathrm{EXP}}$, $C_{\mathrm{IMP}}$, $C_{\mathrm{CND}}$), measuring the fraction of each GT entity's pixels covered by any prediction, averaged over entities, frames, and clips. 

\paragraph{Entity-level evaluation (matching-based).} For multi-mask methods, we associate predictions with GT functional entities using label-agnostic spatial matching. Starting from a one-to-one Hungarian assignment, we allow many-to-one associations to accommodate fragmented or instance-based predictions. We also consider alternative hollow and solid GT masks for spatially enclosing objects, avoiding penalties caused by equally valid conventions for overlapping objects. We report \textbf{entity-level mIoU}, averaging the IoU of GT entities within each frame and subsequently across frames and clips, both overall and separately for each relevance tier. We additionally measure \textbf{entity identification Precision, Recall, and F1} using an IoU threshold of $\tau_{\mathrm{IoU}}=0.5$ and micro-averaging across the evaluation set. Additional diagnostics include prediction and false-positive counts and semantic consistency for methods producing object labels. Full metric definitions, matching details, and aggregation conventions are provided in \cref{supp:metrics}.

\section{TAVOS Benchmark and Analysis}
\label{sec:experiments}

In this section, we evaluate how existing approaches address the TAVOS problem. First, we introduce the baselines and experimental setup, followed by a pixel-level comparison across different model families. Then, a detailed analysis of modular pipelines is performed, studying the impact of reasoning input context, grounding strategy, temporal propagation, and prompting and filtering strategies.
 
\subsection{Evaluated methods}
\label{sec:methods}

Addressing TAVOS requires methods capable of both reasoning about the task and segmenting objects over time. We evaluate two families of approaches: \emph{end-to-end segmentation models}, which directly predict masks from their input, and \emph{modular pipelines}, which explicitly separate object-reasoning from visual grounding and segmentation. See \cref{supp:baselines} for baseline implementation details.

\paragraph{End-to-End Segmentation Models.}
Recent methods integrate multimodal language reasoning and segmentation into a unified architecture, learning to predict masks directly from natural language instructions \cite{VideoGLaMM,VideoLISA,Sa2VA}.
We evaluate their zero-shot transferability to TAVOS, to test whether models trained for language-guided segmentation can recover the full set of objects involved in complex procedural tasks.
Specifically, we evaluate VideoLISA~\cite{VideoLISA} and Sa2VA~\cite{Sa2VA}, which return a single mask for all objects, and VideoGLaMM~\cite{VideoGLaMM}, which returns separate masks per instance.
We additionally evaluate ActionVOS~\cite{ActionVOS}, an action-conditioned video segmentation method for egocentric vision based on ReferFormer~\cite{ReferFormer}. Unlike the previous models, ActionVOS requires object names as input, which we provide from the ground truth, together with the task description $\mathcal{T}$. 
While this is a different evaluation setting, it provides a complementary perspective on how methods designed for short-term action grounding transfer to the task-level object relevance considered in TAVOS.

\paragraph{Modular Pipelines.}
In contrast to end-to-end approaches, modular pipelines decouple high-level semantic reasoning from low-level spatial grounding and segmentation. 
We evaluate combinations of existing pretrained models, allowing us to study the impact of different reasoning, grounding, and temporal propagation strategies. Their modular design also allows individual components to be replaced independently, facilitating the evaluation of new reasoning and segmentation models without retraining the entire pipeline. While by default these baselines require no additional training, we also investigate how LoRA fine-tuning of the reasoning module on the TAVOS training set impacts performance. 
We consider the following stages:

\begin{itemize}
\item \textbf{Reasoning.}
An MLLM (Qwen3.5-4B~\cite{Qwen35}, hereafter referred to as \qwen) identifies the objects relevant to the task $\mathcal{T}$, returning either \emph{semantic references} (e.g., object names) or \emph{spatial references} (bounding boxes).
We evaluate different input contexts, ranging from the task description alone ($\mathcal{T}$), to the task with a single image ($\mathcal{T}+\mathcal{I}$) or with video frames ($\mathcal{T}+\mathcal{V}$).
With $\mathcal{T}$ or $\mathcal{T}{+}\mathcal{V}$ (video-level setting), the reasoner runs once per clip and outputs a single list of objects valid for all frames. With $\mathcal{T}{+}\mathcal{I}$ (image-level setting), it runs independently on each evaluation frame.
We also investigate different prompting strategies, including explicit task-relevance definitions (Tax.), few-shot examples (FS), and relevance grading (Grade).
Regarding the latter, inspired by prior work on verbalized confidence and self-evaluation in LLMs~\cite{GRADE_1,GRADE_2}, we ask the model to assign each predicted object a relevance grade $s_i$ from 0 to 10.
These grades can optionally be thresholded, retaining only objects whose grade is at least $\tau_G$.

\item \textbf{Grounding.}
The generated references are converted into segmentation masks using pretrained segmentation models.
Semantic references are grounded to pixel masks using open-vocabulary models, either SAM3~\cite{SAM3} or GroundingDINO (GDINO)~\cite{GroundingDINO} followed by SAM2~\cite{SAM2}, whereas spatial references directly prompt SAM2.

\item \textbf{Temporal propagation.}
We additionally evaluate an optional temporal mask propagation in the video-level setting. Without propagation, the grounding model independently segments the objects in each frame. In contrast, with propagation (Prop.), we select up to $K$ high-confidence masks per object as seeds. We propagate each one forward and backward using SAM, discarding redundant ones. The resulting tracks provide temporally associated object masks.
\end{itemize}

\subsection{Experimental setup}
\label{sec:exp_setup}

All methods are evaluated on the same evaluation subset (\cref{sec:dataset}), so the results for all methods and configurations are directly comparable. \qwen\ uses greedy decoding (\texttt{do\_sample=False}), removing sampling randomness. All experiments run on a single NVIDIA RTX 4090 GPU. 
Unless stated otherwise, Prop. uses by default $K=3$ seeds per object. The Grade threshold is $\tau_G=5$ by default (the middle of the grading scale). In the tables, Basic denotes prompting without Tax., Grade, or FS. For modular methods, pipelines are described as ``Reasoner (reference format)$\rightarrow$ Grounder'' (e.g., \qwen\ (text)$\rightarrow$ SAM3), and additional components or configurations are added with ``+'' (e.g., +Prop.+$\tau_G$). As diagnostic references, we replace the reasoner by the ground-truth (GT) text and box annotations. 
Additional results, including alternative metric aggregations, tier-wise entity
results, matching-protocol ablations, and sensitivity to the grade threshold
$\tau_G$ and the number of propagation seeds $K$, are provided in
\cref{supp:additional_results}.

\subsection{Benchmark Comparison}
\label{sec:results}
\begin{figure*}[t]
    \centering
    \def\figwidth{0.194\textwidth}

    \begin{subfigure}[t]{\figwidth}
        \includegraphics[width=\linewidth]{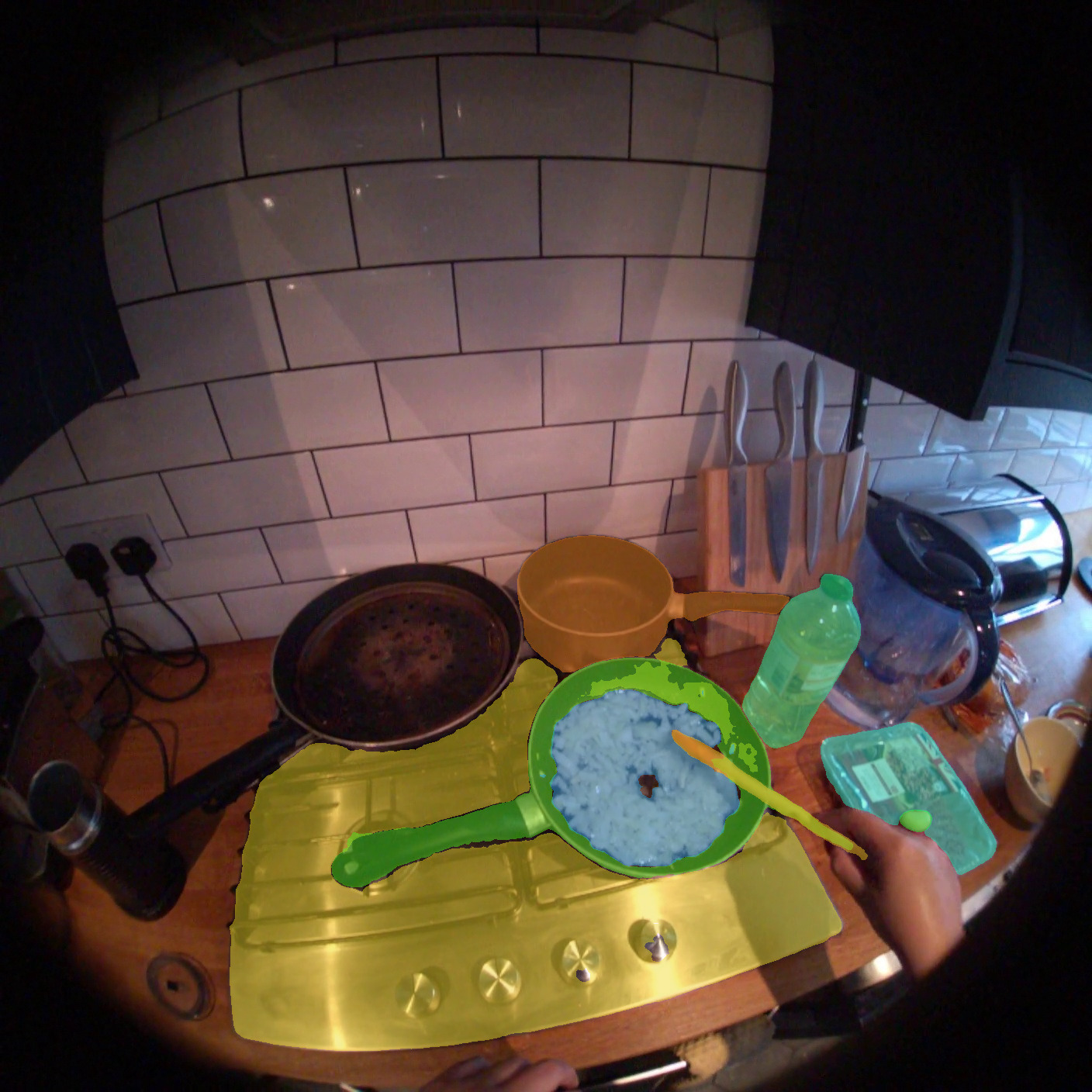}
    \end{subfigure}%
    \hspace{0.010\textwidth}
    \begin{subfigure}[t]{\figwidth}
        \includegraphics[width=\linewidth]{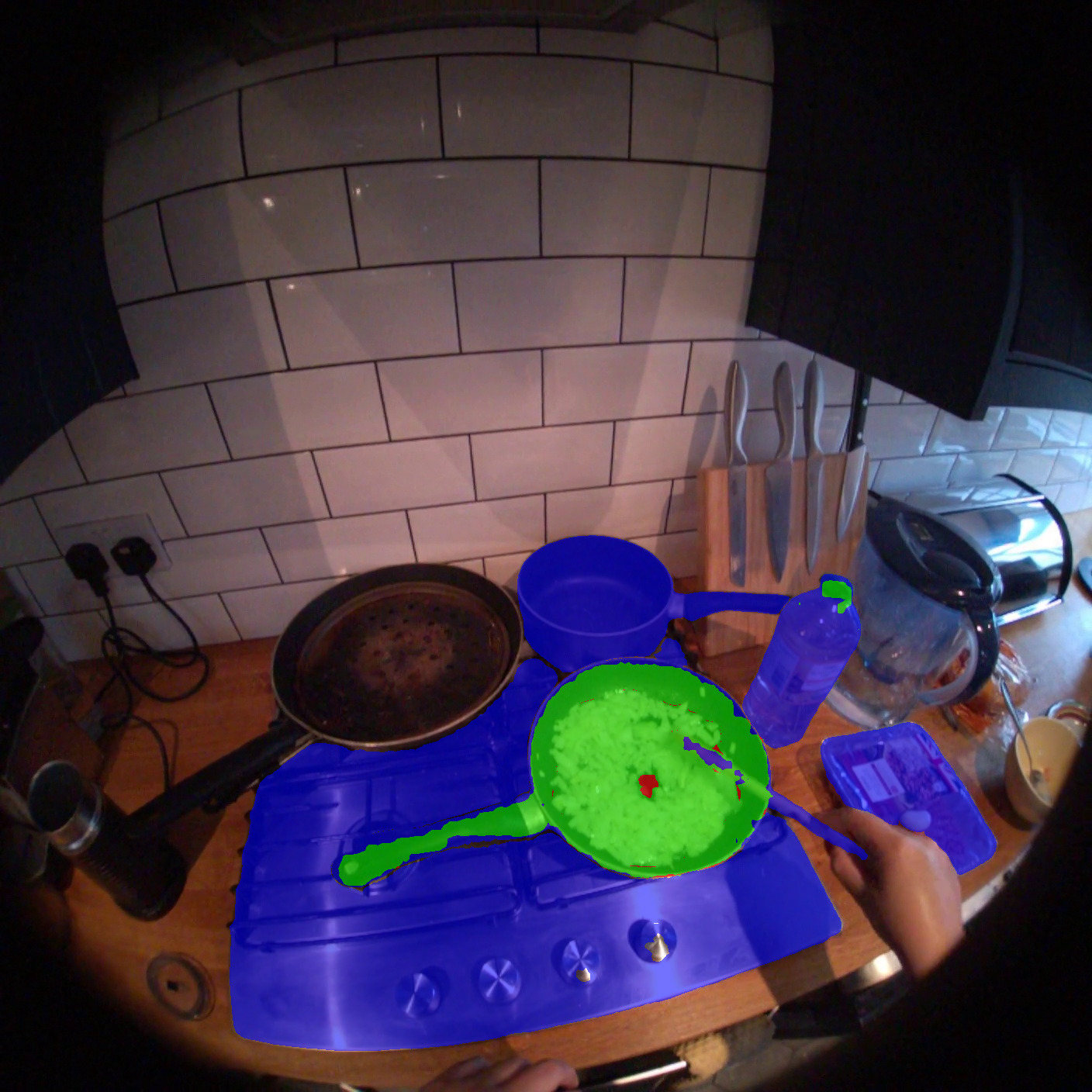}
    \end{subfigure}%
    \begin{subfigure}[t]{\figwidth}
        \includegraphics[width=\linewidth]{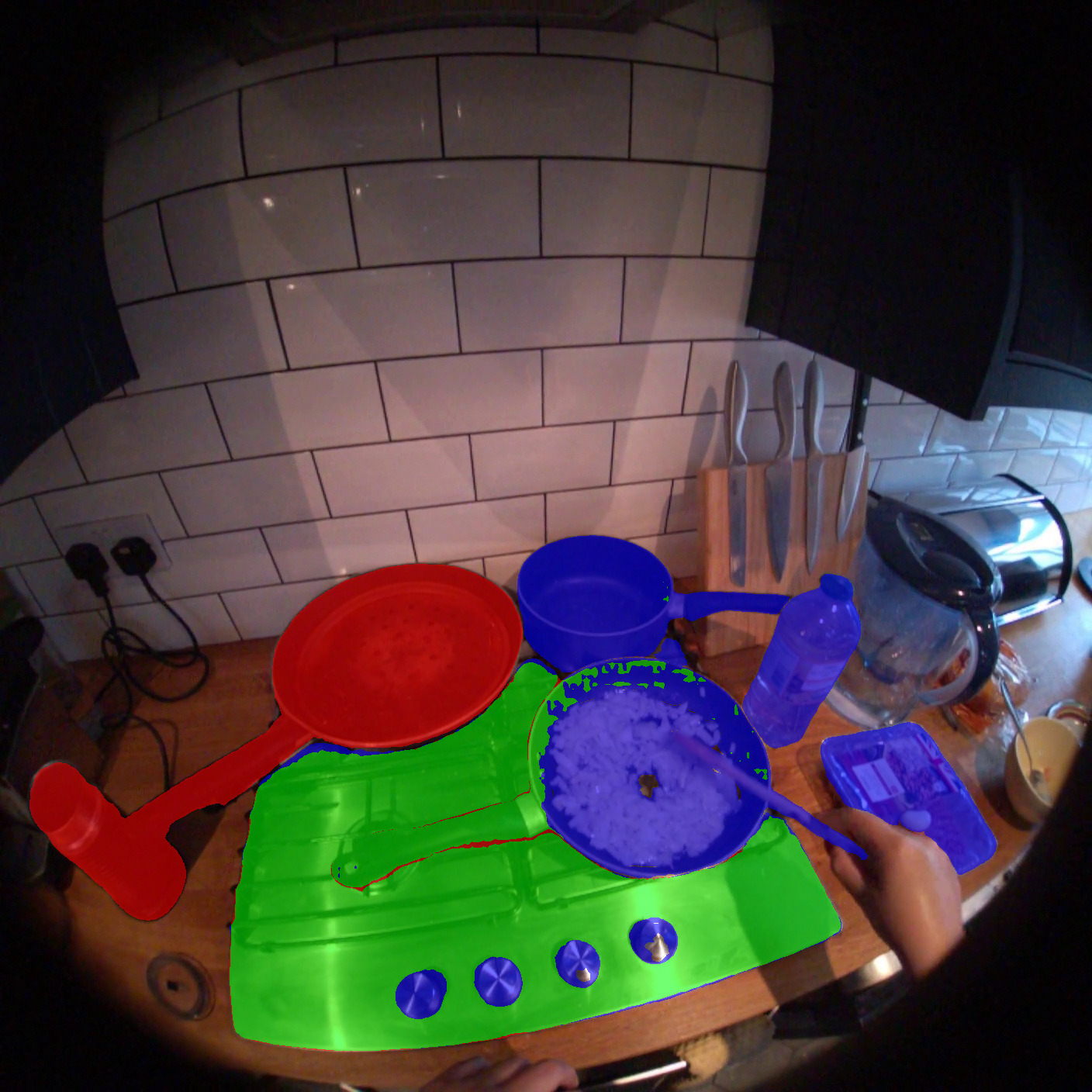}
    \end{subfigure}%
    \begin{subfigure}[t]{\figwidth}
        \includegraphics[width=\linewidth]{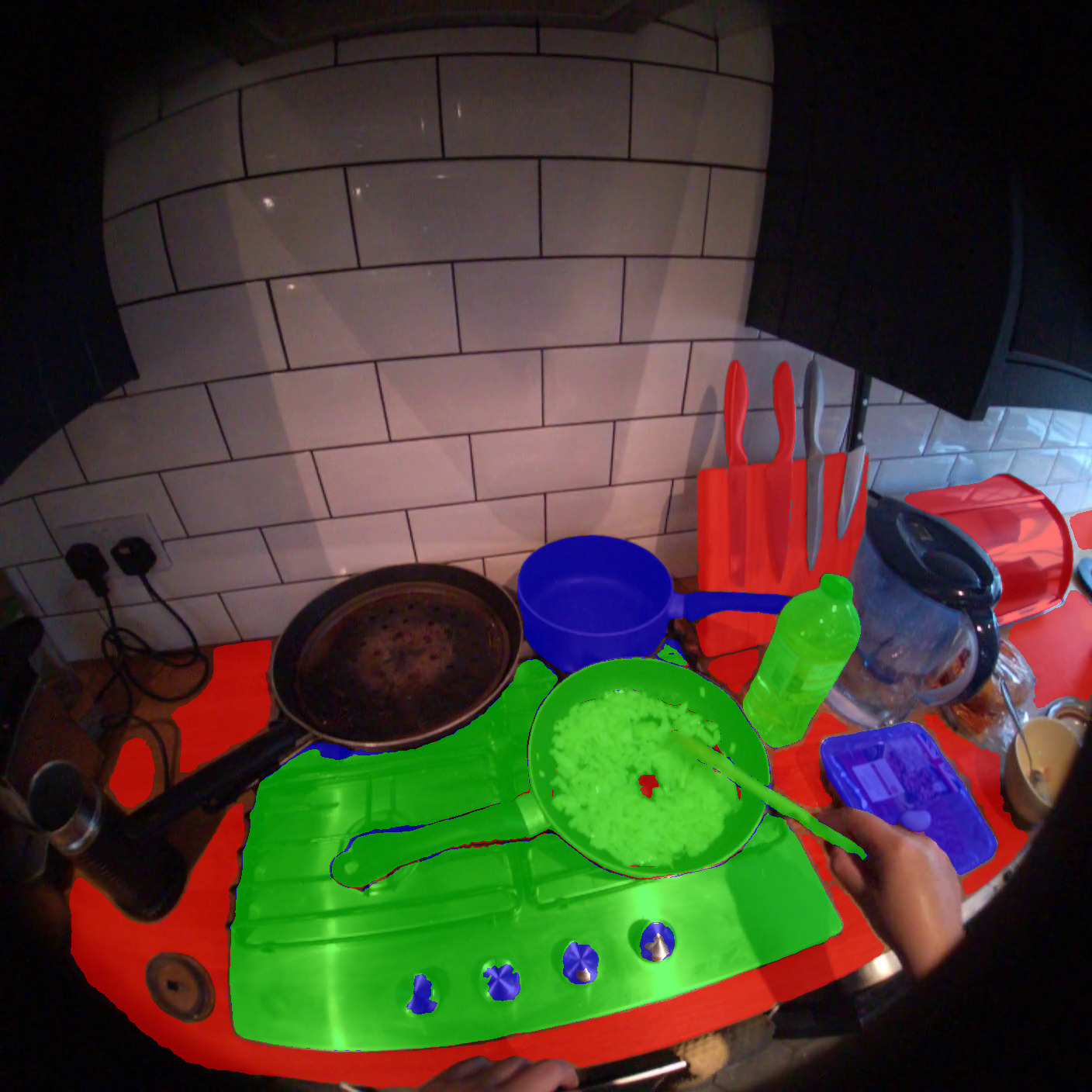}
    \end{subfigure}%
    \begin{subfigure}[t]{\figwidth}
        \includegraphics[width=\linewidth]{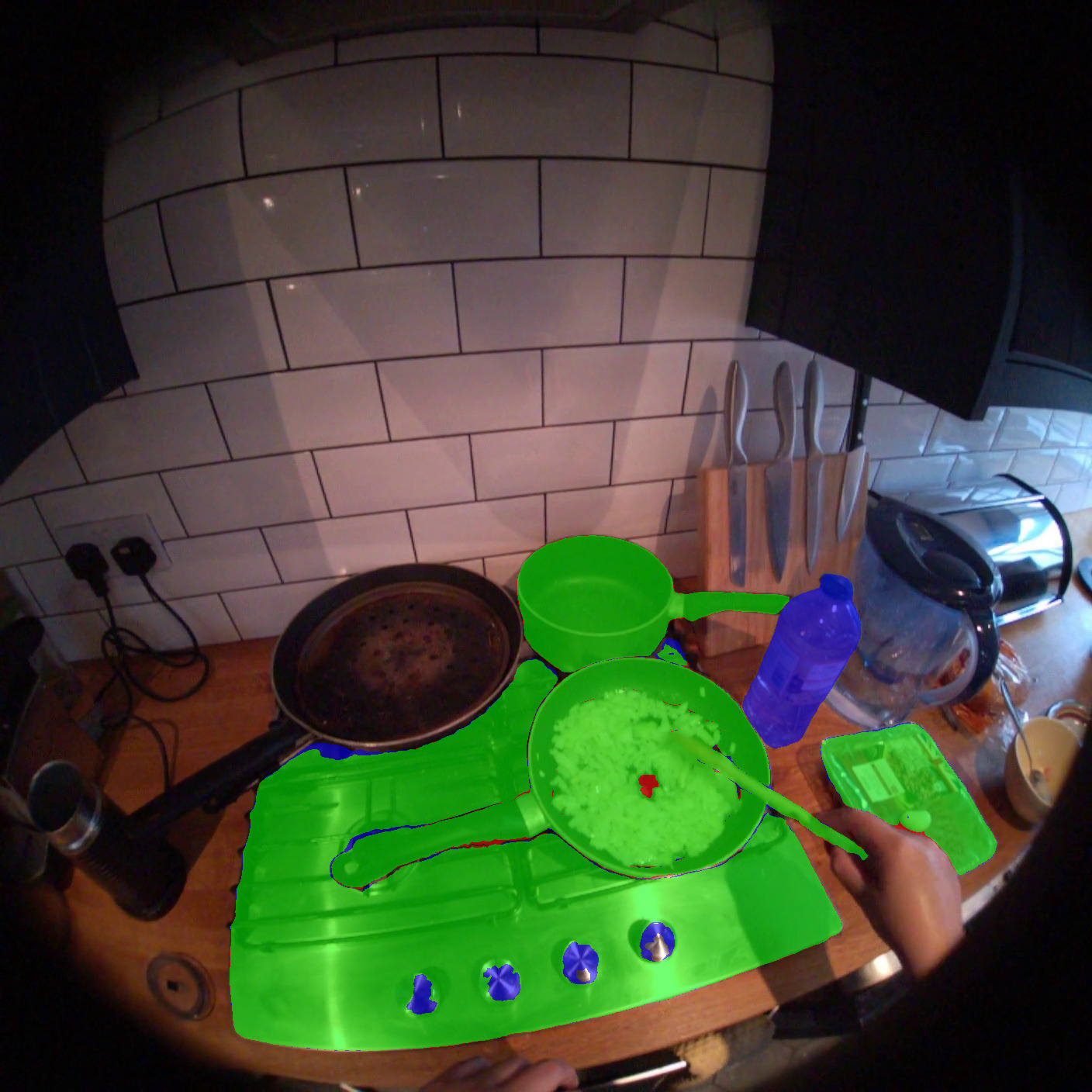}
    \end{subfigure}%

   \begin{subfigure}[t]{\figwidth}
        \includegraphics[width=\linewidth]{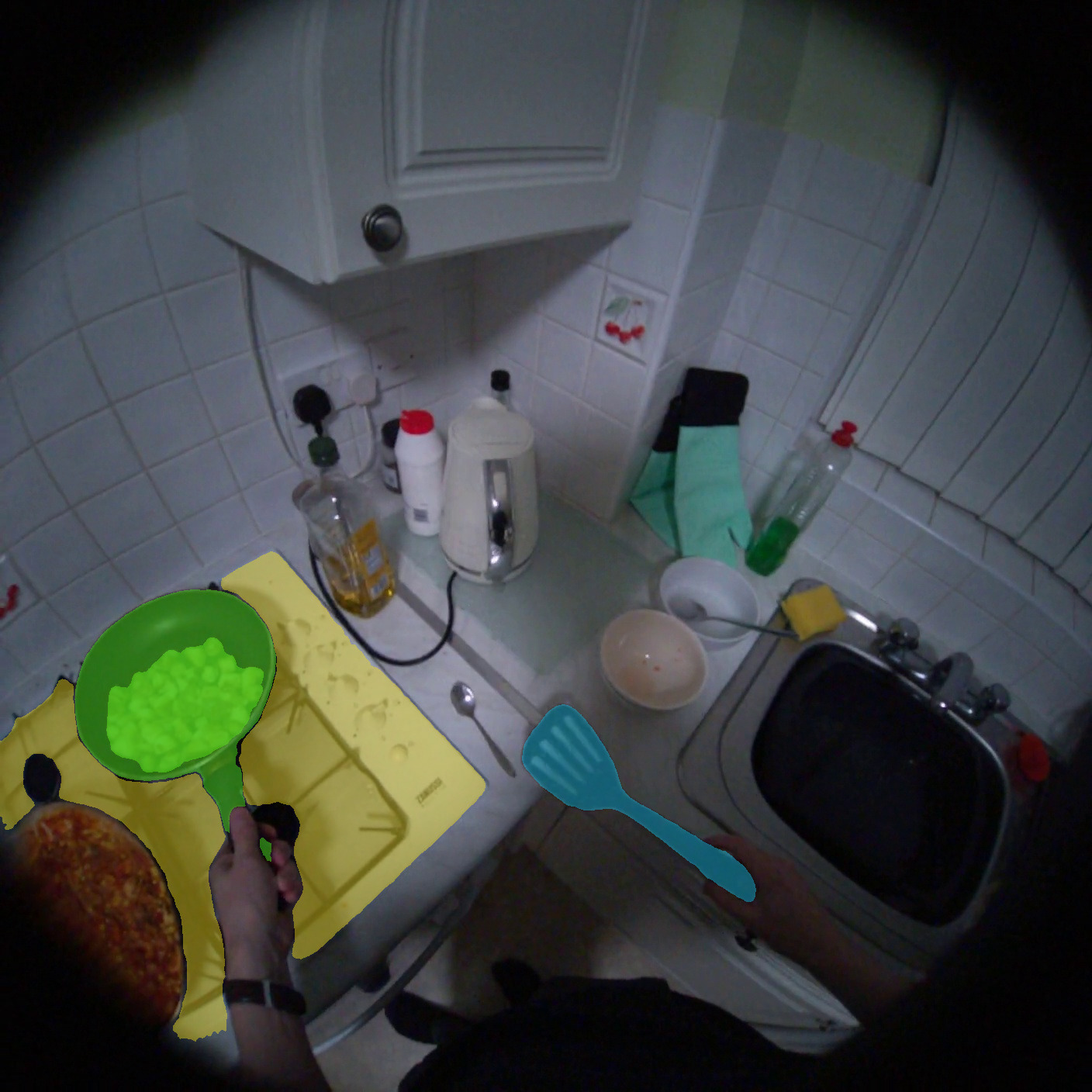}
        \caption{Ground-truth}
    \end{subfigure}%
    \hspace{0.010\textwidth}
    \begin{subfigure}[t]{\figwidth}
        \includegraphics[width=\linewidth]{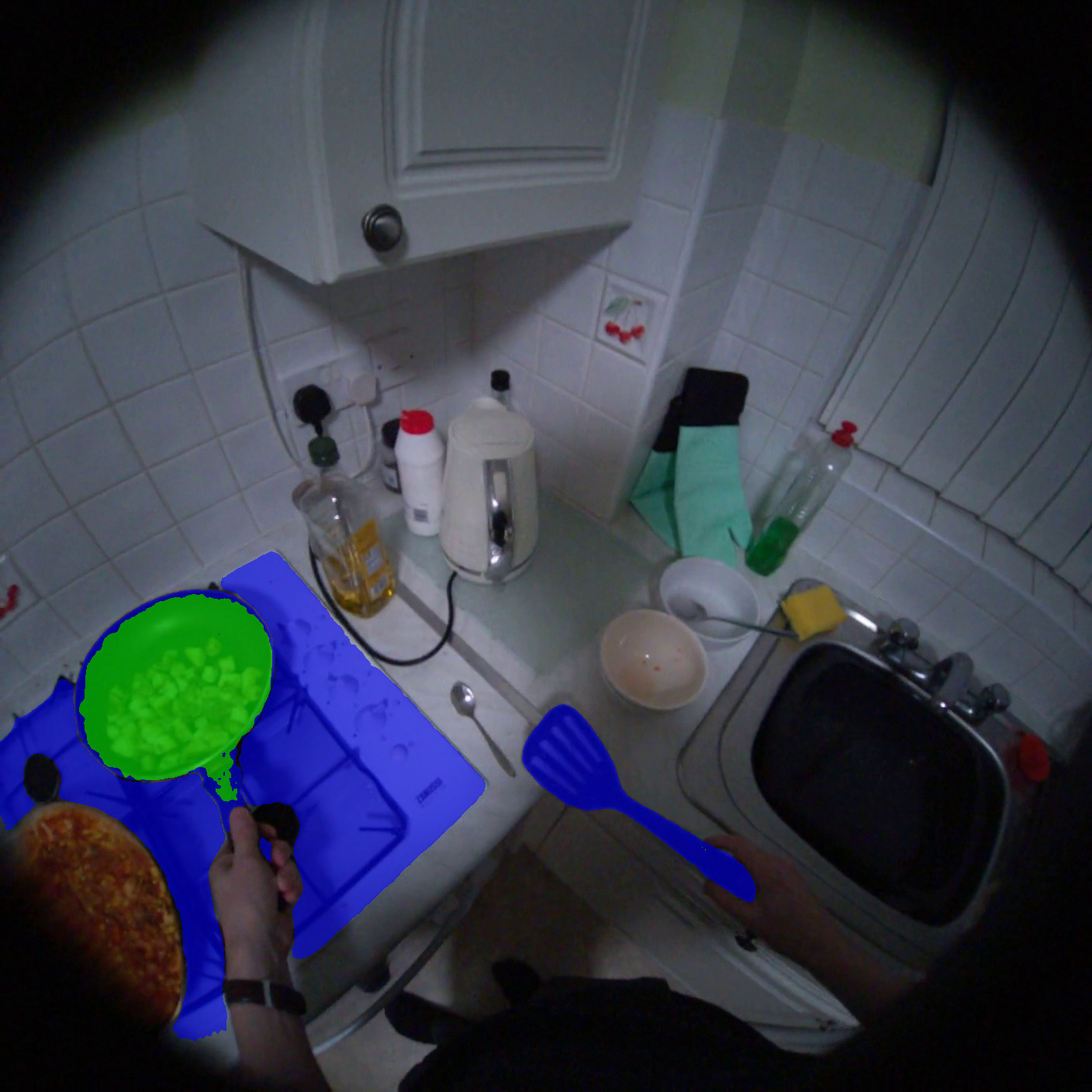}
        \caption{Sa2VA \cite{Sa2VA}}
    \end{subfigure}%
    \begin{subfigure}[t]{\figwidth}
        \includegraphics[width=\linewidth]{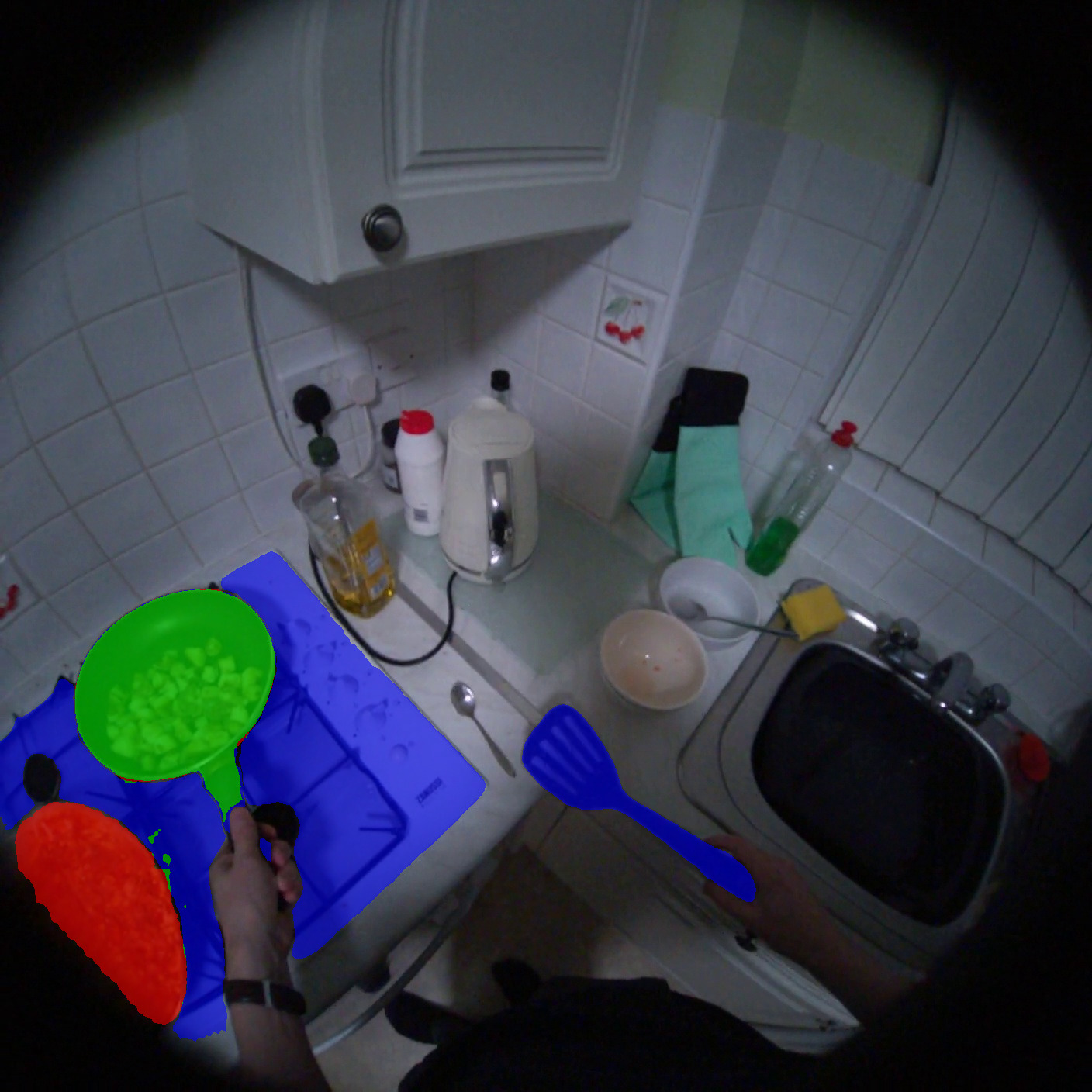}
        \caption{VideoGLaMM \cite{VideoGLaMM}}
    \end{subfigure}%
    \begin{subfigure}[t]{\figwidth}
        \includegraphics[width=\linewidth]{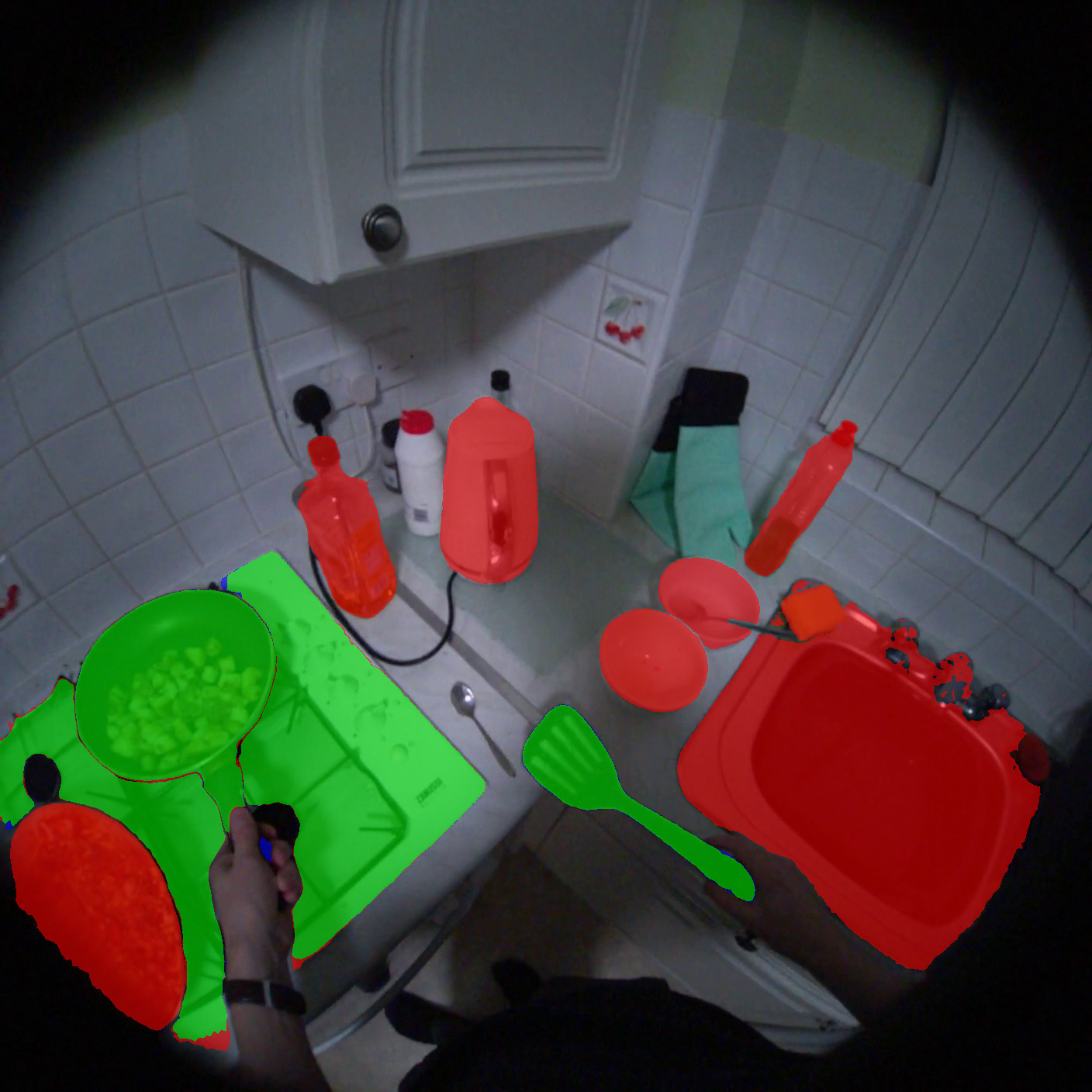}
        \caption{Q4B+SAM3+Prop}
    \end{subfigure}%
    \begin{subfigure}[t]{\figwidth}
        \includegraphics[width=\linewidth]{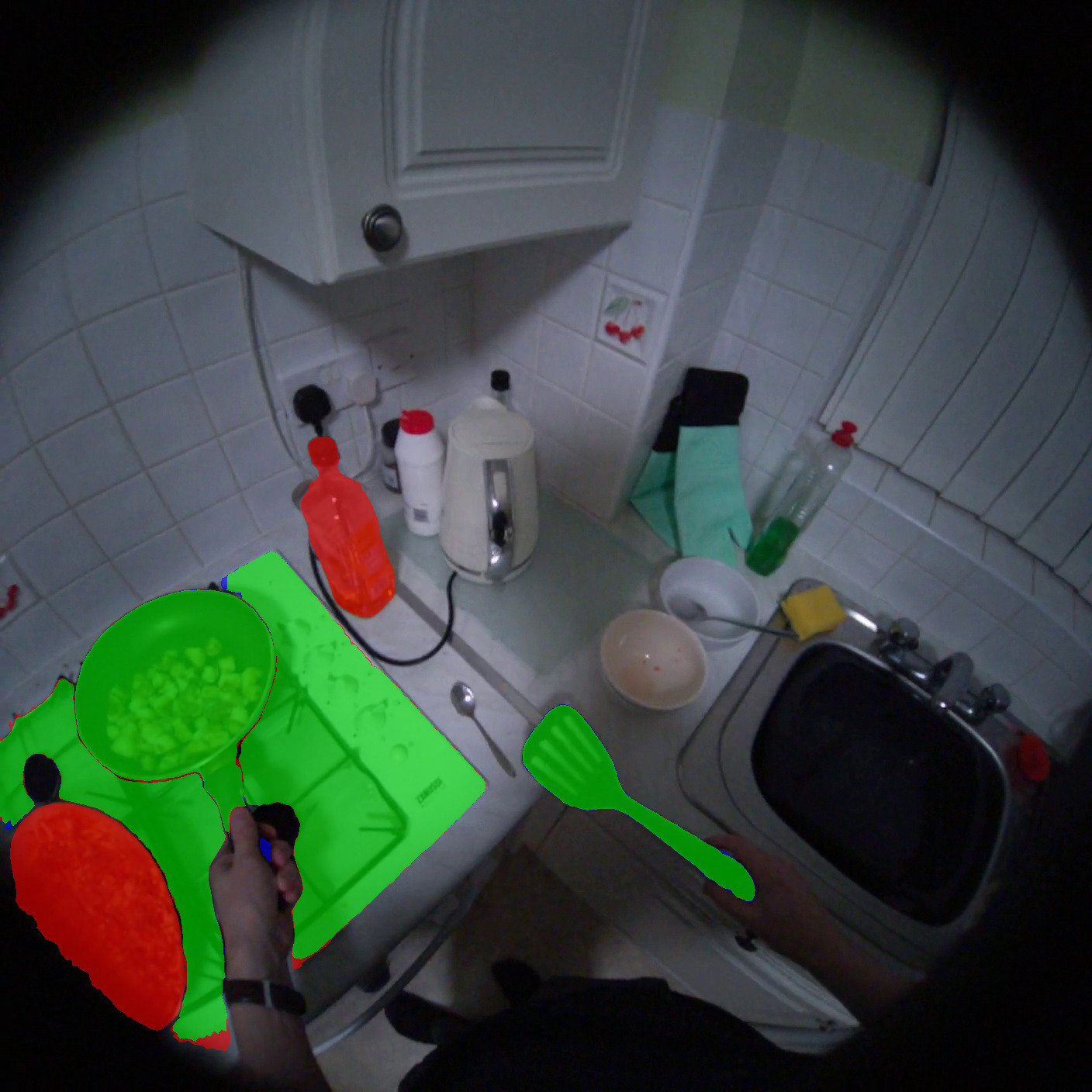}
        \captionsetup{justification=centering, singlelinecheck=false}
        \caption{Q4B+SAM3+Prop\\+Tax+Grade+$\tau_G$}
    \end{subfigure}%  
    \caption{\textbf{Qualitative comparison of methods (pixel-level).} (a) Ground-truth masks, each object in a different color. (b)--(e) Representative predictions of Sa2VA~\cite{Sa2VA}, VideoGLaMM~\cite{VideoGLaMM}, \qwen$\rightarrow$SAM3+Prop., and \qwen$\rightarrow$SAM3+Prop.\ with Tax.+Grade+$\tau_G$. Colors in (b)--(e) encode agreement with the ground truth, not relevance tiers: \textcolor{green!60!black}{green} = correct, \textcolor{red}{red} = false positive, \textcolor{blue}{blue} = missed.}
    \label{fig:qualitative}
\end{figure*}

We first compare model families using pixel-level metrics, which are suitable for both single-mask and multi-mask methods. See \cref{tab:main_matching_free} for metrics and \cref{fig:qualitative} for representative qualitative examples.

Evaluated off-the-shelf models struggle to recover the complete set of task-relevant objects. Single-mask architectures like VideoLISA~\cite{VideoLISA} and Sa2VA~\cite{Sa2VA} output a single region for the prompted task with moderate to high precision (.515 and .796), but with very low recall (.219 and .260), achieving limited \giou\ (.216 and .285). Their masks tend to concentrate around the current action (\cref{fig:qualitative}), missing most secondary entities, as indicated by the low $C_{\mathrm{CND}}$ (.069 and .111, respectively). 
Multi-mask models like VideoGLaMM~\cite{VideoGLaMM} improve secondary object recovery ($C_{\mathrm{IMP}}$=.440, $C_{\mathrm{CND}}$=.191), but with lower precision (.337), suggesting that its masks are often in the wrong place (\cref{fig:qualitative}). Finally, ActionVOS~\cite{ActionVOS} is very precise when it predicts (.921), but covers only about 3\% of the GT area ($R_\mathrm{pix}=$.031), even though GT object names are explicitly provided as additional input. This likely stems from being trained on short atomic interactions, which biases the prediction toward active objects, and from lacking an LLM to interpret long task descriptions such as $\mathcal{T}$.

For this comparison, we pick two representative Modular pipelines with $\mathcal{T}{+}\mathcal{V}$ context: \qwen\ (text)$\rightarrow$SAM3+Prop., and the same pipeline with additional prompting (+Tax.+Grade+$\tau_G$). Overall, both achieve higher \giou\ and per-tier coverage than the end-to-end models across all tiers, especially for Implicit and Candidate objects. However, the first pipeline tends to generate an overcomplete set of objects, as suggested by its low pixel precision ($.458$) and by predicting about 1.6$\times$ the GT area (predicted-to-GT area ratio $R_{\mathrm{pix}}/P_{\mathrm{pix}}=1.57$). Incorporating additional prompting  mitigates this issue (\cref{fig:qualitative}), increasing precision to .766 while also improving pixel recall (from .717 to .735). As a result, the \giou\ increases from .398 to .599, achieving the best overall performance in the comparison. 
These results suggest that carefully designed modular pipelines are a strong alternative to existing end-to-end models for TAVOS (see \cref{sec:exp_instance} for an extended analysis). Still, the best pipeline misses over a third of the Explicit pixels and more than half of Candidate ones, leaving substantial room for improvement.

\begin{table}[t]
\caption{\textbf{Pixel-level comparison} of video methods. Rows are grouped by
family: single-mask, multi-mask, and modular. Best in
bold, second best underlined. $^\dagger$Receives the GT object names and
$\mathcal{T}$ as text query. Modular rows use the \qwen\ (text) reasoner with
$\mathcal{T}{+}\mathcal{V}$ input context.}
\label{tab:main_matching_free}
\centering
\footnotesize
\setlength{\tabcolsep}{2.5pt}
\begin{tabular}{@{}lcccccc@{}}
\toprule
Method & TA-IoU & $P_{\mathrm{pix}}$ & $R_{\mathrm{pix}}$ & $C_{\mathrm{EXP}}$ & $C_{\mathrm{IMP}}$ & $C_{\mathrm{CND}}$ \\
\midrule
VideoLISA & .216 & .515 & .219 & .311 & .209 & .069 \\
Sa2VA & .285 & \underline{.796} & .260 & .490 & .323 & .111 \\
\midrule
VideoGLaMM & .246 & .337 & .371 & .446 & \underline{.440} & .191 \\
ActionVOS$^\dagger$ & .066 & \textbf{.921} & .031 & .134 & .062 & .000 \\
\midrule
\qwen$\rightarrow$SAM3+Prop. & \underline{.398} & .458 & \underline{.717} & \underline{.600} & \textbf{.695} & \underline{.436} \\
\quad+ Tax.\,+\,Grade\,+\,$\tau_G$ & \textbf{.599} & .766 & \textbf{.735} & \textbf{.622} & \textbf{.695} & \textbf{.478} \\
\bottomrule
\end{tabular}
\end{table}

\subsection{Analysis of modular pipelines}
\label{sec:exp_instance}
For modular pipeline methods, we further evaluate entity-level reasoning by matching predictions to GT entities with many-to-one matching assignment (see \cref{supp:additional_results} for comparisons with alternative matching strategies). \cref{tab:instance-level} compares reasoning context, temporal propagation, grounding strategies, and reasoner adaptation using matching-free  \giou\ and entity-level metrics. GT-informed configurations are included as diagnostic references. Finally, \cref{tab:prompting} isolates the impact of different prompting strategies.

\begin{table*}[t]
\caption{\textbf{Analysis of modular pipeline design factors.} Reasoning context
specifies the task ($\mathcal{T}$), image ($\mathcal{I}$), and video
($\mathcal{V}$) inputs to \qwen; Basic denotes prompting without Tax., Grade, or
FS. Pred./f and FP/f are raw predicted masks and false-positive hypotheses per frame. Best in bold and second best underlined among non-diagnostic rows (lower is
better for FP/f). GT-informed diagnostics replace the reasoner by the GT entities
visible in each frame (frame) or in the whole clip with propagation (video), and
are shaded in gray.}
\label{tab:instance-level}
\centering
\scriptsize
\setlength{\tabcolsep}{3pt}
\resizebox{\textwidth}{!}{%
\begin{tabular}{@{}lll*{10}{c}@{}}
\toprule
& & & Pixel
& \multicolumn{4}{c}{Entity segmentation (mIoU)}
& \multicolumn{3}{c}{Entity identification}
& \multicolumn{2}{c}{Predictions} \\
\cmidrule(lr){4-4}
\cmidrule(lr){5-8}
\cmidrule(lr){9-11}
\cmidrule(l){12-13}
Method & Reasoning context & Prompt
& TA-IoU
& All & EXP & IMP & CND
& P & R & F1
& Pred./f & FP/f \\
\midrule

\multicolumn{13}{@{}l}{\emph{Reasoning context and temporal propagation}} \\

\qwen\ (text) $\rightarrow$ SAM3
& $\mathcal{T}$ & Basic
& .297 & .336 & .444 & .228 & .241
& .224 & .352 & .274 & 9.6 & 6.0 \\

\qwen\ (text) $\rightarrow$ SAM3
& $\mathcal{T}+\mathcal{I}$ & Basic
& .312 & .393 & .350 & .400 & \textbf{.459}
& .233 & .420 & .300 & 11.1 & 6.8 \\

\qwen\ (text) $\rightarrow$ SAM3
& $\mathcal{T}+\mathcal{V}$ & Basic
& .330 & .525 & .448 & .579 & \underline{.451}
& .186 & \underline{.579} & .282 & 18.3 & 12.5 \\

\qwen\ (text) $\rightarrow$ SAM3+Prop.
& $\mathcal{T}+\mathcal{V}$ & Basic
& \underline{.398} & \underline{.548} & \underline{.478} & \underline{.597} & .414
& .406 & .569 & .473 & 7.5 & 4.1 \\

\qwen\ (text) $\rightarrow$ SAM3+Prop.
& $\mathcal{T}+\mathcal{V}$ & Tax.+Grade+$\tau_G$
& \textbf{.599} & \textbf{.557} & .476 & \textbf{.598} & .442
& \underline{.599} & \textbf{.585} & \underline{.592} & 5.3 & \underline{1.9} \\

\midrule
\multicolumn{13}{@{}l}{\emph{Grounding strategies and reasoner adaptation}} \\

\qwen\ (text) $\rightarrow$ GDINO+SAM2
& $\mathcal{T}+\mathcal{I}$ & Basic
& .320 & .295 & .281 & .294 & .260
& .402 & .341 & .369 & 4.7 & 2.5 \\

\qwen\ (boxes) $\rightarrow$ SAM2
& $\mathcal{T}+\mathcal{I}$ & Basic
& .396 & .376 & .392 & .364 & .235
& .484 & .404 & .440 & 4.5 & 2.1 \\

\qwen\ + LoRA (boxes) $\rightarrow$ SAM2
& $\mathcal{T}+\mathcal{I}$ & Basic
& \textbf{.599} & .530 & \textbf{.527} & .555 & .101
& \textbf{.720} & .550 & \textbf{.624} & 4.2 & \textbf{1.1} \\

\midrule
\rowcolor[gray]{0.94}
\multicolumn{13}{@{}l}{\emph{GT-informed diagnostic references}} \\

\rowcolor[gray]{0.94}
GT (text/frame) $\rightarrow$ SAM3
& -- & --
& .449 & .541 & .470 & .557 & .615
& .320 & .590 & .415 & 11.4 & 6.2 \\

\rowcolor[gray]{0.94}
GT (boxes/frame) $\rightarrow$ SAM2
& -- & --
& .894 & .837 & .833 & .828 & .856
& .808 & .940 & .869 & 7.0 & 1.1 \\

\rowcolor[gray]{0.94}
GT (text/video) $\rightarrow$ SAM3+Prop.
& -- & --
& .581 & .613 & .542 & .628 & .638
& .636 & .659 & .648 & 5.7 & 1.9 \\

\bottomrule
\end{tabular}%
}
\end{table*}
\paragraph{Reasoner context and propagation.}
Compared to task-only input ($\mathcal{T}$), providing single-frame context ($\mathcal{T}+\mathcal{I}$) to the reasoner slightly improves \giou\ (.297$\rightarrow$.312) and entity recall (.352$\rightarrow$.420), particularly for Implicit and Candidate entities (.228$\rightarrow$.400 and .241$\rightarrow$.459 mIoU), as most of these objects must be inferred from the visual context of the scene.  Explicit objects, which are named in the task, are better recovered from text alone (.444 vs. .350). Providing the full video as context ($\mathcal{T}{+}\mathcal{V}$) restores Explicit mIoU (.448), yields higher recall (.579), and raises substantially Implicit mIoU up to .579. However, this additional context increases false positives per frame (12.5 compared to 6.8), reducing entity identification P to the lowest value on the table (.186). Temporal propagation reduces false positives notably (12.47 to 4.11 FP/f), improving precision (.186$\rightarrow$.406),
F1 (.282$\rightarrow$.473), and \giou\ 
(.330$\rightarrow$.398), while keeping most of the recall. This suggests that selecting and propagating only high-confidence seeds effectively filters spurious per-frame detections. Incorporating additional prompting further improves \giou\ and entity identification, mainly by reducing false positives (4.1 to 1.9 per frame), while entity mIoU changes only marginally. These improvements require no task-specific training. 

\paragraph{Grounding strategies.}
Under the same reasoning context ($\mathcal{T}{+}\mathcal{I}$), the three grounding strategies exhibit distinct trade-offs. Text grounding with SAM3 achieves higher entity mIoU than GroundingDINO+SAM2 (.393 vs. .295),
particularly for Candidate entities (.459 vs. .260),
despite their similar \giou. Asking \qwen\ zero-shot to predict bounding boxes directly achieves higher \giou\ (.396) and a balanced P/R (.484/.404), but underperforms on Candidate entities (.235). While this setting is constrained to single-frame inference (because \qwen\ does not reliably localize boxes across video inputs), this experiment shows that leaving the spatial grounding to a MLLM is a competitive alternative for TAVOS.

\paragraph{Adaptation.} Keeping the same input context as in the previous experiment (\qwen\ (boxes), $\mathcal{T}{+}\mathcal{I}$), LoRA adaptation improves \giou\ (.396$\rightarrow$.599) and F1 (.440$\rightarrow$.624), matching the best zero-shot pipeline in \giou\ while surpassing its F1 score (.592). This shows the value of the TAVOS training split for selecting task-relevant objects. However, Candidate mIoU drops to .101, possibly because they are scarce in the data (7.2\% of the annotated masks), leaving rare tiers as an open challenge.
 
\paragraph{GT-informed references.} These diagnostics replace the reasoner by GT annotations: the entities visible in each frame (frame), or with the whole clip context (video). In the equivalent pipeline, using GT text labels raises \giou\ from .312 to .449 (\qwen\ (text)$\rightarrow$ SAM3, $\mathcal{T}+\mathcal{I}$), while GT boxes prompting SAM2 reach .894, versus .396 for \qwen\ (boxes). Therefore, even when the right objects are identified, text labels are a less informative prompt than boxes, which contain explicit spatial information. In the video-level setting, GT labels with propagation reach .581 \giou\, below the best modular pipeline (.599), although with higher F1, suggesting that the segmenter is sensitive to how the text prompt is worded.
 
\paragraph{Prompting strategy.}
\label{sec:exp_prompt}
Finally, we isolate the role of the prompting strategy by evaluating the same pipeline varying only the instructions to the reasoning model. As shown in \cref{tab:prompting}, adding grading and filtering to the basic prompt improves \giou\ from .398$\rightarrow$.477$\rightarrow$.537. Adding a proper definition of the relevance taxonomy into the prompt improves pixel precision but reduces recall. However, combining taxonomy with grading and filtering achieves substantially better results (\giou\ of .594), with further increase with $\tau_G=5$, reaching the best result in the table (.599 of \giou\ and .766 of P). A similar trend can be observed in entity-level metrics. While few-shot prompting also provides improvements over Basic (.488), combining it with grading is less consistent (.461, .520 with $\tau_G$), which can be explained since our few-shot examples do not include grades. Overall, this experiment highlights the sensitivity of task-aware segmentation to how functional relevance is specified. In particular, the strongest improvements come from reducing the prediction of irrelevant objects rather than simply increasing object coverage.

\subsection*{Key takeaways.}
(i) Current end-to-end models are far from solving TAVOS, whereas modular pipelines
are a strong alternative.
(ii) The bottleneck is deciding \emph{what} is relevant and how to prompt the
segmenter, not mask quality: GT boxes nearly solve segmentation, but text prompts,
even with correct object names, do not.
(iii) Most gains come from precision rather than coverage: suppressing irrelevant
predictions (via prompting, grade filtering, or propagation) matters more than
retrieving more objects.
(iv) Video context helps mainly Implicit objects, while propagation mainly removes
spurious predictions.
(v) Adapting the reasoner on the training split helps substantially, but not
uniformly: rare tiers such as Candidate degrade, which motivates tier-wise analysis.

\begin{table}[t]
\caption{\textbf{Prompting strategy} (Reasoner $\mathcal{T}{+}\mathcal{V}$
$\rightarrow$ SAM3 + Prop.).
We compare Basic, taxonomy-aware (Tax.), and few-shot (FS) prompts,
each without grading, with relevance grading (Grade), and with
grade-based filtering ($\tau_G=5$).
\textbf{Bold}: best; \underline{underline}: second best.}
\label{tab:prompting}
\centering
\scriptsize
\setlength{\tabcolsep}{3pt}
\resizebox{\columnwidth}{!}{%
\begin{tabular}{@{}llccccc@{}}
\toprule
& & \multicolumn{2}{c}{Pixel-level}
& \multicolumn{3}{c}{Entity-level} \\
\cmidrule(lr){3-4}
\cmidrule(l){5-7}
Prompt & Grade & TA-IoU & P/R
& mIoU & P/R & F1 \\
\midrule

Basic & ---
& .398 & .458/.717
& .548 & .406/.569 & .473 \\
& Grade
& .477 & .511/\textbf{.799}
& .564 & .477/.590 & .528 \\
& Grade + $\tau_G$
& .537 & .604/\underline{.793}
& .562 & .548/.586 & .567 \\

\midrule

+ Tax. & ---
& .474 & .728/.654
& .471 & .538/.520 & .529 \\
& Grade
& \underline{.594} & \underline{.744}/.743
& .558 & \underline{.589}/.589 & \underline{.589} \\
& Grade + $\tau_G$
& \textbf{.599} & \textbf{.766}/.735
& .557 & \textbf{.599}/.585 & \textbf{.592} \\

\midrule

+ FS & ---
& .488 & .544/.752
& \textbf{.589} & .471/\textbf{.619} & .535 \\
& Grade
& .461 & .497/.792
& \underline{.574} & .457/\underline{.612} & .523 \\
& Grade + $\tau_G$
& .520 & .603/.759
& .564 & .544/.596 & .569 \\

\bottomrule
\end{tabular}%
}
\end{table}
\section{Conclusions}
\label{sec:Conclusions}

We introduced \textbf{TAVOS}, a benchmark for Task-Aware Video Object Segmentation built upon HD-EPIC, where the input is a high-level task description and a video and the output is the segmentation of every object functionally relevant for the task. We release dense annotations, a formal problem definition, and an evaluation protocol with pixel-level and entity-level metrics, organized into relevance tiers. Current end-to-end models are far from solving the task (best TA-IoU $.285$), while a modular pipeline combining a reasoner (\qwen) with open-vocabulary segmentation reaches $.599$. Deciding what is relevant, rather than mask quality remains the main bottleneck. TAVOS is currently limited to cooking videos from nine kitchens and to short clips, so generalization to other procedural domains and to longer, untrimmed videos remains to be studied. We hope TAVOS encourages models that reason about what a task requires, and not only about what it names, as a step towards proactive egocentric assistants.

\section{Acknowledgements}
This work was supported by project PID2024-158322OB-I00 and grant PRE2022-104910 (MCIN/AEI/10.13039/501100011033/ FEDER, UE).

{\small\putbib[main]}
\end{bibunit}

\let\cref\oldcref \let\Cref\oldCref
\clearpage\begin{bibunit}

\setcounter{figure}{0} 
\renewcommand{\thefigure}{S\arabic{figure}} 
\renewcommand{\theHfigure}{S\arabic{figure}} 

\setcounter{table}{0}
\renewcommand{\thetable}{S\arabic{table}}
\renewcommand{\theHtable}{S\arabic{table}} % 

\clearpage
\setcounter{page}{1}
\maketitlesupplementary

\let\paragraph\oldparagraph
\newcommand{\lab}[1]{{\setlength{\fboxsep}{1.2pt}\colorbox{gray!15}{\small\texttt{#1}}}}

\appendix

\etocsetlocaltop.toc{part}
\etocsetnexttocdepth{2}
\etocsettocstyle{\noindent\textbf{Contents}\par\small}{\par\medskip}
\localtableofcontents

\section{TAVOS Dataset}
\label{supp:dataset}

This section expands \cref{sec:dataset} with the details of how TAVOS was built and what it consists of. We first describe the semi-automatic annotation pipeline (\cref{supp:annotation}) and the written annotation protocol (\cref{supp:guidelines}). We then report the inter-annotator agreement on both mask quality and tier assignment (\cref{supp:iaa}) and the statistics of the resulting dataset (\cref{supp:statistics}), and close with its licensing and release (\cref{supp:licensing}).

\subsection{Semi-automatic annotation pipeline}
\label{supp:annotation}

We introduce a semi-automatic, human-in-the-loop (HITL) pipeline that balances scalability with high-quality dense masks. We leverage modern segmentation foundation models, specifically SAM3~\cite{sam3} and SAM2~\cite{sam2}, for object segmentation and temporal propagation across frames. Human annotators subsequently refine these automatic annotations by removing task-irrelevant entities, adding omitted task-relevant objects, renaming incorrect labels and ensuring taxonomic consistency across annotations. The annotation process is organized in three stages:

\subsubsection{Stage 1: Automatic Stage}
The first stage generates a high-recall set of object masks by combining the structured annotations of HD-EPIC~\cite{hdepic} with the segmentation capabilities of SAM models.

\paragraph{Semantic Mapping and Noun Extraction.}
First, each recipe step (adopted as a task $\mathcal{T}$) is mapped to its temporal interval in the raw video. Cross-referencing these intervals with HD-EPIC annotations, we retrieve possibly task-relevant objects from two complementary sources:

\begin{enumerate}
    \item \textbf{Narration nouns}: object nouns extracted from natural language narrations overlapping the recipe step.
    \item \textbf{Visual interaction seeds}: bounding boxes retrieved at contact boundaries, providing spatial cues for object localization. 
\end{enumerate}

\paragraph{Clip extraction.}
Recipe steps can last several minutes, so we select a single clip of up to 20 seconds from each task interval, prioritizing task diversity over temporal coverage. We sample every second frame from the original 30 FPS video, resulting in clips of up to 300 frames. Each clip inherits the task and its associated objects, i.e., the narration nouns and the visual interaction seeds. We deliberately collect narration nouns over the entire recipe step, rather than only within the clip, to maximize recall. In contrast, the visual interaction seeds are restricted to the bounding boxes that fall within the clip.

\paragraph{Mask Initialization and Propagation.}
\label{supp:mask_propagation}

Given the initial objects associated with each clip, we perform automatic mask generation using SAM models. For visual interaction seeds, these annotations are used as spatial prompts to initialize bidirectional mask propagation within the clip.
For narration nouns, we prompt SAM3~\cite{sam3} as an open-vocabulary segmentation model on about 15 uniformly sampled frames of the clip. The resulting mask proposals are ranked by confidence across all sampled frames, and the bounding boxes of the top $K=3$ proposals are retained as mask propagation seeds. Seeds are processed sequentially using a greedy strategy. The highest-confidence seed initializes the SAM3 video predictor, which propagates the mask bidirectionally throughout the clip. We call each of these temporally propagated mask sequences a \textit{track} or \textit{masklet}. To avoid redundant tracks, each subsequent seed is checked against previously propagated masks at the corresponding timestamp. Seeds whose bounding boxes have an Intersection over Union (IoU) greater than 0.7 with the bounding box of an existing propagated mask are discarded. Otherwise, they are used to initialize a new track. This iterative procedure allows multiple instances of the same object to be recovered, including those missed in other sampled frames or temporarily occluded.

Finally, propagated tracks are consolidated based on their temporal overlap. Tracks associated with the same object noun are considered duplicates and merged when their mean IoU across shared frames is at least 0.6. Conversely, when tracks associated with different nouns exhibit the same degree of overlap, only one is retained, prioritizing tracks initialized from visual interaction seeds, and otherwise the one with the highest detection confidence. Overlaps between the remaining masks are preserved, since our protocol allows overlapping objects (\cref{supp:guidelines}).

\subsubsection{Stage 2: Human-in-the-Loop Refinement}
The mask set generated in Stage 1 may contain spurious objects or omit contextually relevant entities. To address these limitations, we introduce a Human-in-the-Loop (HITL) refinement stage to verify, correct, and complete the automated proposals.

\begin{figure}
    \centering
    \makebox[\linewidth][c]{
    \includegraphics[width=\linewidth]{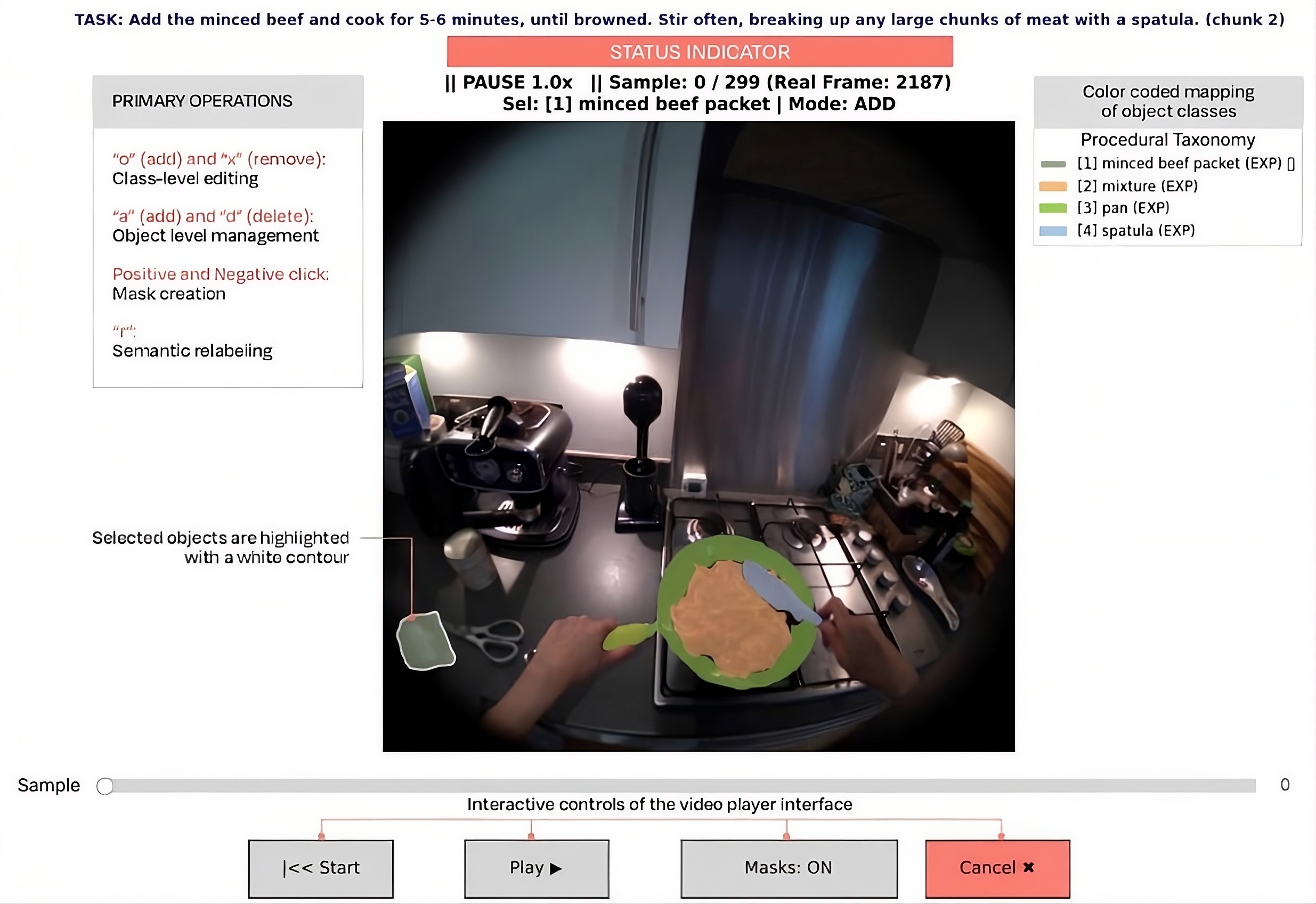}}
    \caption{\textbf{Annotation tool interface.} Integrated view of the video player, interactive annotation controls, color-coded object legend and status panel displaying editing modes and object metadata.}
    \label{fig:interfaz}
\end{figure}

\paragraph{Custom Annotation Interface.}
We developed a dedicated annotation interface for video-based mask correction and object-level editing that combines video playback, segmentation outputs, and semantic labels (\cref{fig:interfaz}). Specifically, the interface integrates three key components:
\begin{enumerate}
    \item \textbf{Synchronized view:} A 15 FPS video player with real-time mask overlays, paired with the clip's task description and an interactive timeline for frame navigation. In addition, a dynamic, color-coded object legend allows annotators to identify individual entities and monitor their presence throughout the clip.
    \item \textbf{Interactive segmentation support:} Integration with a SAM-based segmentation module enables annotators to generate masks using sparse visual prompts (positive/negative clicks), with automatic bidirectional propagation within each clip.
    \item \textbf{Interactive visual feedback:} Selected objects are highlighted in the video viewer and the object legend, and color can be reassigned in real time to distinguish adjacent entities and facilitate visual inspection of their segmentation boundaries.
\end{enumerate}

\paragraph{Refinement Operations.}
Annotators perform structured corrections over each clip through three primary operations, following the annotation protocol (\cref{supp:guidelines}):
\begin{enumerate}
    \item \textbf{Label editing:} Annotators can introduce new labels inferred from visual context, change their name, or remove those deemed irrelevant to the task.
     \item \textbf{Track management:} Tracks associated with each label can be added or removed to account for multiple instances of the same object (e.g., several bowls) or to correct partial, missed or spurious detections. Since all tracks sharing a label are grouped into a single entity, annotators can also add tracks to complete an object that a single track does not cover.
    \item \textbf{Mask correction:} Annotators can delete unsatisfactory masks and re-generate them using sparse visual prompts (positive/negative clicks) with SAM2 \cite{sam2} until the desired segmentation quality is achieved.
\end{enumerate}

\paragraph{Traceability and Quality Control.} All manual interventions are logged with the operation type, timestamp, and annotator identity. Uncertain or borderline instances are flagged via an internal uncertainty marker for a subsequent review pass to maintain consistency across annotations. Additionally, the annotation interface provides an Auto-Stop Mode that pauses the video player at any frame where an entity has no mask, to prompt annotators to inspect potential temporal gaps.

\subsubsection{Stage 3: Taxonomic Classification}
The final stage of the pipeline involves reviewing the annotations for consistency and assigning the four-tier functional taxonomy (\textit{Explicit}, \textit{Implicit}, \textit{Candidate}, and \textit{Ambiguous}) to the final functional entities, strictly following the annotation protocol described in \cref{supp:guidelines}. Quantitative validation of both spatial segmentation and taxonomic consistency across annotators is detailed in \cref{supp:iaa}.

\subsection{Detailed annotation protocol}
\label{supp:guidelines}
To ensure consistent and reproducible annotations across the dataset, annotators followed a standardized written protocol accompanied by examples. Below, we detail the core annotation units, functional tier definitions, temporal consistency rules, and edge-case conventions governing how each task $\mathcal{T}$ is segmented and labeled.

\begin{figure}
    \centering
    \includegraphics[width=0.9\linewidth]{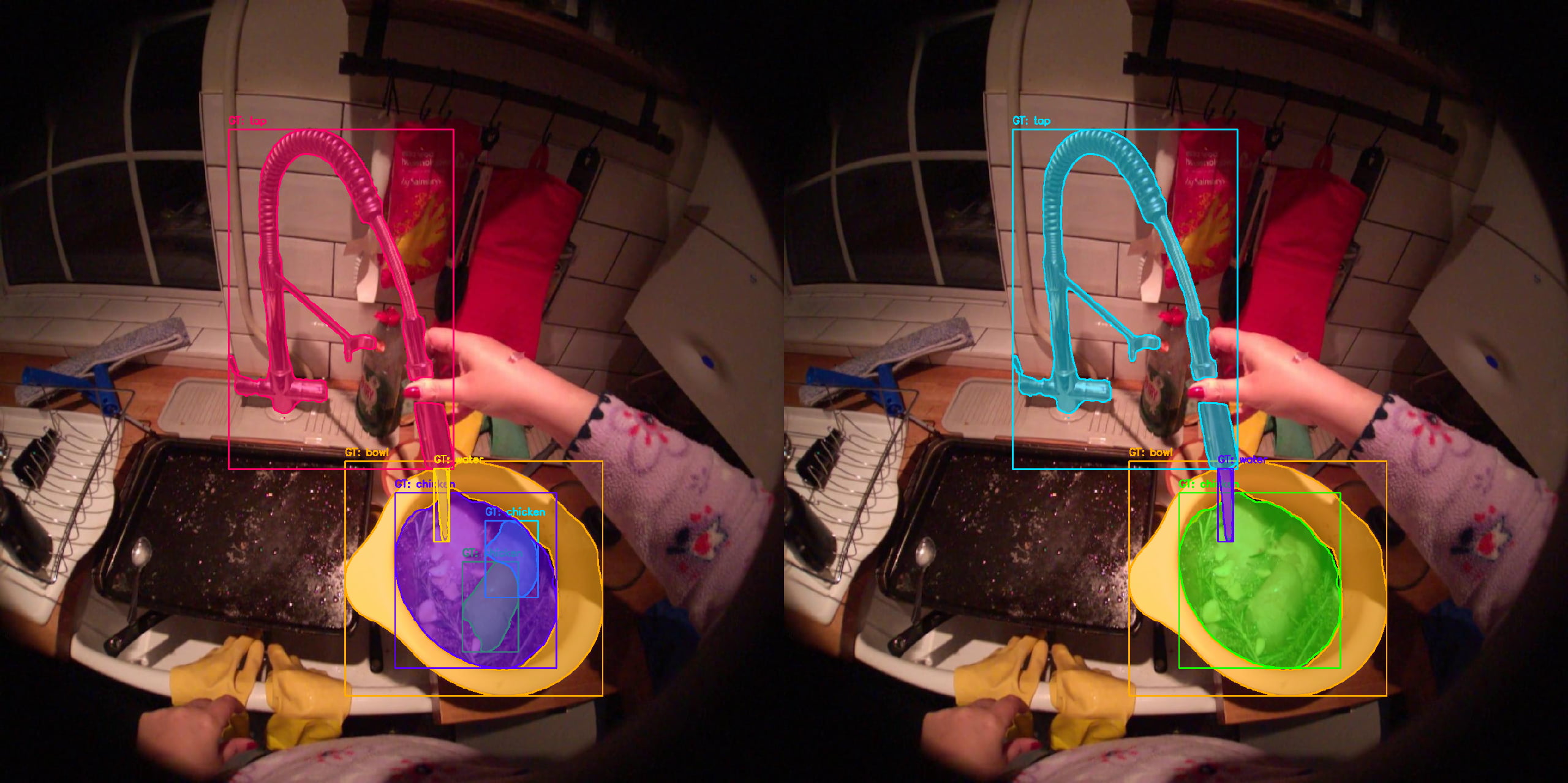}
    \caption{\textbf{Unit of annotation}. Several chicken pieces have been labeled as \lab{chicken}, as well as the mixture. All those masks are aggregated into a single functional entity.}
    \label{fig:semantic_instance_aggregation}
\end{figure}

\paragraph{Unit of annotation.}
Each task is annotated within a single video clip, where the fundamental unit is an \textbf{entity}, identified by its \textbf{label} (a free-form name given by the annotator) and a single tier, constant throughout the clip. An entity may cover multiple physical instances and disconnected regions, such as three cups, an onion that transitions from whole to halved and chopped, or several pieces of chicken (\cref{fig:semantic_instance_aggregation}). Consequently, assigning multiple SAM tracks to the same label merges them into a single annotation unit rather than creating separate entities. A new entity is created only when the semantic label or the functional tier differs (e.g., \lab{pot} as EXP versus \lab{other pot} as CND, rather than numbering identical instances of the same role such as \lab{parsley\_1} and \lab{parsley\_2}). Label names are free-form, simple English descriptors (e.g., \lab{bowl} rather than \lab{blue bowl with flour}). Objects are segmented in full without manually trimming overlaps (e.g., an ingredient inside a bowl may overlap with the bowl itself, see \cref{fig:example_dual}). Finally, only visible pixels are segmented. Partially occluded objects are segmented solely over their visible parts, while hands and arms are never annotated and are treated strictly as occluders.

\paragraph{Tiers.}
Each annotated label is assigned to one of four functional tiers according to its role in the task $\mathcal{T}$:

\begin{itemize}
  \item \textbf{Explicit (EXP).} Entities explicitly referenced in $\mathcal{T}$ in a task-compatible state, covering four cases. 
  \emph{Named consumables:} all visible instances of a named ingredient in $\mathcal{T}$, whether or not the person touches them.
  \emph{Proxies:} any identifiable, non-discarded packaging or container specific to a named ingredient (e.g., a labeled jar, can, spice shaker, bag, or glass of water), regardless of fill level. For ``add parsley'', both the chopped parsley and an identifiable bag of parsley are EXP and can share the label \lab{parsley}.
  \emph{Named non-consumables} (tools, containers): if one is used, only the active instance is EXP while other plausible ones are CND (e.g., for ``put it on a plate'', the chosen plate is EXP and other free plates are CND). If none is used, all plausible instances are EXP.
  \emph{Named as a verb:} an action verb referring directly to an object makes that object EXP (e.g., ``microwave until hot'' makes the microwave EXP).

  \item \textbf{Implicit (IMP).}
  Unnamed entities required to accomplish $\mathcal{T}$ and inferred from visual context or procedural common sense, covering three cases.
  \emph{Action-inferred:} unnamed tools or devices required by the action of $\mathcal{T}$ when there is a single clear option (e.g., the knife used for ``chop the potatoes''), including devices that need not be manipulated (e.g., a lit hob when $\mathcal{T}$ implies cooking). Having a single clear option does not mean that only one object of that class exists, but that the video unambiguously identifies which entity fulfills the function (inferring that \emph{some} cup is needed does not make every visible cup IMP).
  \emph{Context-inferred:} unnamed tools, containers, or devices not directly implied by the verb of $\mathcal{T}$ but actively used in the video to execute the task (e.g., a spatula or an auxiliary bowl). If several equivalent objects exist and one is used, that one is IMP and the others are CND. This category also covers \emph{source containers}, meaning containers holding a named ingredient, even if never touched during the clip (e.g., a tub or bowl of vegetables that $\mathcal{T}$ asks to add), unless $\mathcal{T}$ explicitly names them.
  \emph{Unnamed consumables:} task-relevant unnamed ingredients that are actively used (e.g., oil poured to ``fry the onions''), as well as the unnamed content of a used container.

  \item \textbf{Candidate (CND).}
  Recognizable non-consumable objects that are never used but could plausibly serve the task, comprising two kinds: alternatives to the object that is used (another knife, board, or pan) and, in addition,  tools for an evident pending transformation of a named ingredient (e.g., a knife and board for ``add chopped onion'' when the onion is whole, or a grater next to a block of cheese). No candidates apply if the transformation is already done (evaluated at the start of the clip). Specifically, an object is CND only if (1) it is recognizable and compatible with the action or pending transformation, (2) it remains available during the whole clip (reachable, clean, not occupied by another task), and (3) there is no evidence of use. Failing (1) or (2) gives no mask (e.g., a peeler for ``stir the sauce'', a dirty bowl, or an upside-down plate), whereas failing (3) makes the object IMP (or EXP if $\mathcal{T}$ names its class). For $\mathcal{T}=$ ``make coffee'' with three free equivalent cups and none used, all three are CND under one label (\lab{cups}). If one is used, it becomes IMP (\lab{cup}) and the others stay CND (\lab{other cups}). Consumables are never CND.

  \item \textbf{Ambiguous (AMB).}
  Regions whose relevance cannot be reliably determined and are ignored in evaluation, covering confounding elements and genuine uncertainty: (i) \emph{residues and waste}, including peels, shells, or bones on active surfaces and clearly discarded packaging (crushed, thrown away, or never touched again); (ii) \emph{unverifiable identity or availability}, such as containers that might be proxies for a named ingredient but cannot be confirmed (e.g., soy sauce vs.\ vinegar), jars being actively searched, unrecognizable objects, or potential CND objects whose availability is uncertain (e.g., a pot that may be dirty); and (iii) \emph{invalid mentions and unsegmentable liquids}, covering named objects in an incompatible state (e.g., ``peel'' an already fried item), context-only mentions in $\mathcal{T}$ (e.g., ``the salad'' in ``before mixing the salad, whisk the dressing'', decided once from the instruction alone), and relevant transparent liquids that cannot be reliably delineated (e.g., water or oil), marked with an approximate region. AMB is never a shortcut for hard decisions. If an object is recognized and only its use is uncertain, the IMP/CND rules apply. Uncertainty flags raised during annotation (\cref{supp:annotation}) are resolved in the subsequent review pass. Only entities that remain genuinely undeterminable are assigned to AMB.
\end{itemize}

\paragraph{Objects without a mask.}
Several object categories are intentionally left unlabeled (assigned to background). First, objects actively used for an unrelated activity are excluded since they are neither EXP nor IMP, and cannot be CND because they are occupied. Second, an identified wrong ingredient mistakenly used instead of the one specified in $\mathcal{T}$ (e.g., sugar instead of salt) is omitted, becoming AMB only when its identity cannot be determined. Third, no empty or placeholder masks are created for objects named in $\mathcal{T}$ that never appear in the clip. Finally, architectural and fixed kitchen structures (e.g., countertops, sinks, cabinets, refrigerators, walls, or trash bins) are not annotated unless explicitly named in $\mathcal{T}$ or acting as the direct working surface of a transformation (e.g., kneading dough directly on the countertop). In contrast, appliances such as the hob, oven, and microwave are treated as devices rather than fixed structures.

\begin{figure*}[t]
    \centering
    \begin{subfigure}[b]{0.23\textwidth}
        \includegraphics[width=\textwidth]{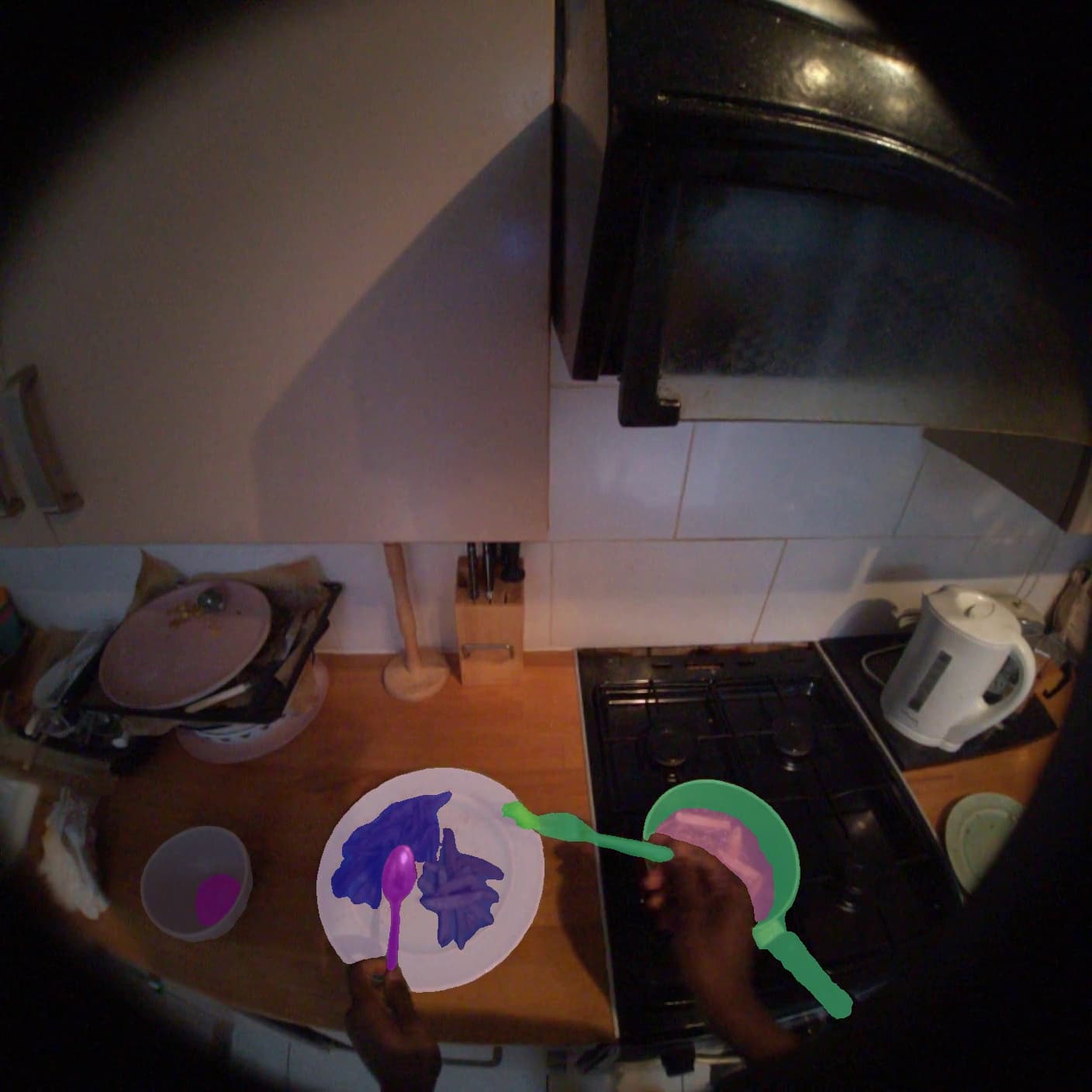}
        \caption{Persistent labeling}
    \end{subfigure}
    \hfill\rule[-0.1cm]{0.4pt}{5cm}\hfill
    \begin{subfigure}[b]{0.718\textwidth}
        \includegraphics[width=0.32\textwidth]{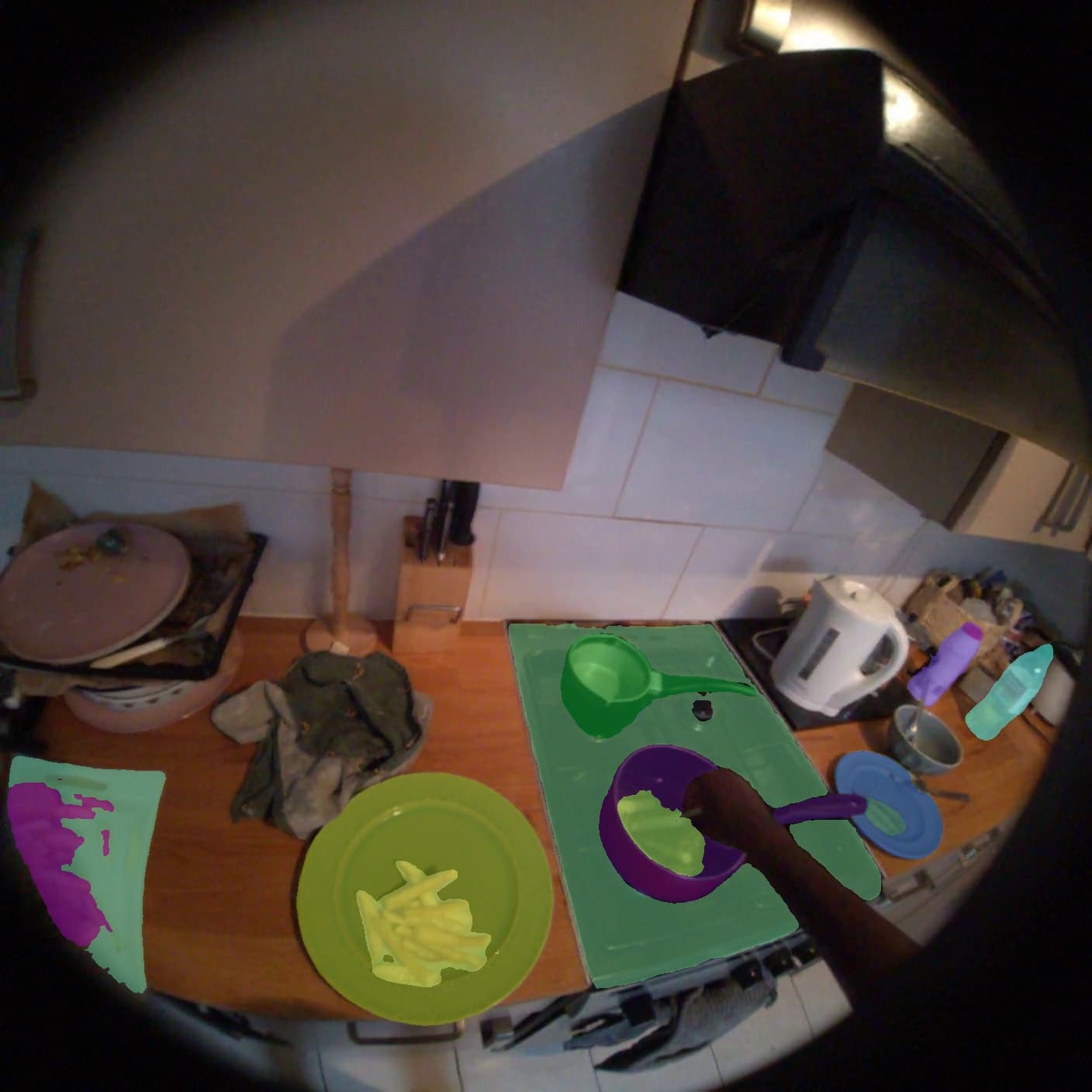}% 
        \includegraphics[width=0.32\textwidth]{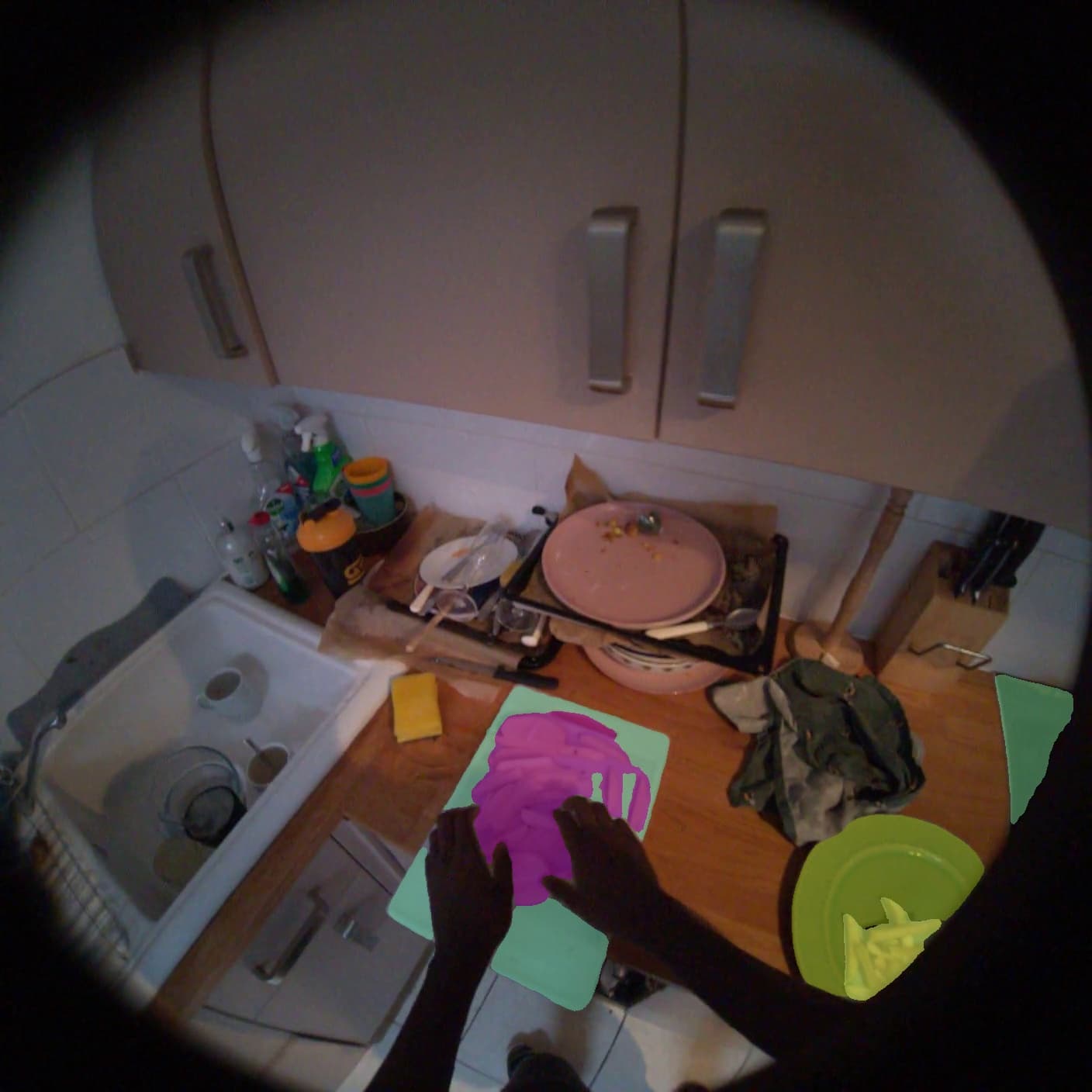}% 
        \includegraphics[width=0.32\textwidth]{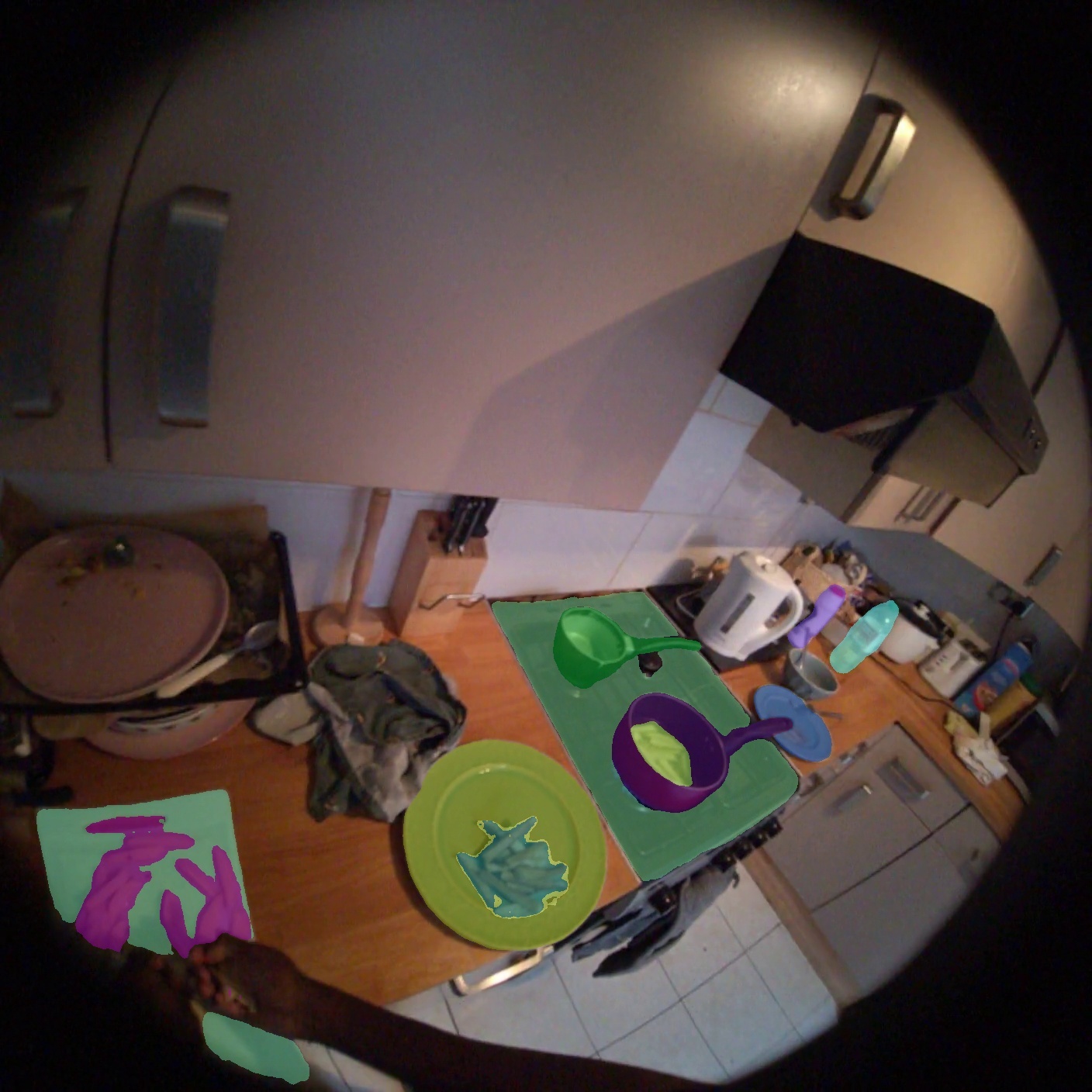}
        \caption{Re-entry}
    \end{subfigure}
    
    \caption{\textbf{Persistence and temporal constraints.} (a) \textit{Persistent labeling: } For task $\mathcal{T}=$ ``Once fried, transfer to a plate and season with peri-peri seasoning'', the seasoning remains segmented to stay within the user's visual awareness, even while potatoes are still being transferred. (b) \textit{Re-entry:} Objects stay with the same labels and assigned tiers even if they disappear from the field of view.
    }
    \label{fig:persistence}
\end{figure*}

\paragraph{Temporal rules.}
Tiers remain constant from the first to the last frame (\cref{fig:persistence}). An object that is \emph{used} or referenced at any point in the clip holds its functional tier (EXP or IMP) from frame~0, even before it is interacted with (\cref{fig:persistence}a). Annotators therefore review the entire clip before finalizing the annotations. Actions observed within the clip constitute valid evidence, whereas annotators never extrapolate future intent beyond the clip boundaries nor arbitrarily select a single option when no evidence of choice exists. An object is considered used when it is touched or moved to carry out $\mathcal{T}$, when it receives or delivers food, or when it performs its active function (e.g., a lit hob heating a pan). However, simply moving an object aside to clear workspace does not count as use. Notably, functional use only needs to occur in a single frame to qualify as EXP or IMP, whereas CND eligibility requires the object to remain available (clean, reachable, and unoccupied) throughout the entire clip, meaning that if it becomes soiled or occupied even briefly, it is disqualified as a CND for the whole clip. Finally, objects that temporarily exit and re-enter the camera view retain their identity and tier across all visible frames (\cref{fig:persistence}b), and partial or full occlusions are never treated as disappearances.

\paragraph{Other conventions.}
Lexical synonyms and functional equivalents (pot and pan, chopping board and cutting board) are treated as equivalent for tier assignment. For instance, if $\mathcal{T}$ mentions a \lab{pot} and the person uses a pan instead, the pan is labeled EXP, while any unused pot remains a CND. Detachable parts of an appliance (such as a blender jar or grinder lid) are included within the main device mask, whereas independent covers (such as a pan lid) are segmented separately if used (IMP, or EXP if named). Handles are always part of their container, and jar or bottle lids belong to the container when attached and are left unlabeled once removed, unless named in $\mathcal{T}$. The kitchen scale follows a dedicated rule that overrides general use. It is EXP only when $\mathcal{T}$ mentions \lab{scale}, IMP when $\mathcal{T}$ instructs to measure or weigh, and unlabeled otherwise even if physically used (quantities such as ``50~g'' alone do not make it EXP). Named water is annotated through its container (\lab{water}, EXP).

\subsection{Inter-Annotator Agreement}
\label{supp:iaa}

To quantitatively evaluate annotation reliability across both spatial segmentation and taxonomic classification, we conducted two complementary inter-annotator agreement (IAA) studies involving three independent annotators. Prior to the formal evaluation, all annotators read the written protocol (\cref{supp:guidelines}) and completed a brief warm-up round on $10$ representative examples, reviewing their initial outputs together to align on boundary cases.

\paragraph{Object and Spatial Agreement.}
First, all three annotators independently annotated an identical subset of 20 video clips from scratch (task-relevant object discovery and mask tracking), using the same SAM-assisted tool from \cref{supp:annotation}. Object discovery (F1) was evaluated at the spatio-temporal entity level across each clip, while spatial mask quality (IoU) was computed frame-by-frame and averaged over each matched entity's duration. Since each annotator already groups the masks of an object under a single label, all masks sharing a label were merged into one entity per annotator, and entities were matched one-to-one across annotators by IoU\,$>$\,0.5 on the masks accumulated over the clip. Averaged over the three annotator pairs, the annotations achieve an entity-level detection F1 of 0.876 (95\% CI [0.840, 0.919]) and a mean mask IoU of 0.910 [0.887, 0.932], with IoU\,$>$\,0.90 in 70.4\% of matched entities (intervals from a bootstrap over clips). Allowing many-to-many matches across granularities would raise these values to 0.915 and 0.929. 

\paragraph{Taxonomic Classification Agreement.}
Second, to decouple semantic tier assignment from segmentation variance, the three annotators independently classified $N=100$ pre-segmented entities. To prevent forced-choice bias and assess their ability to filter out irrelevant objects, we included a fifth option (\textit{Not relevant}) alongside the four dataset tiers. Even under this stricter 5-class setup, annotators achieved \textit{almost perfect} global agreement ~\cite{landis1977measurement}, with Fleiss' $\kappa = 0.844$, Krippendorff's $\alpha = 0.845$, and $88.7\%$ mean pairwise agreement (reaching unanimous consensus on $84.0\%$ of entities and at least majority consensus on $98.0\%$).
At the tier level, agreement is almost perfect for the primary functional tiers  (\textit{Explicit} with $\kappa = 0.927$ and \textit{Implicit} with $\kappa = 0.861$), whereas the inherently more subjective tiers maintain \textit{substantial} agreement (\textit{Candidate} with $\kappa = 0.787$ and \textit{Ambiguous} with $\kappa = 0.771$), with most residual disagreements involving \textit{Not relevant}. In the benchmark, Ambiguous entities are excluded from quantitative evaluation to ensure benchmark clarity, and they are likewise ignored in the spatial study above.

\subsection{Dataset statistics}
\label{supp:statistics}

To further characterize the visual and structural complexity of TAVOS, we present a detailed statistical analysis of the benchmark across task, entity, and mask granularities, examining task and annotation statistics, complexity correlations, functional composition, spatial characteristics, temporal persistence, and dataset split composition.

\begin{figure*}[t!]
    \centering
    \includegraphics[width=\textwidth]{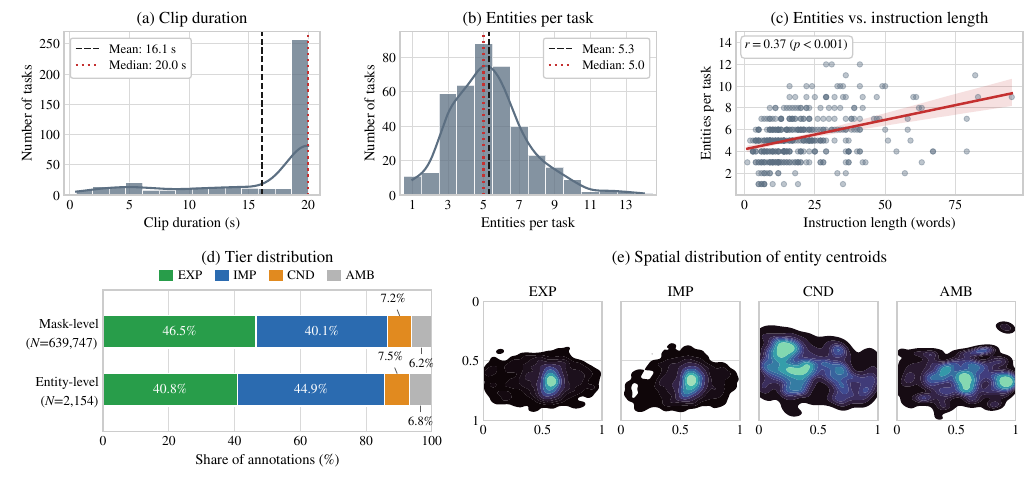}
    \caption{\textbf{Dataset statistics.} (a) Clip duration and (b) number of functional entities per task; vertical lines mark the mean and the median, and most clips reach the 20\,s limit. (c) Entities per task against instruction length in words, with a linear fit ($r = 0.37$). (d) Share of each functional tier at the mask level ($N = 639{,}747$) and at the entity level ($N = 2{,}154$). (e) Spatial density of entity centroids in normalized image coordinates, per tier.}
    \label{fig:supp_stats}
\end{figure*}

\paragraph{Task and annotation statistics.}
TAVOS comprises 406 task clips with an average duration of 16.1\,s ($\text{SD} = 6.0$\,s,  median = 20.0\,s), corresponding to an average of 241.6 annotated frames per clip (median = 300). Across the dataset, each clip contains an average of 5.31 annotated entities (median = 5, range: 1--14). \cref{fig:supp_stats}\,(a, b) illustrates the distributions of clip durations and entities per task, highlighting the broad variability in task complexity across the benchmark.

\paragraph{Complexity correlations.}
We also examine how task complexity relates to linguistic structure. As shown in \cref{fig:supp_stats}\,(c), the number of functional entities per task exhibits a moderate positive correlation with instruction length in words (Pearson $r = 0.37$, $p < 0.001$). This suggests that longer instructions typically involve more tools, ingredients, and supporting objects, whereas concise, single-verb commands focus on fewer entities.

\paragraph{Functional composition across granularity levels.}
At the mask level, \textit{Explicit} masks account for the largest share of annotations (46.5\%), followed by \textit{Implicit} (40.1\%), \textit{Candidate} (7.2\%), and \textit{Ambiguous} (6.2\%), see \cref{fig:supp_stats}\,(d). Extending this analysis to the entity level (across 2,154 annotated entities), the ranking of the two dominant tiers reverses: \textit{Implicit} becomes the most prevalent tier (44.9\%), surpassing \textit{Explicit} (40.8\%), \textit{Candidate} (7.5\%), and \textit{Ambiguous} (6.8\%). This pattern suggests that \textit{Explicit} entities often correspond to multi-instance targets or countable ingredients (e.g., multiple pieces of food) that require several individual masks per frame, yielding a higher mask-to-entity ratio. 
At the task level, the four functional tiers are not mutually exclusive and frequently co-occur within the same activity. Specifically, 180 tasks contain only \textit{Explicit} and \textit{Implicit} entities (44.3\%), while 84 tasks (20.7\%) involve \textit{Explicit}, \textit{Implicit}, and \textit{Candidate} entities simultaneously, and 38 tasks (9.4\%) include all four tiers. Conversely, only 25 tasks (6.2\%) contain exclusively \textit{Explicit} entities.

\paragraph{Spatial characteristics and temporal persistence.}
Examining the spatial scale of annotated masks reveals marked differences across tiers. The median relative mask area (normalized by image resolution) is 0.0048 for \textit{Explicit}, 0.0098 for \textit{Implicit}, 0.0025 for \textit{Candidate}, and 0.0039 for \textit{Ambiguous} masks. Notably, \textit{Implicit} masks (often corresponding to supporting surfaces, containers, or larger background tools) occupy roughly twice the median area of \textit{Explicit} targets, whereas \textit{Candidate} objects tend to be substantially smaller. \cref{fig:supp_stats}\,(e) shows that \textit{Explicit} and \textit{Implicit} targets concentrate in the lower-central region of the frame, where most interactions happen, whereas \textit{Candidate} and \textit{Ambiguous} objects are more broadly dispersed.
A similar contrast appears over time: counting the fraction of frames where the entity is visible, \textit{Explicit} and \textit{Implicit} entities exhibit identical average presence ratios (93.7\% for both), whereas \textit{Candidate} and \textit{Ambiguous} entities appear more intermittently (82.5\% and 87.1\%, respectively), suggesting that the first two categories are the primary subject of the ongoing interaction.

\paragraph{Dataset splits.}
Following HD-EPIC's participants, the splits are cross-subject, with 6 participants for training, 1 for validation, and 2 for test, ensuring that the test set features kitchens unseen during training (\cref{sec:dataset}). \cref{tab:supp_splits} summarizes the size and tier composition of each subset, partitioning the 406 clips into 268 training (66.0\%), 63 validation (15.5\%), and 75 test (18.5\%) clips. Notably, functional tier proportions remain well balanced across all three partitions, with \textit{Explicit} and \textit{Implicit} masks jointly accounting for 85--90\% of the annotations in every split, while \textit{Candidate} (5.1--8.2\%) and \textit{Ambiguous} (5.0--7.4\%) masks retain comparable shares.
\begin{table}[t]
\caption{\textbf{Dataset split composition.} Breakdown of participants, clips, annotations, and functional tier shares across the cross-subject training, validation, and test subsets.
} 
\centering
\small
\setlength{\tabcolsep}{7pt}
\begin{tabular}{@{}lcccc@{}}
\toprule
& \multicolumn{3}{c}{\textbf{Split}} & \\
\cmidrule(lr){2-4}
\textbf{Statistic} & \textbf{Train} & \textbf{Val} & \textbf{Test} & \textbf{Total} \\
\midrule
Participants & 6 & 1 & 2 & 9 \\
Clips & 268 & 63 & 75 & 406 \\
Annotated frames & 65,143 & 16,833 & 16,123 & 98,099 \\
Entities & 1,460 & 317 & 377 & 2,154 \\
Masks & 426,830 & 99,387 & 113,530 & 639,747 \\
\midrule
\multicolumn{5}{@{}l}{\textit{Share of masks per tier (\%)}} \\
\quad Explicit & 47.1 & 47.3 & 43.8 & 46.5 \\
\quad Implicit & 38.5 & 40.3 & 46.0 & 40.1 \\
\quad Candidate & 8.2 & 5.1 & 5.3 & 7.2 \\
\quad Ambiguous & 6.2 & 7.4 & 5.0 & 6.2 \\
\bottomrule
\end{tabular}
\label{tab:supp_splits}
\end{table}

\subsection{Licensing and release}
\label{supp:licensing}
TAVOS is built on the videos of HD-EPIC and adds no new recordings. Our annotations are derived from HD-EPIC and will be released under terms compatible with those of the original dataset. We do not redistribute the videos: a script is provided to extract the clips from the original HD-EPIC release. The dataset, evaluation code and baselines will be publicly released upon acceptance.
\section{Detailed definition of TAVOS metrics}
\label{supp:metrics}

This section details the TAVOS evaluation. We first establish the notation (\cref{supp:formal_notation}) and give an overview of the protocol (\cref{supp:evaluation_protocol}), then define the pixel-level segmentation metrics (\cref{supp:pixel_eval}) and the entity-level matching and identification metrics (\cref{supp:entity_eval}). Finally, we report additional diagnostics (\cref{supp:additional_diagnostics}).

\subsection{Formal notation}
\label{supp:formal_notation}

Let $\mathcal{V}=\{f_t\}_{t=1}^{T}$ be a video clip associated with a procedural task $\mathcal{T}$ (\cref{sec:problem}). The GT is a set of functional entities $\mathcal{G}=\{g_1,\dots,g_n\}$ (\cref{supp:guidelines,supp:evaluation_protocol}). Each $g_i$ has a binary mask $m_{i,t}\in\{0,1\}^{H\times W}$ at frame $t$, an open-vocabulary label $l_i$, and a relevance tier $r_i\in\{\mathrm{EXP},\mathrm{IMP},\mathrm{CND},\mathrm{AMB}\}$. Label and tier are constant along the clip, and $\mathcal{G}_t\subseteq\mathcal{G}$ denotes the entities with a non-empty mask at frame $t$. Let $\mathcal{K}$ be the set of evaluated clips and $\mathcal{F}_k$ the evaluated frames of clip $k$. We drop the clip index when it is clear from context.
 
A model outputs at frame $t$ a set of predicted masks $\mathcal{P}_t=\{\hat{p}_{j,t}\}_{j=1}^{n'_t}$, each with a binary mask $\hat{m}_{j,t}$ and, optionally, a label $\hat{l}_{j,t}$. This representation supports methods with a single mask, one mask per entity or per instance, and with or without labels. At frame $t$ we use the following pixel maps. 
\begin{itemize}
    \item $M_t=\bigcup_{g_i\in\mathcal{G}_t,\, r_i\neq\mathrm{AMB}} m_{i,t}$ is the union of the non-ambiguous GT masks,
    \item $A_t=\big(\bigcup_{g_i\in\mathcal{G}_t,\,r_i=\mathrm{AMB}} m_{i,t}\big) \setminus M_t$ is the region labeled only as ambiguous, which is ignored in evaluation,
    \item $\hat{M}_t=\bigcup_j \hat{m}_{j,t}$ is the union of predicted masks,
    \item $\hat{M}^{*}_t=\hat{M}_t\setminus A_t$ is the same mask after ignoring the ambiguous-only pixels ($A_t$).
\end{itemize}
Indices $i$, $j$, $k$ and $t$ denote entities, predictions, clips and frames, respectively.

\subsection{Evaluation protocol}
\label{supp:evaluation_protocol}

We evaluate all methods on the same annotated frames from the evaluation subset (\cref{sec:dataset}), regardless of the visual context given to the model. Some methods predict each frame independently from single-frame context, whereas others use video context.

\paragraph{Ground-truth entities.}
Following the unit of annotation (\cref{supp:guidelines}), all GT tracks sharing the same label and tier are merged, by union of their masks, into one functional entity mask per frame. This avoids penalizing differences in instance decomposition, such as segmenting several pieces of an ingredient individually or as a single region (e.g., several oranges in a bowl, or a group of mushrooms; see \cref{fig:semantic_instance_aggregation}).

\begin{figure}[t]
  \centering
  \includegraphics[width=\linewidth]{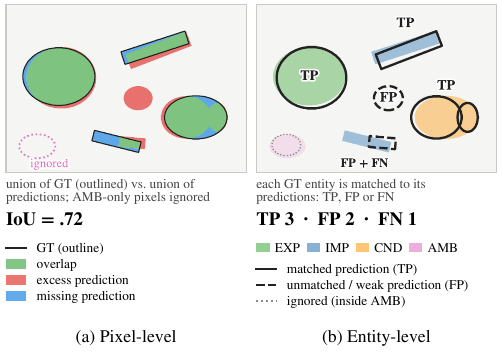}
  \caption{\textbf{The two evaluation levels on the same toy example.} (a) Pixel-level: the union of the GT masks (black outline) is compared with the union of the predictions (overlap in green, excess prediction in red, missing prediction in blue). Pixels covered only by AMB entities are ignored. (b) Entity-level: each GT entity (filled, colored by tier) is matched to its predicted masks (outlined), and every match is counted as a true positive (TP), false positive (FP) or false negative (FN). Colors indicate the tier of each GT entity (EXP, IMP, CND, AMB).}
  \label{fig:eval_levels}
\end{figure}

\paragraph{Evaluation levels.}
To accommodate methods with different output representations, we distinguish two complementary levels (\cref{fig:eval_levels}):
 
\begin{itemize}
    \item \textbf{Pixel-level evaluation (matching-free):} All GT and predicted masks are independently merged into binary maps, and metrics are computed directly from them, without any matching or semantic labeling.
    \item \textbf{Entity-level evaluation (matching-based):} For methods that produce multiple masks, predictions are spatially associated with GT entities through label-agnostic matching. This enables evaluating the localization and identification of individual entities, including methods that represent a single entity with several predicted masks.
\end{itemize}

\paragraph{Ambiguous regions.}
Entities labeled as Ambiguous (AMB) are treated as \textit{ignore} regions, following the \textit{void}/\textit{ignore} convention of established segmentation benchmarks~\cite{cordts2016cityscapes,coco}. They are never targets of entity-level evaluation, predicted pixels falling in ambiguous-only regions ($A_t$ in \cref{supp:formal_notation}) are ignored in pixel-level evaluation, and predictions lying mostly within them are discarded before entity many-to-one aggregation (\cref{supp:entity_eval}).

\paragraph{Metric aggregation.}
Spatial metrics (pixel-level IoU, tier coverage and entity mIoU) are averaged within each clip and then across clips, so that every task weighs the same regardless of its duration or number of annotated entities. 
We take the task as the unit of evaluation because frames within a clip share the same scene and objects and are therefore strongly correlated. 
This differs from DAVIS, which averages over annotated object instances~\cite{pont20172017}. Such a convention is not applicable to pixel-level metrics, which operate on the union of masks and carry no object identity. 
Precision, recall and entity identification scores are instead computed from counts accumulated over all evaluated frames. The specific aggregation rules for each metric are detailed in the following sections.

\subsection{Pixel-level evaluation (Matching-free)}
\label{supp:pixel_eval}

We evaluate segmentation independently of the number, granularity, or semantic labels of the predicted masks. For each frame, the union of all predicted masks after ignoring ambiguous-only pixels ($\hat{M}^{*}_t$), is compared directly against the non-ambiguous GT mask $M_t$ (\cref{supp:formal_notation}), so overlapping predictions contribute only once. \cref{fig:eval_levels}a shows the pixel-level comparison on a toy example. For each frame we define the intersection and union:
\begin{equation}
    I_t = |M_t \cap \hat{M}^{*}_t|,
    \qquad
    U_t = |M_t \cup \hat{M}^{*}_t|.
\end{equation}

\paragraph{Task-Averaged IoU (\giou).}
Our primary pixel-level metric is the IoU between both masks. We first average frame-level scores within each video clip, and then across all clips:
\begin{equation}
    \giou =
    \frac{1}{|\mathcal{K}|}\sum_{k\in\mathcal{K}}
    \left(
    \frac{1}{|\mathcal{F}_k|}
    \sum_{t\in\mathcal{F}_k}
    \frac{I_{k,t}}{U_{k,t}}
    \right).
\end{equation}
Since each clip corresponds to a different procedural task, every task has the same weight. While in our evaluation subset every frame contains at least one non-ambiguous GT entity ($U_{k,t}>0$ for all frames), we adopt the empty-target convention from MeViS and GRES \cite{ding2025mevis,gres}: an empty prediction on an empty target scores IoU$=1$.
 
Alternative aggregation strategies are examined in \cref{supp:matching_free}. The frame-averaged variant corresponds to gIoU and the cumulative variant to cIoU~\cite{gres,lisa}, the two conventions most common in referring and reasoning segmentation. These variants show the sensitivity of the benchmark results to the aggregation convention.

\paragraph{Pixel Precision and Recall.}
We additionally report pixel-level Precision and Recall to distinguish excessive predictions from insufficient GT coverage:
\begin{equation}
    P_{\mathrm{pix}} =
    \frac{\sum_{k,t} I_{k,t}}
         {\sum_{k,t}|\hat{M}^{*}_{k,t}|},
    \qquad
    R_{\mathrm{pix}} =
    \frac{\sum_{k,t} I_{k,t}}
         {\sum_{k,t}|M_{k,t}|},
\end{equation}
where $\sum_{k,t}$ denotes summation over all evaluated frames of all clips. Precision measures the proportion of predicted pixels that corresponds to annotated task-relevant objects, while Recall measures the proportion of annotated pixels successfully recovered. Since both accumulate pixels over all frames (micro-averaging), they are linked to the cumulative IoU by $1/\mathrm{cIoU} = 1/P_{\mathrm{pix}} + 1/R_{\mathrm{pix}} - 1$, but are not directly comparable to the task-averaged \giou.

\paragraph{Tier-wise Coverage.}
To analyze which types of functional entities are successfully recovered, we also report coverage separately for Explicit (EXP), Implicit (IMP), and Candidate (CND) entities.
For each non-ambiguous tier $r \in \{\mathrm{EXP},\mathrm{IMP},\mathrm{CND}\}$, let $\mathcal{G}_{r,t} \subseteq \mathcal{G}_t$ denote the set of GT entities belonging to that tier. In frames where $\mathcal{G}_{r,t}\neq\emptyset$, we compute their average pixel coverage as:
\begin{equation}
    C_{r,k,t} =
    \frac{1}{|\mathcal{G}_{r,t}|}
    \sum_{g_i \in \mathcal{G}_{r,t}}
    \frac{|m_{i,t} \cap \hat{M}^{*}_{k,t}|}{|m_{i,t}|}.
\end{equation}

Scores are then averaged over the frames of each clip that contain entities of tier $r$, and over the clips where that tier is present:
\begin{equation}
    C_r =
    \frac{1}{|\mathcal{K}_r|}\sum_{k\in\mathcal{K}_r}
    \left(
    \frac{1}{|\mathcal{F}_{k,r}|}
    \sum_{t\in\mathcal{F}_{k,r}}
    C_{r,k,t}
    \right),
\end{equation}
where $\mathcal{F}_{k,r}=\{t\in\mathcal{F}_k:\mathcal{G}_{r,t}\neq\emptyset\}$ and $\mathcal{K}_r=\{k\in\mathcal{K}:\mathcal{F}_{k,r}\neq\emptyset\}$. 
Unlike $R_{\mathrm{pix}}$, $C_r$ is not accumulated over pixels (alternative aggregations are reported in \cref{supp:matching_free}). 

\subsection{Entity-level evaluation (Matching-based)}
\label{supp:entity_eval}

While pixel-level metrics assess the overall segmentation of task-relevant regions, entity-level evaluation measures the localization and identification of individual functional entities. These metrics are applicable to methods producing distinguishable object- or instance-level masks, and require spatial matching between predictions and GT entities. \cref{fig:eval_levels}b shows how the entity-level evaluation counts TP, FP and FN on the same example.

\begin{figure*}[t]
    \centering
    \includegraphics[width=\textwidth]{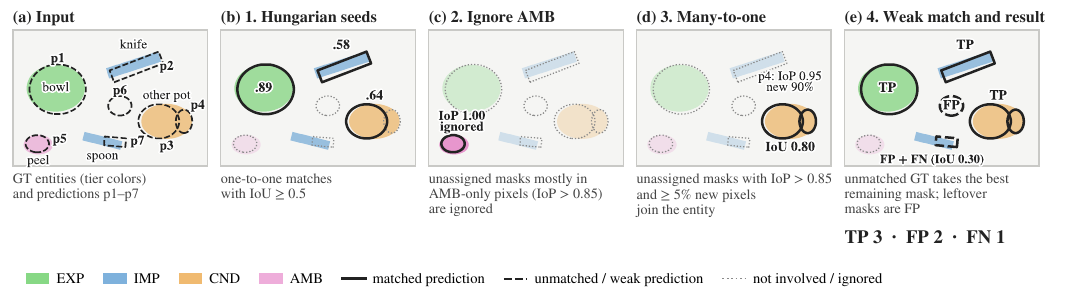}
    \caption{\textbf{Entity-level matching on a toy frame.} (a) GT entities (colored by tier) and predicted masks p1--p7. (b) One-to-one Hungarian initial matches with IoU $\geq 0.5$. (c) Unassigned masks mostly inside AMB-only pixels (IoP $>0.85$) are ignored. (d) Unassigned masks with IoP $>0.85$ and at least 5\% new pixels are added to an existing entity. (e) A GT entity without an initial match takes its best remaining mask, but the resulting IoU is below 0.5 ($0.30$), so the entity counts as one FN and its assigned mask as one FP. Leftover masks are FP.}
    \label{fig:matching_steps}
\end{figure*}

\paragraph{Spatial Matching Strategy.}
Since models may represent the same functional entity at different granularities, we adopt a many-to-one matching strategy, allowing multiple predicted masks to be associated with a single GT entity. Matching is performed independently at each frame and does not rely on semantic labels (\cref{fig:matching_steps}).

We first establish one-to-one correspondences between non-ambiguous GT entities and predictions using Hungarian matching, prioritizing the number of valid matches and subsequently their spatial overlap. Only pairs with an IoU of at least $\tau_{\mathrm{IoU}}=0.5$ are considered valid initial matches (\cref{fig:matching_steps}b).
We then allow additional unmatched predictions, except those ignored as ambiguous (see below), to be aggregated into existing GT assignments when their Intersection over Prediction (IoP) exceeds $\tau_{\mathrm{IoP}}=0.85$:
\begin{equation}
    \operatorname{IoP}(\hat{m}_{j,t},m_{i,t}) =
    \frac{|\hat{m}_{j,t}\cap m_{i,t}|}{|\hat{m}_{j,t}|}.
\end{equation}
To avoid absorbing nearly identical predictions, additional masks must contribute at least 5\% previously uncovered pixels relative to their own area (\cref{fig:matching_steps}d). GT entities without a valid initial match may subsequently receive their highest-IoU remaining prediction, provided there is positive overlap. This allows evaluating partial segmentation quality without forcing unmatched entities to zero IoU (\cref{fig:matching_steps}e).

For each GT entity $g_i$, let $\mathcal{P}_{i,t}\subseteq\mathcal{P}_t$ denote its assigned predictions. Their masks are combined into:
\begin{equation}
    \hat{M}_{i,t} =
    \bigcup_{\hat{p}_{j,t}\in\mathcal{P}_{i,t}}\hat{m}_{j,t}.
\end{equation}
Each prediction can contribute to at most one GT assignment.

\begin{figure}
    \centering
    \includegraphics[width=0.95\linewidth]{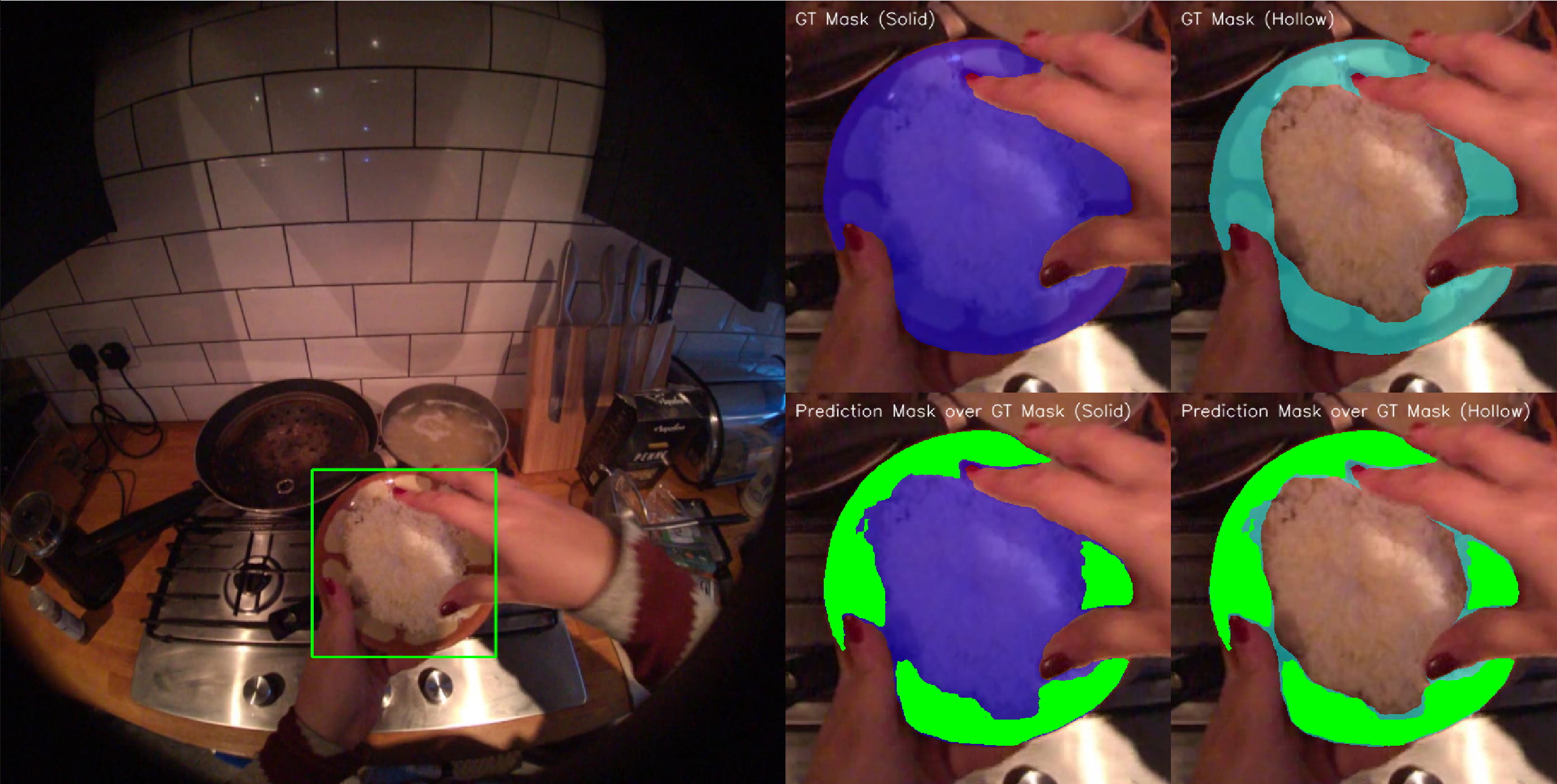}
    \caption{\textbf{Dual GT masks for overlapping objects (e.g., containers).} A container with ingredients inside can be validly segmented either as a solid region including its content, or as a hollow region excluding it. The entity IoU is computed against both variants and the most favorable one is retained. In this example, the prediction (green) excludes the content, and the IoU changes from 0.37 (solid) to 0.84 (hollow).}
    \label{fig:example_dual}
\end{figure}

\paragraph{Dual GT Masks.}
To accommodate different valid interpretations of partially occluded or spatially overlapping objects (\cref{fig:example_dual}), we consider two GT mask representations. For each entity $g_i$, let $\mathcal{E}_{i,t}$ be the set of other GT entities enclosed by it, i.e., whose masks are more than 95\% contained in the hole-filled mask of $g_i$: $|\mathrm{fill}(m_{i,t})\cap m_{i',t}|>0.95\,|m_{i',t}|$, and let $E_{i,t}=\bigcup_{i'\in\mathcal{E}_{i,t}} m_{i',t}$ be the union of their masks. Excluding or including them yields two alternatives:
\begin{equation}
    m_{i,t}^{\mathrm{hollow}} = m_{i,t} \setminus E_{i,t},
    \qquad
    m_{i,t}^{\mathrm{solid}} = m_{i,t} \cup E_{i,t}.
\end{equation}
This procedure is entirely label-agnostic and applies to any spatially enclosing object, rather than exclusively to containers. We retain the most favorable IoU:
\begin{equation}
    \mathrm{IoU}_{i,t} =
    \max_{b\in\{\mathrm{hollow},\mathrm{solid}\}}
    \operatorname{IoU}(m_{i,t}^{b},\hat{M}_{i,t}).
\end{equation}
When $\mathcal{E}_{i,t}=\emptyset$, both variants coincide with the original GT mask. Both GT variants are used for spatial matching (IoU and IoP) and entity-level IoU computation, while pixel-level evaluation uses the original GT masks.

\paragraph{Unmatched and Ambiguous Predictions.}
After the initial one-to-one matching, predictions that remain unassigned are checked against the exclusively ambiguous regions $A_t$ (\cref{fig:matching_steps}c). Predictions with an IoP greater than $\tau_{\mathrm{IoP}}=0.85$ are ignored (neither TP nor FP) and excluded from subsequent associations. This gives priority to valid GT correspondences while preventing predictions predominantly contained in \textit{ignore} regions from being assigned through marginal spatial overlap. The remaining predictions are considered for many-to-one aggregation and weaker spatial associations. Any predictions still unassigned afterward are counted as false positives.

\paragraph{Entity-level Mean IoU (mIoU).}
We compute entity-level mean IoU (mIoU) by averaging the IoU of all non-ambiguous GT entities $\mathcal{G}_t^{\neg\mathrm{AMB}}\subseteq\mathcal{G}_t$ present in each frame:
\begin{equation}
    \mathrm{mIoU}_t =
    \frac{1}{|\mathcal{G}_t^{\neg\mathrm{AMB}}|}
    \sum_{g_i\in\mathcal{G}_t^{\neg\mathrm{AMB}}}
    \mathrm{IoU}_{i,t},
\end{equation}

where weak matches (below $\tau_{\mathrm{IoU}}$) contribute their actual IoU and entities without associated predictions receive zero. Scores are subsequently averaged within each video clip and across clips. We also report mIoU separately for each functional relevance tier (EXP, IMP, and CND), considering only frames and clips containing entities of the corresponding tier.
Since mIoU averages only over GT entities, it does not penalize spurious predictions. These are captured by \giou, $P_{\mathrm{pix}}$, identification precision (see below) and FP/f (see \cref{supp:additional_diagnostics}).

\paragraph{Entity Identification Metrics.}
A GT entity is considered correctly identified in frame $t$ (true positive) when its aggregated prediction achieves $\mathrm{IoU}_{i,t}\geq\tau_{\mathrm{IoU}}$. Otherwise, it is counted as a false negative. Unmatched predictions and assigned groups below this threshold count as false positives, except for those ignored under the AMB policy. Under many-to-one matching, each aggregated prediction group is treated as a single \textit{hypothesis} rather than counting its constituent masks independently. 
Hence, the number of hypotheses in frame $t$ is $\mathrm{Hyp}_t=\mathrm{TP}_t+\mathrm{FP}_t$. We report Precision, Recall, and F1 computed once from the TP, FP, and FN counts accumulated (summed) over all evaluated frames of all clips, rather than averaged per frame or per clip: $P_{\mathrm{ent}}=\mathrm{TP}/(\mathrm{TP}+\mathrm{FP})$, $R_{\mathrm{ent}}=\mathrm{TP}/(\mathrm{TP}+\mathrm{FN})$, and F1 is their harmonic mean.
We additionally report identification Recall separately for each functional tier (EXP, IMP, and CND), measuring the proportion of GT entities of that tier successfully identified.

\subsection{Additional diagnostics}
\label{supp:additional_diagnostics}

Beyond segmentation and entity identification, we report additional statistics to characterize prediction behavior and semantic correctness. 

\paragraph{Prediction and Matching Statistics.}
Besides the TP, FP, and FN counts, we report the prediction density per frame: the number of raw predicted masks (Pred./f) and of effective hypotheses (Hyp./f), where all predicted masks assigned to the same GT entity count as one hypothesis, so that Hyp./f can be compared with the number of GT entities per frame. We also report the number of false-positive hypotheses per frame (FP/f), which measures irrelevant object hypotheses. False positives are further split into $\mathrm{FP}_u$, hypotheses left unassigned to any GT entity, and $\mathrm{FP}_g$, hypotheses assigned to a GT entity whose aggregated mask does not reach $\tau_{\mathrm{IoU}}$, so that $\mathrm{FP}=\mathrm{FP}_u+\mathrm{FP}_g$ and $\mathrm{Hyp}=\mathrm{TP}+\mathrm{FP}$. The number of FN is the number of GT entity-frames (entities visible in a frame) minus TP.

\paragraph{Semantic Consistency (SC).}
\label{supp:metrics_sc}
While entity matching is label-agnostic, for methods producing semantic labels alongside their masks, we additionally evaluate whether the label of each TP corresponds to the label of the GT entity it identifies.
Since TAVOS uses open-vocabulary annotations, semantic agreement is measured through the cosine similarity between GT and predicted labels in a shared text-embedding space. Labels are lowercased and embedded as plain strings with the text encoder of SigLIP~\cite{SigLIP} (\texttt{google/siglip-base-patch16-224}), and two labels are considered semantically consistent when the cosine similarity of their L2-normalized embeddings is at least $\tau_{\mathrm{sem}}=0.85$ (identical labels have similarity $1$). For aggregated prediction groups, the label is taken from the assigned prediction with the highest individual IoU.
We report Semantic Consistency (SC) as the proportion of correctly localized entities with semantically consistent predicted labels:
\begin{equation}
    \mathrm{SC} =
    \frac{\text{Semantically consistent TPs}}
         {\text{TPs with predicted labels}}.
\end{equation}

\section{Baselines implementation details}
\label{supp:baselines}
This section provides the implementation and inference details for all evaluated baselines. We first describe the end-to-end models: VideoLISA, VideoGLaMM, Sa2VA, and ActionVOS (\cref{supp:baselines_endtoend}), followed by the modular pipelines, including the GT-informed references (\cref{supp:baselines_modular}), and the reasoner prompt templates (\cref{supp:prompts}).

All methods are evaluated on the same fixed evaluation subset (\cref{sec:framework}), so every method receives exactly the same frames. All end-to-end models are run zero-shot with the public checkpoints released by their authors, and the only trained component of our study is the LoRA adapter of the reasoner in the modular pipeline.

\subsection{End-to-end baselines}
\label{supp:baselines_endtoend}
\paragraph{VideoLISA.}
We use the public VideoLISA-3.8B checkpoint~\cite{videolisa} (\texttt{ZechenBai/VideoLISA-3.8B}), a Phi-3-based model with a CLIP ViT-L/14-336 vision tower and a SAM mask decoder. Inference is performed in FP16 with eager attention, and each clip is processed in a single pass. The instruction follows the Phi-3 chat template, with the task description inserted verbatim.
\begin{quote}
\small\ttfamily
detect and segment the task relevant objects for accomplishing the task \{$\mathcal{T}$\} in the video
\end{quote}
Following its single-mask formulation, the answer ``Sure, [SEG].'' is appended to the prompt, so no text is generated and decoding involves no sampling. The hidden state at the \texttt{[SEG]} token is projected into a prompt embedding for the SAM mask decoder, which returns  a single mask per frame, i.e., a single prediction covering all the objects in the prompt. Mask logits are binarized at zero.

\paragraph{VideoGLaMM.}
We use the official VideoGLaMM checkpoint~\cite{videoglamm} (\texttt{VideoGPTPlus-\allowbreak Phi3-\allowbreak SAM2-\allowbreak 8frame-\allowbreak tunevlproj-\allowbreak epoch29}), which combines a Phi-3 language model, VideoGPT+ visual encoders and a SAM2 video decoder. The instruction is:
\begin{quote}
\small\ttfamily
Please identify, name, and segment all distinct objects involved in the task '\{$\mathcal{T}$\}'. Output a name followed by a [SEG] token for each individual object. Example: First object [SEG], second object [SEG].
\end{quote}
The model generates a free-form answer of at most 1024 new tokens with greedy decoding, interleaving object names with \texttt{[SEG]} tokens. The hidden state corresponding to each \texttt{[SEG]} token is projected into a prompt embedding, which is used to prompt SAM2 on the first frame of the clip. Each token corresponds to one object,  whose resulting mask is propagated throughout the clip. Mask logits are binarized at zero. Since every \texttt{[SEG]} token yields its own track, VideoGLaMM is a multi-mask method, and each track is kept as an individual prediction.

\paragraph{Sa2VA.}
We use the public Sa2VA-8B checkpoint~\cite{sa2va} 
(\texttt{ByteDance/Sa2VA-8B}) based on InternVL2.5-8B VLM and a SAM2 decoder. The instruction follows the following template, with the task description inserted verbatim.

\begin{quote}
\small\ttfamily
<image> Please segment all the objects (multiple masks) related to the following task: '\{$\mathcal{T}$\}'. 
\end{quote}
As in VideoLISA, the answer ``Sure, [SEG].'' is appended to the prompt, and the hidden state at the \texttt{[SEG]} token is projected into a prompt embedding for the SAM2 mask decoder, which returns a single mask per frame.

\paragraph{ActionVOS.}
We use the official ActionVOS checkpoint~\cite{actionvos} (ReferFormer with a ResNet-101 backbone, box refinement and a frozen text encoder). Unlike the previous models, it takes object names as input, which we obtain from the ground truth: the labels of all non-ambiguous entities of the clip. For each object, we build one lowercased text query following the ActionVOS expression format, with the full task description in place of the action.
\begin{quote}
\small\ttfamily
\{object\} used in the action of \{$\mathcal{T}$\}
\end{quote}
Each query is processed independently and returns one mask per frame. A positive-classification head decides whether the object participates in the action, and the masks of an object are discarded when its probability is below a threshold, which is set to $0.1$. The remaining masks are binarized at $0.5$, and each object is kept as an individual prediction.

\subsection{Modular pipelines}
\label{supp:baselines_modular}
The modular pipelines decouple \emph{which} objects the task requires from \emph{where} they are. A multimodal reasoner first identifies the task-relevant entities, a visual grounder localizes them in each frame, and an optional tracker propagates the masks over time. Depending on the temporal scope of the reasoning step, these pipelines operate at two levels. Clip-level pipelines ($\mathcal{T}$ and $\mathcal{T}{+}\mathcal{V}$) query the reasoner once per clip and share its output across frames, whereas frame-level pipelines ($\mathcal{T}{+}\mathcal{I}$) query it independently on each evaluation frame.
We first describe the pipeline configurations (\cref{supp:modular_configurations}) and then the prompting of the reasoner (\cref{supp:prompts}).

\subsubsection{Pipeline configurations}
\label{supp:modular_configurations}

\paragraph{Reasoner.}
Qwen3.5-4B~\cite{qwen35} (Q4B) serves as the multimodal reasoner, evaluated zero-shot except in the LoRA fine-tuned variant. Given a system prompt that defines its role and output format alongside a user prompt with the task $\mathcal{T}$, the model predicts a JSON list of task-relevant objects, each with its name and, depending on the prompting strategy, a bounding box or a relevance grade. Inference uses greedy decoding with thinking mode disabled. The output is parsed as JSON, defaulting to an empty prediction if parsing fails. Predicted names are stripped and deduplicated case-insensitively with no upper limit on the number of objects. While the prompting strategies detailed below only modify the textual instructions, both the visual input and query frequency depend on the reasoning context, which we describe separately for clip-level and frame-level pipelines.

\paragraph{Clip-level pipelines.}
In the clip-level pipelines, the reasoner is queried once per clip and its output is shared across all frames. Under $\mathcal{T}$ the model receives no visual input, whereas under $\mathcal{T}{+}\mathcal{V}$ it receives the evaluation clip resized to a maximum side of 640 pixels. The processor's internal frame sampling is disabled so that the reasoner sees the exact frames that are later evaluated. We use the Hugging Face implementation in \texttt{bf16}, and the reasoner returns object names only. Spatial grounding is then performed independently on every frame by passing each predicted name as a text prompt to the SAM3 image model. Every detection with confidence $\ge 0.25$ and a non-empty mask is kept as a separate predicted mask. Optionally, these per-frame detections are used as seeds for temporal propagation (described below), which yields tracks and is used exclusively at the clip level.

\paragraph{Frame-level pipelines.}
In the frame-level pipelines ($\mathcal{T}{+}\mathcal{I}$), the reasoner processes each evaluation frame independently at its original resolution, predicting object names along with a bounding box per object in the box variants. Zero-shot frame-level runs are executed via Ollama (\texttt{qwen3.5:4b}, temperature 0), whereas the clip-level and LoRA runs use the Hugging Face implementation. The reasoner outputs bounding boxes in \texttt{xyxy} format normalized to $[0,1000]$, which we rescale to the image resolution. Predictions lacking a name or having a degenerate box ($x_{\min}\ge x_{\max}$ or $y_{\min}\ge y_{\max}$) are discarded. Since every predicted item includes both a name and a box, the text and box pipelines correspond to two interpretations of the same model response, where text pipelines retain only the names while box pipelines use the names as labels and the boxes as spatial prompts. Each response is grounded independently on its corresponding frame using one of three strategies. In \qwen\ (text)$\rightarrow$SAM3, grounding follows the same per-frame SAM3 procedure described above. In \qwen\ (text)$\rightarrow$GDINO+SAM2, each name is lowercased and passed as a single-phrase caption to GroundingDINO (box threshold 0.35, text threshold 0.25). Each detected box then prompts SAM2 to produce the corresponding mask. In \qwen\ (boxes)$\rightarrow$SAM2, the bounding boxes predicted by the reasoner prompt SAM2 in the exact same manner to produce the predicted masks.

\paragraph{Temporal propagation.}
Temporal propagation operates independently per predicted object name, grouping the per-frame predicted masks into spatio-temporal tracks. For a given text prompt, all per-frame masks across the clip are ranked by confidence, and the top $K$ (by default we choose $K{=}3$) are selected as seeds. Each seed is defined by the bounding box of its SAM3 mask on the corresponding frame, and they are processed in descending order of confidence. The SAM3 video tracker then uses each box prompt to propagate the mask forward and backward throughout the clip, resetting the tracker state between seeds. The resulting sequence of non-empty masks forms a track that inherits the confidence of its initializing seed. To avoid redundant tracks, any remaining seed already covered by the newly propagated track is discarded, where coverage requires an IoU of at least 0.7 between the propagated mask and the seed mask on its frame. Consequently, each predicted name with at least one detection yields between one and $K$ tracks, which are retained as separate predictions. 

\paragraph{LoRA fine-tuning.}
We adapt the reasoner to the frame-level box output format by fine-tuning Qwen3.5-4B with LoRA on the TAVOS training split. Each training sample pairs a single frame and its task description with a non-empty target JSON array of relevant objects and their bounding boxes normalized to $[0,1000]$. From the 273 training-split frame samples, we randomly hold out 5\% (13 samples) for validation and train on the remaining 260 samples. Input sequences use the same chat template and system message as at inference, with thinking mode disabled, and the cross-entropy loss is computed exclusively over the assistant response tokens (including the end-of-turn token). LoRA adapters with rank $r{=}32$, scaling factor $\alpha{=}64$, and dropout $0.05$ are applied to the language model attention (\texttt{q\_proj}, \texttt{k\_proj}, \texttt{v\_proj}, \texttt{o\_proj}) and MLP (\texttt{gate\_proj}, \texttt{up\_proj}, \texttt{down\_proj}) projections, while the vision tower remains completely frozen and excluded from adaptation. Because Qwen3.5 interleaves linear-attention layers, standard attention projections are present only in a subset of blocks, whereas MLP adapters span all layers. Training runs in \texttt{bf16} precision with gradient checkpointing for 3 epochs using AdamW, a peak learning rate of $10^{-4}$, a cosine decay schedule with a 5\% warm-up ratio, and an effective batch size of 8 (per-device batch size 1 with 8 gradient accumulation steps). Validation loss is evaluated after each epoch, and we retain the checkpoint with the lowest validation loss. At inference time, the learned LoRA weights are merged into the base model, and predictions are generated via greedy decoding up to 2048 new tokens.

\paragraph{GT-informed references.}
To isolate segmentation and tracking errors from object-discovery errors, we also evaluate ground-truth-informed diagnostic references that replace the reasoner predictions with the dataset annotations. At the frame level, all ground-truth entities visible in each frame are provided directly. Their verbatim names serve as text prompts for SAM3 (text/frame in \cref{tab:instance-level}), whereas the tight bounding boxes of all annotated masks in that frame serve as spatial prompts for SAM2 (boxes/frame). At the clip level, the set of verbatim entity names across the clip is shared across all frames, grounded with SAM3, and propagated through time using the same multi-seed strategy (text/video). Entities marked as \textit{Ambiguous} are excluded from these references.

\subsubsection{Reasoner prompting}
\label{supp:prompts}

All modular reasoner prompts follow a system--user chat structure that defines the detector role, output schema, and task instruction. We first describe the prompting strategies and then provide the complete templates used across input modalities and prompting strategies.

\begin{figure*}[t]
\centering
\scriptsize
\setlength{\fboxsep}{5pt}

\begin{minipage}[t]{0.32\textwidth}
    \centering
    \includegraphics[width=\linewidth]{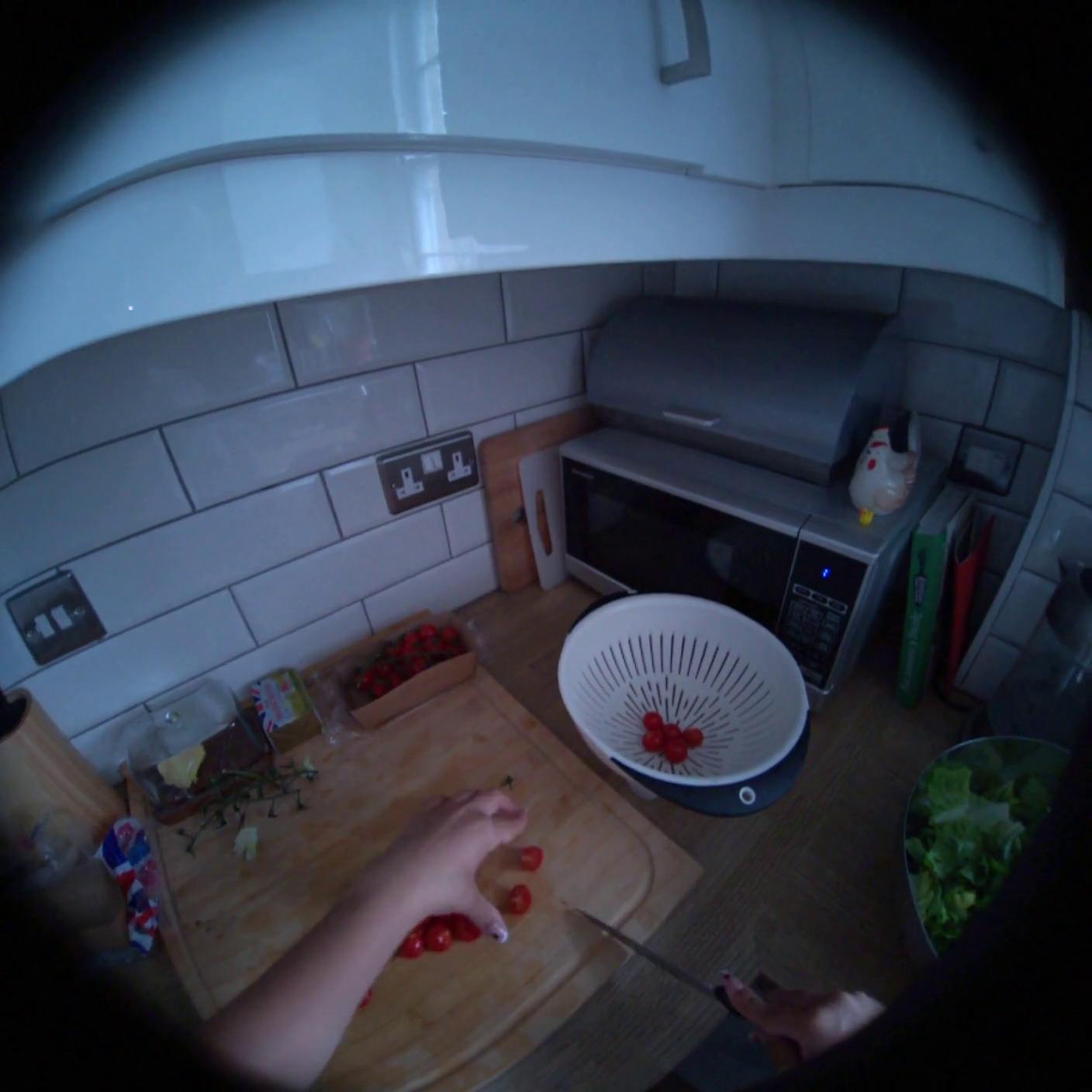}\\[4pt]
    \begin{minipage}[t]{\linewidth}\raggedright
        \textbf{Example 1 (\texttt{P07})}\\[2pt]
        \textbf{Task.} ``Wash the tomatoes and then cut them in half.''\\[3pt]
        \textbf{Output.} \texttt{["wooden chopping board", "tomatoes", "tomatoes container", "colander", "knife"]}
    \end{minipage}
\end{minipage}
\hfill
\begin{minipage}[t]{0.32\textwidth}
    \centering
    \includegraphics[width=\linewidth]{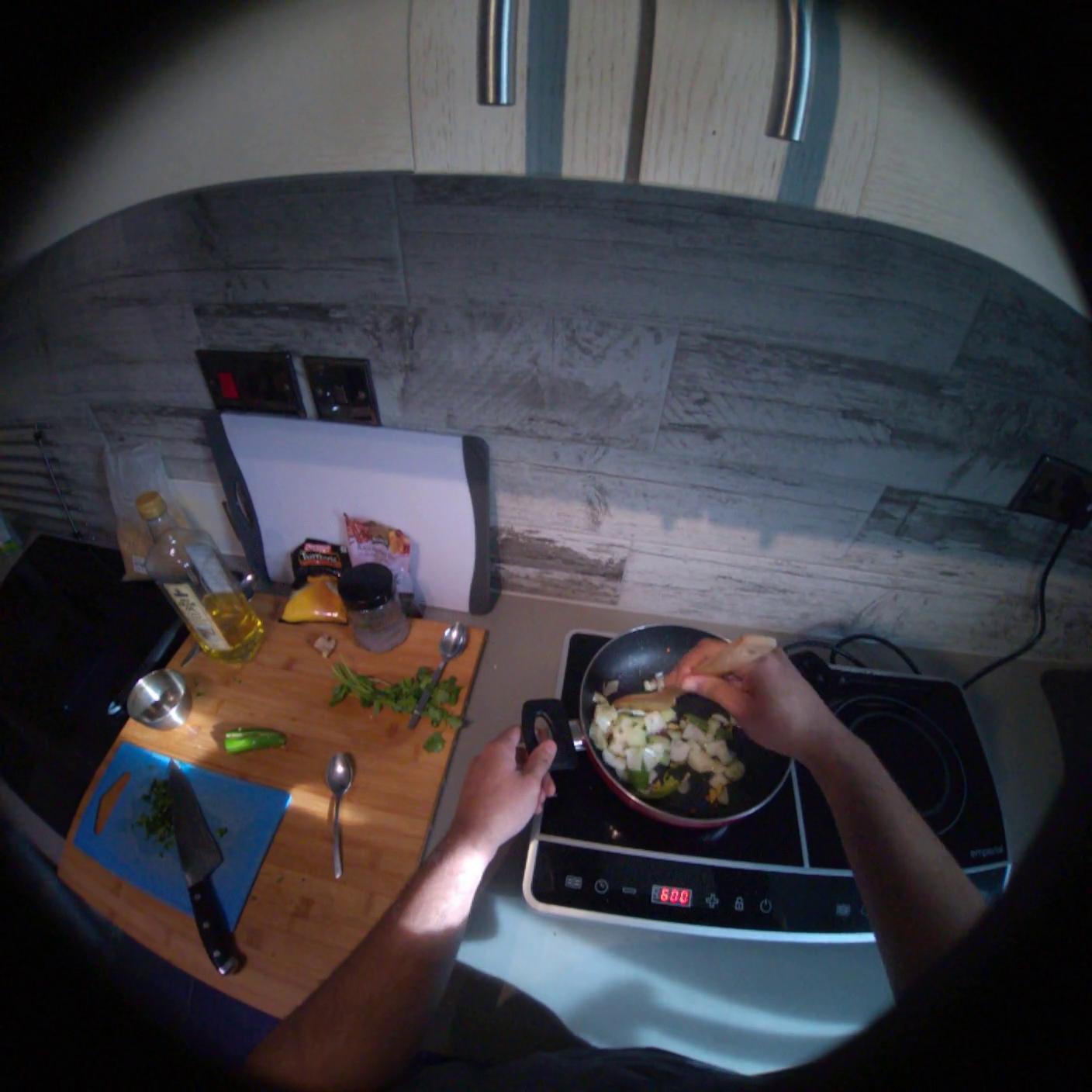}\\[4pt]
    \begin{minipage}[t]{\linewidth}\raggedright
        \textbf{Example 2 (\texttt{P04})}\\[2pt]
        \textbf{Task.} ``Then add chopped onion, along with 1 tbsp oil and salt and then continue frying until the onions turn soft. Add turmeric powder, saute for a few seconds. Remove the pan from the heat and allow contents to cool.''\\[3pt]
        \textbf{Output.} \texttt{["spatula", "hob", "salt", "spoon", "mixture", "oil bottle", "turmeric powder bag", "pot"]} 
    \end{minipage}
\end{minipage}
\hfill
\begin{minipage}[t]{0.32\textwidth}
    \centering
    \includegraphics[width=\linewidth]{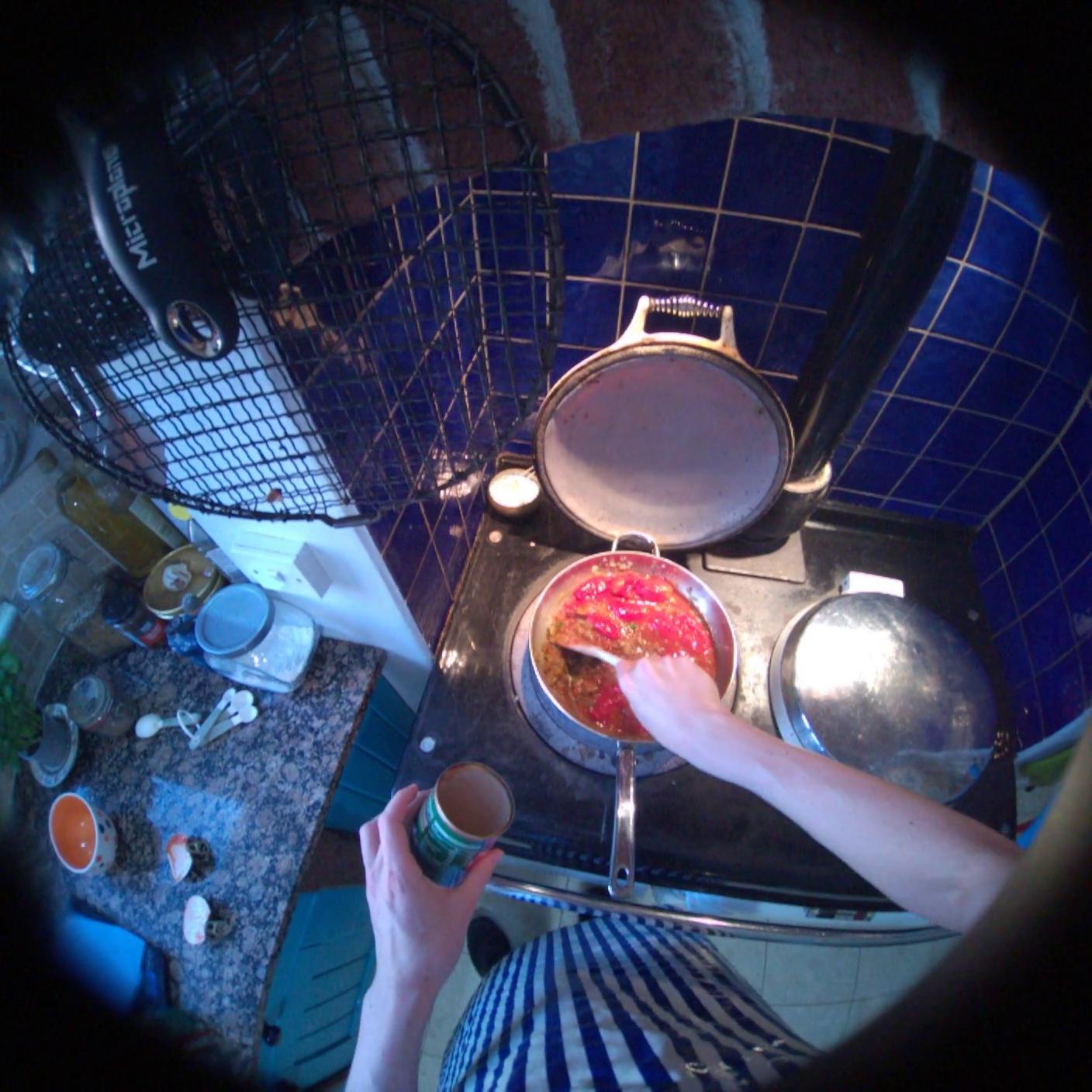}\\[4pt]
    \begin{minipage}[t]{\linewidth}\raggedright
        \textbf{Example 3 (\texttt{P05})}\\[2pt]
        \textbf{Task.} ``Add the diluted tomato puree, stir in and cook for 30 seconds or so.''\\[3pt]
        \textbf{Output.} \texttt{["wooden spoon", "tomato can", "pan", "mixture", "hob"]}
    \end{minipage}
\end{minipage}

\caption{\textbf{In-context few-shot demonstrations.} Three training-split examples from distinct participants (\texttt{P07}, \texttt{P04}, and \texttt{P05}) prepended as user--assistant turns in the \emph{few-shot} prompting strategy. Each demonstration pairs a single representative video frame and its task description with the ground-truth JSON list of task-relevant objects.}
\label{fig:fewshot_examples}
\end{figure*}

\paragraph{Prompting strategies.}
The prompting strategies are extensions of a basic instruction (verbatim listings are provided below). The \emph{basic} prompt (\textit{Basic}) instructs the reasoner to output a JSON array of unique object names. \emph{Relevance grading} (\textit{Grade}) extends each element into a JSON object containing the fields \texttt{object} and \texttt{grade}, an integer score from 0 (irrelevant) to 10 (essential). When grade-based filtering is enabled (Grade+$\tau_G$), predictions with a score below $\tau_G = 5$ are discarded prior to spatial grounding. \emph{Taxonomy-aware prompting} (Tax.) augments the system message with the definitions and examples of \textit{Explicit}, \textit{Implicit}, and \textit{Candidate} roles, emphasizing that functional relevance is determined over the entire procedural step rather than an isolated frame. Finally, \emph{few-shot prompting} (FS) prepends three solved demonstrations from distinct participants in the training split as user--assistant turns before the target query. Each demonstration pairs a representative frame and its task instruction with the ground-truth JSON list of object names (exact examples shown in \cref{fig:fewshot_examples}). In this setting, the system message introduces the demonstrations and omits the synthetic format example of the basic prompt.

\paragraph{Basic clip-level prompt ($\mathcal{T}{+}\mathcal{V}$).}
Base template used for clip-level video experiments.
\begin{lstlisting}[basicstyle=\ttfamily\scriptsize,breaklines=true,frame=single]
[System]
You are a task-relevant object detector for an egocentric video.
Your goal is to identify the objects relevant for accomplishing the given task that appear in the provided video.
OUTPUT FORMAT -- VERY IMPORTANT:
Output ONLY a valid JSON array of strings.
Do NOT output markdown fences. Do NOT include explanations or extra text.
Each element MUST be the name of one unique object (string). List each object only once, even if it appears in many moments of the video.
Example: ["knife", "cutting board", "onion"]

[User]
The task is: "<TASK>".
Identify the objects relevant for the task that appear in this video.
Return ONLY the single JSON array of object names.
\end{lstlisting}

\paragraph{Basic task-only prompt ($\mathcal{T}$).}
Text-only baseline template without visual input.
\begin{lstlisting}[basicstyle=\ttfamily\scriptsize,breaklines=true,frame=single]
[System]
You are a task-relevant object detector for a given task.
Your goal is to identify the objects relevant for accomplishing the given task.
OUTPUT FORMAT -- VERY IMPORTANT:
Output ONLY a valid JSON array of strings.
Do NOT output markdown fences. Do NOT include explanations or extra text.
Each element MUST be the name of one unique object (string). List each object only once, even if it appears in many moments of the video.
Example: ["knife", "cutting board", "onion"]

[User]
The task is: "<TASK>".
Identify the objects relevant for the task.
Return ONLY the single JSON array of object names.
\end{lstlisting}

\paragraph{Relevance grading (\textit{Grade}).}
Clip-level template requiring an integer relevance score per predicted object.
\begin{lstlisting}[basicstyle=\ttfamily\scriptsize,breaklines=true,frame=single]
[System]
You are a task-relevant object detector for an egocentric video.
Your goal is to identify the objects relevant for accomplishing the given task that appear in the provided video.
OUTPUT FORMAT -- VERY IMPORTANT:
Output ONLY a valid JSON array of objects.
Do NOT output markdown fences. Do NOT include explanations or extra text.
Each element MUST have EXACTLY the fields "object" (string) and "grade" (integer 0-10, 10 = essential for the task, 0 = irrelevant).
List each object only once, even if it appears in many moments of the video.
Example: [{"object": "knife", "grade": 9}, {"object": "cutting board", "grade": 7}]

[User]
The task is: "<TASK>".
Identify the objects relevant for the task that appear in this video and assign each object a relevance grade (0-10).
Return ONLY the single JSON array.
\end{lstlisting}

\paragraph{Taxonomy-aware prompt (\textit{Tax.}).}
Clip-level template incorporating the functional role definitions before the JSON output format rules.
\begin{lstlisting}[basicstyle=\ttfamily\scriptsize,breaklines=true,frame=single]
[System]
You are a task-relevant object detector for an egocentric video.
Your goal is to identify the objects relevant for accomplishing the given task that appear in the provided video.

A task is a procedural step that unfolds over the whole video. Objects are organized into three categories according to their functional role in the step as a whole (not only in the current action):
1. Explicit Objects: Entities explicitly mentioned in the task description that are functionally relevant and available in the scene. If an object is named but its identity or state contradicts the instruction (e.g., a mismatch in ingredient or an invalid procedural state), it is not an Explicit object.
2. Implicit Objects (Instrumental): Unnamed but functionally indispensable entities inferred through visual common sense. These are never explicitly mentioned in the task but are required for its execution.
- Action-Inferred: Tools required by the verb. In a task like 'cut the  potatoes', the knife is Implicit; it is not named, but the verb requires it.
- Context-Inferred: Source containers or necessary supports revealed by  the scene (e.g., the pot holding the macaroni in a pouring task).
3. Candidate Objects (Functional Redundancy): Idle instances that possess the necessary affordances to replace or augment a current tool or container. Example: if three empty bowls are visible, they are Candidates. However, a bowl containing unrelated ingredients is excluded, as it is functionally unavailable for the current task.
Do NOT include objects that are only tangentially related to the task: residues (e.g., eggshells), preparatory tools for unmentioned sub-steps, or objects with severe visual occlusion (e.g., transparent liquids).
Do not include objects unrelated to the task.

OUTPUT FORMAT -- VERY IMPORTANT:
Output ONLY a valid JSON array of strings.
Do NOT output markdown fences. Do NOT include explanations or extra text.
Each element MUST be the name of one unique object (string). List each object only once, even if it appears in many moments of the video.
Example: ["knife", "cutting board", "onion"]

[User]
The task is: "<TASK>".
Identify the objects relevant for the task that appear in this video.
Return ONLY the single JSON array of object names.
\end{lstlisting}

\paragraph{Few-shot prompt (\textit{FS}).}
Clip-level template that omits the synthetic format example from the system message and prepends three solved single-frame demonstrations (\cref{fig:fewshot_examples}) as user--assistant turns before the target video query.
\begin{lstlisting}[basicstyle=\ttfamily\scriptsize,breaklines=true,frame=single]
[System]
You are a task-relevant object detector for an egocentric video.
Your goal is to identify the objects relevant for accomplishing the given task
that appear in the provided video.

You will first see some solved examples, each with an image from a different video, its task and the correct answer. Then you will get the real video and task to solve.

OUTPUT FORMAT -- VERY IMPORTANT:
Output ONLY a valid JSON array of strings.
Do NOT output markdown fences (e.g. ```json).
Do NOT include explanations or extra text.

Each element in the array MUST be the name of one unique object (string).
List each object only once, even if it appears in many moments of the video.

[User -- Demonstration 1..3]
<Frame_i>
The task is: "<TASK_i>".

Identify the objects relevant for the task that appear in this image.

Return ONLY the single JSON array of object names.

[Assistant -- Demonstration 1..3]
<GT_JSON_ARRAY_i>

[User -- Target query]
<Video>
The task is: "<TASK>".

Identify the objects relevant for the task that appear in this video.

Return ONLY the single JSON array of object names.
\end{lstlisting}
\paragraph{Frame-level detection prompt ($\mathcal{T}{+}\mathcal{I}$).}
Single-frame template used for zero-shot and LoRA frame-level inference.
\begin{lstlisting}[basicstyle=\ttfamily\scriptsize,breaklines=true,frame=single]
[System]
You are a task-relevant object detector for an egocentric image.
Your goal is to identify the objects relevant for accomplishing the given task that appear in the provided image.
OUTPUT FORMAT -- VERY IMPORTANT:
Output ONLY a valid JSON array of objects.
Do NOT output markdown fences. Do NOT include explanations or extra text.
Each element MUST have EXACTLY the fields "object" and "bbox_object" ([x_min, y_min, x_max, y_max], x_min < x_max, y_min < y_max).
Example: [{"object": "knife", "bbox_object": [120, 340, 280, 490]}]

[User]
The task is: "<TASK>".
Identify the objects relevant for the task that appear in this image.
Return ONLY the single JSON array.
\end{lstlisting}

\section{Additional results}
\label{supp:additional_results}

This section complements the results of the main paper. We first extend the pixel-level and entity-level evaluations to all configurations (\cref{supp:matching_free,supp:entity_results}) and analyze the sensitivity of the entity-level protocol to its matching strategy and hyperparameters (\cref{supp:matching_ablation}). We then study two design choices of the modular pipeline, the grade threshold $\tau_G$ and the number of propagation seeds $K$ (\cref{supp:grade_threshold,supp:propagation_k}), and evaluate the semantic consistency of the predicted labels (\cref{supp:semantic_consistency}). Finally, we quantify the statistical uncertainty of the results with bootstrap confidence intervals (\cref{supp:bootstrap}) and check that our main conclusions do not depend on the exact mask boundaries with a box-level evaluation (\cref{supp:box_eval}). Finally, in \cref{supp:qualitative} we show some additional qualitative results for both single-mask and multi-mask approaches.

\subsection{Additional pixel-level results}
\label{supp:matching_free}

Here we extend the pixel-level results and conclusions derived from \cref{tab:main_matching_free,tab:instance-level} in the main paper to all configurations and different aggregation strategies.

\paragraph{Alternative aggregation conventions.} 
We adopt task-averaged IoU (\giou)
and task-averaged tier-wise coverage
($C_{\mathrm{EXP}}$, $C_{\mathrm{IMP}}$, $C_{\mathrm{CND}}$)
as our primary pixel-level metrics in the main paper.
However, here we provide extended results under two additional aggregation strategies, frame-averaged
and cumulative, to evaluate the sensitivity of our results to different conventions (\cref{tab:supp_matching_free_detailed}). The table also reports the micro-averaged pixel precision and recall defined in \cref{supp:pixel_eval}.

Recall that $\mathcal{K}$ denotes the set of evaluated video clips and $\mathcal{F}_k$ the evaluated frames of clip $k$, and let $I_{k,t}$ and $U_{k,t}$ be the intersection and union of the GT mask $M_{k,t}$ and the predicted mask $\hat{M}^{*}_{k,t}$. The three aggregation strategies are:
\begin{align}
\giou{}
&= \frac{1}{|\mathcal{K}|}\sum_{k\in\mathcal{K}}\frac{1}{|\mathcal{F}_k|}\sum_{t\in\mathcal{F}_k}\frac{I_{k,t}}{U_{k,t}},
\\
\mathrm{gIoU}
&= \frac{1}{\sum_{k\in\mathcal{K}}|\mathcal{F}_k|}\sum_{k\in\mathcal{K}}\sum_{t\in\mathcal{F}_k}\frac{I_{k,t}}{U_{k,t}},
\\
\mathrm{cIoU}
&= \frac{\sum_{k\in\mathcal{K}}\sum_{t\in\mathcal{F}_k} I_{k,t}}{\sum_{k\in\mathcal{K}}\sum_{t\in\mathcal{F}_k} U_{k,t}}.
\end{align}
Task averaging assigns equal weight to each video clip, frame averaging (gIoU) assigns equal weight to each frame, and cumulative IoU (cIoU) weights frames by their union area~\cite{lisa,gres}, which biases it towards large objects~\cite{gres}.

The same aggregation conventions apply to tier-wise coverage. With $C_{r,k,t}$, $\mathcal{F}_{k,r}$, $\mathcal{K}_r$, $\mathcal{G}_{r,k,t}$ and $m_{i,k,t}$ as defined in \cref{supp:pixel_eval}, the three aggregation strategies for tier-wise coverage are:
\begin{align}
C_r
&= \frac{1}{|\mathcal{K}_r|}
\sum_{k\in\mathcal{K}_r}
\frac{1}{|\mathcal{F}_{k,r}|}
\sum_{t\in\mathcal{F}_{k,r}} C_{r,k,t},
\\
C_r^{\mathrm{frame}}
&= \frac{1}{
\sum_{k\in\mathcal{K}_r}|\mathcal{F}_{k,r}|
}
\sum_{k\in\mathcal{K}_r}
\sum_{t\in\mathcal{F}_{k,r}} C_{r,k,t},
\\
C_r^{\mathrm{cum}}
&= \frac{
\sum_{k\in\mathcal{K}}\sum_{t\in\mathcal{F}_k}
\sum_{g_i\in\mathcal{G}_{r,k,t}}
|m_{i,k,t}\cap\hat{M}^{*}_{k,t}|
}{
\sum_{k\in\mathcal{K}}\sum_{t\in\mathcal{F}_k}
\sum_{g_i\in\mathcal{G}_{r,k,t}}
|m_{i,k,t}|
}.
\end{align}

\begin{figure}[t]
\centering
\includegraphics[width=\columnwidth]{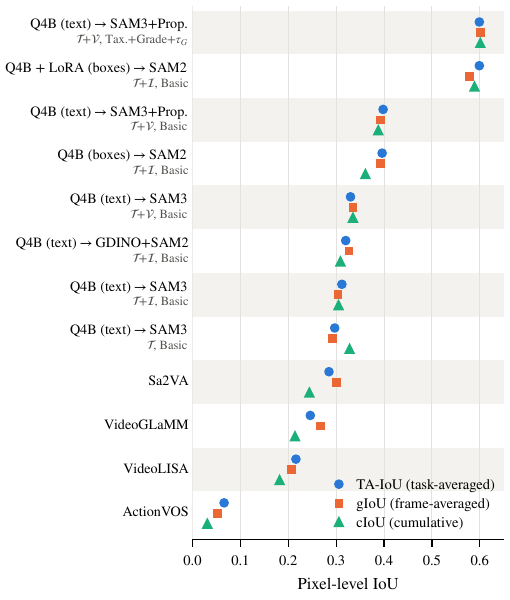}
\caption{\textbf{Pixel-level IoU under three aggregation conventions} for the 12 configurations of \cref{tab:main_matching_free,tab:instance-level}, sorted by \giou{}. The three conventions yield highly similar rankings, with a few inversions. The largest deviations occur under cIoU.}
\label{fig:supp_pixel_aggregations}
\end{figure}

\paragraph{Results.}
Our conclusions do not depend on the choice of \giou{} as primary metric: the two conventions most common in referring and reasoning segmentation, gIoU and cIoU, give the same picture. 
The ranking of the six methods of \cref{tab:main_matching_free} is identical under the three aggregations (see \Cref{fig:supp_pixel_aggregations} for a visual comparison). Over the 12 configurations (excluding GT diagnostics) of \cref{tab:main_matching_free,tab:instance-level}, the ranking given by \giou{} is highly correlated with those of gIoU and cIoU (Kendall's $\tau=0.95$ and $0.93$, where $1$ means identical rankings), and the few swapped pairs involve configurations whose \giou{} differs by less than $.03$. 
Differences below $.03$ should therefore be interpreted with caution.

The differences arise mainly under cumulative aggregation, which weights frames by their union area (see above).
For instance, $\mathcal{T}$-only reasoning outperforms $\mathcal{T}{+}\mathcal{I}$ reasoning under cIoU (.328 vs.\ .305), while the order reverses under \giou{} (.297 vs.\ .312).
In the main paper, we prefer \giou{} because the frames of a clip share the same scene and objects and are therefore strongly correlated: weighting by frames (gIoU) or by pixels (cIoU) lets clips with more evaluated frames or larger masks dominate the average with little new information, whereas \giou{} gives every task the same weight. 
This choice follows from the structure of our benchmark, where each clip is a distinct task and therefore the natural unit of evaluation.

Tier-wise coverage is more sensitive to aggregation than IoU, especially for the rarest tier (CND, present in 21 of the 75 clips), since a few clips with large or small Candidate objects weigh very differently depending on the convention.
Cumulative coverage weights each GT observation by its mask area, and for Candidate entities it is never lower than the task-averaged coverage. For instance, for SAM3+Prop.\ with Basic prompting, Explicit coverage exceeds Candidate coverage under task averaging (.600 vs.\ .436) but falls below it under cumulative aggregation (.560 vs.\ .776).
Likewise, LoRA adaptation lowers Candidate coverage relative to the non-adapted model under task and frame averaging, but not under cumulative aggregation, which is consistent with the adapted reasoner missing the smaller Candidate entities rather than all of them.

\begin{table*}[t]
\caption{\textbf{Extended pixel-level results under different aggregation strategies} (metric definitions in \cref{supp:metrics}).
$\mathcal{T}$, $\mathcal{I}$, and $\mathcal{V}$ denote task, image, and video inputs to the reasoner; Basic denotes prompting without Tax., Grade, or FS; Text and boxes indicate the reasoner's output format.
Best in \textbf{bold} and second best \underline{underlined} among non-diagnostic rows. GT-informed diagnostic configurations are shaded in gray.}
\label{tab:supp_matching_free_detailed}
\centering
\scriptsize
\setlength{\tabcolsep}{3pt}
\resizebox{\textwidth}{!}{%
\begin{tabular}{@{}ll*{14}{c}@{}}
\toprule
& & \multicolumn{4}{c}{Task-averaged (ours)}
& \multicolumn{4}{c}{Frame-averaged}
& \multicolumn{4}{c}{Cumulative}
& \multicolumn{2}{c}{Pixel (micro)} \\
\cmidrule(lr){3-6}\cmidrule(lr){7-10}\cmidrule(lr){11-14}\cmidrule(l){15-16}
Method & Reasoning setup
& \giou & $C_{\mathrm{EXP}}$ & $C_{\mathrm{IMP}}$ & $C_{\mathrm{CND}}$
& gIoU & $C_{\mathrm{EXP}}$ & $C_{\mathrm{IMP}}$ & $C_{\mathrm{CND}}$
& cIoU & $C_{\mathrm{EXP}}$ & $C_{\mathrm{IMP}}$ & $C_{\mathrm{CND}}$
& $P_{\mathrm{pix}}$ & $R_{\mathrm{pix}}$ \\
\midrule
VideoLISA
& --
& .216 & .311 & .209 & .069 & .207 & .297 & .198 & .079 & .182 & .358 & .191 & .090 & .515 & .219 \\

Sa2VA
& --
& .285 & .490 & .323 & .111 & .300 & .494 & .336 & .150 & .244 & .490 & .231 & .204 & .796 & .260 \\

VideoGLaMM
& --
& .246 & .446 & .440 & .191 & .268 & .433 & .458 & .210 & .214 & .429 & .393 & .222 & .337 & .371 \\

ActionVOS (+GT names)
& --
& .066 & .134 & .062 & .000 & .052 & .122 & .054 & .000 & .031 & .088 & .021 & .000 & \textbf{.921} & .031 \\
\midrule
Q4B (text) $\rightarrow$ SAM3
& $\mathcal{T}$, Basic
& .297 & .559 & .287 & .237 & .292 & .541 & .281 & .273 & .328 & .595 & .347 & .412 & .662 & .393 \\

Q4B (text) $\rightarrow$ SAM3
& $\mathcal{T}+\mathcal{I}$, Basic
& .312 & .490 & .465 & \underline{.464} & .304 & .471 & .470 & \underline{.523} & .305 & .490 & .454 & .481 & .495 & .442 \\

Q4B (text) $\rightarrow$ SAM3
& $\mathcal{T}+\mathcal{V}$, Basic
& .330 & .572 & .658 & .458 & .335 & .537 & .651 & .494 & .335 & .540 & \underline{.771} & .559 & .392 & .698 \\

Q4B (text) $\rightarrow$ SAM3+Prop.
& $\mathcal{T}+\mathcal{V}$, Basic
& \underline{.398} & .600 & \textbf{.695} & .436 & .393 & .556 & \underline{.686} & .511 & .388 & .560 & \textbf{.786} & \underline{.776} & .458 & \underline{.717} \\

Q4B (text) $\rightarrow$ SAM3+Prop.
& $\mathcal{T}+\mathcal{V}$, Tax.+Grade+$\tau_G$
& \textbf{.599} & .622 & \textbf{.695} & \textbf{.478} & \textbf{.602} & .594 & \textbf{.737} & \textbf{.567} & \textbf{.601} & \underline{.675} & .765 & \textbf{.794} & .766 & \textbf{.735} \\
\midrule
Q4B (text) $\rightarrow$ GDINO+SAM2
& $\mathcal{T}+\mathcal{I}$, Basic
& .320 & .462 & .418 & .309 & .327 & .472 & .439 & .374 & .309 & .529 & .415 & .407 & .532 & .424 \\

Q4B (boxes) $\rightarrow$ SAM2
& $\mathcal{T}+\mathcal{I}$, Basic
& .396 & \underline{.640} & .515 & .284 & .393 & \underline{.647} & .527 & .322 & .361 & .654 & .471 & .405 & .586 & .485 \\

Q4B + LoRA (boxes) $\rightarrow$ SAM2
& $\mathcal{T}+\mathcal{I}$, Basic
& \textbf{.599} & \textbf{.713} & \underline{.681} & .162 & \underline{.579} & \textbf{.689} & .676 & .173 & \underline{.589} & \textbf{.693} & .720 & .407 & \underline{.811} & .683 \\
\midrule
\rowcolor[gray]{0.94}
GT (boxes/frame) $\rightarrow$ SAM2
& --
& .894 & .966 & .936 & .973 & .897 & .969 & .936 & .972 & .881 & .950 & .912 & .975 & .960 & .915 \\

\rowcolor[gray]{0.94}
GT (text/frame) $\rightarrow$ SAM3
& --
& .449 & .618 & .636 & .628 & .460 & .595 & .655 & .690 & .449 & .646 & .564 & .797 & .676 & .573 \\

\rowcolor[gray]{0.94}
GT (text/video) $\rightarrow$ SAM3+Prop.
& --
& .581 & .670 & .702 & .673 & .588 & .652 & .741 & .712 & .555 & .735 & .585 & .907 & .871 & .605 \\
\bottomrule
\end{tabular}%
}
\end{table*}

\subsection{Additional entity-level results}
\label{supp:entity_results}

In \Cref{tab:supp_entity_level} we extend the entity-level evaluation of the main paper (\cref{tab:instance-level}) to the multi-mask end-to-end methods (VideoGLaMM, ActionVOS) and to all prompting strategies of \cref{tab:prompting}, with results broken down by relevance tier and with statistics on false positives and prediction counts. VideoLISA and Sa2VA are not included, since they return a single mask. All methods are evaluated with the matching protocol of \cref{supp:entity_eval} on the same $N_\text{f}=1{,}626$ test frames from 75 clips, which contain 355 GT entities and 8{,}012 entity-frame observations (an entity visible in a frame): 3{,}265 Explicit, 4{,}224 Implicit, and 523 Candidate. 

\begin{table*}[t]
\caption{\textbf{Entity-level results by relevance tier, prediction density and false-positive breakdown.}
Per tier: task-averaged entity mIoU and micro-averaged identification Recall (R). TP: correctly identified entity-frame observations (out of 8{,}012).
Pred./f, Hyp./f and FP/f: raw predicted masks, effective hypotheses and false-positive hypotheses per evaluated frame; $\mathrm{FP}_u$: unassigned predictions; $\mathrm{FP}_g$: assigned groups below $\tau_{\mathrm{IoU}}$ (\cref{supp:additional_diagnostics}).
Prompting rows follow \cref{tab:prompting}.
Best in \textbf{bold} and second best \underline{underlined} among Q4B-based rows (lower is better for FP/f, $\mathrm{FP}_u$ and $\mathrm{FP}_g$; Pred./f and Hyp./f are not ranked). GT-informed references are shaded in gray.}
\label{tab:supp_entity_level}
\centering
\scriptsize
\setlength{\tabcolsep}{3pt}
\resizebox{\textwidth}{!}{%
\begin{tabular}{@{}lll*{12}{c}@{}}
\toprule
& & & \multicolumn{2}{c}{Explicit (EXP)}
& \multicolumn{2}{c}{Implicit (IMP)}
& \multicolumn{2}{c}{Candidate (CND)}
& Ident. & \multicolumn{3}{c}{Predictions per frame} & \multicolumn{2}{c}{FP breakdown} \\
\cmidrule(lr){4-5}\cmidrule(lr){6-7}\cmidrule(lr){8-9}\cmidrule(lr){10-10}\cmidrule(lr){11-13}\cmidrule(l){14-15}
Method & Reasoning context & Prompt
& mIoU & R & mIoU & R & mIoU & R
& TP & Pred./f & Hyp./f & FP/f & $\mathrm{FP}_u$ & $\mathrm{FP}_g$ \\
\midrule
VideoGLaMM
& -- & --
& .188 & .180 & .234 & .282 & .088 & .111
& 1836 & 3.06 & 3.00 & 1.88 & 1056 & 1993 \\
ActionVOS (+GT names)
& -- & --
& .095 & .101 & .020 & .014 & .000 & .000
& 390 & 0.81 & 0.80 & 0.56 & 418 & 489 \\
\midrule
Q4B (text) $\rightarrow$ SAM3
& $\mathcal{T}$ & Basic
& .444 & .467 & .228 & .272 & .241 & .287
& 2824 & 9.56 & 7.75 & 6.02 & 8658 & 1126 \\
Q4B (text) $\rightarrow$ SAM3
& $\mathcal{T}+\mathcal{I}$ & Basic
& .350 & .357 & .400 & .456 & \underline{.459} & \underline{.526}
& 3368 & 11.12 & 8.90 & 6.82 & 10064 & 1032 \\
Q4B (text) $\rightarrow$ SAM3
& $\mathcal{T}+\mathcal{V}$ & Basic
& .448 & .452 & .579 & .688 & .451 & .503
& 4642 & 18.26 & 15.33 & 12.47 & 19636 & \textbf{641} \\
\cmidrule{1-15}
Q4B (text) $\rightarrow$ SAM3+Prop.
& $\mathcal{T}+\mathcal{V}$ & Basic
& .478 & .431 & .597 & .681 & .414 & .522
& 4557 & 7.50 & 6.91 & 4.11 & 5828 & 852 \\
Q4B (text) $\rightarrow$ SAM3+Prop.
& $\mathcal{T}+\mathcal{V}$ & Basic+Grade
& .486 & .480 & \underline{.602} & .683 & .442 & \underline{.526}
& 4728 & 6.71 & 6.09 & 3.18 & 3969 & 1209 \\
Q4B (text) $\rightarrow$ SAM3+Prop.
& $\mathcal{T}+\mathcal{V}$ & Basic+Grade+$\tau_G$
& .484 & .471 & \underline{.602} & .683 & .442 & \underline{.526}
& 4698 & 5.87 & 5.27 & 2.38 & 2700 & 1168 \\
Q4B (text) $\rightarrow$ SAM3+Prop.
& $\mathcal{T}+\mathcal{V}$ & Tax.
& .409 & .410 & .508 & .609 & .431 & .491
& 4170 & 5.29 & 4.77 & 2.20 & 2671 & 907 \\
Q4B (text) $\rightarrow$ SAM3+Prop.
& $\mathcal{T}+\mathcal{V}$ & Tax.+Grade
& .479 & .457 & .598 & \textbf{.698} & .442 & \underline{.526}
& 4717 & 5.43 & 4.92 & 2.02 & 2291 & 995 \\
Q4B (text) $\rightarrow$ SAM3+Prop.
& $\mathcal{T}+\mathcal{V}$ & Tax.+Grade+$\tau_G$
& .476 & .448 & .598 & \textbf{.698} & .442 & \underline{.526}
& 4687 & 5.32 & 4.81 & \underline{1.93} & \underline{2142} & 995 \\
Q4B (text) $\rightarrow$ SAM3+Prop.
& $\mathcal{T}+\mathcal{V}$ & FS
& \textbf{.553} & \textbf{.547} & \textbf{.607} & \underline{.689} & .399 & .497
& \textbf{4959} & 7.02 & 6.48 & 3.43 & 4418 & 1152 \\
Q4B (text) $\rightarrow$ SAM3+Prop.
& $\mathcal{T}+\mathcal{V}$ & FS+Grade
& .524 & \underline{.536} & .593 & .673 & \textbf{.502} & \textbf{.600}
& \underline{4906} & 7.18 & 6.61 & 3.59 & 4610 & 1226 \\
Q4B (text) $\rightarrow$ SAM3+Prop.
& $\mathcal{T}+\mathcal{V}$ & FS+Grade+$\tau_G$
& .522 & .526 & .584 & .659 & .446 & .524
& 4775 & 5.90 & 5.40 & 2.46 & 2852 & 1150 \\
\midrule
Q4B (text) $\rightarrow$ GDINO+SAM2
& $\mathcal{T}+\mathcal{I}$ & Basic
& .281 & .311 & .294 & .366 & .260 & .323
& 2730 & 4.70 & 4.18 & 2.50 & 3184 & 877 \\
Q4B (boxes) $\rightarrow$ SAM2
& $\mathcal{T}+\mathcal{I}$ & Basic
& .392 & .406 & .364 & .417 & .235 & .279
& 3234 & 4.46 & 4.11 & 2.12 & 2283 & 1164 \\
Q4B + LoRA (boxes) $\rightarrow$ SAM2
& $\mathcal{T}+\mathcal{I}$ & Basic
& \underline{.527} & .534 & .555 & .615 & .101 & .130
& 4408 & 4.16 & 3.76 & \textbf{1.05} & \textbf{907} & \underline{803} \\
\midrule
\rowcolor[gray]{0.94}
GT (text/frame) $\rightarrow$ SAM3
& -- & --
& .470 & .525 & .557 & .624 & .615 & .715
& 4725 & 11.41 & 9.08 & 6.17 & 9004 & 1030 \\
\rowcolor[gray]{0.94}
GT (boxes/frame) $\rightarrow$ SAM2
& -- & --
& .833 & .945 & .828 & .933 & .856 & .969
& 7533 & 7.02 & 5.73 & 1.10 & 1349 & 440 \\
\rowcolor[gray]{0.94}
GT (text/video) $\rightarrow$ SAM3+Prop.
& -- & --
& .542 & .589 & .628 & .705 & .638 & .725
& 5280 & 5.70 & 5.10 & 1.85 & 2096 & 920 \\
\bottomrule
\end{tabular}%
}
\end{table*}

\paragraph{Tier-wise results.}
For each tier, we report the entity mIoU, which is averaged per task, and the identification Recall (R), which is micro-averaged (\cref{supp:entity_eval}). TP is the total number of correctly identified entity-frame observations.
R requires $\mathrm{IoU}\geq\tau_{\mathrm{IoU}}=0.5$, unlike the mIoU, which is a continuous overlap measure after spatial matching. Incrementally adding visual context ($\mathcal{T}\rightarrow\mathcal{T}{+}\mathcal{I}\rightarrow\mathcal{T}{+}\mathcal{V}$) mainly benefits Implicit and Candidate entities.
For instance, Implicit Recall increases monotonically with more visual context (.272$\rightarrow$.456$\rightarrow$.688), since many retrievable entities are context-inferred. By contrast, Candidate Recall improves from .287 with $\mathcal{T}$ to .526 and .503 (with $+\mathcal{I}$ and $+\mathcal{V}$ respectively), so video brings no further gain. A plausible reason is that the relevance of Implicit entities can be determined by ongoing interactions, better observed in video, whereas Candidates remain unused throughout the clip.
LoRA adaptation improves Explicit and Implicit identification over its zero-shot counterpart, but reduces Candidate Recall from .279 to .130.
The GT-informed references show where the gap lies: with GT boxes, Recall is above .93 for all tiers, whereas grounding the GT labels with SAM3 stays between .525 and .725, both frame by frame (text/frame) and with propagation over the whole clip (text/video).

\paragraph{False positives and prediction density.}
The definitions of Pred./f, Hyp./f, FP/f and of the FP breakdown ($\mathrm{FP}_u$, $\mathrm{FP}_g$) are given in \cref{supp:additional_diagnostics}. Because masks assigned to the same entity count as a single hypothesis, Hyp./f = (TP+FP)/$N_\text{f}$ can be directly compared with the 4.93 GT entities per frame, which Pred./f cannot.
For example, Q4B (text)$\rightarrow$SAM3 with $\mathcal{T}{+}\mathcal{V}$ (no propagation or filtering) outputs 18.26 masks per frame, which become 15.33 hypotheses, of which 12.47 are FP, far above the GT, whereas the Tax.\,+\,Grade\,+\,$\tau_G$ configuration produces 4.81 hypotheses per frame, close to the GT.

The breakdown shows where the improvements come from.
For $\mathcal{T}{+}\mathcal{V}$, most FP of Q4B (text)$\rightarrow$SAM3 are unassigned predictions (19,636 out of 20,277).
Temporal propagation (Prop.) reduces them to 5,828, and Tax.\,+\,Grade\,+\,$\tau_G$ to 2,142, while the number of failed groups does not decrease and TP stays within the same range.
Therefore, the improvements mainly arise from suppressing spurious predictions rather than from better localization of already-associated entities.

\begin{table*}[t]
\caption{\textbf{Ablation of the entity matching protocol} on Q4B (text)$\rightarrow$SAM3+Prop.\ ($\mathcal{T}{+}\mathcal{V}$, Basic), varying one component of the reference protocol at a time (changed parameters in bold).
We report task-averaged entity mIoU, micro-averaged identification Precision (P), Recall (R) and F1, true positives (TP), and false-positive hypotheses per frame (FP/f) with their unassigned ($\mathrm{FP}_u$) and failed-group ($\mathrm{FP}_g$) breakdown (\cref{supp:additional_diagnostics}).
M:1: many-to-one; 1:1: one-to-one.}
\label{tab:supp_matching_ablation}
\centering
\footnotesize
\setlength{\tabcolsep}{3pt}
\begin{tabular}{@{}lllcccccrrrrrrrr@{}}
\toprule
& \multicolumn{6}{c}{Matching configuration} & Seg. & \multicolumn{4}{c}{Identification} & \multicolumn{3}{c}{False positives} \\
\cmidrule(lr){2-7}\cmidrule(lr){8-8}\cmidrule(lr){9-12}\cmidrule(l){13-15}
Setting & Matching & Initial Matching & Dual GT & $\tau_{\mathrm{IoU}}$ & $\tau_{\mathrm{IoP}}$ & Min.\ new & mIoU & P & R & F1 & TP & FP/f & $\mathrm{FP}_u$ & $\mathrm{FP}_g$ \\
\midrule
\rowcolor[gray]{0.94}
\textbf{Reference (main paper)}
& M:1 & Hungarian & \checkmark & .50 & .85 & .05
& .548 & .406 & .569 & .473 & 4557 & 4.11 & 5828 & 852 \\
\midrule
\multicolumn{15}{@{}l}{\textit{Matching strategy}} \\
1:1 matching
& \textbf{1:1} & Hungarian & \checkmark & .50 & .85 & .05
& .539 & .377 & .562 & .451 & 4499 & 4.57 & 6409 & 1019 \\
\midrule
\multicolumn{15}{@{}l}{\textit{Initial assignment}} \\
Greedy (M:1)
& M:1 & \textbf{Greedy} & \checkmark & .50 & .85 & .05
& .547 & .404 & .566 & .471 & 4538 & 4.12 & 5830 & 872 \\
Greedy (1:1)
& \textbf{1:1} & \textbf{Greedy} & \checkmark & .50 & .85 & .05
& .539 & .375 & .559 & .449 & 4476 & 4.58 & 6408 & 1043 \\
\midrule
\multicolumn{15}{@{}l}{\textit{Dual GT masks}} \\
Disabled (M:1)
& M:1 & Hungarian & \textbf{--} & .50 & .85 & .05
& .547 & .407 & .571 & .475 & 4574 & 4.10 & 5843 & 829 \\
Disabled (1:1)
& \textbf{1:1} & Hungarian & \textbf{--} & .50 & .85 & .05
& .538 & .378 & .562 & .452 & 4504 & 4.57 & 6413 & 1010 \\
\midrule
\multicolumn{15}{@{}l}{\textit{Identification IoU threshold}} \\
$\tau_{\mathrm{IoU}}=.4$ (M:1)
& M:1 & Hungarian & \checkmark & \textbf{.40} & .85 & .05
& .548 & .419 & .587 & .489 & 4705 & 4.02 & 5832 & 702 \\
$\tau_{\mathrm{IoU}}=.6$ (M:1)
& M:1 & Hungarian & \checkmark & \textbf{.60} & .85 & .05
& .546 & .386 & .542 & .451 & 4344 & 4.24 & 5830 & 1067 \\
$\tau_{\mathrm{IoU}}=.4$ (1:1)
& \textbf{1:1} & Hungarian & \checkmark & \textbf{.40} & .85 & .05
& .540 & .391 & .583 & .468 & 4669 & 4.46 & 6414 & 844 \\
$\tau_{\mathrm{IoU}}=.6$ (1:1)
& \textbf{1:1} & Hungarian & \checkmark & \textbf{.60} & .85 & .05
& .538 & .353 & .525 & .422 & 4205 & 4.75 & 6406 & 1316 \\
\midrule
\multicolumn{15}{@{}l}{\textit{Intersection-over-prediction threshold}} \\
$\tau_{\mathrm{IoP}}=.4$
& M:1 & Hungarian & \checkmark & .50 & \textbf{.40} & .05
& .539 & .411 & .560 & .474 & 4485 & 3.95 & 5586 & 840 \\
$\tau_{\mathrm{IoP}}=.5$
& M:1 & Hungarian & \checkmark & .50 & \textbf{.50} & .05
& .542 & .413 & .566 & .478 & 4537 & 3.97 & 5639 & 815 \\
$\tau_{\mathrm{IoP}}=.7$
& M:1 & Hungarian & \checkmark & .50 & \textbf{.70} & .05
& .547 & .408 & .569 & .475 & 4556 & 4.06 & 5758 & 839 \\
$\tau_{\mathrm{IoP}}=.95$
& M:1 & Hungarian & \checkmark & .50 & \textbf{.95} & .05
& .547 & .399 & .568 & .469 & 4551 & 4.21 & 5949 & 896 \\
\midrule
\multicolumn{15}{@{}l}{\textit{Minimum new-coverage fraction}} \\
$0$ (disabled)
& M:1 & Hungarian & \checkmark & .50 & .85 & \textbf{.00}
& .542 & .470 & .569 & .514 & 4557 & 3.17 & 4632 & 515 \\
$0.01$
& M:1 & Hungarian & \checkmark & .50 & .85 & \textbf{.01}
& .547 & .419 & .569 & .483 & 4557 & 3.88 & 5510 & 804 \\
$0.10$
& M:1 & Hungarian & \checkmark & .50 & .85 & \textbf{.10}
& .548 & .403 & .569 & .472 & 4556 & 4.15 & 5882 & 862 \\
\bottomrule
\end{tabular}
\end{table*}

\subsection{Entity matching ablations}
\label{supp:matching_ablation}

We analyze the sensitivity of the entity-level evaluation protocol (\cref{supp:entity_eval}) to its matching strategy and hyperparameters.
All experiments re-evaluate the same predictions of Q4B (text)$\rightarrow$SAM3+Prop.\ with $\mathcal{T}{+}\mathcal{V}$ context and Basic prompting on the evaluation subset, so differences arise exclusively from the evaluation protocol and not from changes in the predictions.
Our reference configuration, used in the main paper, applies Hungarian initial matching, followed by many-to-one (M:1) matching, with dual GT masks, $\tau_{\mathrm{IoU}}=0.5$, $\tau_{\mathrm{IoP}}=0.85$ and a minimum new-coverage fraction of 0.05 (5\%).
\Cref{tab:supp_matching_ablation} groups the comparisons to different configurations, which we describe below. 

\paragraph{Matching strategy.}
M:1 matching improves both entity segmentation and identification over 1:1 matching (mIoU .539 to .548, F1 .451 to .473).
The gain comes mainly from fewer false positives (FP/f 4.57 to 4.11), since under M:1 matching, additional fragments of an entity that the evaluation protocol aggregates are not counted as FP.
This supports allowing several predicted masks to represent a single functional entity, which is part of our protocol and allows evaluating methods with different mask output conventions.
The choice between Hungarian and greedy initialization and the use of dual GT masks have a comparatively minor effect, with differences of at most .002 in F1 and .001 in mIoU, under both matching strategies. We used Hungarian initial matching because it yields an optimal assignment. Dual GT masks barely change the results (at most .002 in F1), but we keep them because hollow and solid masks are both valid annotation conventions in our protocol.

\paragraph{Thresholds.}
Identification scores depend directly on the IoU threshold that defines a correct match: relaxing $\tau_{\mathrm{IoU}}$ to 0.4 raises F1 from .473 to .489, and tightening it to 0.6 lowers it to .451, with the same trend under 1:1 matching.
These changes reflect a stricter or more permissive definition of identification rather than changes in the predictions.
The results are stable for $\tau_{\mathrm{IoP}}$ between 0.7 and 0.95 (F1 .475 to .469).
Lower values aggregate more fragments into each entity, which reduces FP/f (3.95 at 0.4) but also mIoU (.539).
Among the evaluated $\tau_{\mathrm{IoP}}$ values, the reference 0.85 gives the highest mIoU, although not the highest F1.

\paragraph{Minimum new coverage.}
The minimum new coverage fraction barely affects TP or Recall, only false positives. 
Values from 0.05 to 0.10 give practically the same results, whereas smaller values absorb more redundant masks and thus increase Precision and reduce FP, however, without any gain in other metrics (mIoU, TP). As part of our protocol, we retain 0.05, which penalizes redundant predictions, rather than selecting the value that maximizes F1.

\paragraph{Robustness across methods.}
To verify that these conclusions do not depend on the pipeline used in the ablation, \cref{tab:supp_matching_methods} compares 1:1 and M:1 matching for five methods with different prediction behavior, keeping all other parameters of the reference protocol.
M:1 matching improves the F1 of all methods, by +.02 to +.04 for the modular pipelines, mostly through fewer false positives (e.g., FP/f 15.29 to 12.47 for Q4B (text)$\rightarrow$SAM3), and only marginally for VideoGLaMM (+.002), which predicts few masks per frame. The F1 ranking of the five methods is identical under both strategies. M:1 narrows the gap between the two lowest methods (VideoGLaMM .285 and Q4B (text)$\rightarrow$SAM3 .282), since it removes the penalty for representing an entity with several masks.

\begin{table}[t]
\caption{\textbf{Entity matching strategy across methods.}
Identification F1 and false positives per frame (FP/f) under one-to-one (1:1) and many-to-one (M:1) matching, with all other parameters of the reference protocol unchanged.
Pred./f: raw predicted masks per frame.
Reasoning context and prompting in parentheses.}
\label{tab:supp_matching_methods}
\centering
\footnotesize
\setlength{\tabcolsep}{2.5pt}
\renewcommand{\arraystretch}{1.1}
\begin{tabular}{@{}lccccccc@{}}
\toprule
& & \multicolumn{3}{c}{F1} & \multicolumn{2}{c}{FP/f} \\
\cmidrule(lr){3-5}\cmidrule(l){6-7}
Method & Pred./f & 1:1 & M:1 & $\Delta$ & 1:1 & M:1 \\
\midrule
VideoGLaMM
& 3.06 & .283 & .285 & +.002 & 1.93 & 1.88 \\[5pt]
\shortstack[l]{Q4B (text)$\rightarrow$SAM3\\[1pt]{\scriptsize($\mathcal{T}{+}\mathcal{V}$, Basic)}}
& 18.26 & .239 & .282 & +.043 & 15.29 & 12.47 \\[5pt]
\shortstack[l]{Q4B (text)$\rightarrow$SAM3+Prop.\\[1pt]{\scriptsize($\mathcal{T}{+}\mathcal{V}$, Basic)}}
& 7.50 & .451 & .473 & +.022 & 4.57 & 4.11 \\[5pt]
\shortstack[l]{Q4B (text)$\rightarrow$SAM3+Prop.\\[1pt]{\scriptsize($\mathcal{T}{+}\mathcal{V}$, Tax.\,+\,Grade\,+\,$\tau_G$)}}
& 5.32 & .559 & .592 & +.033 & 2.43 & 1.93 \\[5pt]
\shortstack[l]{Q4B\,+\,LoRA (boxes)$\rightarrow$SAM2\\[1pt]{\scriptsize($\mathcal{T}{+}\mathcal{I}$, Basic)}}
& 4.16 & .589 & .624 & +.035 & 1.45 & 1.05 \\
\bottomrule
\end{tabular}
\end{table}
 
\subsection{Grade threshold sensitivity}
\label{supp:grade_threshold}

We analyze the sensitivity of the grade-based filtering strategy to the threshold $\tau_G$.
Using Basic+Grade prompting and the same pipeline ($\mathcal{T}{+}\mathcal{V}$, Q4B (text)$\rightarrow$SAM3+Prop.), we vary the minimum relevance grade (0--10) required to retain an object.

\begin{figure*}[t]
\centering
\includegraphics[width=\textwidth]{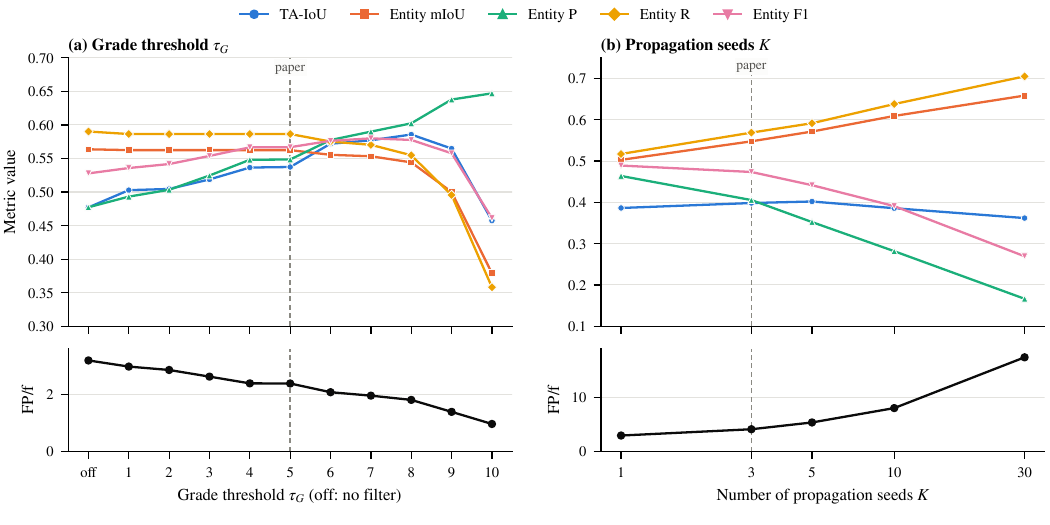}
\caption{\textbf{Sensitivity to the grade threshold $\tau_G$ and to the number of propagation seeds $K$} ($\mathcal{T}{+}\mathcal{V}$, Q4B (text)$\rightarrow$SAM3+Prop.). (a) Basic\,+\,Grade. \textit{off}: no filter. (b) Basic. Top: \giou{}, task-averaged entity mIoU and micro-averaged entity Precision, Recall and F1; bottom: false positives per frame (FP/f, lower is better). Dashed line: setting used in the paper ($\tau_G=5$, $K=3$).}
\label{fig:supp_sweeps}
\end{figure*}

As shown in \cref{tab:supp_grade_threshold} and \cref{fig:supp_sweeps}a, increasing $\tau_G$ steadily raises pixel- and entity-level precision and lowers FP/f (from 3.18 without filtering to 0.96 at $\tau_G=10$).
Pixel recall and entity mIoU remain essentially unchanged up to $\tau_G=5$ and decrease for stricter thresholds.
\giou{} and entity F1 improve up to $\tau_G=7$--8 and then drop: at $\tau_G=10$, \giou{} (.457) falls below the unfiltered value (.477).

These results illustrate the trade-off introduced by grade-based filtering: stricter thresholds suppress spurious predictions but also discard relevant entities, and the latter dominates at the extreme of the scale.
While $\tau_G=5$ is not the best-performing value ($\tau_G=6$--$8$ give +.035 to +.049 \giou{} and up to +.013 entity F1), we use it as the default of the main experiments because it is the middle of the 0--10 grading scale, a fixed and interpretable threshold, rather than selecting the value that maximizes test-set performance. Nevertheless, this simple strategy seems to be effective at filtering out spurious predictions, and part of the future work could investigate more relevance filtering strategies. 

\begin{table}[t]
\caption{\textbf{Sensitivity to the grade threshold $\tau_G$}
($\mathcal{T}{+}\mathcal{V}$, Basic\,+\,Grade prompt, Q4B (text)$\rightarrow$SAM3+Prop.).
No filter: grades are assigned but no object is discarded. Best per column in \textbf{bold}. The setting used in the paper is shaded.}
\label{tab:supp_grade_threshold}
\centering
\footnotesize
\setlength{\tabcolsep}{3.5pt}
\begin{tabular}{@{}lccccccc@{}}
\toprule
& & \multicolumn{2}{c}{Pixel-level} & Seg. & \multicolumn{3}{c}{Entity-level} \\
\cmidrule(lr){3-4}\cmidrule(lr){6-8}
$\tau_G$ & \giou & P & R & mIoU & P & F1 & FP/f \\
\midrule
No filter & .477 & .511 & \textbf{.799} & \textbf{.564} & .477 & .528 & 3.18 \\
\midrule
1 & .503 & .534 & .793 & .562 & .493 & .536 & 2.97 \\
2 & .505 & .537 & .793 & .562 & .503 & .542 & 2.85 \\
3 & .519 & .561 & .793 & .562 & .525 & .554 & 2.62 \\
4 & .536 & .603 & .793 & .562 & .548 & .567 & 2.38 \\
\rowcolor[gray]{0.94}
5 (paper) & .537 & .604 & .793 & .562 & .548 & .567 & 2.38 \\
6 & .572 & .679 & .766 & .555 & .577 & .576 & 2.07 \\
7 & .577 & .694 & .764 & .553 & .590 & \textbf{.580} & 1.95 \\
8 & \textbf{.586} & .710 & .755 & .544 & .602 & .578 & 1.81 \\
9 & .565 & .803 & .654 & .500 & .638 & .558 & 1.39 \\
10 & .457 & \textbf{.831} & .529 & .379 & \textbf{.647} & .461 & \textbf{0.96} \\
\bottomrule
\end{tabular}
\end{table}

\subsection{Number of propagation seeds}
\label{supp:propagation_k}

We analyze the effect of the number of propagation seeds $K$, i.e., the maximum number of detections per predicted object name that initialize tracks in temporal propagation (Prop.). All other components remain unchanged.

As shown in \cref{tab:supp_propagation_k} and \cref{fig:supp_sweeps}b, increasing $K$ consistently improves entity-level mIoU (.503 to .658) and identification Recall (.517 to .705).
However, this comes at the cost of substantially lower Precision since the number of false positives per frame increases from 2.95 to 17.38.
Consequently, \giou{} peaks at moderate values of $K$ (.398--.402 for $K=3$--$5$) and decreases with additional seeds.

We use $K=3$ in the main experiments as a computationally reasonable default; varying $K$ mostly shifts the balance between entity coverage and over-segmentation rather than \giou{}.
For comparison, a lower value ($K=1$) yields the highest entity F1 (.489) but the lowest coverage (Recall .517, mIoU .503), and a slightly higher value ($K=5$) improves Recall but at the expense of more FP/f (+1.25), with \giou{} value differing by only .004. 
Since \giou{} varies by at most $.016$ for $K\leq10$ and higher $K$ increases computational cost, we keep $K=3$ as a balanced choice, although extended studies should be performed for longer sequences.

\begin{table}[t]
\caption{\textbf{Sensitivity to the number of propagation seeds $K$}
($\mathcal{T}{+}\mathcal{V}$, Basic prompt, Q4B (text)$\rightarrow$SAM3+Prop.).
$K$ is the maximum number of initial masks selected per semantic reference. Best per column in \textbf{bold}. The setting used in the paper is shaded.}
\label{tab:supp_propagation_k}
\centering
\footnotesize
\setlength{\tabcolsep}{3pt}
\begin{tabular}{@{}rcccccc@{}}
\toprule
& Pixel & Seg. & \multicolumn{3}{c}{Entity identification} & \\
\cmidrule(lr){4-6}
$K$ & \giou & mIoU & P & R & F1 & FP/f \\
\midrule
1          & .386 & .503 & \textbf{.464} & .517 & \textbf{.489} & \textbf{2.95} \\
\rowcolor[gray]{0.94}
3 (paper)  & .398 & .548 & .406 & .569 & .473 & 4.11 \\
5          & \textbf{.402} & .571 & .352 & .591 & .442 & 5.36 \\
10         & .386 & .609 & .282 & .638 & .391 & 8.01 \\
30         & .362 & \textbf{.658} & .167 & \textbf{.705} & .269 & 17.38 \\
\bottomrule
\end{tabular}
\end{table}

\subsection{Semantic consistency of predicted labels}
\label{supp:semantic_consistency}

The entity-level evaluation is label-agnostic: a hypothesis is a true positive (TP) if it spatially identifies a GT entity ($\mathrm{IoU}\geq\tau_{\mathrm{IoU}}$), regardless of the label attached to it.
For the pipelines in which the reasoner produces object names, Semantic Consistency (SC, \cref{supp:metrics_sc}) measures whether the label of each TP corresponds to the label of the GT entity it identifies.
Labels are lowercased and embedded as plain strings with the text encoder of SigLIP~\cite{SigLIP} (\texttt{google/siglip-base-patch16-224}). Two labels are consistent if the cosine similarity of their L2-normalized embeddings is at least $\tau_{\mathrm{sem}}=0.85$.
For a hypothesis made of several assigned masks, the label is that of the assigned mask with the highest IoU with the GT entity.
We also report the mean similarity (Sim.) between GT and predicted labels over the TPs.

\Cref{tab:supp_semantic_consistency} reports SC for the SAM3-based configurations of the main paper, which are the ones whose reasoning module returns object names. SC ranges from .492 to .608 (Sim. from .832 to .871), whereas prompting SAM3+Prop.\ with the GT labels reaches .899 (Sim. .965), so SC does not reach 1 even with perfect labels, since the TP assignment is label-agnostic and the mask obtained by prompting with the label of one GT entity can be matched to a different entity.
FS prompting obtains the highest SC (.586--.608, versus .523--.563 for Basic and Tax.), which may be due to its examples showing the reasoner how the objects selected for a task are named (see \cref{supp:prompts}).
Grade and grade-based filtering further increases SC and Sim.
SC is only weakly related to the localization metrics: the configurations with the best F1 and TA-IoU (Tax.\,+\,Grade, with and without $\tau_G$) rank fifth and sixth out of 12 in SC. 

\begin{table}[t]
\caption{\textbf{Semantic consistency of the predicted labels.}
SC: fraction of true positives (TP) whose predicted label has a SigLIP text similarity $\geq \tau_{\mathrm{sem}}{=}0.85$ with the GT label; Sim.: mean similarity between GT and predicted labels over the TPs; F1: micro-averaged identification F1, shown for reference.
Best SC and Sim.\ among non-GT configurations in \textbf{bold}; the GT-informed reference is shaded in gray.}
\label{tab:supp_semantic_consistency}
\centering
\footnotesize
\setlength{\tabcolsep}{4pt}
\begin{tabular}{@{}lrccc@{}}
\toprule
Setting & TP & F1 & SC & Sim. \\
\midrule
\multicolumn{5}{@{}l}{\textit{Q4B (text)$\rightarrow$SAM3, Basic: reasoning context}} \\
\quad $\mathcal{T}$ & 2{,}824 & .274 & .552 & .832 \\
\quad $\mathcal{T}{+}\mathcal{I}$ & 3{,}368 & .300 & .565 & .853 \\
\quad $\mathcal{T}{+}\mathcal{V}$ & 4{,}642 & .282 & .492 & .833 \\
\midrule
\multicolumn{5}{@{}l}{\textit{Q4B (text)$\rightarrow$SAM3+Prop.\ ($\mathcal{T}{+}\mathcal{V}$): prompting}} \\
\quad Basic & 4{,}557 & .473 & .528 & .848 \\
\quad Basic\,+\,Grade & 4{,}728 & .528 & .552 & .853 \\
\quad Basic\,+\,Grade\,+\,$\tau_G$ & 4{,}698 & .567 & .556 & .854 \\
\addlinespace[2pt]
\quad Tax. & 4{,}170 & .529 & .523 & .847 \\
\quad Tax.\,+\,Grade & 4{,}717 & .589 & .559 & .855 \\
\quad Tax.\,+\,Grade\,+\,$\tau_G$ & 4{,}687 & .592 & .563 & .856 \\
\addlinespace[2pt]
\quad FS & 4{,}959 & .535 & .586 & .863 \\
\quad FS\,+\,Grade & 4{,}906 & .523 & .600 & .868 \\
\quad FS\,+\,Grade\,+\,$\tau_G$ & 4{,}775 & .569 & \textbf{.608} & \textbf{.871} \\
\midrule
\rowcolor[gray]{0.94}
GT (text/video) $\rightarrow$ SAM3+Prop. & 5{,}280 & .648 & .899 & .965 \\
\bottomrule
\end{tabular}
\end{table}

\paragraph{Label differences and grounding.}
Semantic consistency compares the label of a matched prediction with the GT
label, but a different label does not necessarily mean a worse mask.
Table~\ref{tab:supp_label_examples} shows entities where the label produced by
Q4B differs from the annotated one, and compares the IoU obtained when the same
segmenter (SAM3+Prop.) is prompted with each label. Often the two labels are
near-synonyms and the masks are equivalent (\emph{chopping board} vs.\
\emph{cutting board}). In other cases, a very specific GT label (\emph{teaspoon},
\emph{measuring jug}) is not segmented by SAM3, whereas the more generic label
produced by Q4B (\emph{spoon}, \emph{bowl}) is. Conversely, the GT label is
better when Q4B names the content rather than the container (\emph{oil bottle}
$\rightarrow$ \emph{oil}) or a less specific object (\emph{pot lid}
$\rightarrow$ \emph{pot}). A label mismatch is therefore not always a grounding
error, and conversely the GT label is not always the best prompt for the
segmenter. This is one reason why TA-IoU is computed on masks and SC is
reported separately.

\begin{table}[t]
\caption{\textbf{Examples of entities whose Q4B label differs from the annotated one}.
GT / Q4B: mean entity IoU when SAM3+Prop.\ is prompted with the GT label (GT)
or with the label produced by Q4B ($\mathcal{T}{+}\mathcal{V}$, Tax.\,+\,Grade\,+\,$\tau_G$). Examples are hand-picked to illustrate each case and are not a random sample.
}
\centering
\footnotesize
\setlength{\tabcolsep}{4pt}
\renewcommand{\arraystretch}{1.05}
\begin{tabular}{@{}llcc@{}}
\toprule
GT label & Q4B label & GT & Q4B \\
\midrule
\multicolumn{4}{@{}l}{\emph{Q4B label grounds better}} \\[1pt]
teaspoon & spoon & .00 & .66 \\
measuring jug & bowl & .00 & .75 \\
yeast container & cup & .00 & .60 \\
puff pastry & dough & .00 & .99 \\
\addlinespace[3pt]
\multicolumn{4}{@{}l}{\emph{GT label grounds better}} \\[1pt]
oil bottle & oil & .93 & .38 \\
butter container & butter & .55 & .17 \\
pot lid & pot & .87 & .55 \\
\addlinespace[3pt]
\multicolumn{4}{@{}l}{\emph{Similar IoU}} \\[1pt]
chopping board & cutting board & .98 & .98 \\
fridge & refrigerator & .85 & .85 \\
oven gloves & oven mitts & .99 & .99 \\
\bottomrule
\end{tabular}
\label{tab:supp_label_examples}
\end{table}

\subsection{Statistical uncertainty}
\label{supp:bootstrap}

\begin{figure*}[t]
  \centering
  \includegraphics[width=\textwidth]{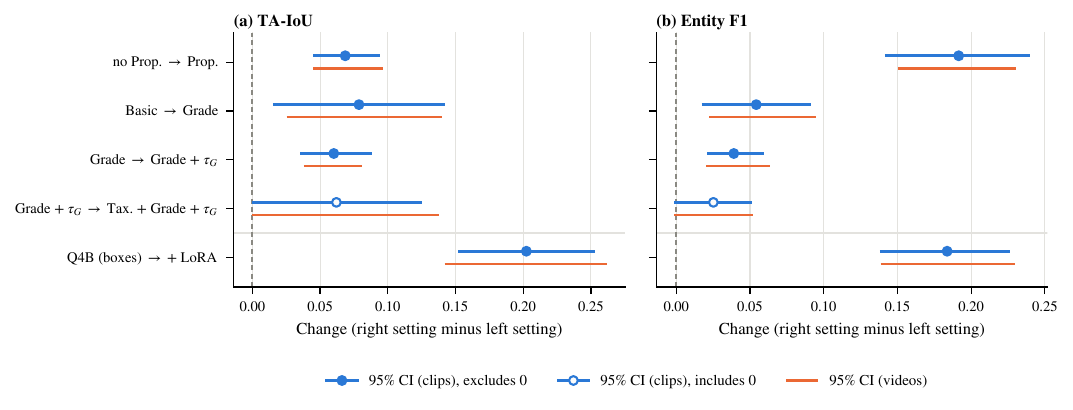}
  \caption{Change in \giou{} (a) and entity F1 (b) between two settings. Each row compares the setting left of the arrow with the one on its right (positive: the right one is higher). Rows 1--4 use Q4B (text) $\rightarrow$ SAM3 with $\mathcal{T}{+}\mathcal{V}$: the first changes propagation with the Basic prompt, the others change the prompt with propagation. Row 5 compares Q4B (boxes) $\rightarrow$ SAM2 without and with LoRA. Blue: 95\% interval from resampling clips (filled dot: excludes 0, hollow: includes 0); orange: resampling the 29 videos.}
  \label{fig:supp_paired_diffs}
\end{figure*}

The 75 evaluation clips come from 29 videos, so we use a paired bootstrap~\cite{everingham2015pascal,efron1993bootstrap} to test whether the improvements of our contributions are real rather than an artifact of this sample. We resample the clips with replacement 10{,}000 times and recompute each metric on every resample (\giou{} as the mean over clips, entity F1 from the summed TP/FP/FN counts). The same resample is used for all settings, so the change between two settings is always measured on identical clips. Intervals are 95\% percentile intervals. Resampling the 29 videos instead of the clips (orange in \cref{fig:supp_paired_diffs}) leads to the same conclusions.

\Cref{fig:supp_paired_diffs} shows the change between pairs of settings, read from left to right (positive means that the right-hand setting is higher). Propagation, relevance grading and the filter $\tau_G$ each improve \giou{} and F1 with intervals that exclude zero, while entity mIoU changes by at most .02, in line with the gains coming from fewer false positives per frame. LoRA adaptation improves Q4B (boxes) by $+.20$ in \giou{} and $+.18$ in F1, also with intervals that exclude zero. Adding the taxonomy on top of Grade\,+\,$\tau_G$ gives a further $+.06$ in \giou{}, although the interval of this change reaches zero, so this gain is suggestive but not conclusive.
Overall, this experiment shows that the improvements from propagation, relevance grading, the grade filter and LoRA adaptation are not an artifact of the clip sample.

\subsection{Box-level evaluation}
\label{supp:box_eval}
 
The pipelines we evaluate rely on SAM-family models, and the GT masks were produced semi-automatically with SAM (\cref{supp:annotation}), so the exact mask boundaries could favor SAM-like outputs. To check that our conclusions do not depend on them, we repeat the evaluation after replacing every mask, in both the GT and the predictions, by its filled bounding box. The box is computed for each annotated track and each predicted mask before merging, and the protocol of \cref{supp:metrics} is otherwise unchanged, including the matching and the thresholds.

\Cref{tab:supp_box_eval} compares mask-level and box-level scores for six methods. Box-level TA-IoU is higher for every pipeline (by .05 to .08), as boxes are more lenient than masks. The ordering of the pipelines is preserved in F1, and in TA-IoU except for one swap for methods that were already tied at the mask level (.398 and .396).
However, F1 behaves differently from TA-IoU. It decreases for VideoGLaMM ($-$.047) and for the three Q4B (text)$\rightarrow$SAM3+Prop.\ pipelines ($-$.014 to $-$.018), and increases only slightly ($+$.007) for the two box-based pipelines. This could reflect that these pipelines already operate on box-based predictions at the reasoning stage. The gap to the end-to-end baseline also remains: VideoGLaMM reaches .302 in TA-IoU at the box level, far below the best pipelines (.653 and .663). Thus, the overall ranking of the pipelines does not seem to be an artifact of mask boundaries.
  
\begin{table}[t]
\caption{\textbf{Mask-level and box-level evaluation}. In the box-level evaluation, every GT and predicted mask is replaced by its filled bounding box; everything else is unchanged. Best per column in bold.}
\centering
\footnotesize
\setlength{\tabcolsep}{4pt}
\renewcommand{\arraystretch}{1.05}
\begin{tabular}{@{}lcccc@{}}
\toprule
 & \multicolumn{2}{c}{TA-IoU} & \multicolumn{2}{c}{F1} \\
\cmidrule(lr){2-3}\cmidrule(lr){4-5}
 & Mask & Box & Mask & Box \\
\midrule
\multicolumn{5}{@{}l}{\emph{End-to-end}} \\
\quad VideoGLaMM & .246 & .302 & .285 & .238 \\
\addlinespace[3pt]
\multicolumn{5}{@{}l}{\emph{Q4B (boxes) $\rightarrow$ SAM2, $\mathcal{T}{+}\mathcal{I}$}} \\
\quad Base & .396 & .474 & .440 & .447 \\
\quad + LoRA & \textbf{.599} & .653 & \textbf{.624} & \textbf{.631} \\
\addlinespace[3pt]
\multicolumn{5}{@{}l}{\emph{Q4B (text) $\rightarrow$ SAM3+Prop., $\mathcal{T}{+}\mathcal{V}$}} \\
\quad Basic & .398 & .445 & .473 & .455 \\
\quad Grade & .477 & .548 & .528 & .514 \\
\quad Tax.\,+\,Grade\,+\,$\tau_G$ & \textbf{.599} & \textbf{.663} & .592 & .578 \\
\bottomrule
\end{tabular}

\label{tab:supp_box_eval}
\end{table}
\subsection{Qualitative results}
\label{supp:qualitative}

In this section, we present several qualitative examples of different baselines to complement the experimental evaluation in \cref{sec:experiments}. Since the methods differ in their output formulation, we adopt two complementary visualizations. Single-mask methods are evaluated at the pixel level, where we show the ground-truth masks from the TAVOS Dataset alongside the predicted mask, with colors indicating pixel-level agreement (true positives, false positives, and false negatives). For multi-mask methods, we provide an entity-level evaluation through mask matching, showing the ground-truth masks, the predicted masks after matching (matched predictions retain the color of their corresponding ground-truth object, while unmatched predictions are shown in red), and the matching results, highlighting true positives, false positives, and false negatives. In all cases, the task description is displayed below each example.

\begin{figure}[t]
  \rowtwo{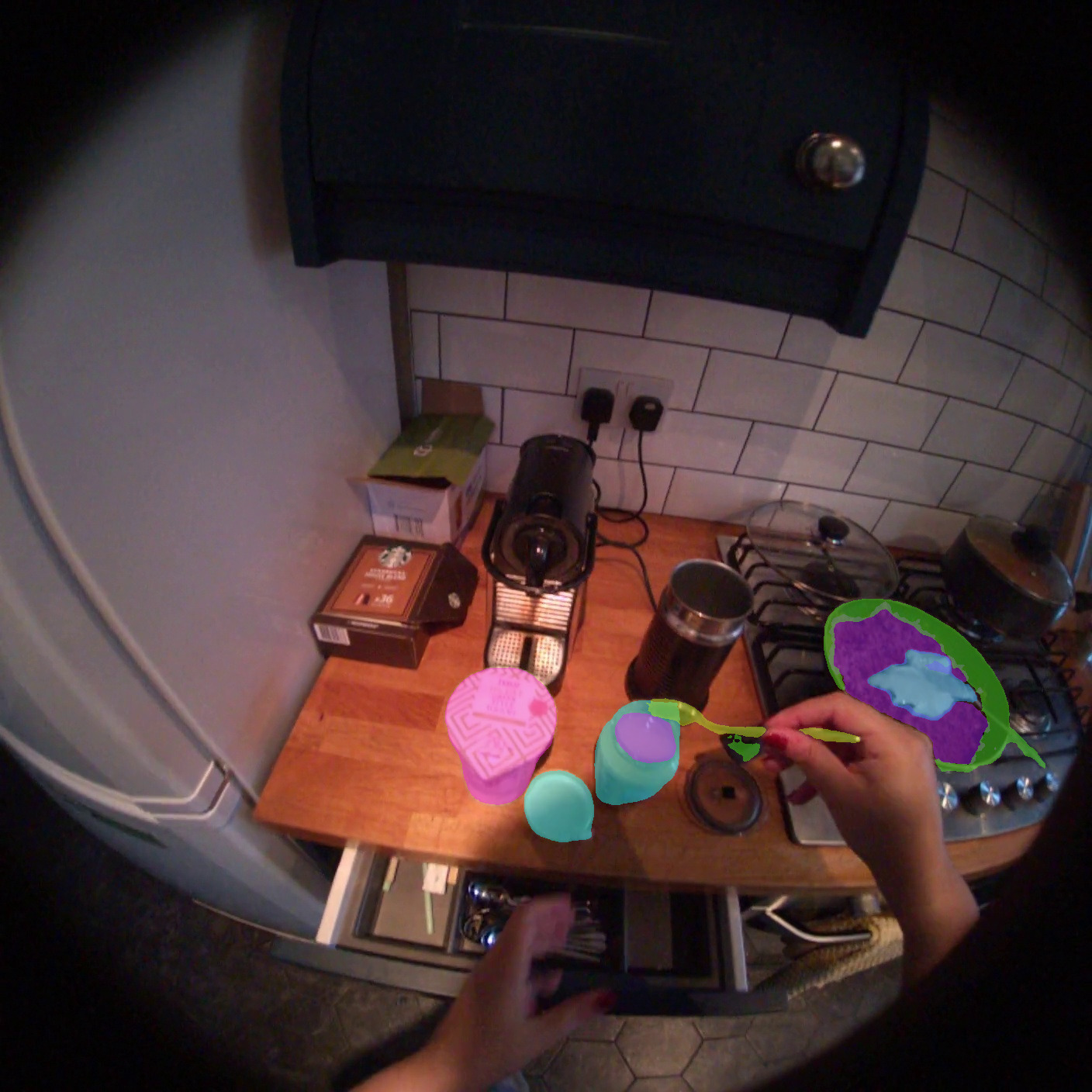}{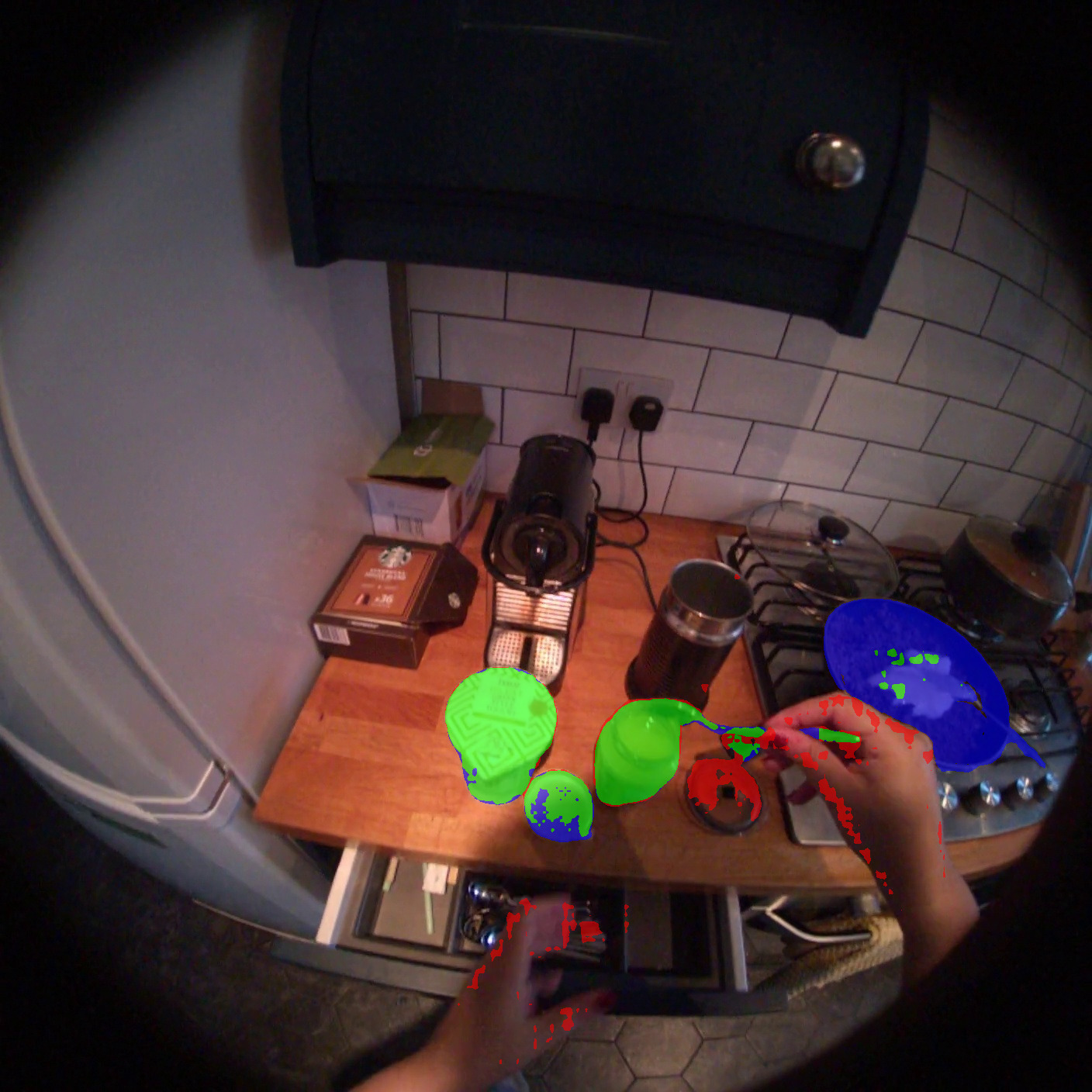}{Leave the stuffing to cool, then add a spoonful of yoghurt and another spoonful of tahini and a generous amount of sumac.}
  \rowtwo{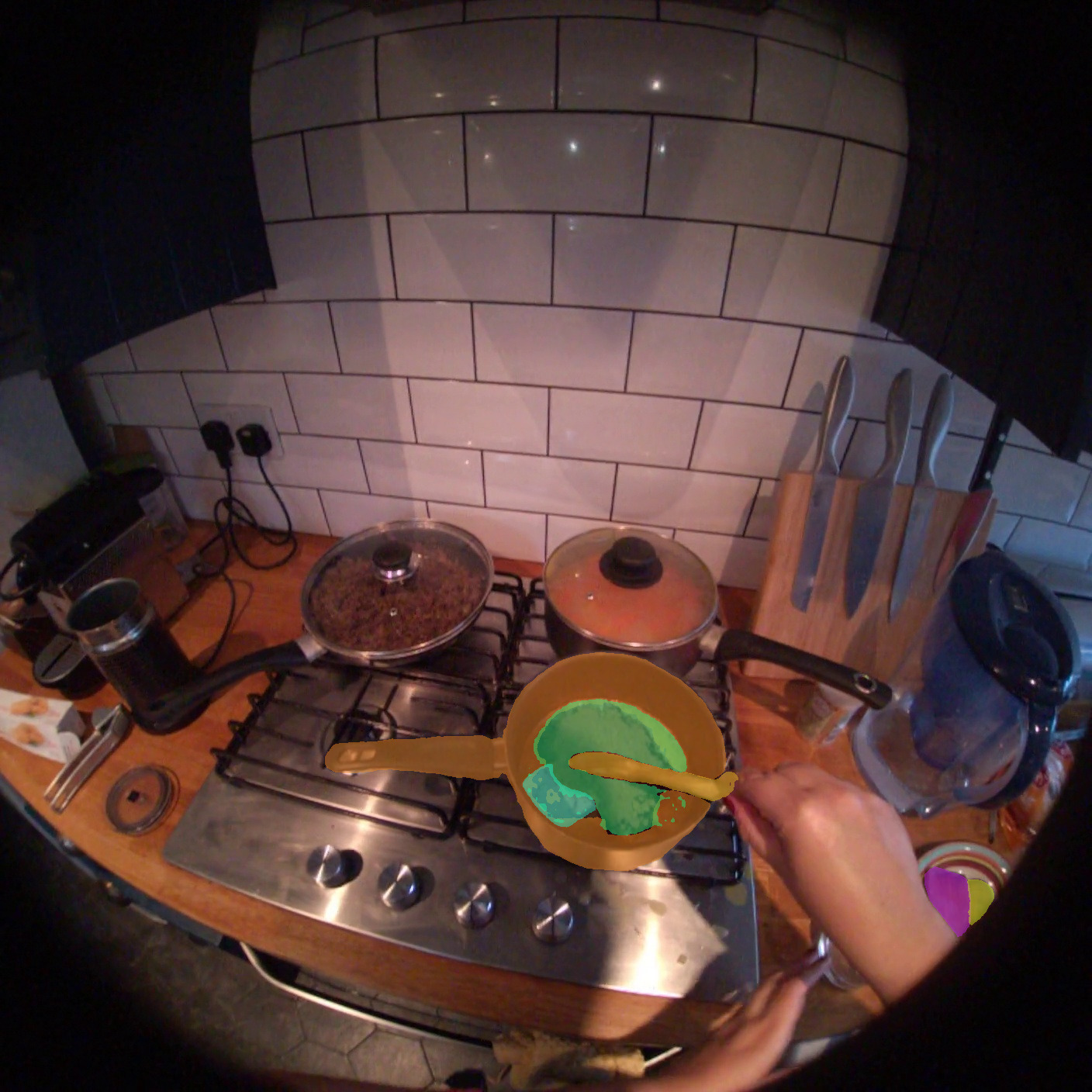}{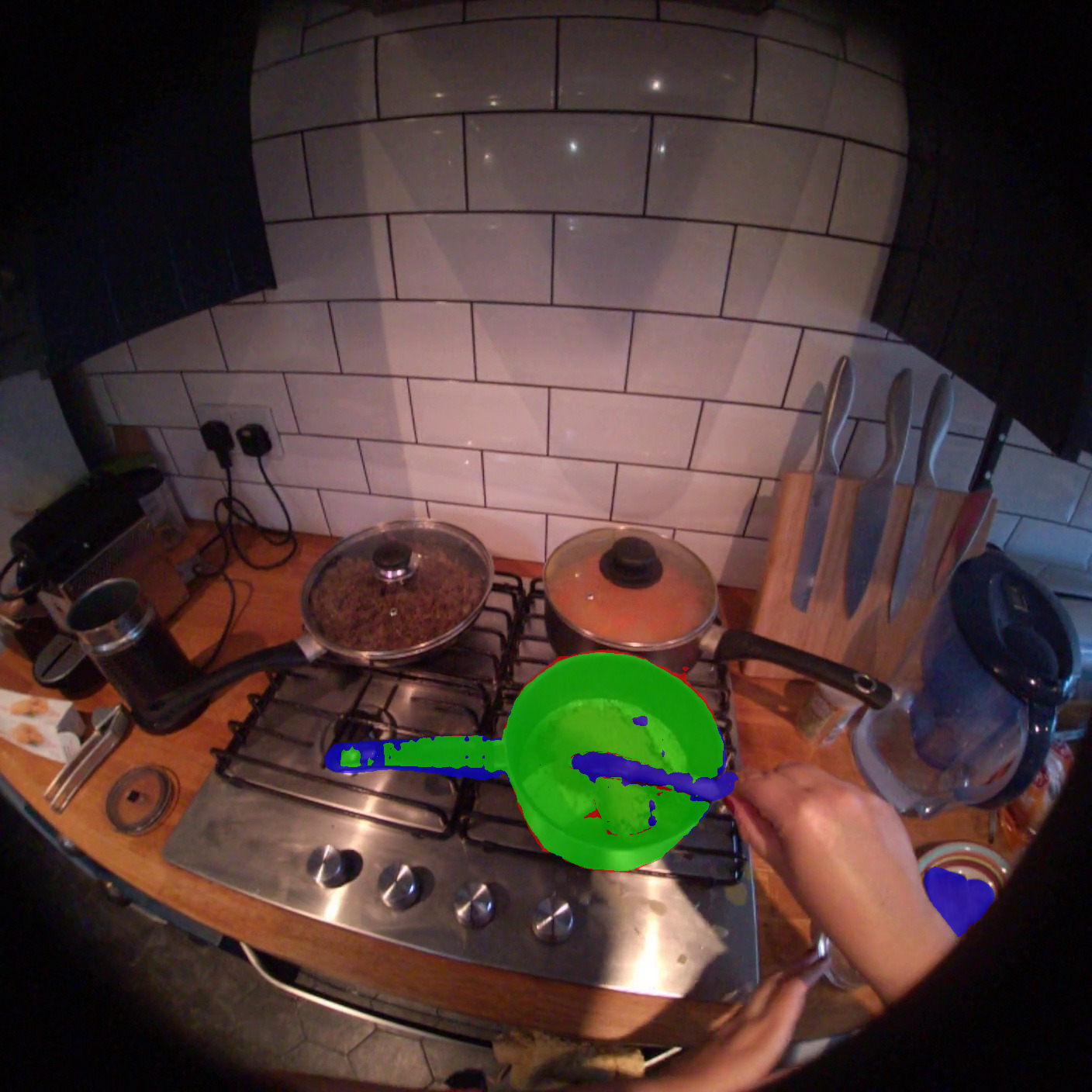}{Start by mixing the melted butter, sweetened condensed milk with the cocoa powder. Combine them really well together, but it's okay if there are a few small lumps.}
  \rowtwo{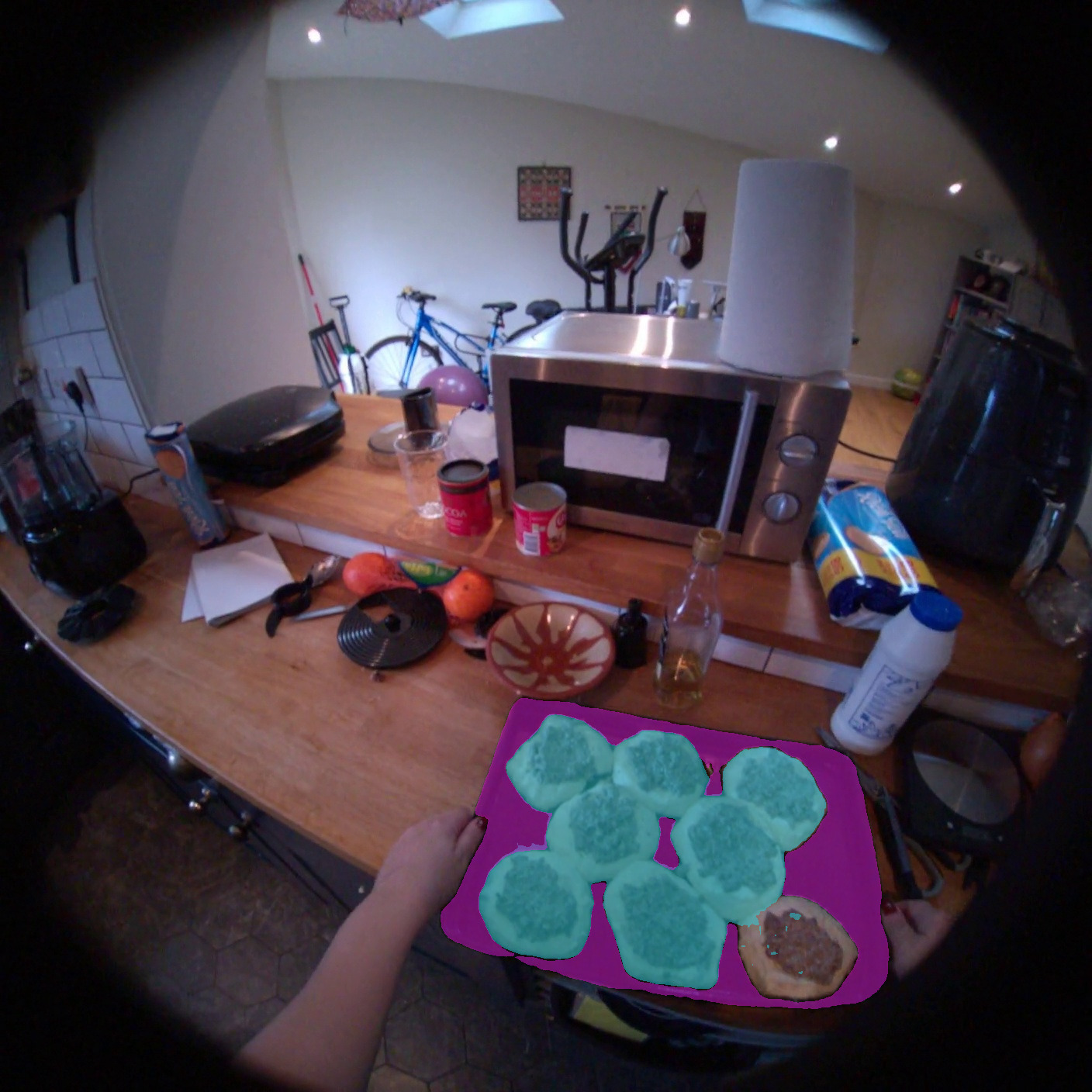}{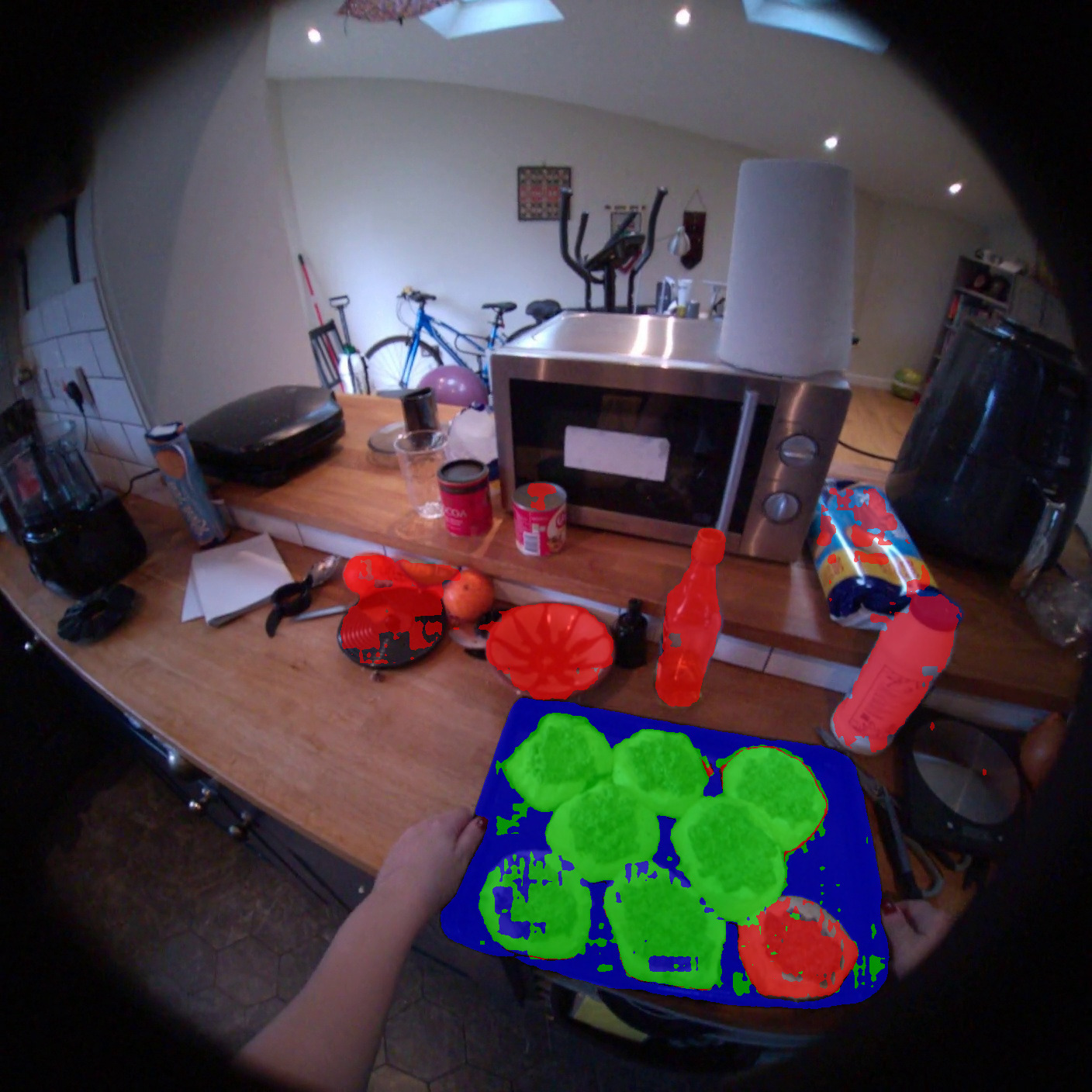}{Bake for about 8-10 minutes or until the bottom turns golden brown.}
  \rowtwo{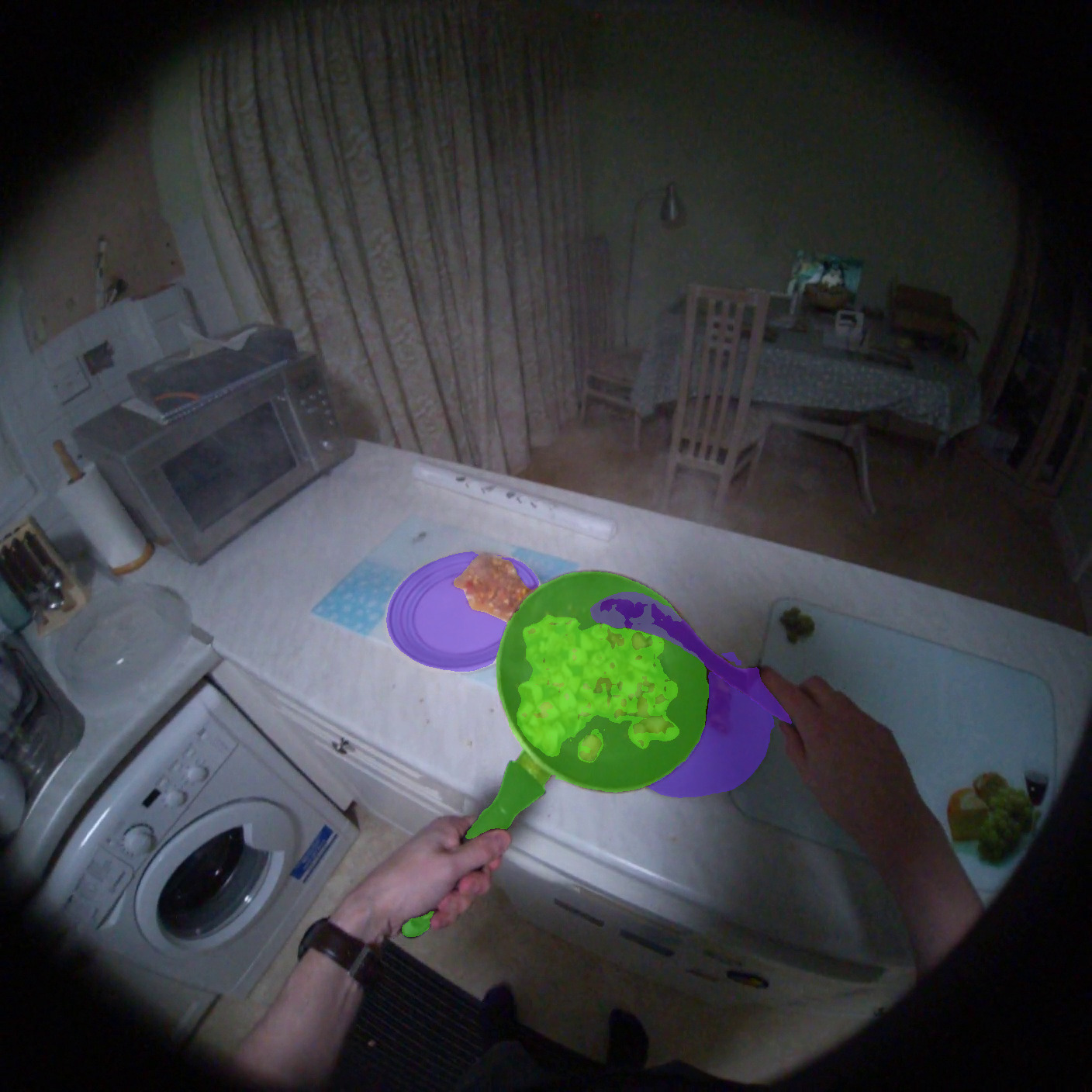}{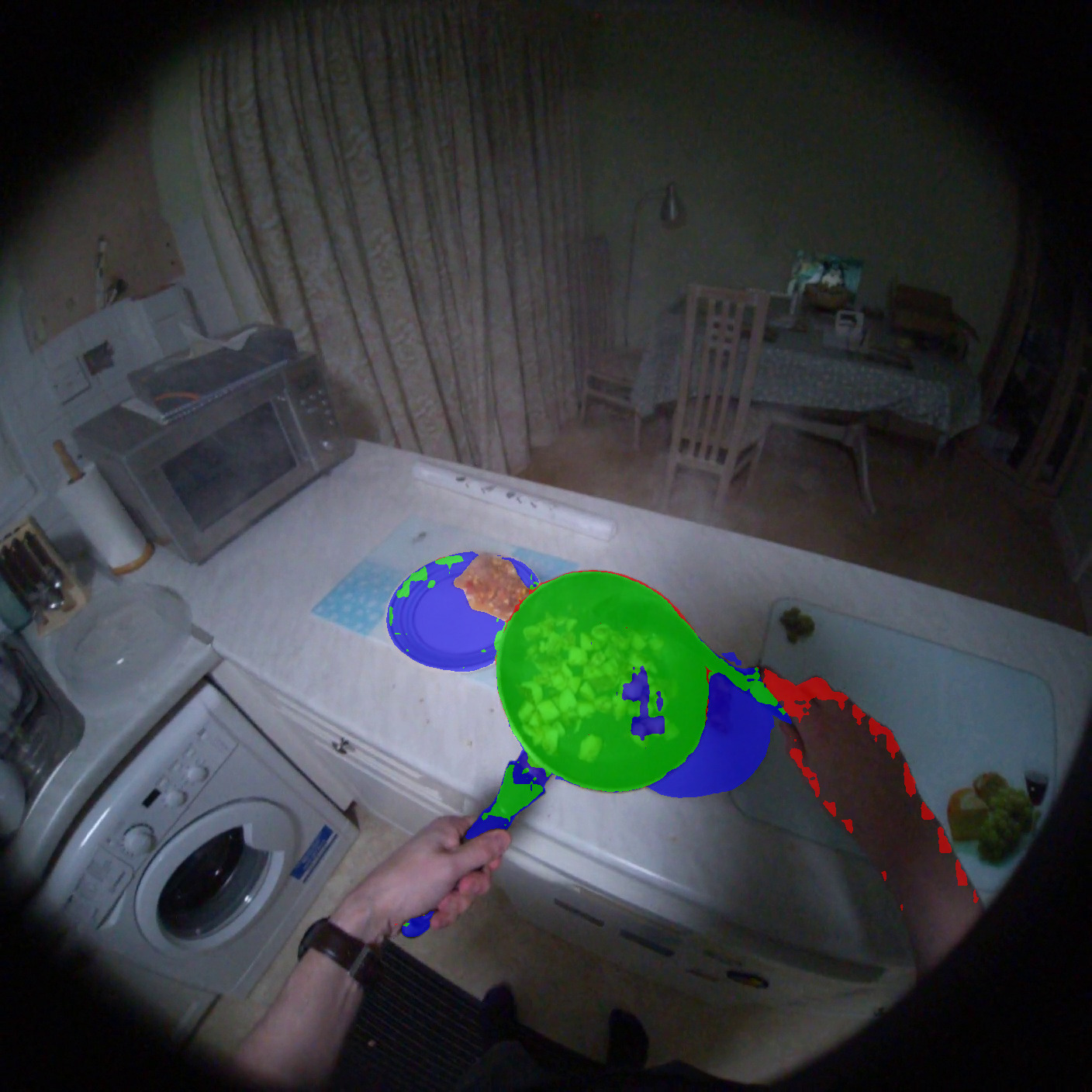}{Then lift out with a fish slice or large spoon. Sprinkle with sea salt.}
  \caption{\textbf{Qualitative results with VideoLISA.} Left: ground-truth masks, with each object shown in a different color. Right: predicted mask, where colors indicate pixel-level agreement with the ground truth: \textcolor{green!60!black}{green} = correct, \textcolor{red}{red} = false positive, \textcolor{blue}{blue} = missed.}
  \label{fig:qualitative_videolisa}
\end{figure}

\paragraph{VideoLISA \cite{videolisa} (\cref{fig:qualitative_videolisa}):} VideoLISA produces a single, unified mask for all predicted objects. While its predictions can cover multiple objects (e.g., Row 1) they tend to focus on the most prominent task-related regions. This can also lead to the inclusion of regions that are not directly relevant to the task, such as the containers segmented in Row 3.

\begin{figure}[t]
  \rowtwo{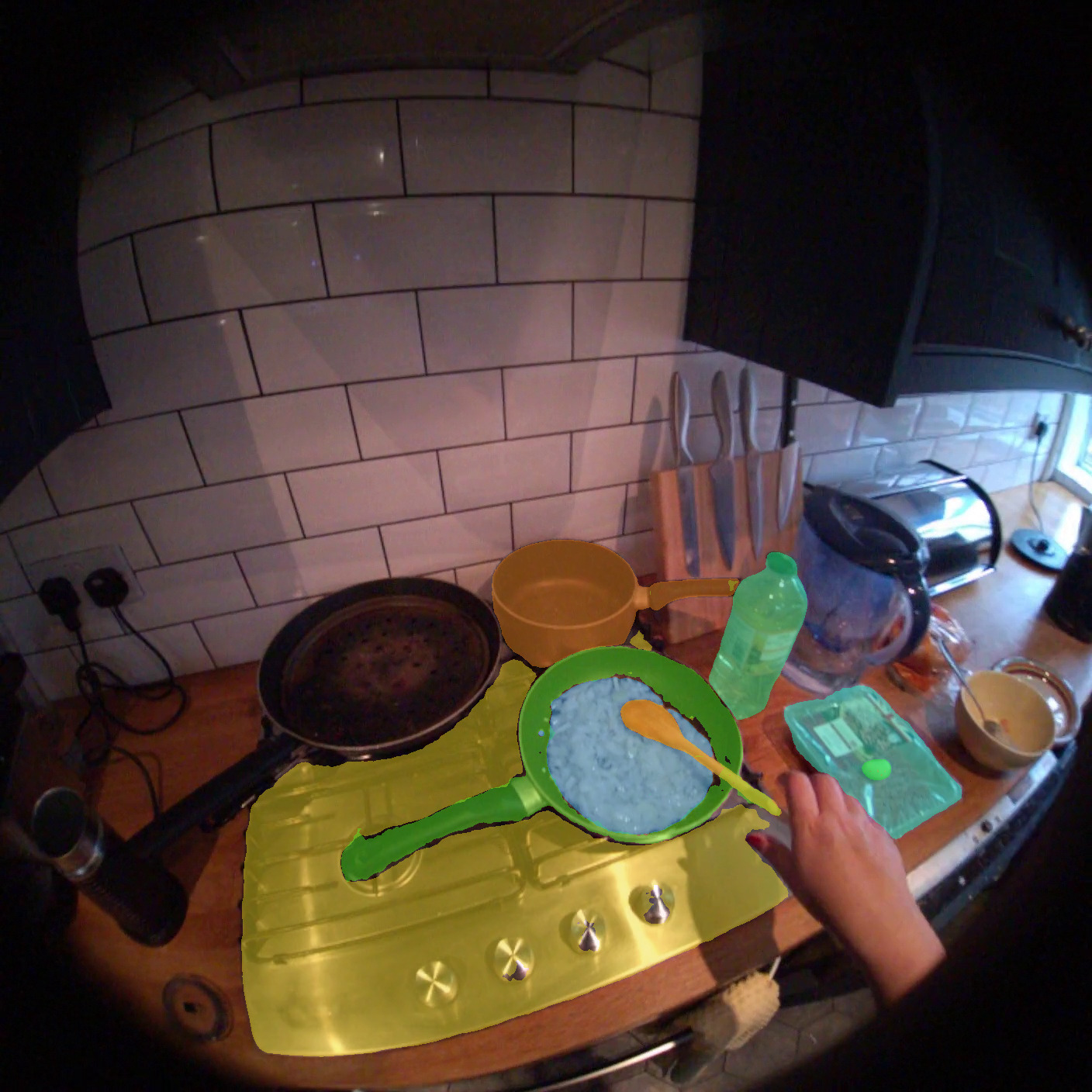}{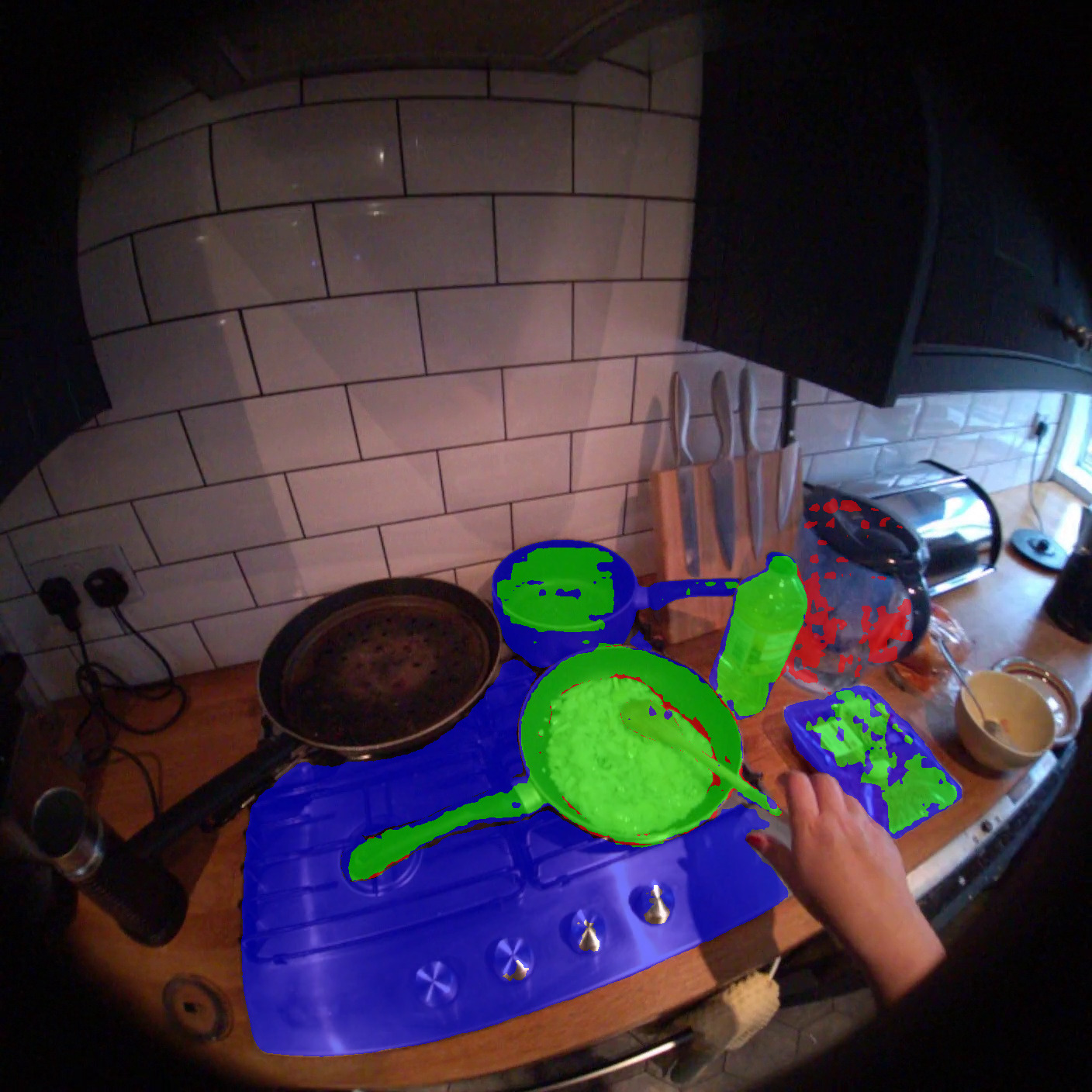}{STUFFING. Start preparing the meat stuffing. Sweat one chopped onion in a pot, for a few minutes and then add minced garlic, then place the meat in the pot and on high heat while continuing stirring let the meat cook until the red color turns into more brownish, the idea here is not to fully cook the meat, but perhaps to get all the water out, this will help to get rid of all the water residue that comes out of the meat so it can help the meat stick to the dough while baking.}
  \rowtwo{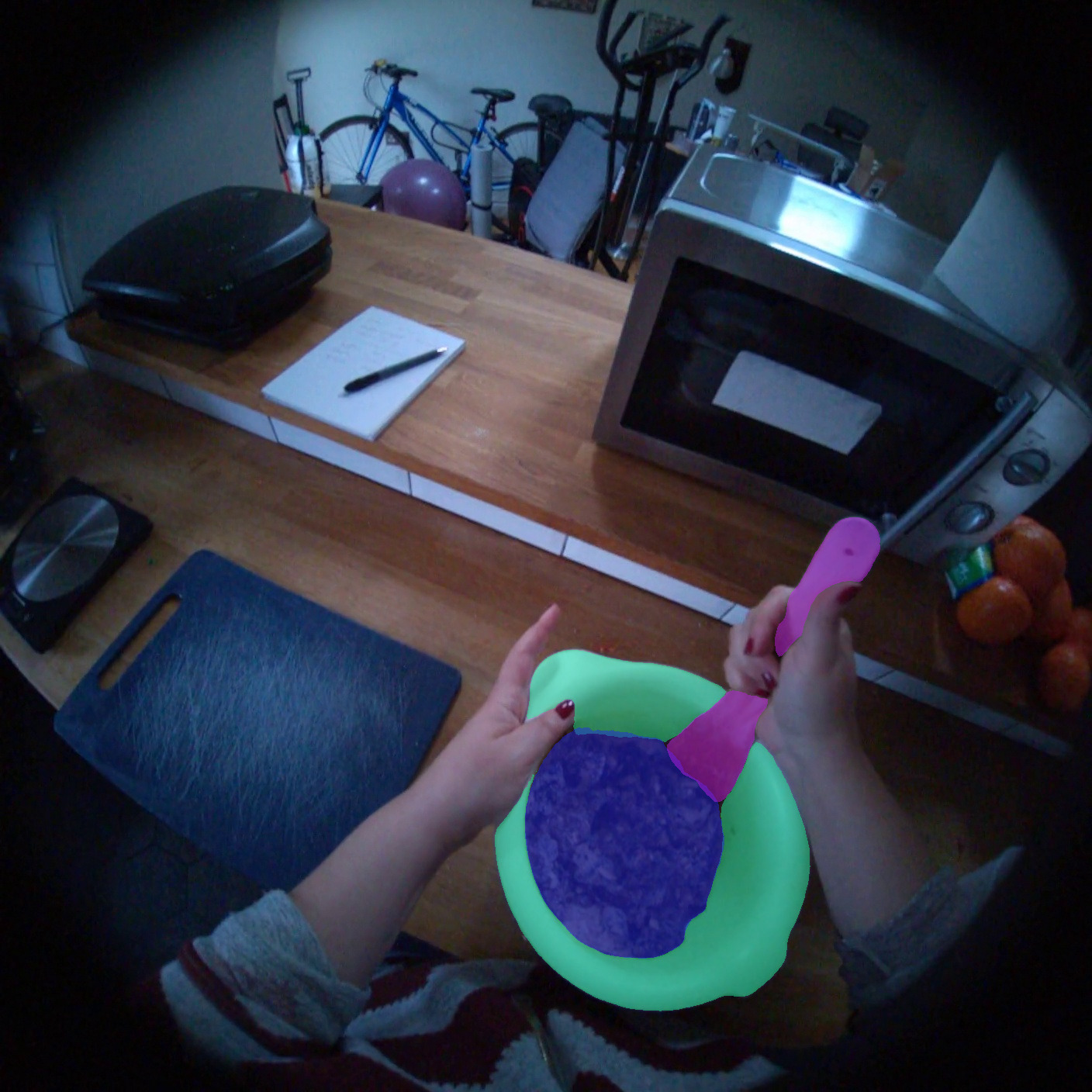}{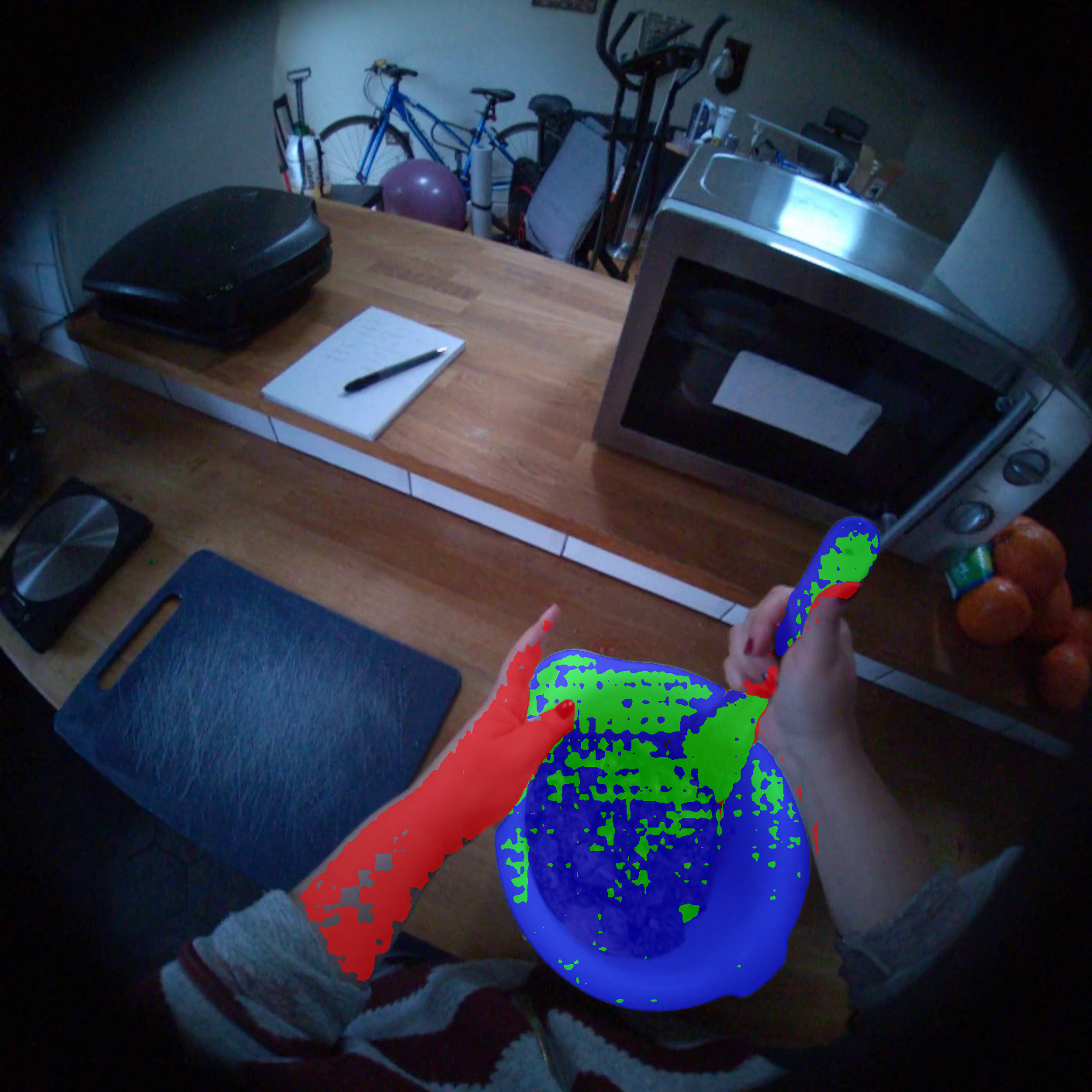}{Wait for the mixture to cool on touch then and mix.}
  \rowtwo{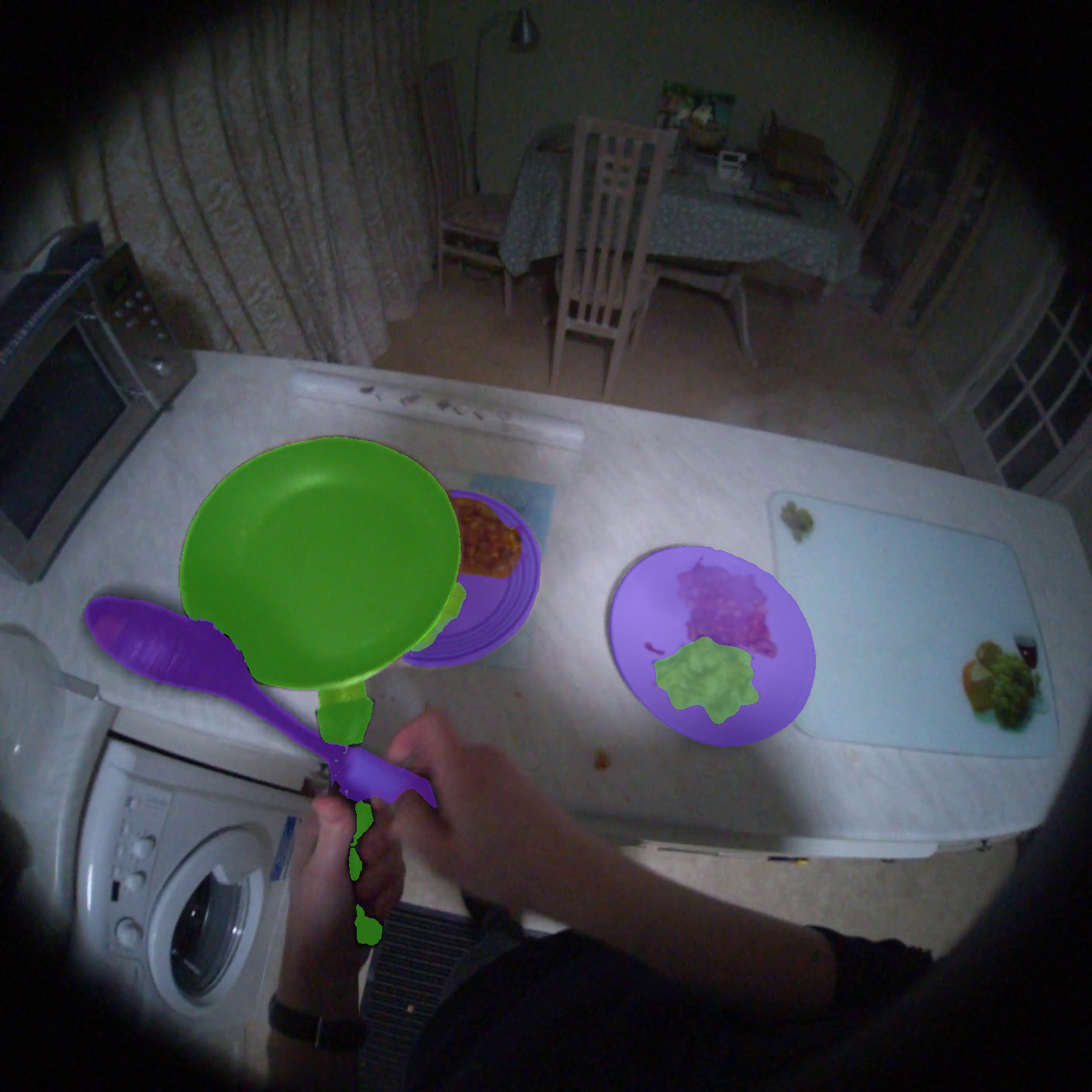}{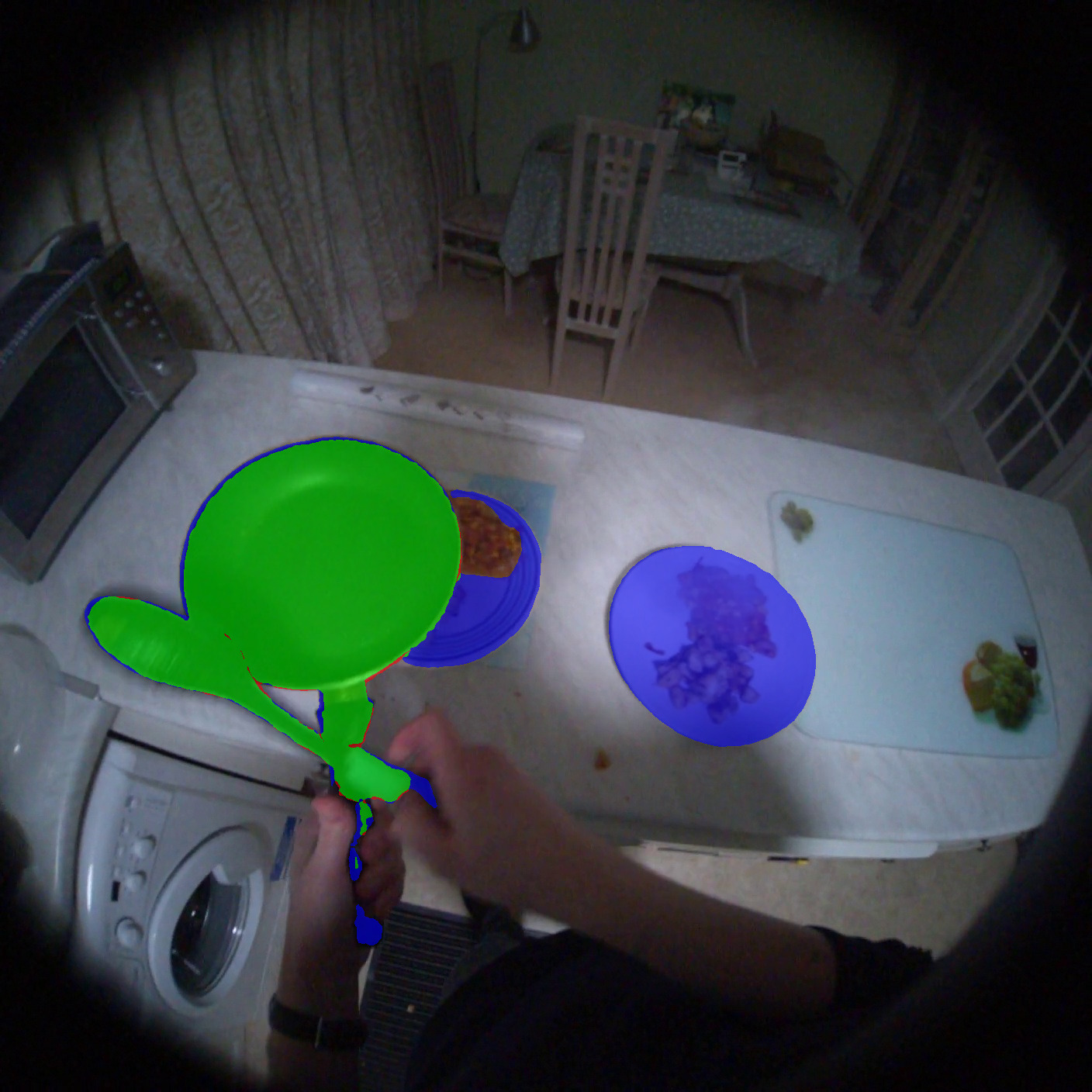}{Then lift out with a fish slice or large spoon. Sprinkle with sea salt.}
  \rowtwo{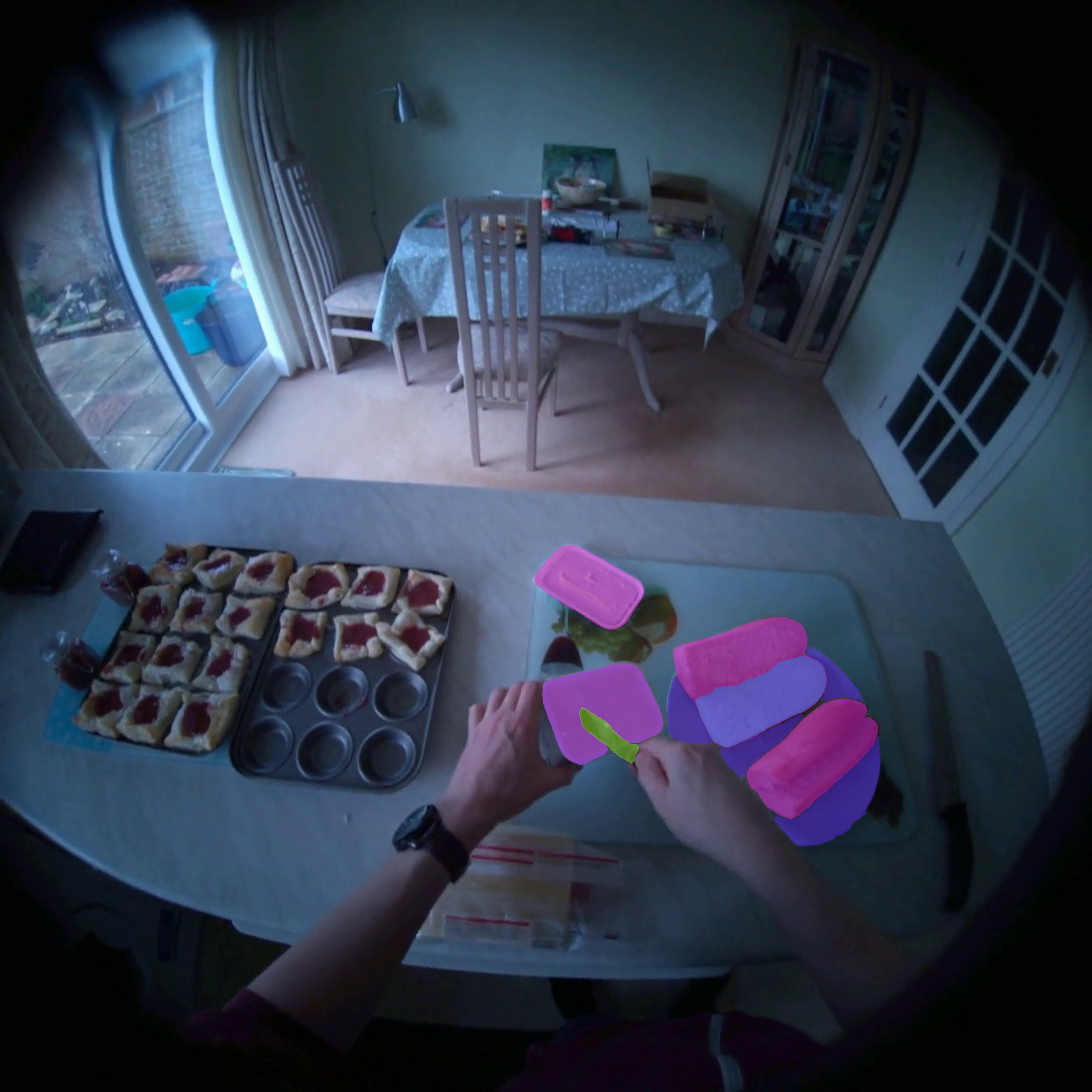}{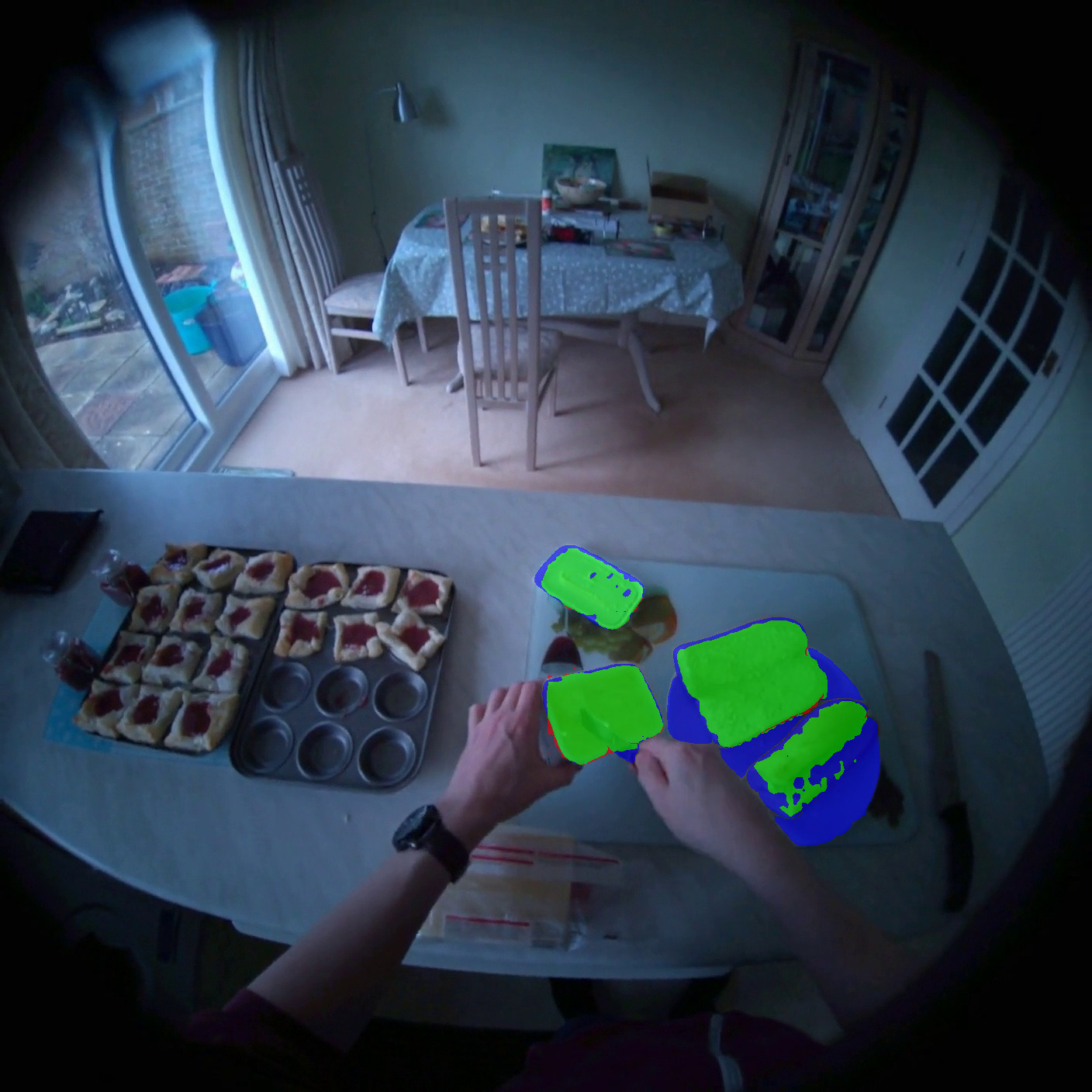}{Liberally butter one side of each slice of bread.}
  \caption{\textbf{Qualitative results with Sa2VA.} Left: ground-truth masks, with each object shown in a different color. Right: predicted mask, where colors indicate pixel-level agreement with the ground truth: \textcolor{green!60!black}{green} = correct, \textcolor{red}{red} = false positive, \textcolor{blue}{blue} = missed.}
  \label{fig:qualitative_sa2va}
\end{figure}

\paragraph{Sa2VA \cite{sa2va} (\cref{fig:qualitative_sa2va}):} Sa2VA also follows a single-mask formulation. Its predictions generally capture regions closely associated with the ongoing task, as seen in Row 3, and can occasionally encompass multiple objects (Row 1). However, the predicted masks often extend beyond irrelevant regions, such as the hands in Row 2. More broadly,  the lack of instance-level separation makes it difficult to disambiguate which specific task-relevant entities have been correctly identified.

\begin{figure*}[t]
  \rowthree{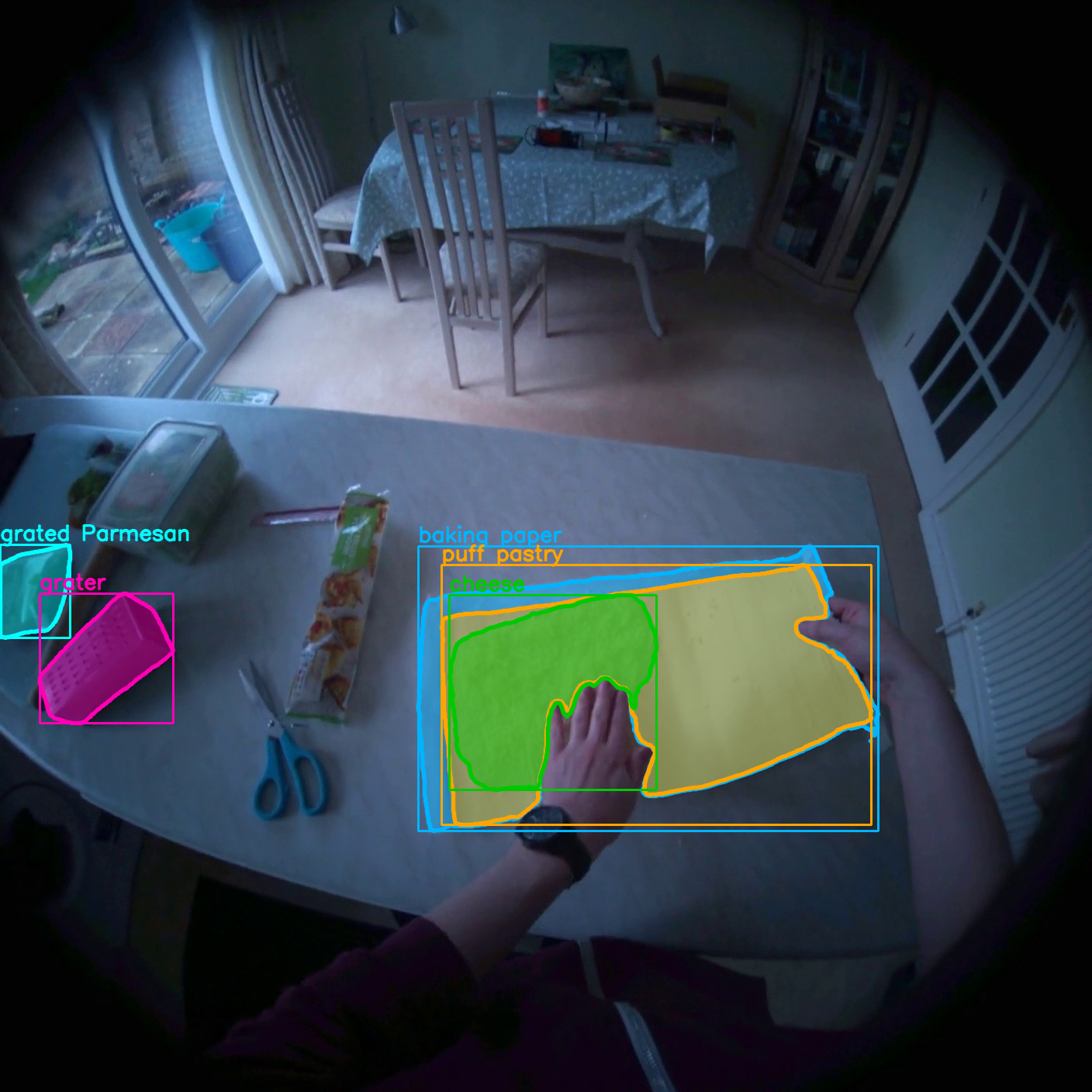}{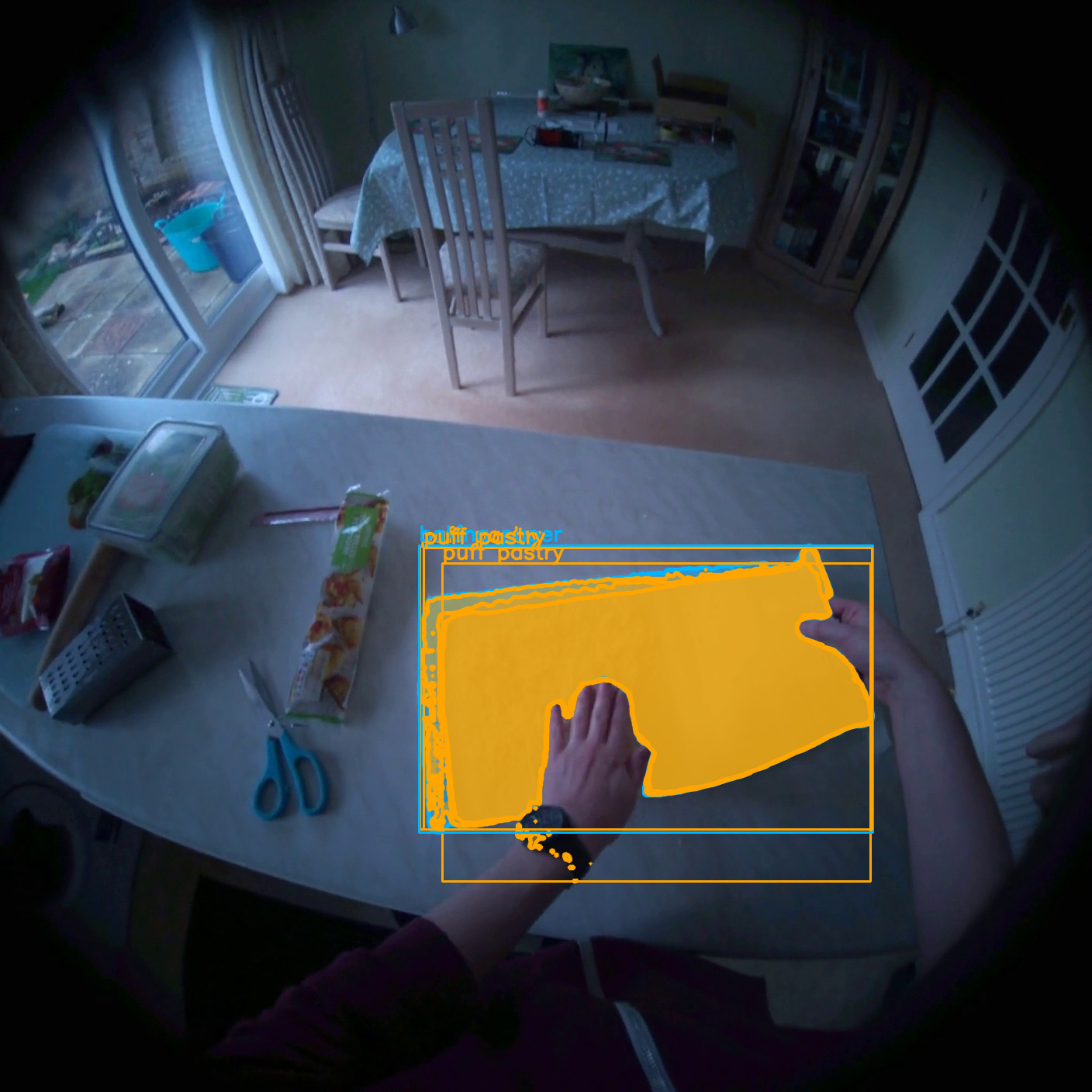}{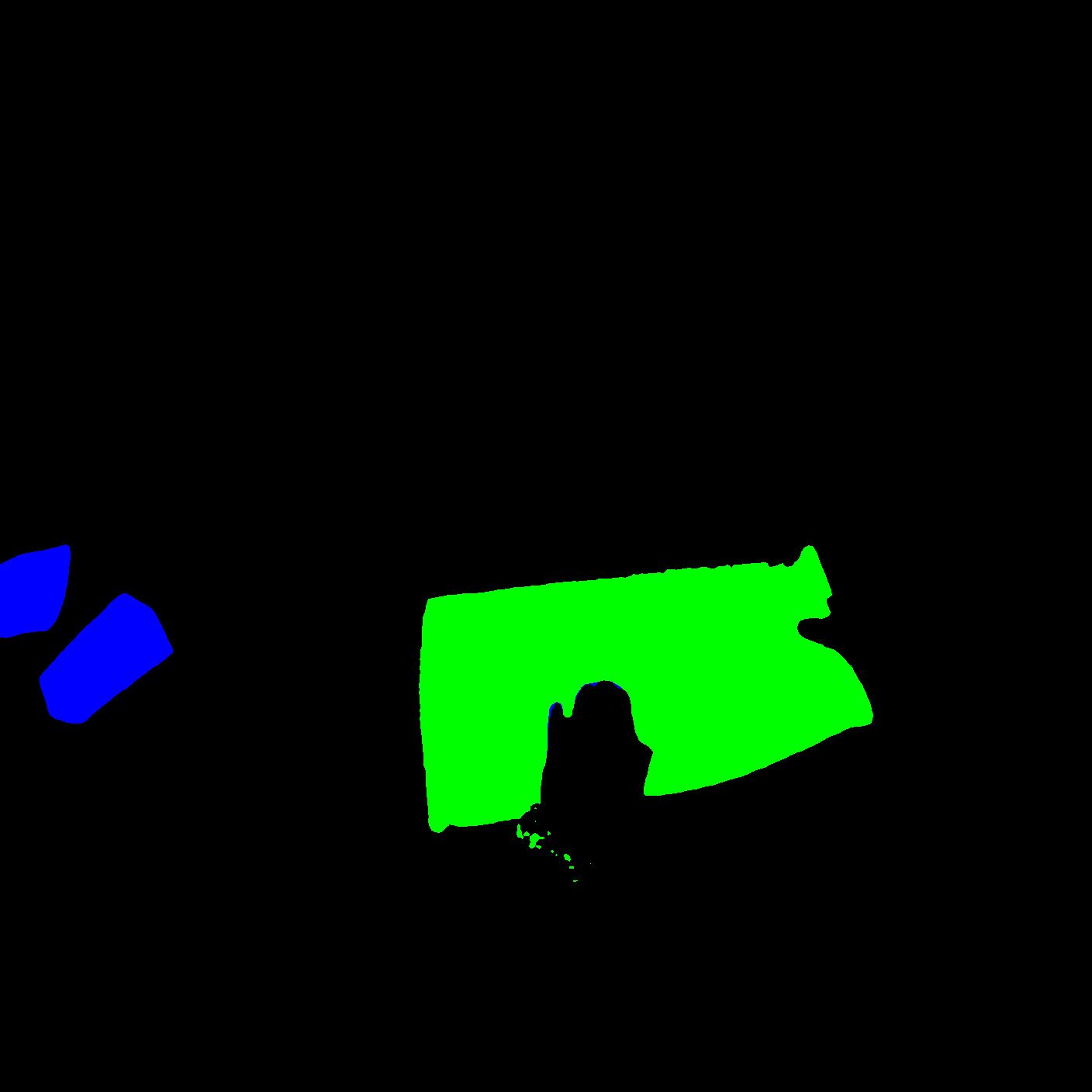}{Unroll a puff pastry, scatter over a couple of handfuls of grated Parmesan and then grate over the cheddar cheese, then fold in half.}
  \rowthree{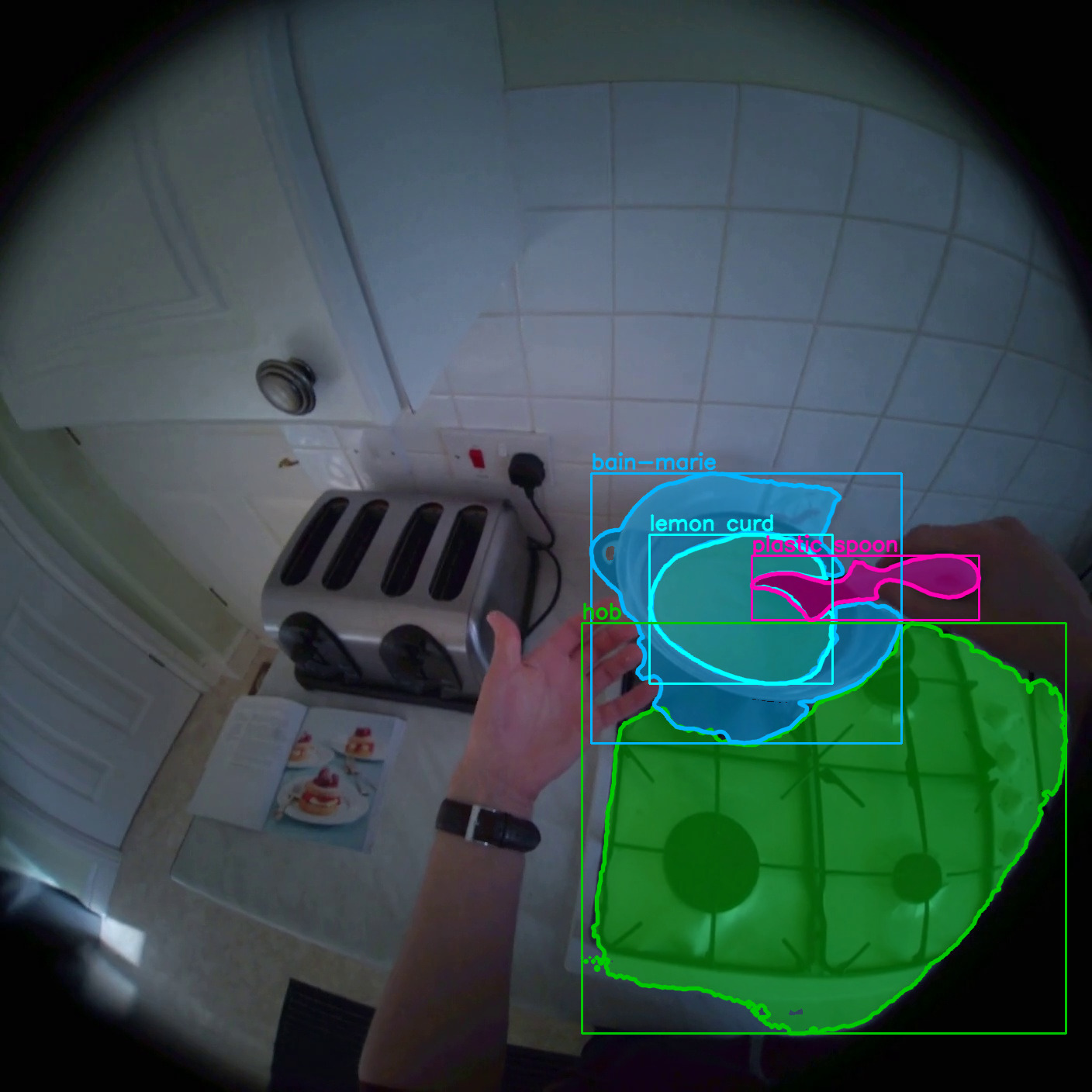}{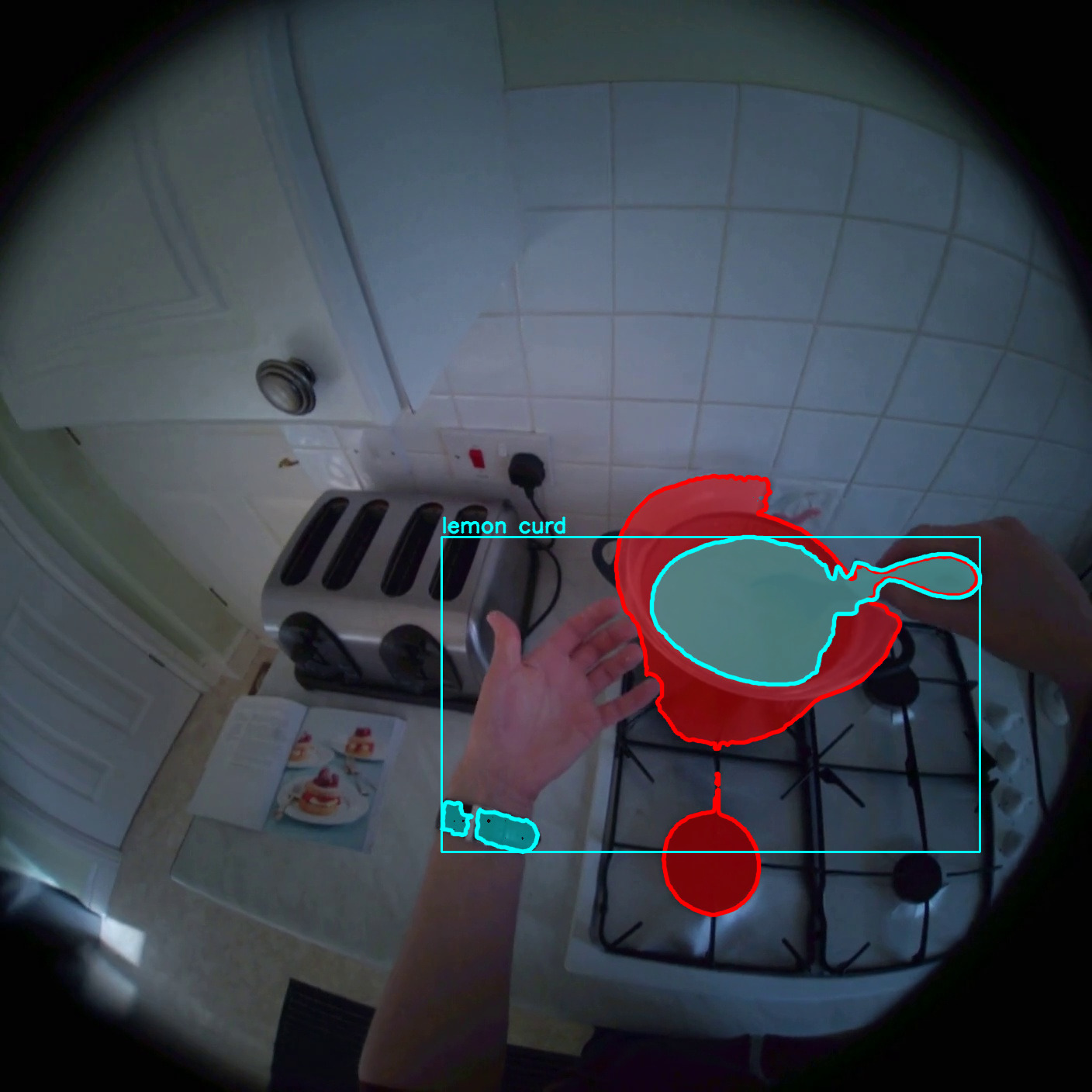}{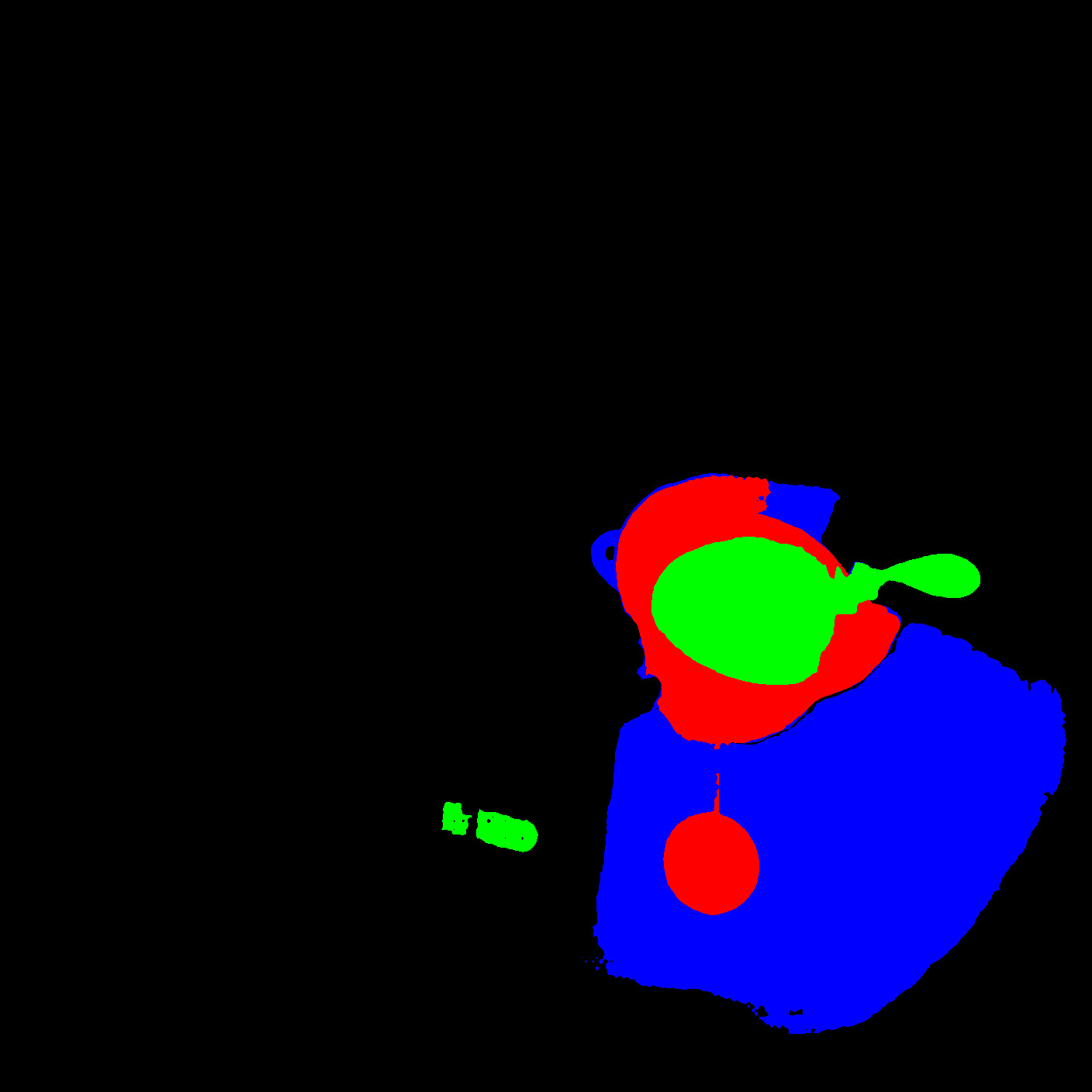}{Prepare the Lemon Curd. Heat a bainmarie on medium-low heat. Add butter and wait for it to melt. Then add lemon juice, zest, raspberry juice, sugar, and eggs and whisk together until sugar melts into the mix and stir continuously. The lemon curd should begin to thicken and small bubbles will begin to form on the surface, about 40 minutes. Remove from heat once the lemon curd is thick enough for the whisk to leave marks on the surface.}
  \rowthree{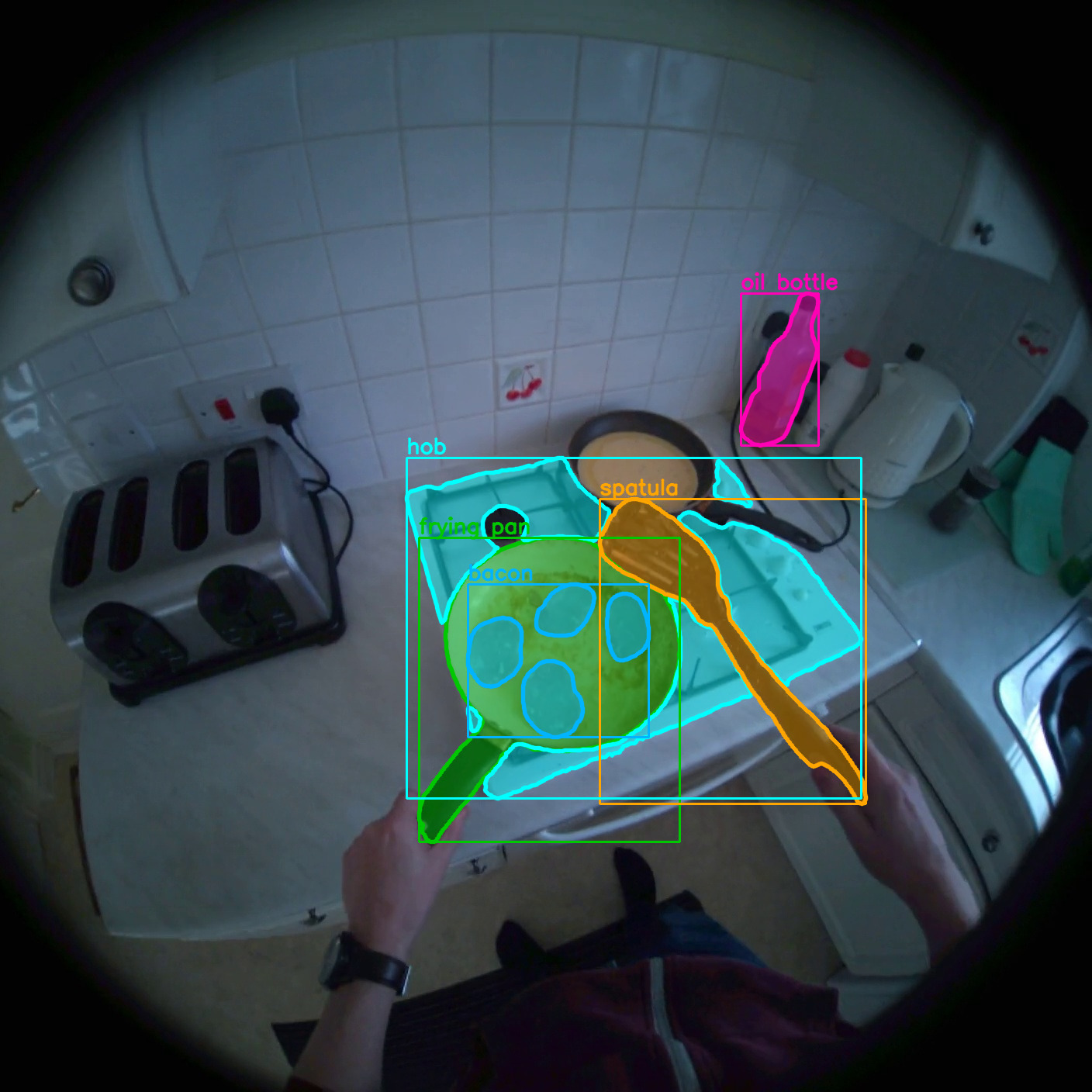}{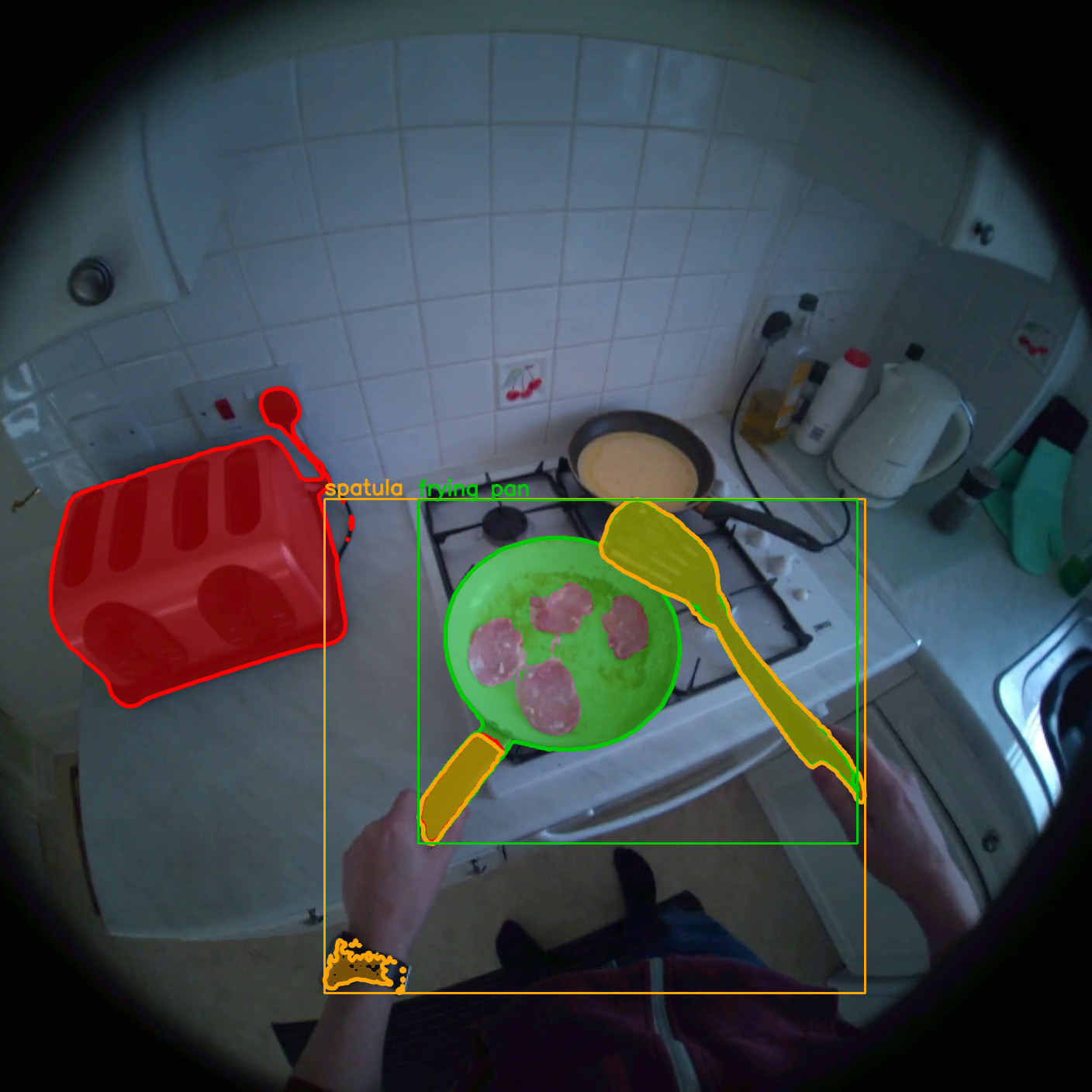}{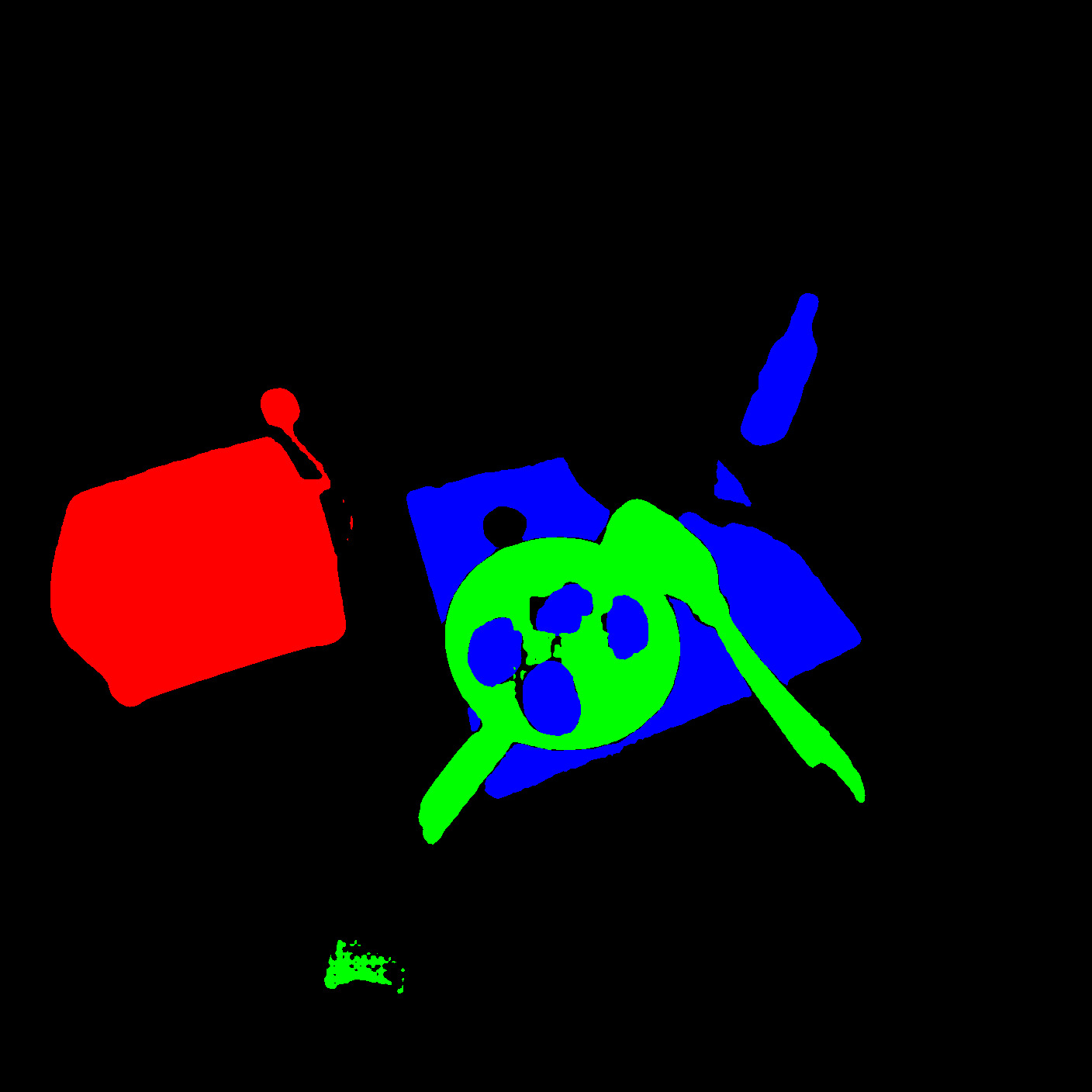}{Heat half the oil in a large frying pan, add bacon and cook, turning occasionally, until browned and cooked to your liking (3-4 minutes for semi-crisp).}
  \rowthree{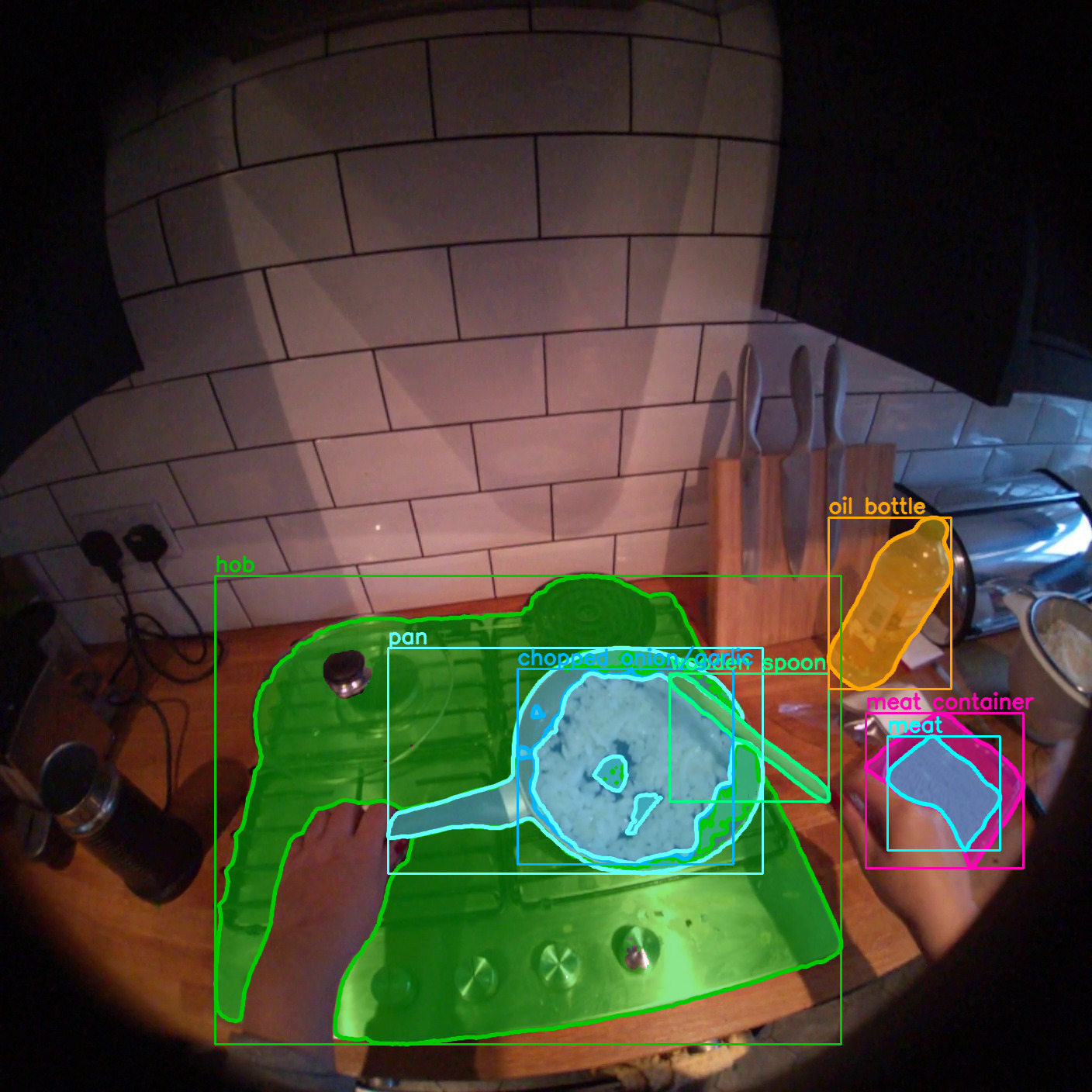}{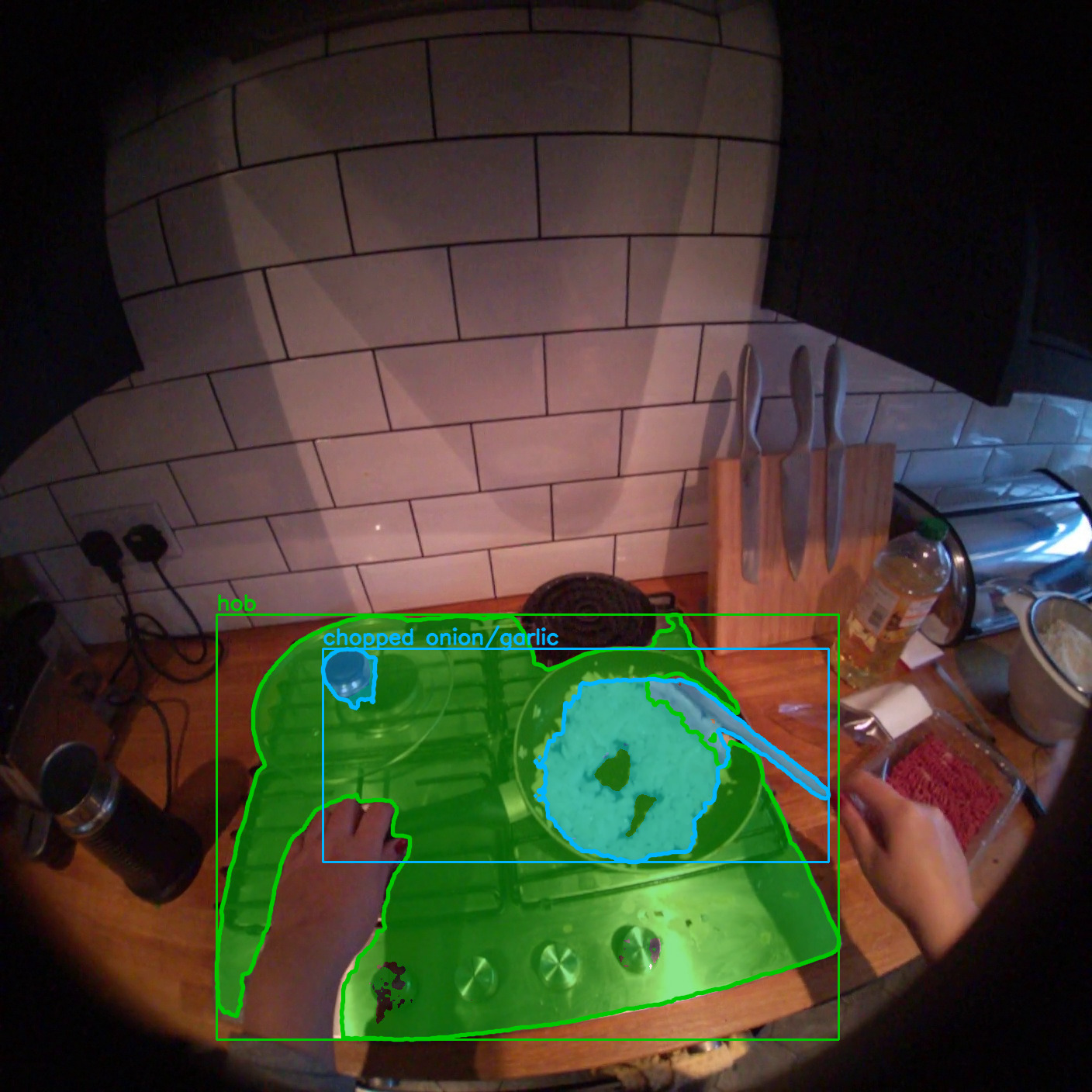}{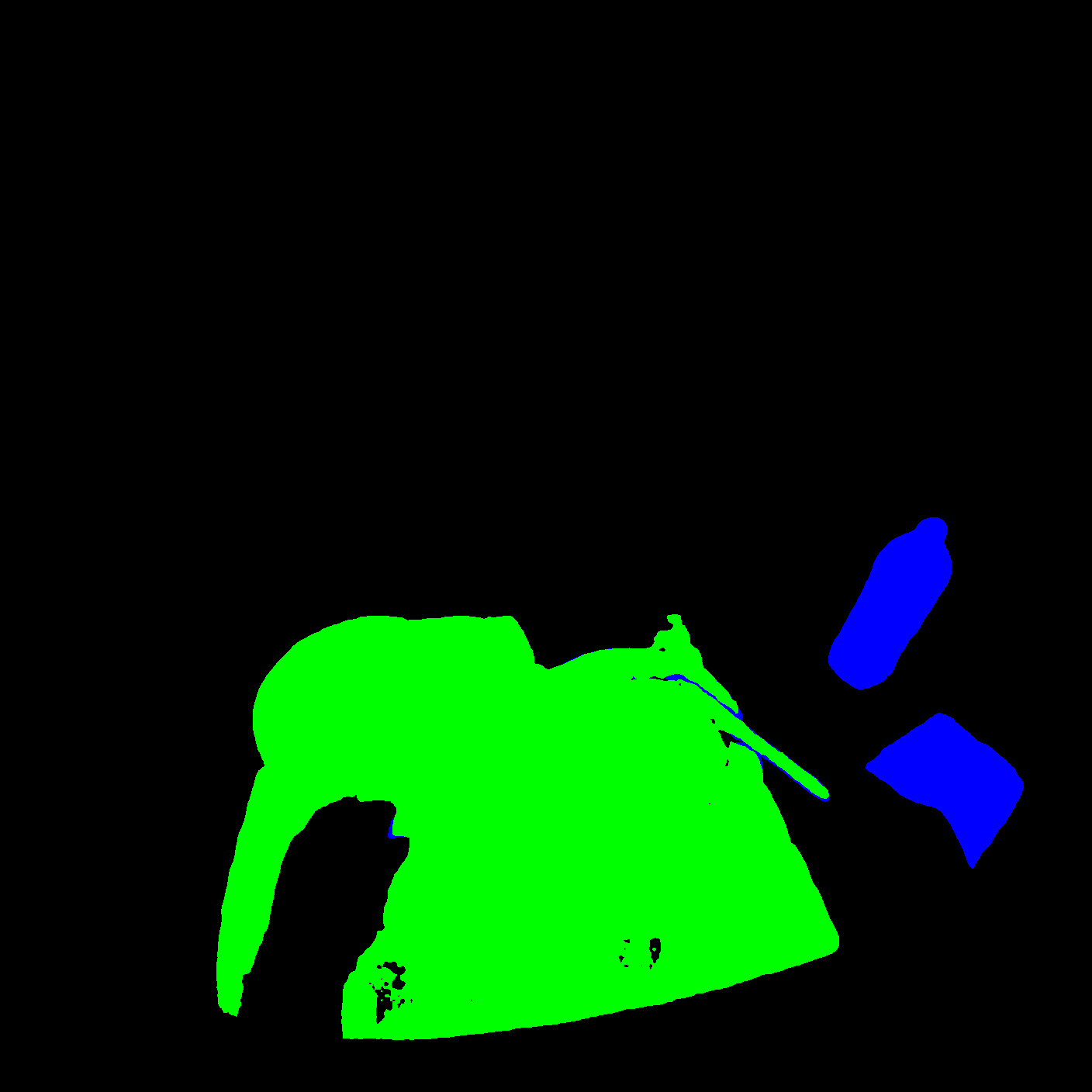}{The meat: Sweat one chopped onion in a pot, for a few minutes and then add minced garlic, then place the meat in the pot and on high heat while continuing stirring let the meat cook until the red color turns into more brownish, the idea here is not to fully cook the meat, but perhaps to get all the water out, this will help to get rid of all the water residue that comes out of the meat.}
  \caption{{\textbf{Qualitative results with VideoGLaMM.} Left: ground-truth masks. Center: predicted masks, with matched predictions shown in the same colors as their corresponding ground-truth masks and unmatched predictions shown in red. Right: matching results: \textcolor{green!60!black}{green} = True Positives, \textcolor{red}{red} = False Positives, \textcolor{blue}{blue} = False Negatives.}}
  \label{fig:qualitative_vg}
\end{figure*}

\paragraph{VideoGLaMM \cite{videoglamm} (\cref{fig:qualitative_vg}):} VideoGLaMM identifies and segments multiple task-related entities, recovering a reasonable subset of the expected objects across several scenes. Nevertheless, its predictions remain incomplete, missing key objects in all examples, while introducing false positives in Row 3. These results highlight the difficulty of consistently recovering the full set of objects required by a task.

\begin{figure*}[t]
  \rowthree{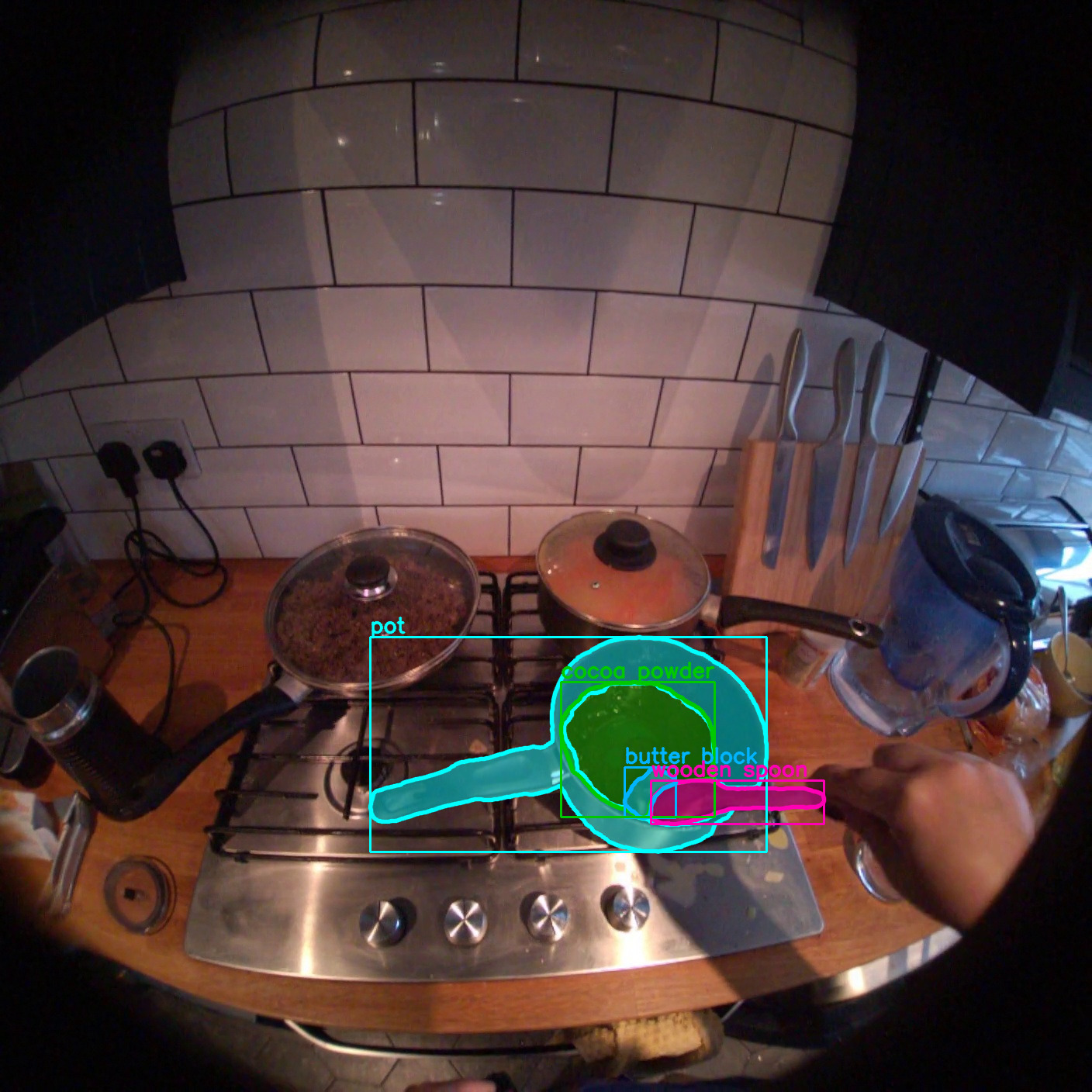}{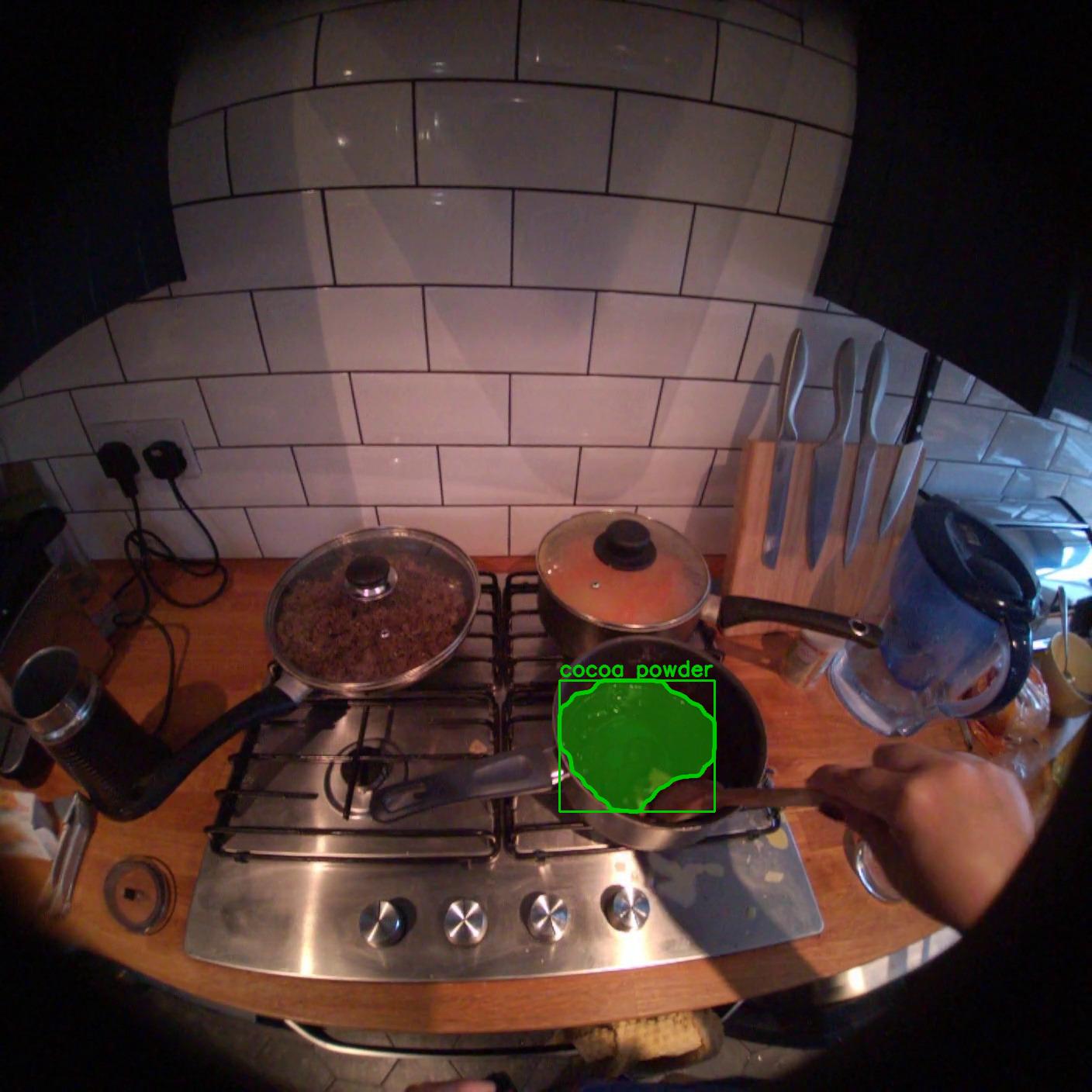}{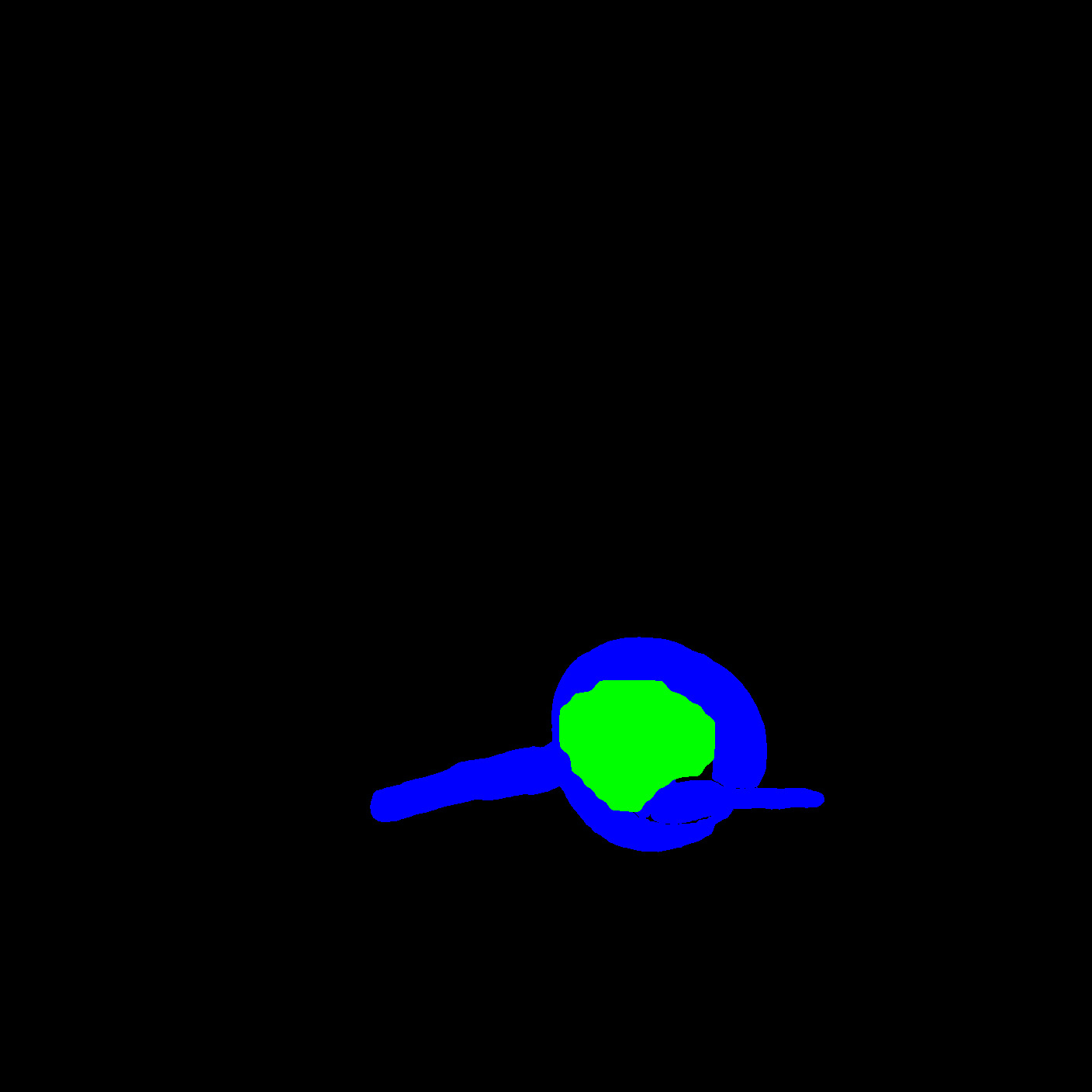}{Start by mixing the melted butter, sweetened condensed milk with the cocoa powder. Combine them really well together, but it's okay if there are a few small lumps.}
  \rowthree{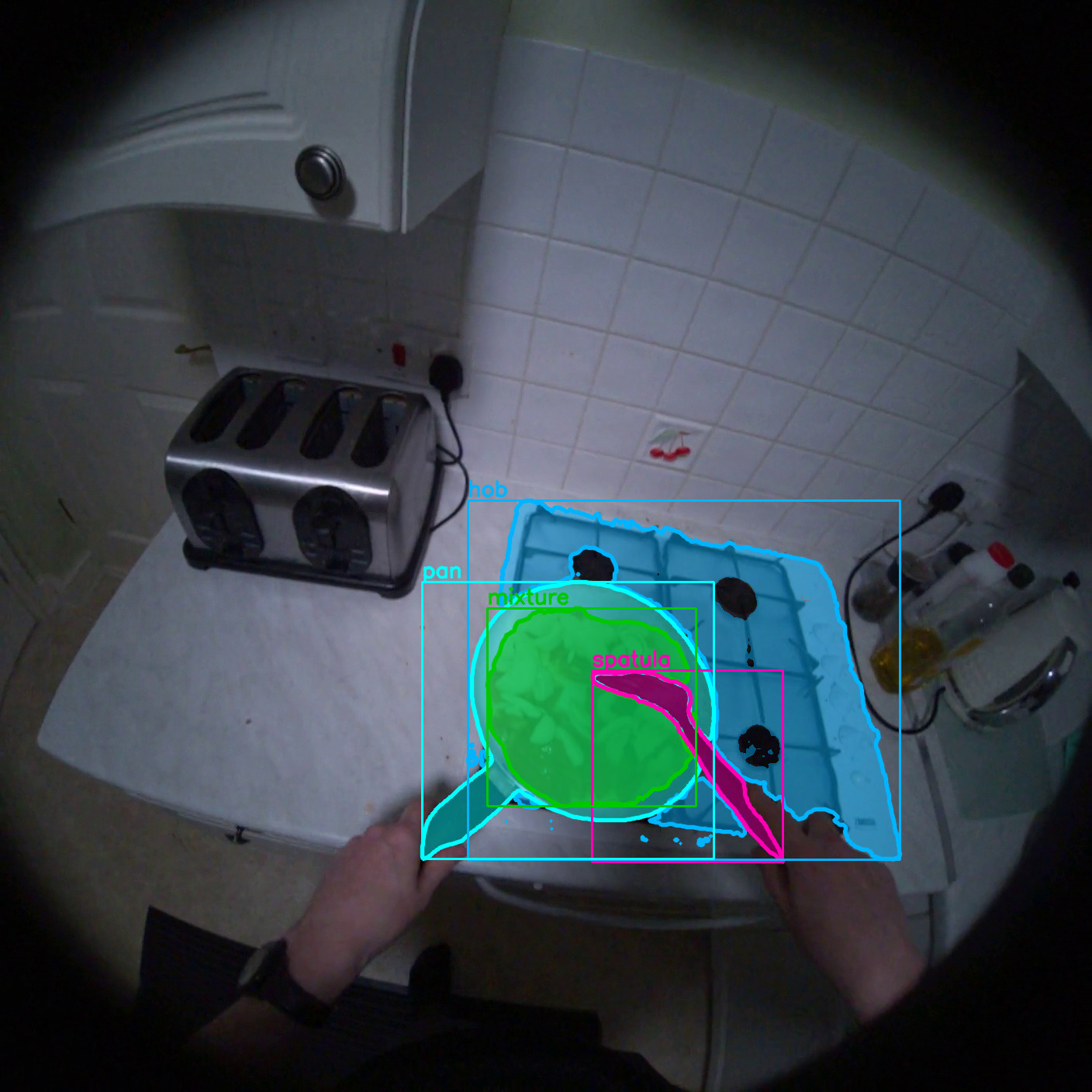}{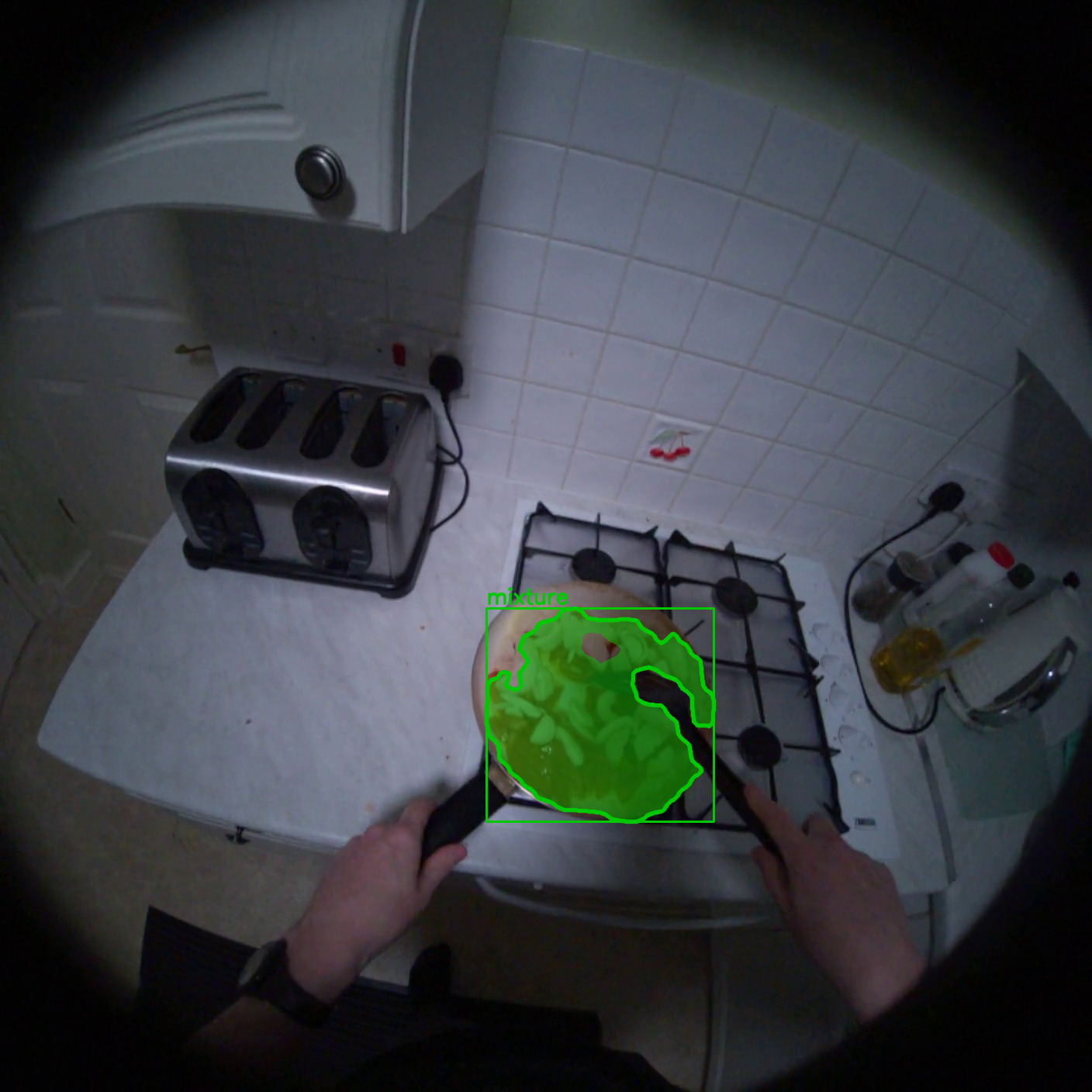}{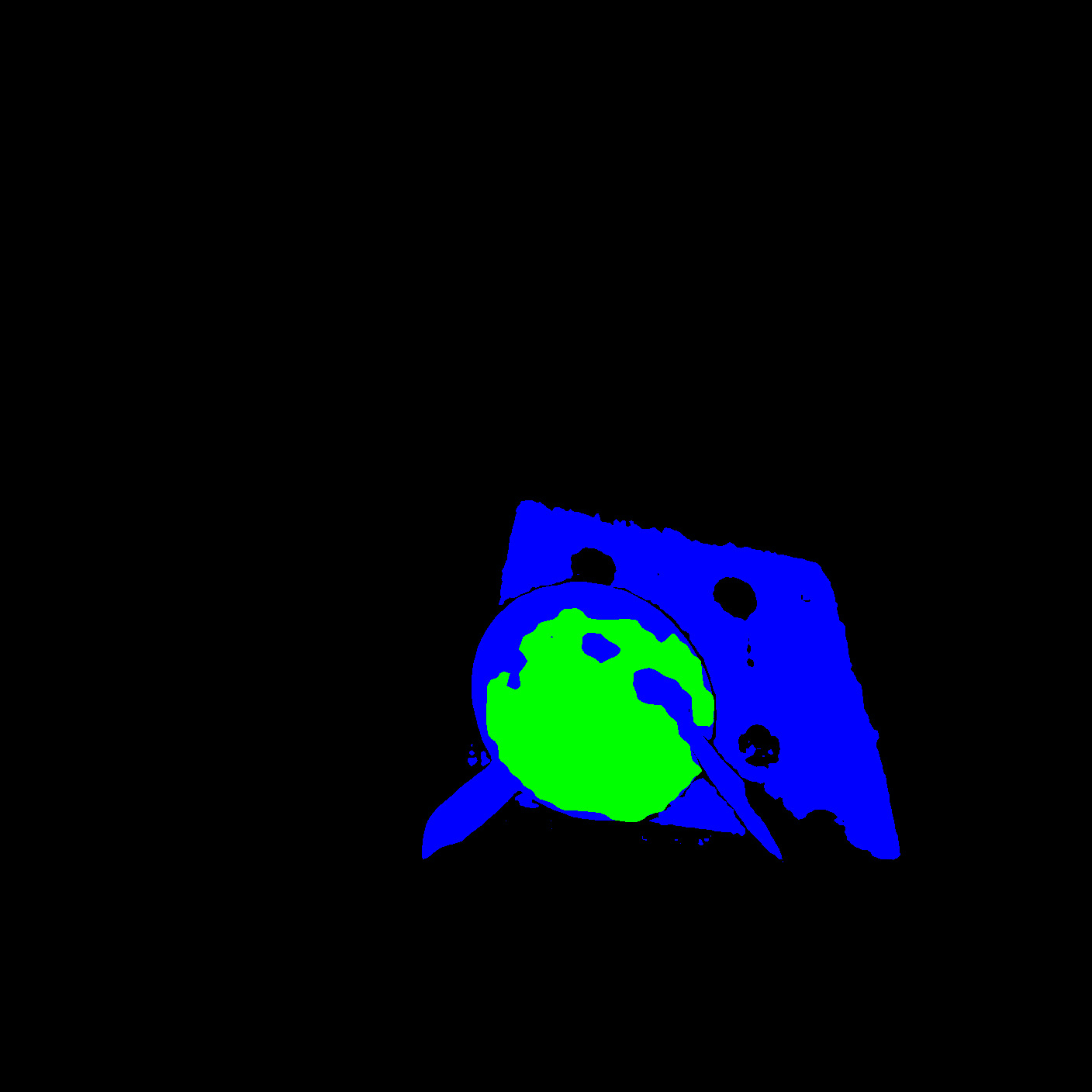}{Add the onions and choped garlic and brown slowly until tender and golden, about 5 minutes.}
  \rowthree{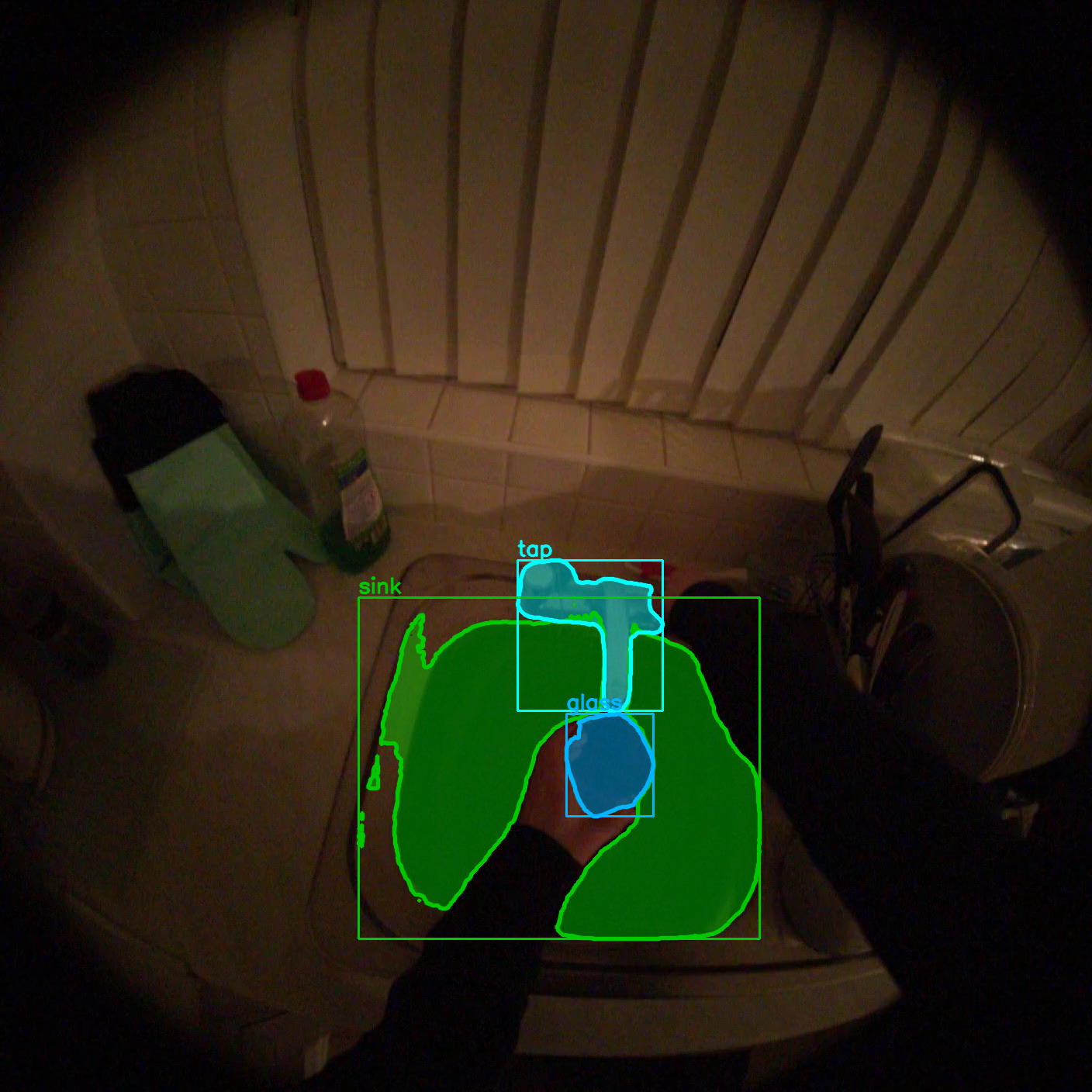}{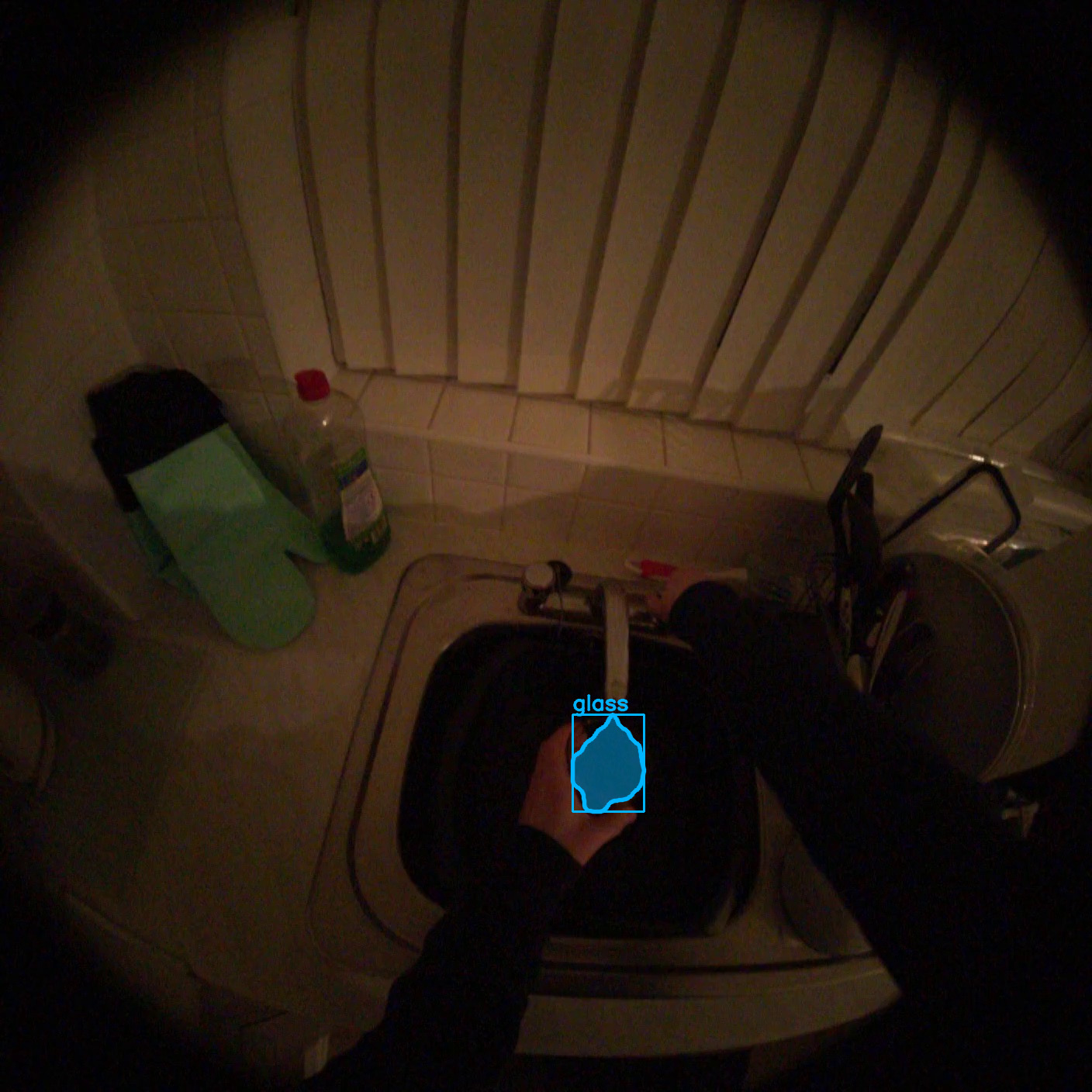}{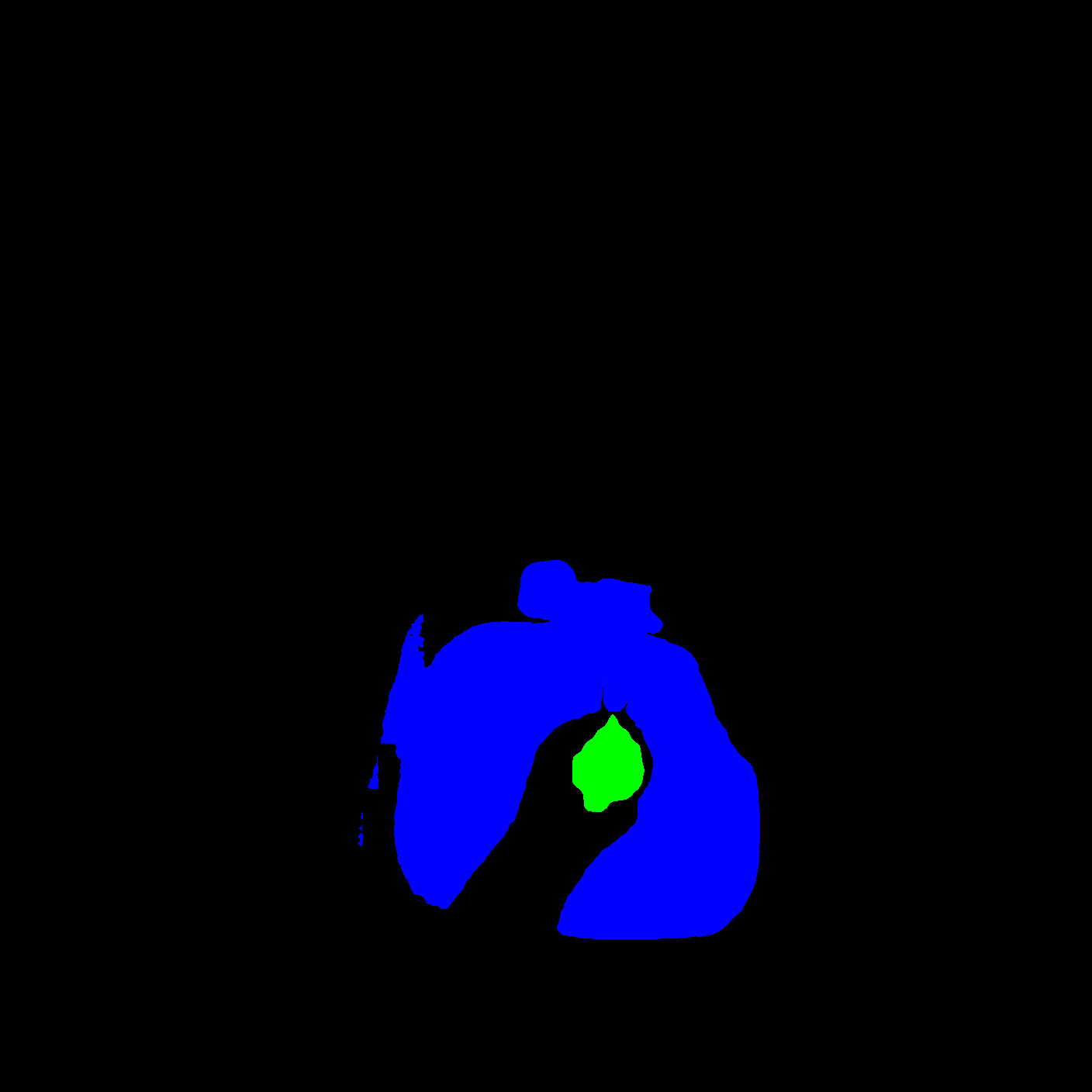}{Fill Your Glass With Water - pour the desired amount of water into your glass.}
  \rowthree{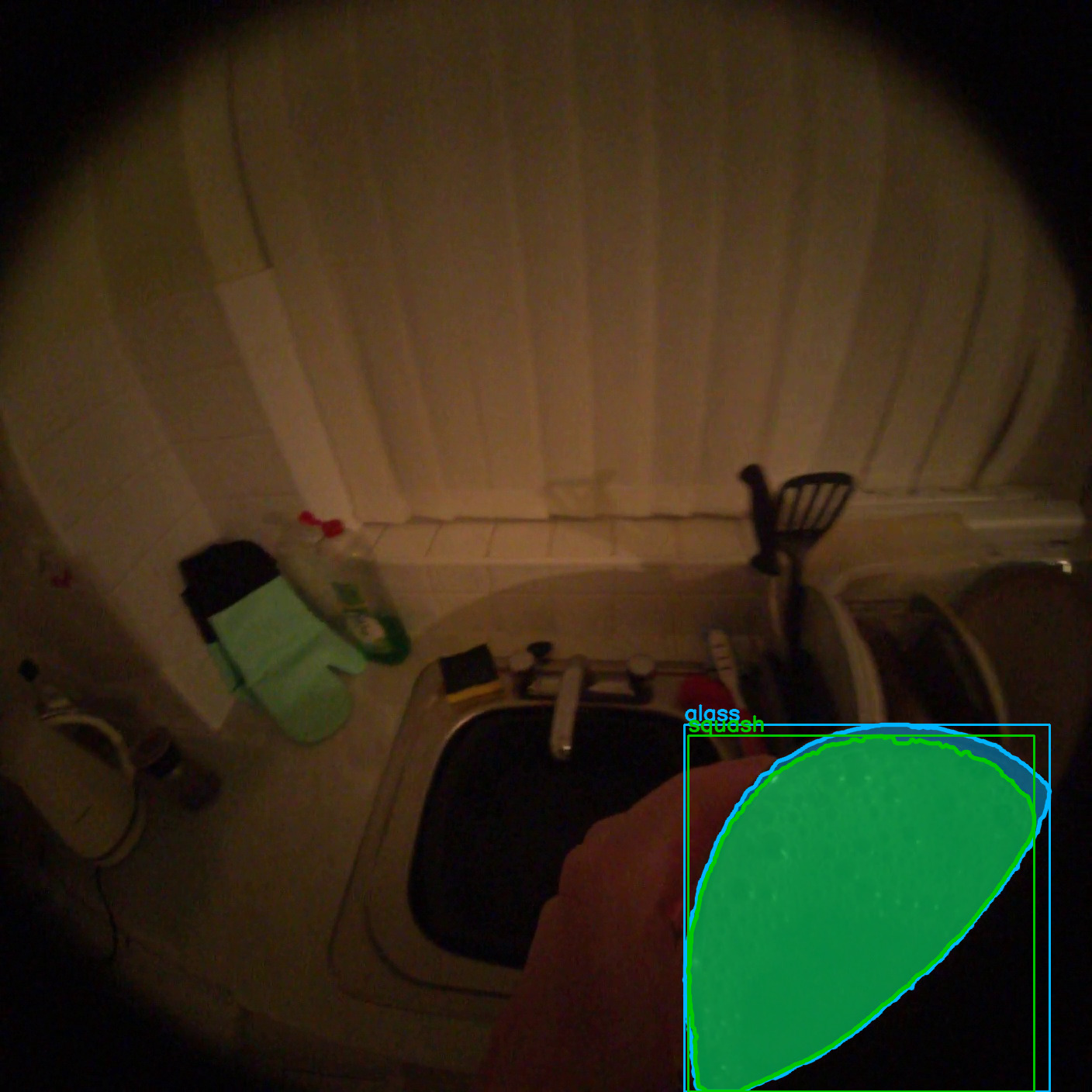}{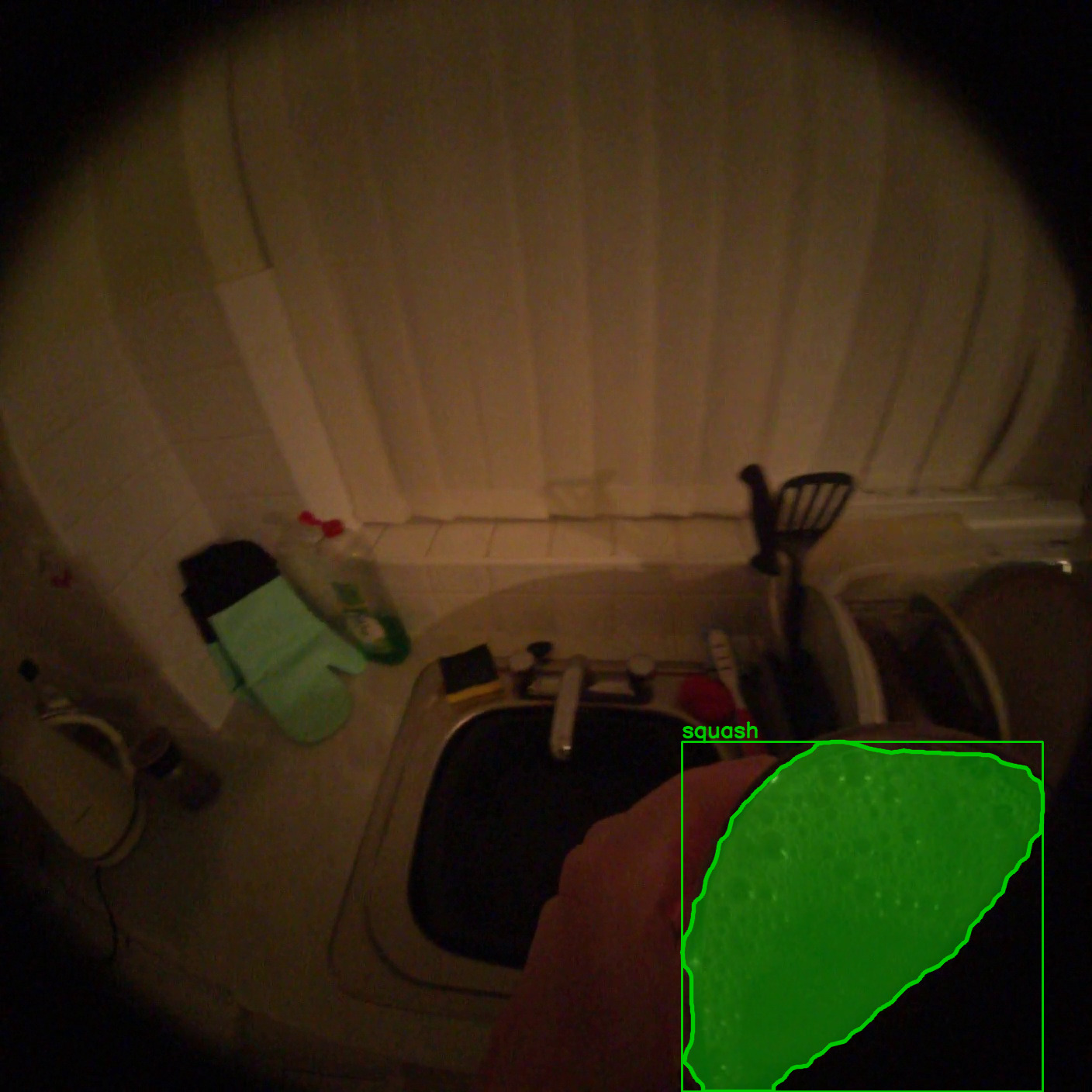}{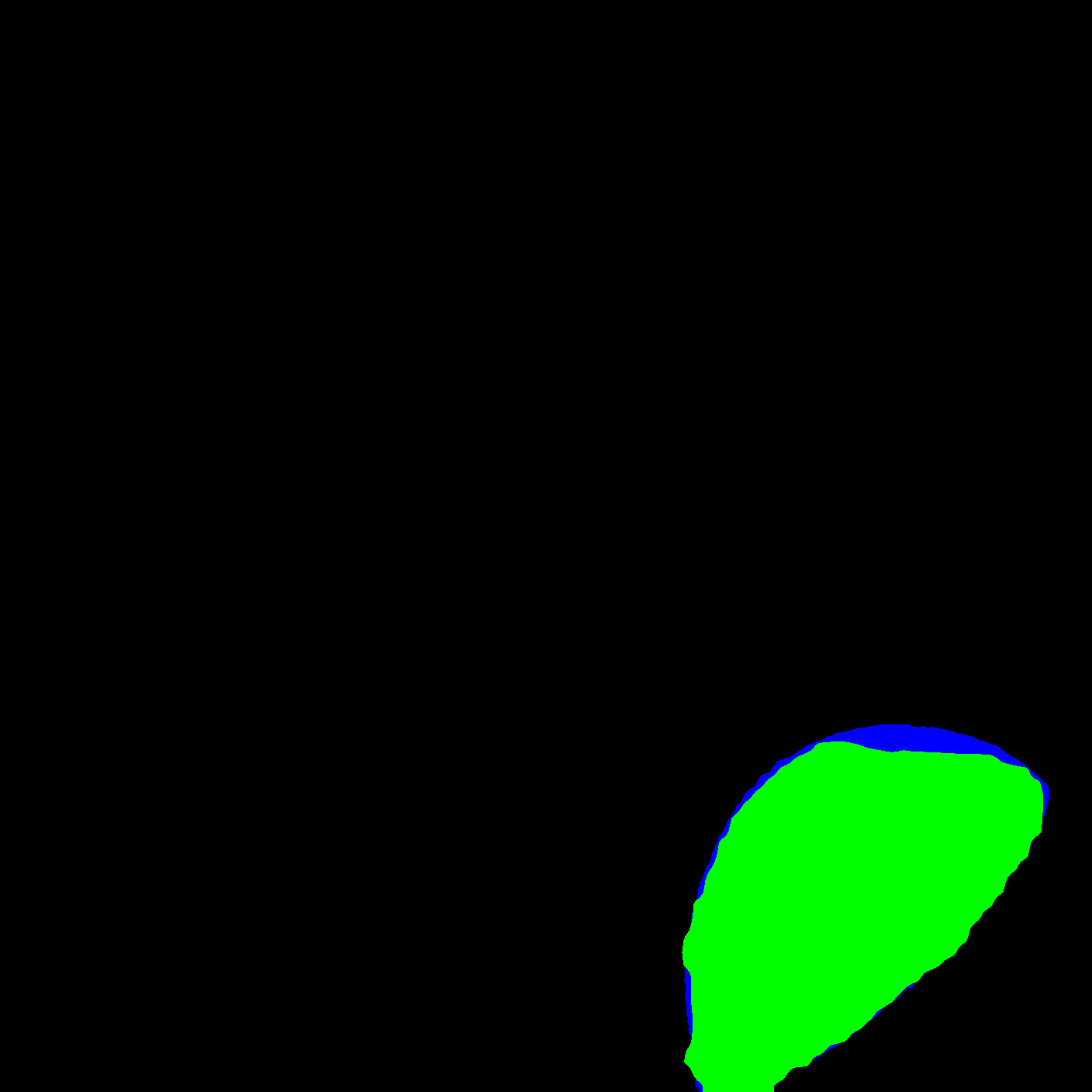}{Enjoy! - Take a sip and savour the perfect glass of squash.}
  \caption{{\textbf{Qualitative results with ActionVOS.} Left: ground-truth masks. Center: predicted masks, with matched predictions shown in the same colors as their corresponding ground-truth masks and unmatched predictions shown in red. Right: matching results: \textcolor{green!60!black}{green} = True Positives, \textcolor{red}{red} = False Positives, \textcolor{blue}{blue} = False Negatives.}}
  \label{fig:qualitative_actionvos}
\end{figure*}

\paragraph{ActionVOS \cite{actionvos} (\cref{fig:qualitative_actionvos}):} Although ActionVOS outputs multiple object masks, it consistently segments only a small fraction of the relevant entities, focusing almost exclusively on objects undergoing immediate physical interaction (e.g., Rows 3 and 4). Despite being trained on VISOR \cite{Visor}, which shares the egocentric setting of HD-EPIC, its reliance on short-term interactions limits its ability to identify the broader functional and contextual objects annotated in TAVOS.

\begin{figure*}[t]
  \rowthree{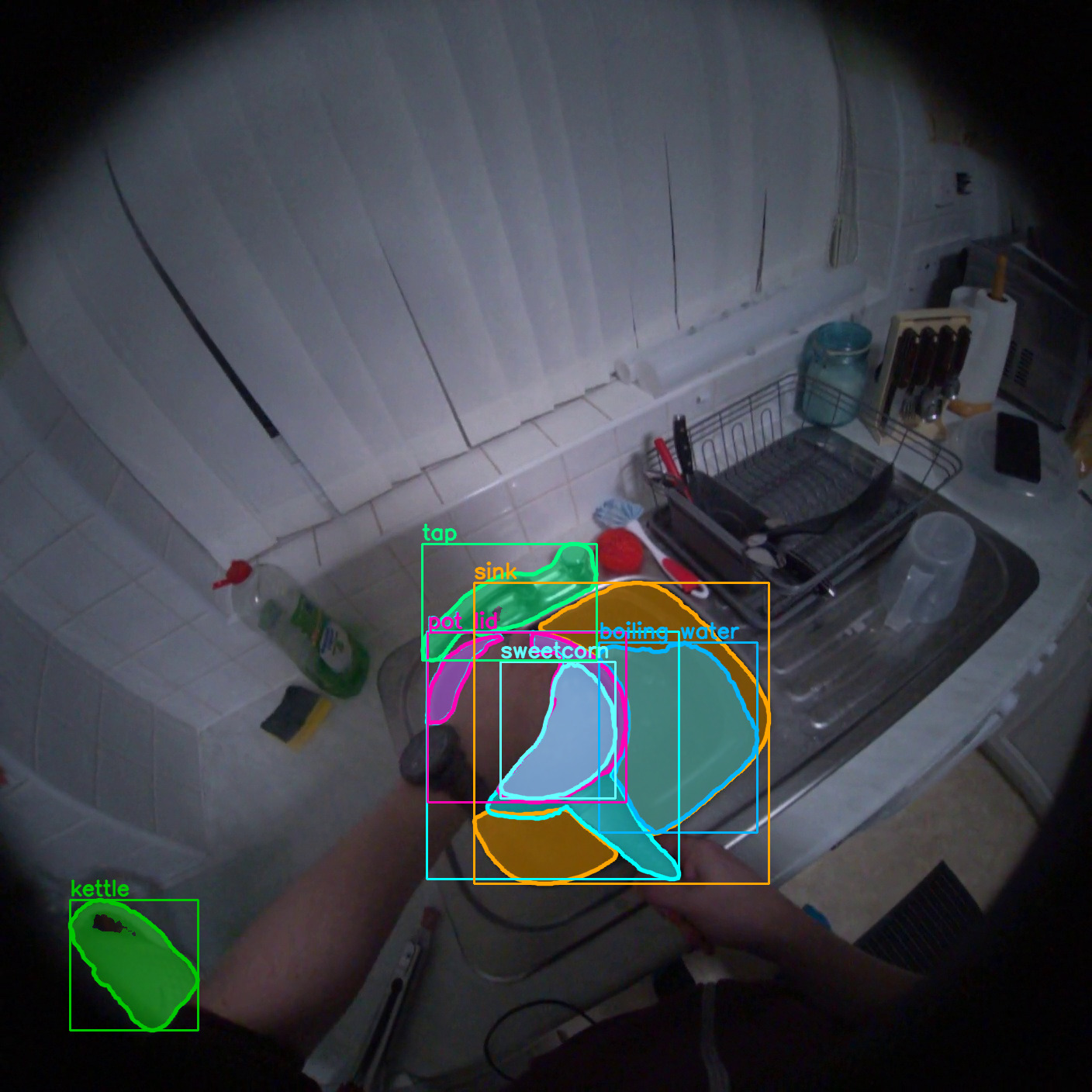}{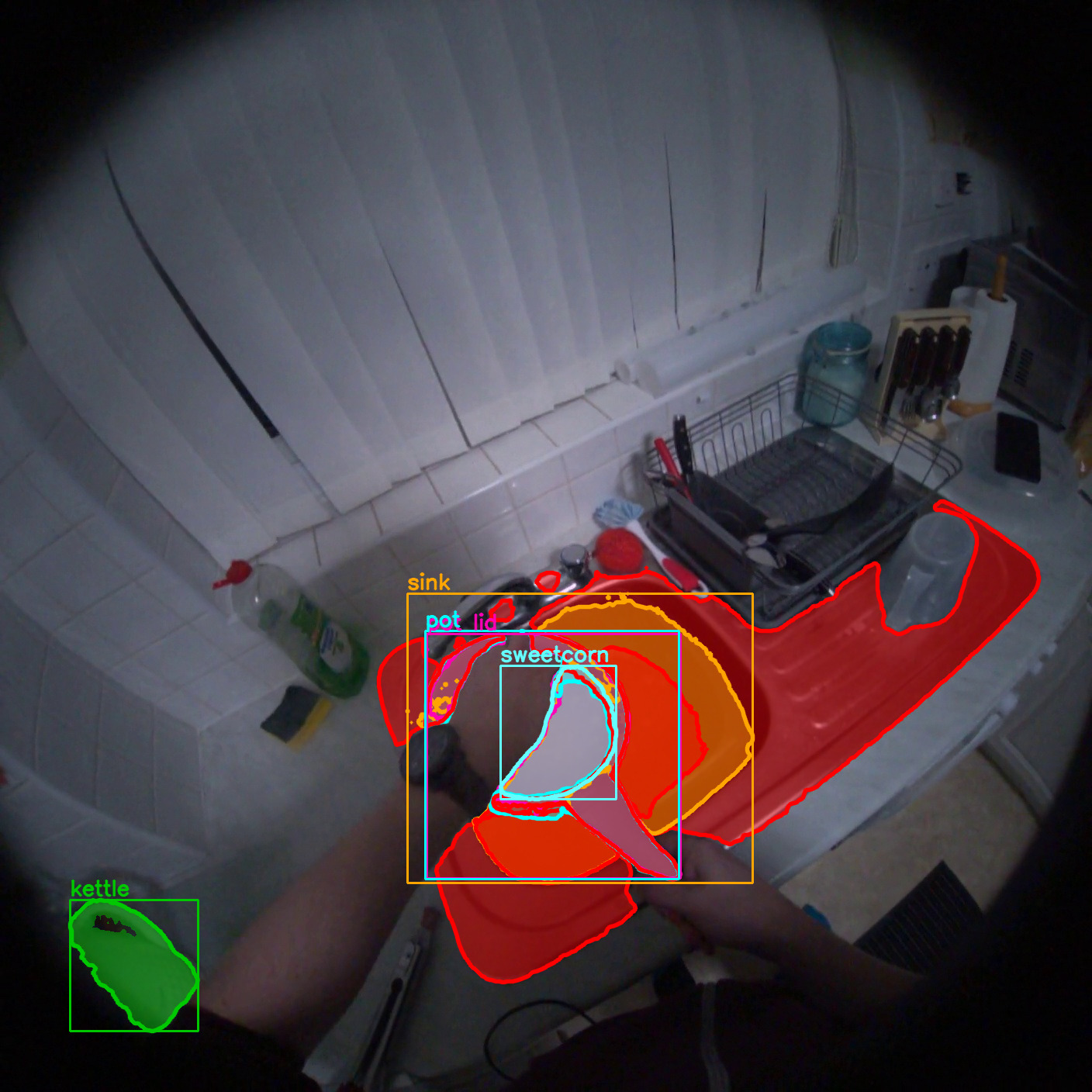}{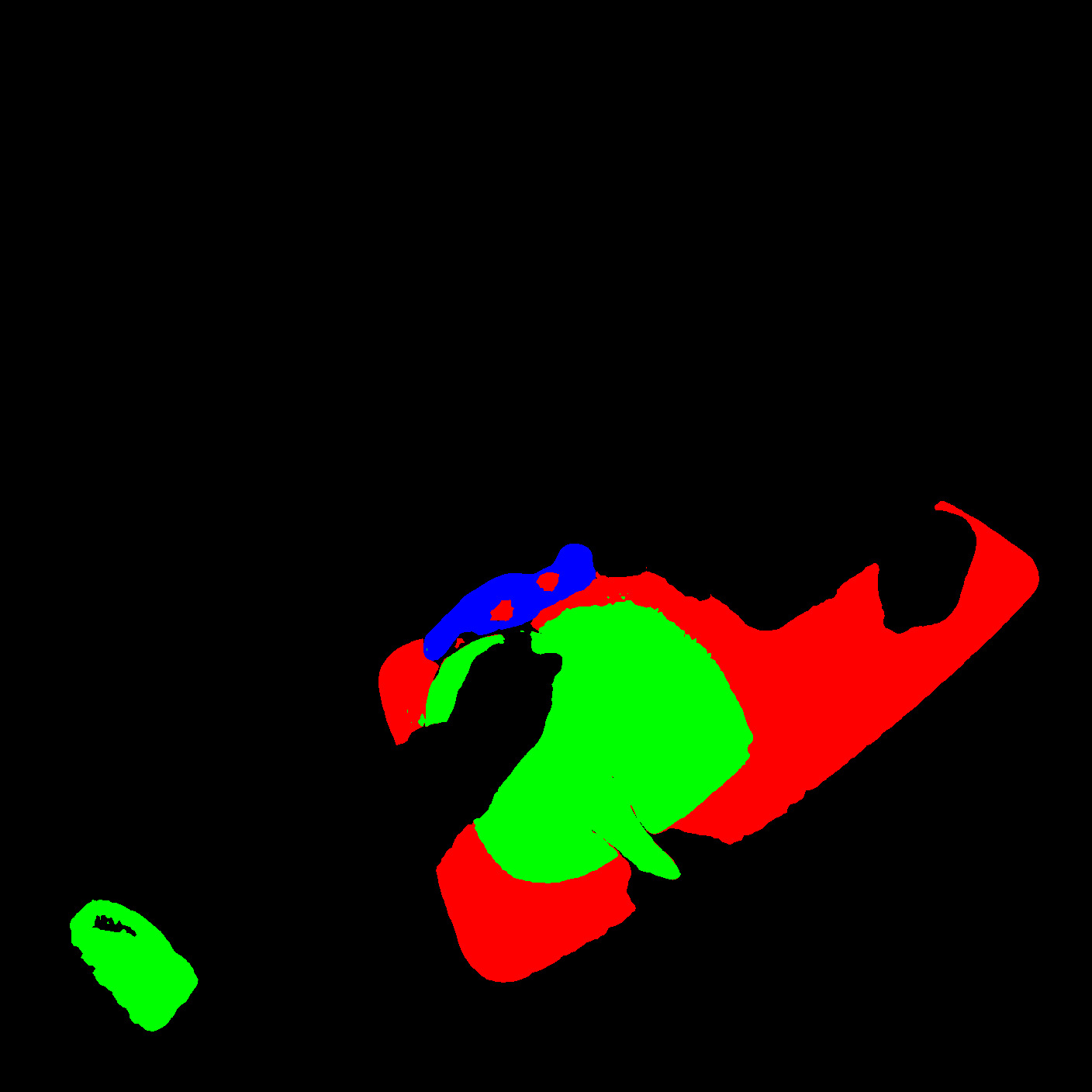}{Place sweetcorn into boiling water, and let the sweetcorn cook in the hot water until tender, about 10 minutes.}
  \rowthree{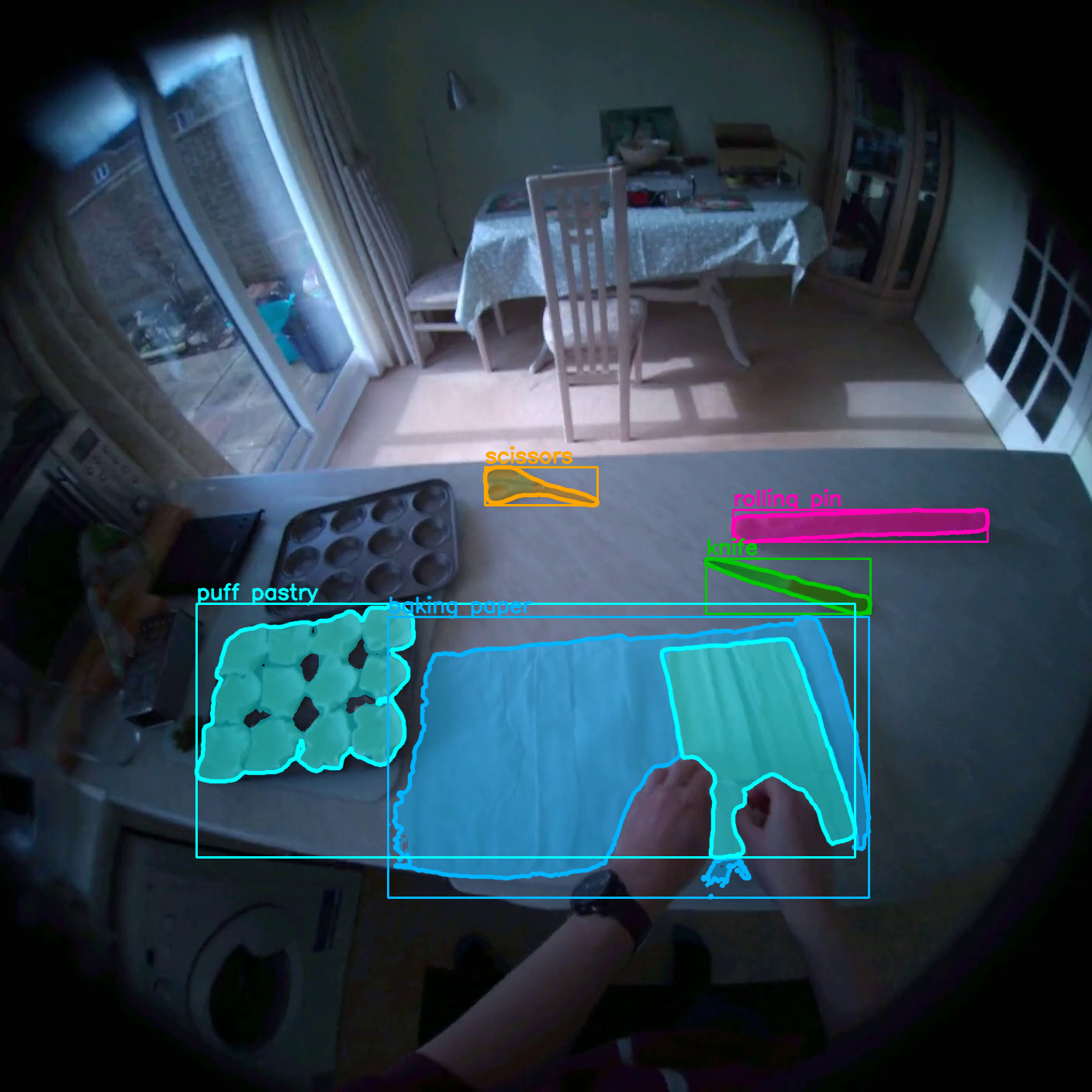}{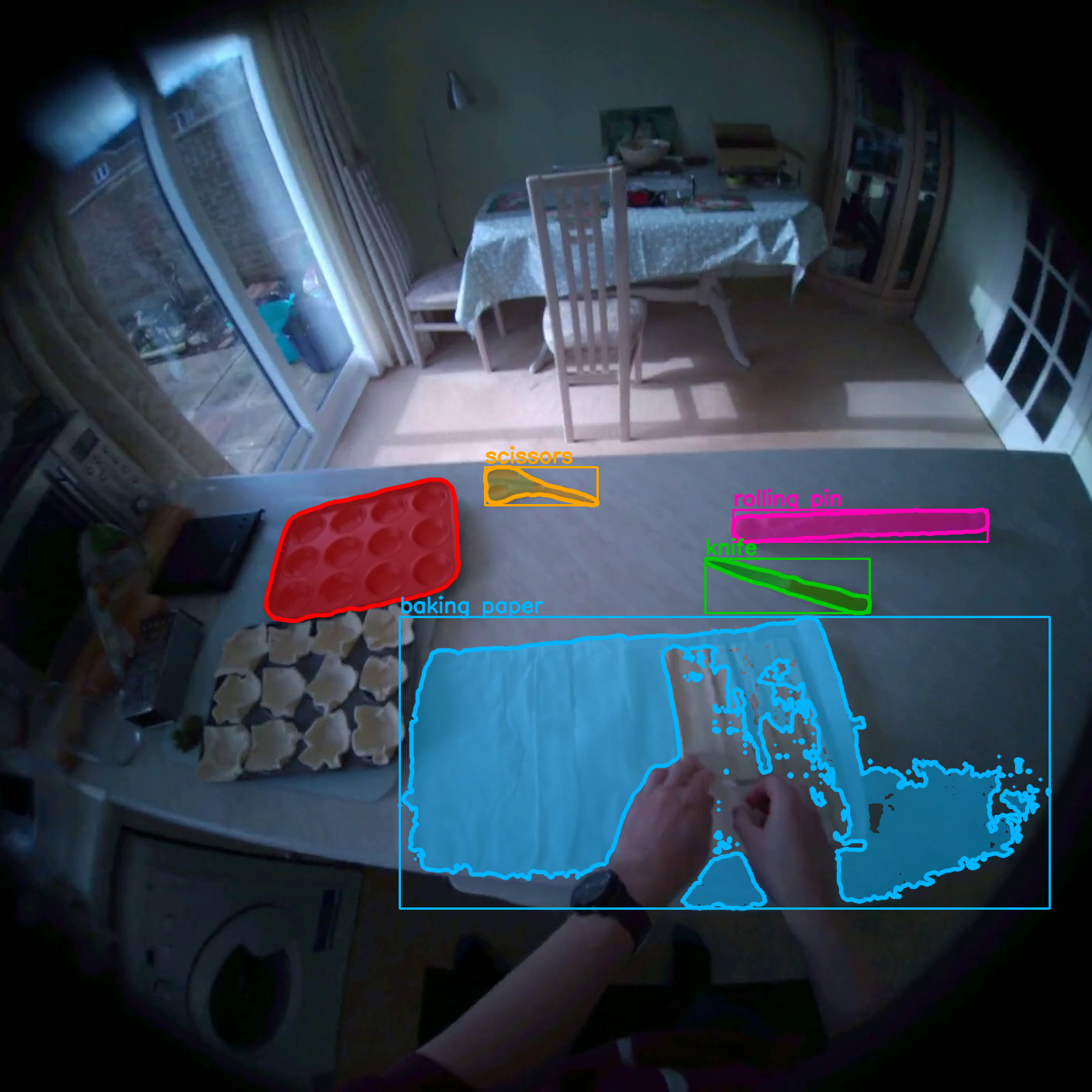}{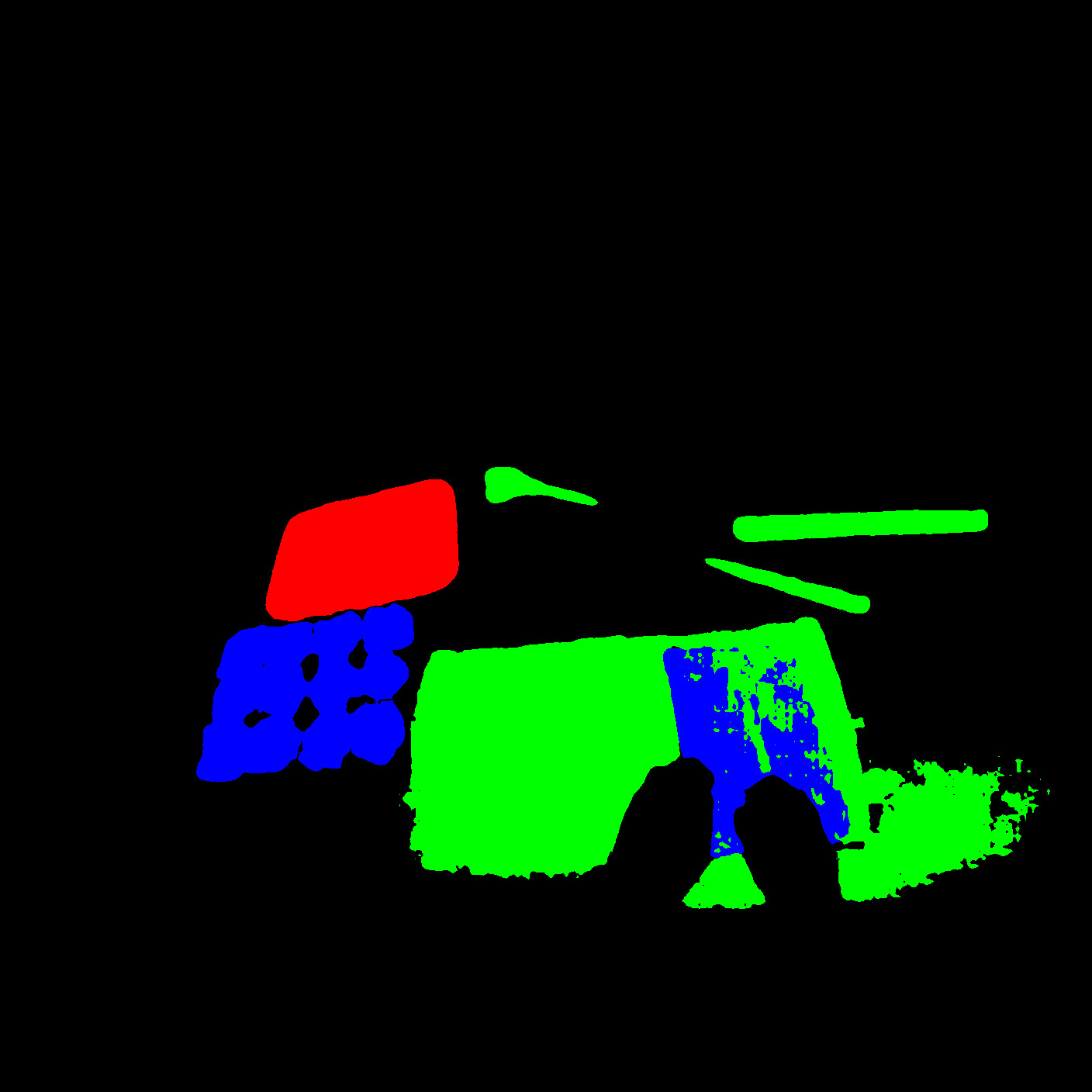}{In the meantime, prepare the puff pastry. Roll out the puff pastry to about 10 inches by 14 inches, then cut into squares.}
  \rowthree{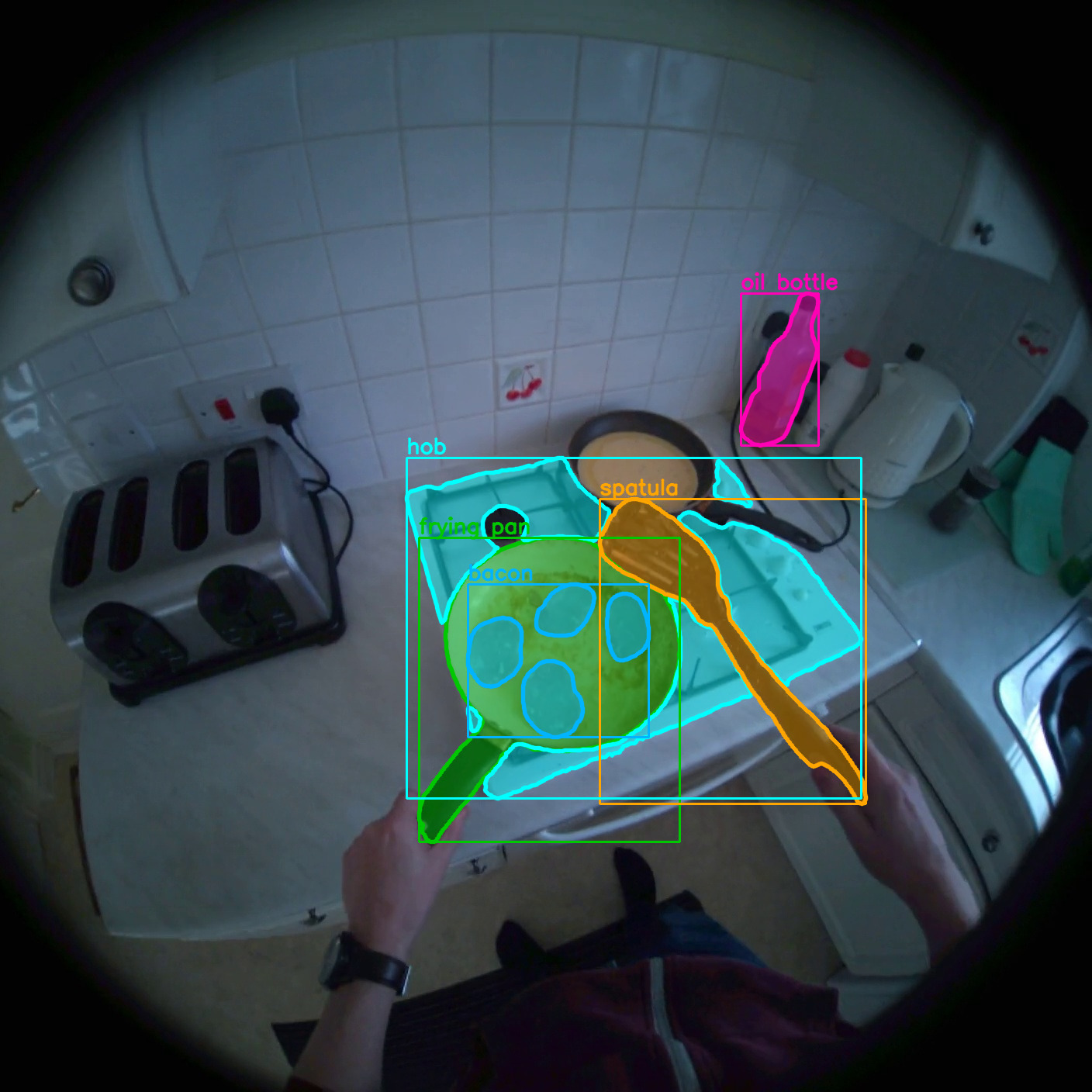}{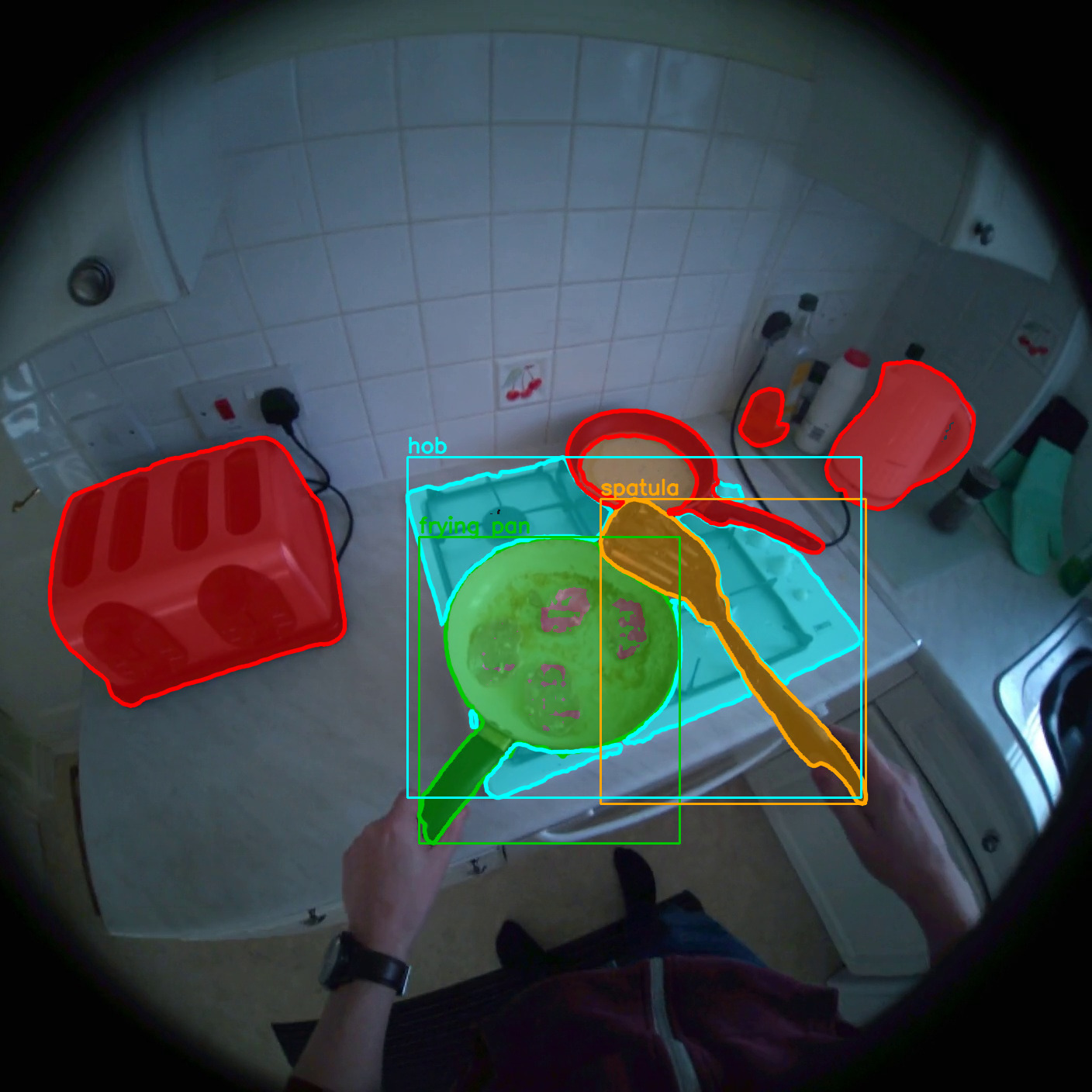}{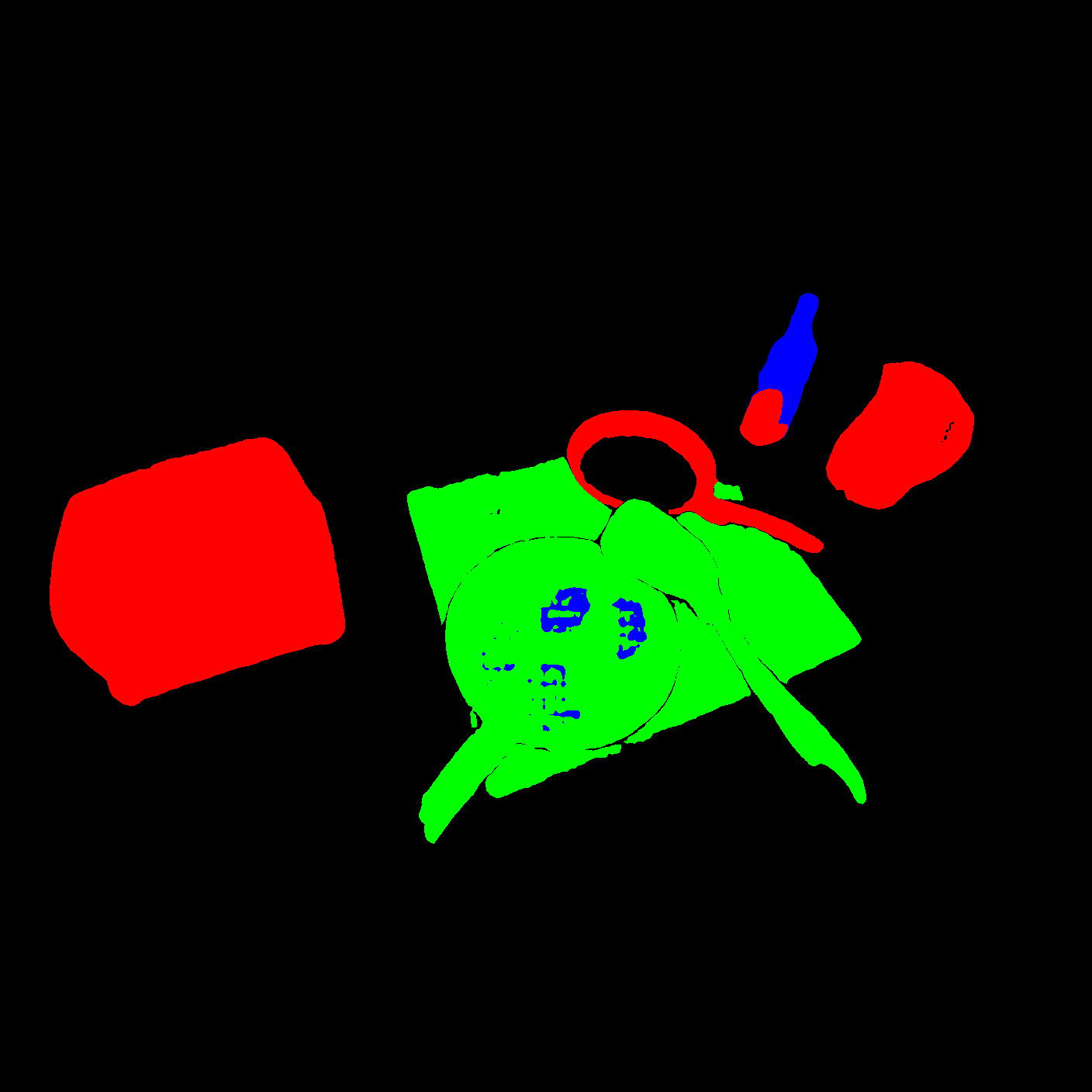}{Heat half the oil in a large frying pan, add bacon and cook, turning occasionally, until browned and cooked to your liking (3-4 minutes for semi-crisp).}
  \rowthree{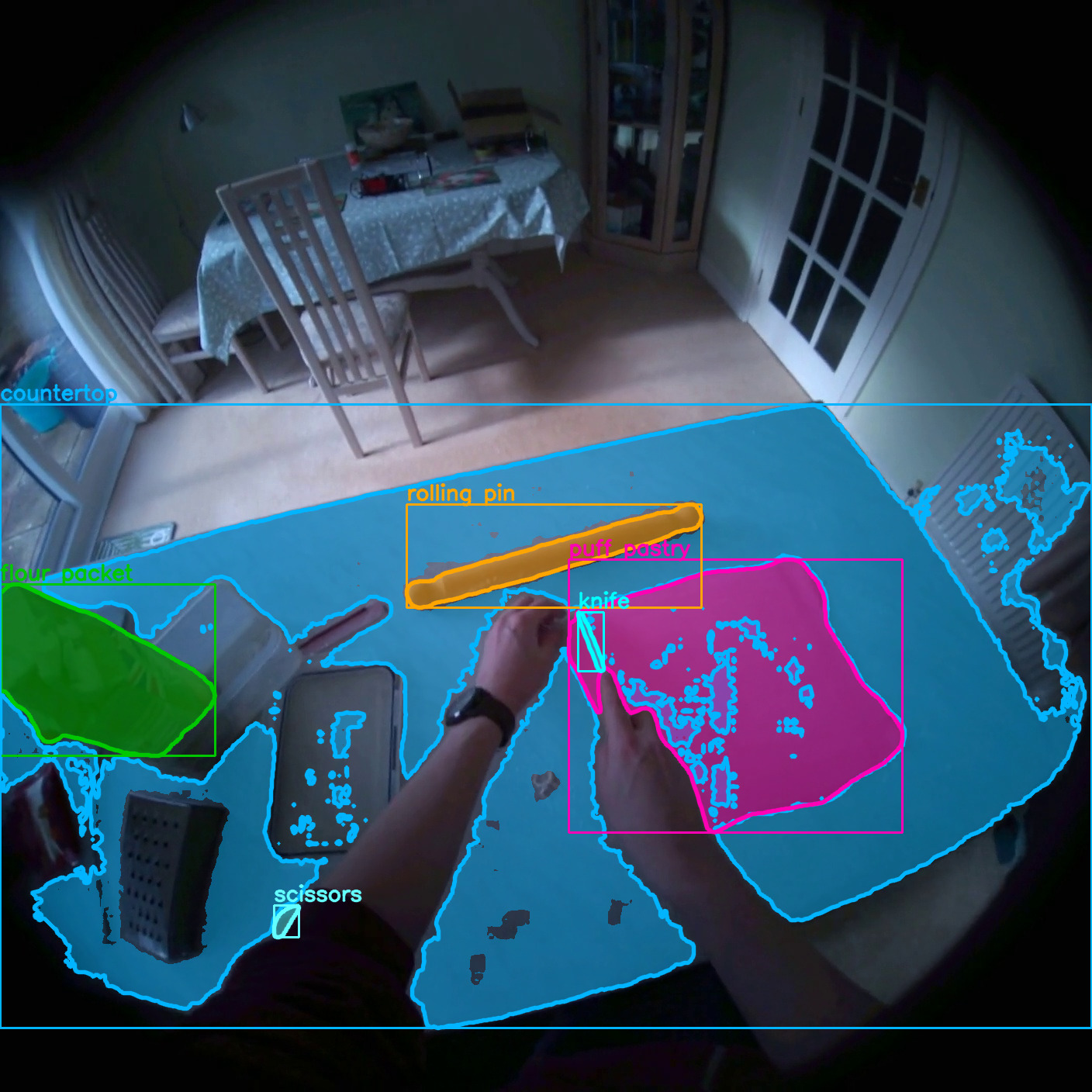}{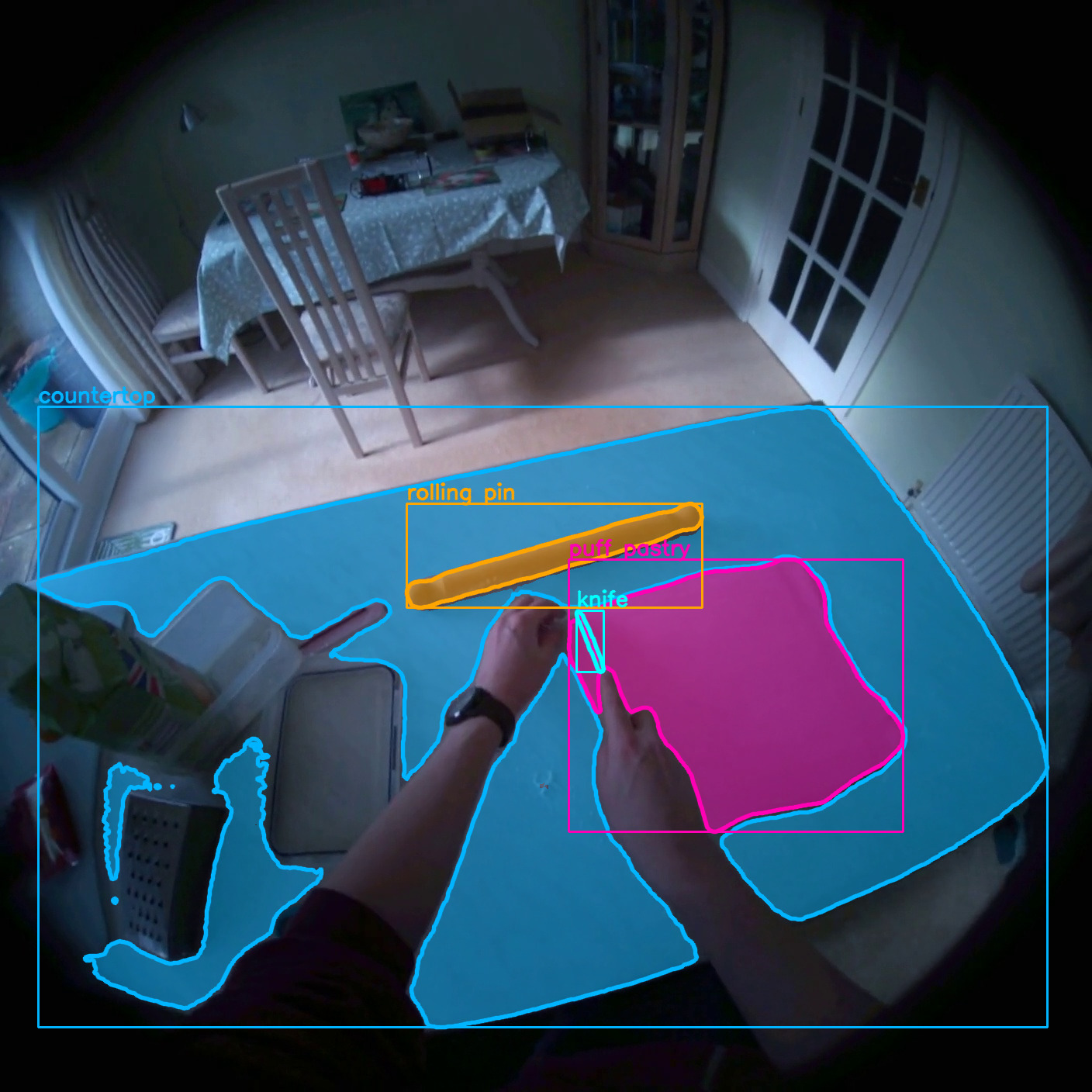}{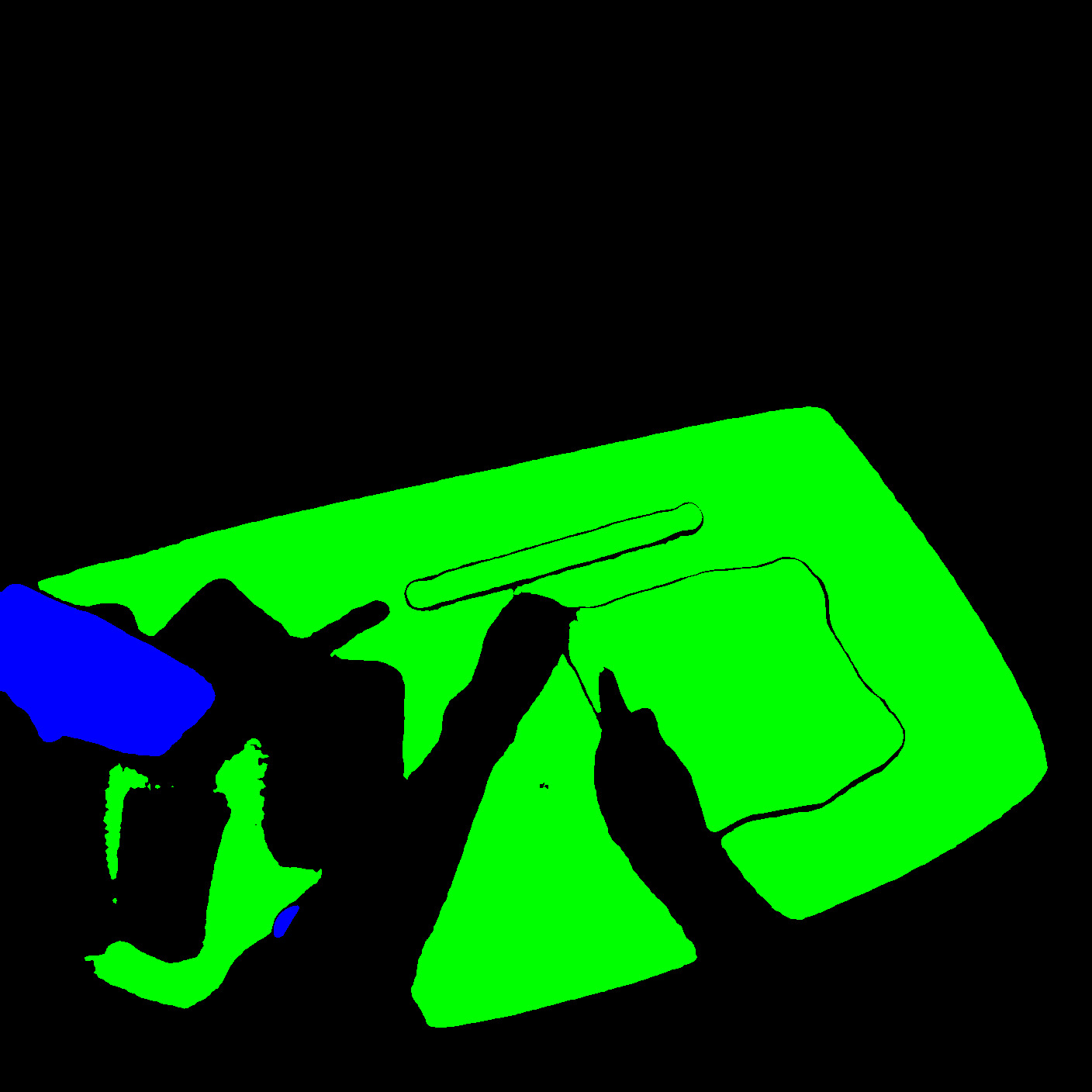}{On a lightly floured surface, roll out to the thickness of a 1 pound coin. Cut into 1cm strips, then twist the strips 3-4 times.}
  \caption{{\textbf{Qualitative results with \qwen$\rightarrow$SAM3+Prop.} Left: ground-truth masks. Center: predicted masks, with matched predictions shown in the same colors as their corresponding ground-truth masks and unmatched predictions shown in red. Right: matching results: \textcolor{green!60!black}{green} = True Positives, \textcolor{red}{red} = False Positives, \textcolor{blue}{blue} = False Negatives.}}
  \label{fig:qualitative_our}
\end{figure*}

\paragraph{\qwen$\rightarrow$SAM3+Prop. (\cref{fig:qualitative_our}):} This pipeline demonstrates the ability to recover multiple task-relevant entities, including small or visually challenging objects that are difficult to segment from single frames alone, such as the rolling pin and puff pastry in Row 4. However, the initial object selection may also include irrelevant entities, such as the kettle and toaster in Row 3, whose masks are subsequently propagated throughout the clip.

\begin{figure*}[t]
  \rowthree{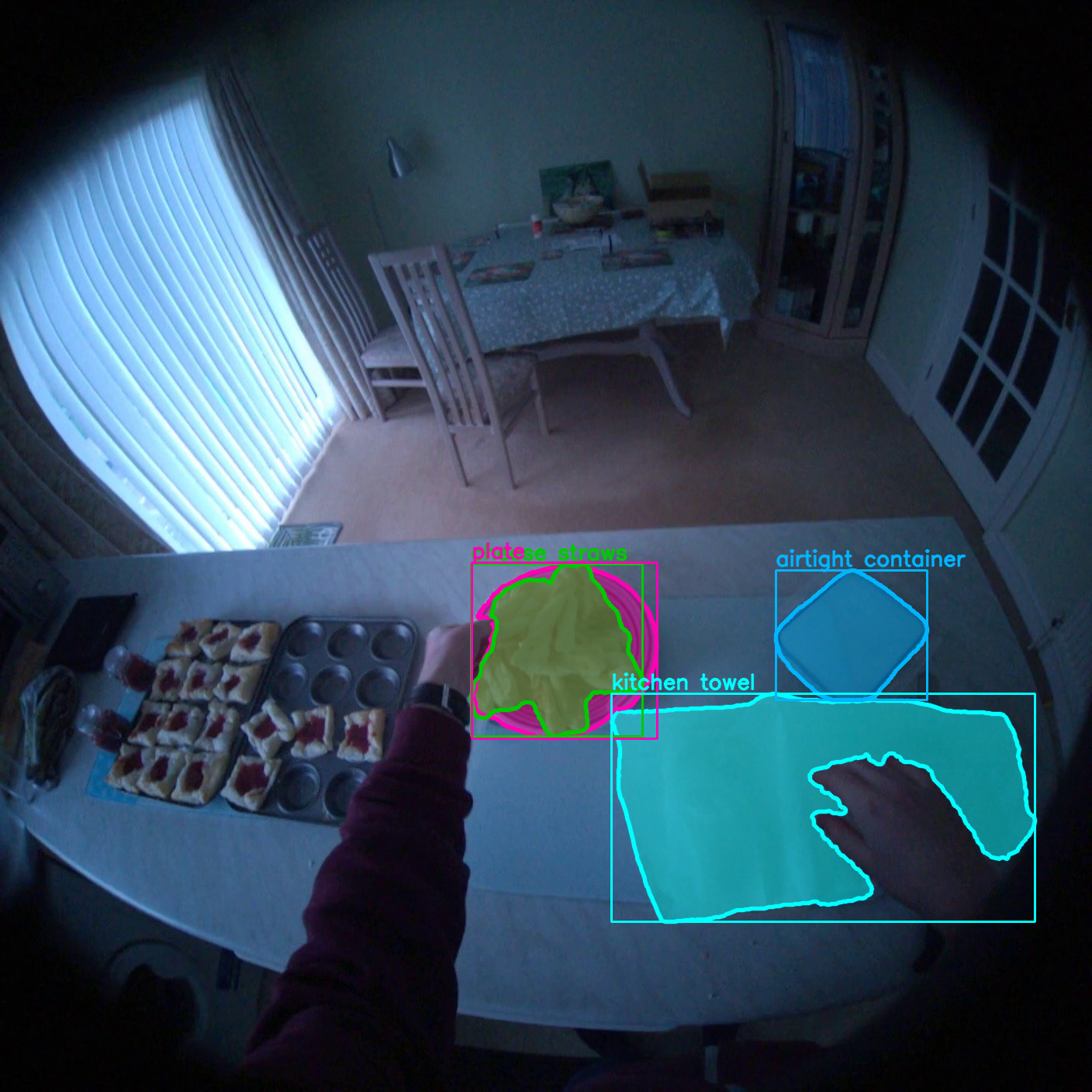}{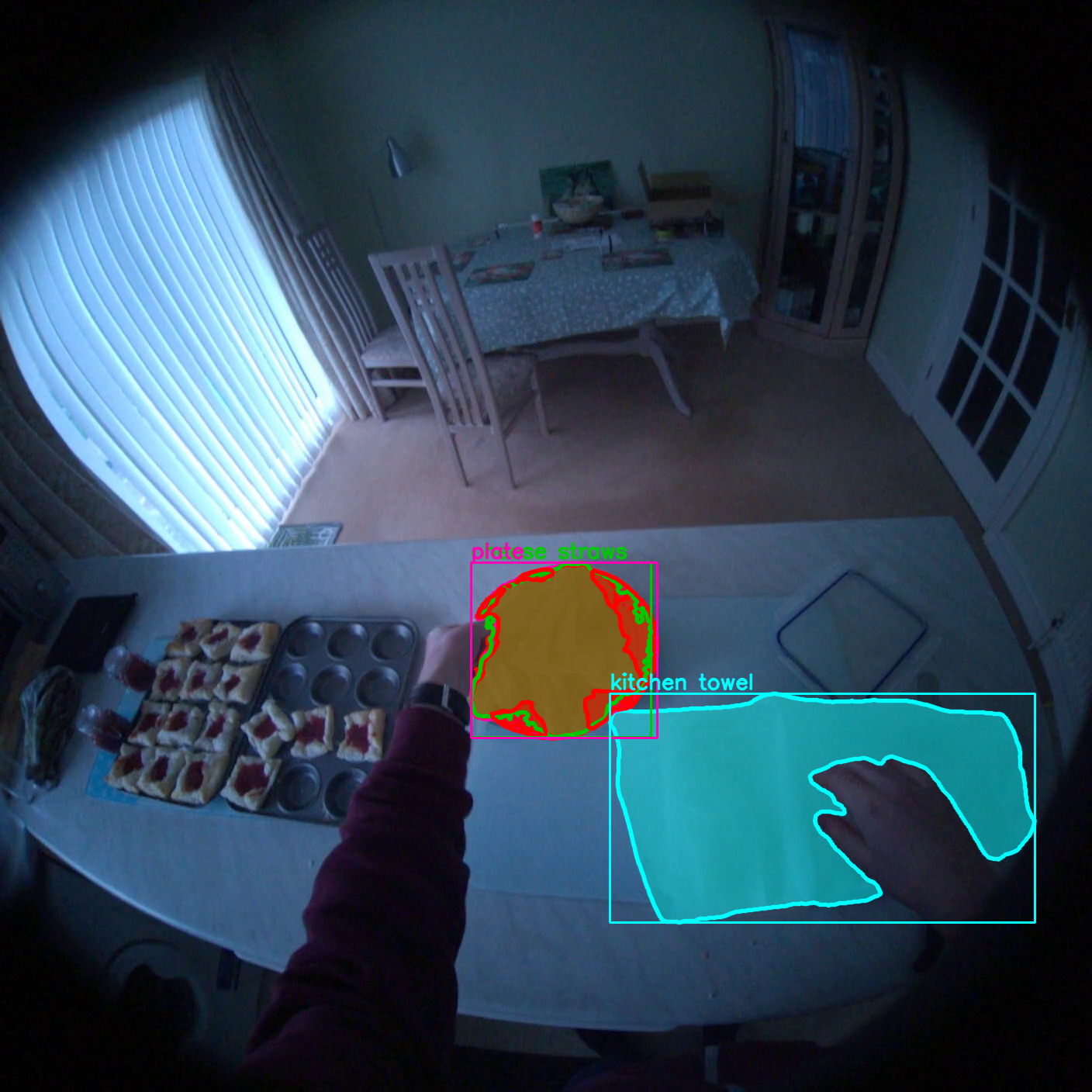}{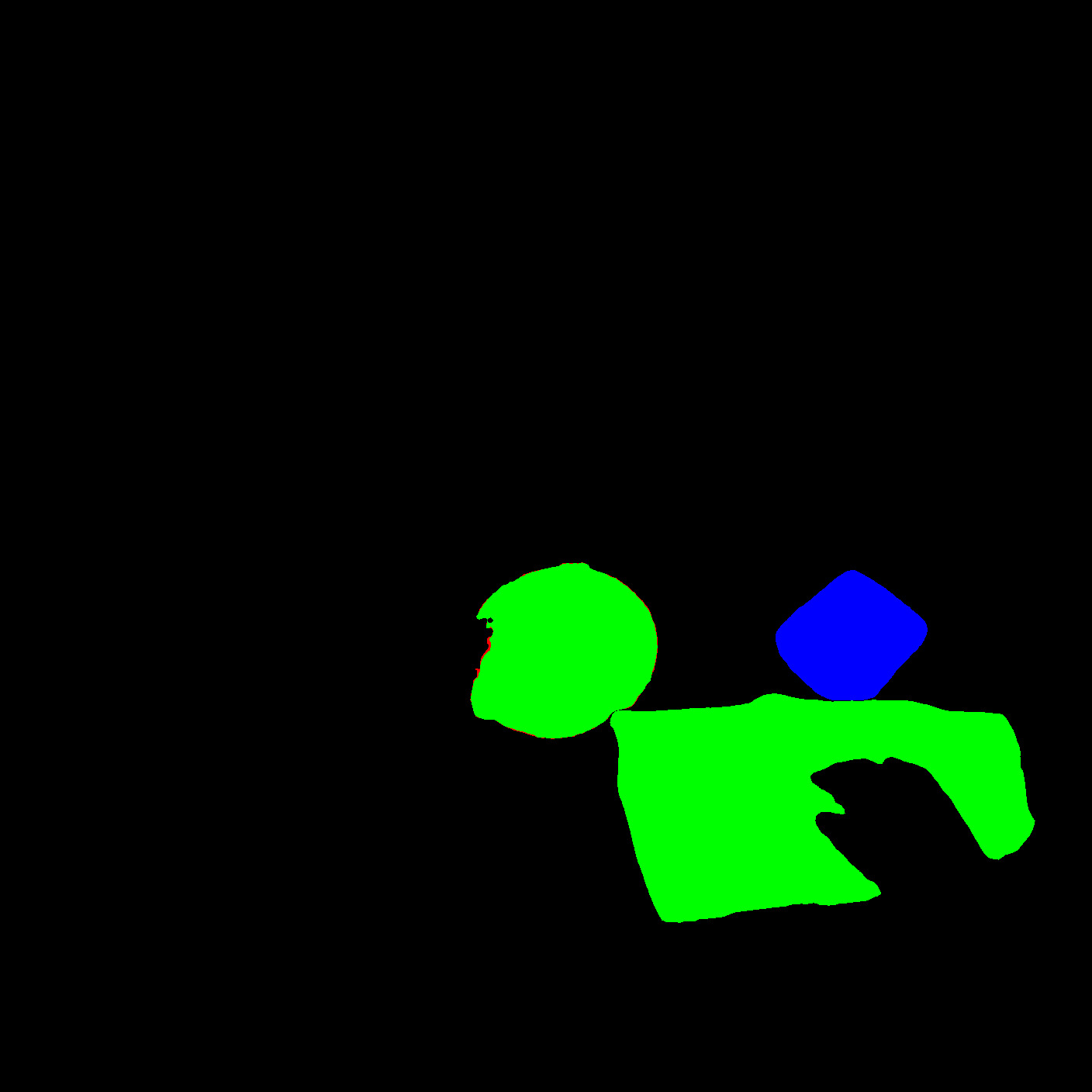}{Leave to cool, then keep in an airtight container for up to 2 days.}
  \rowthree{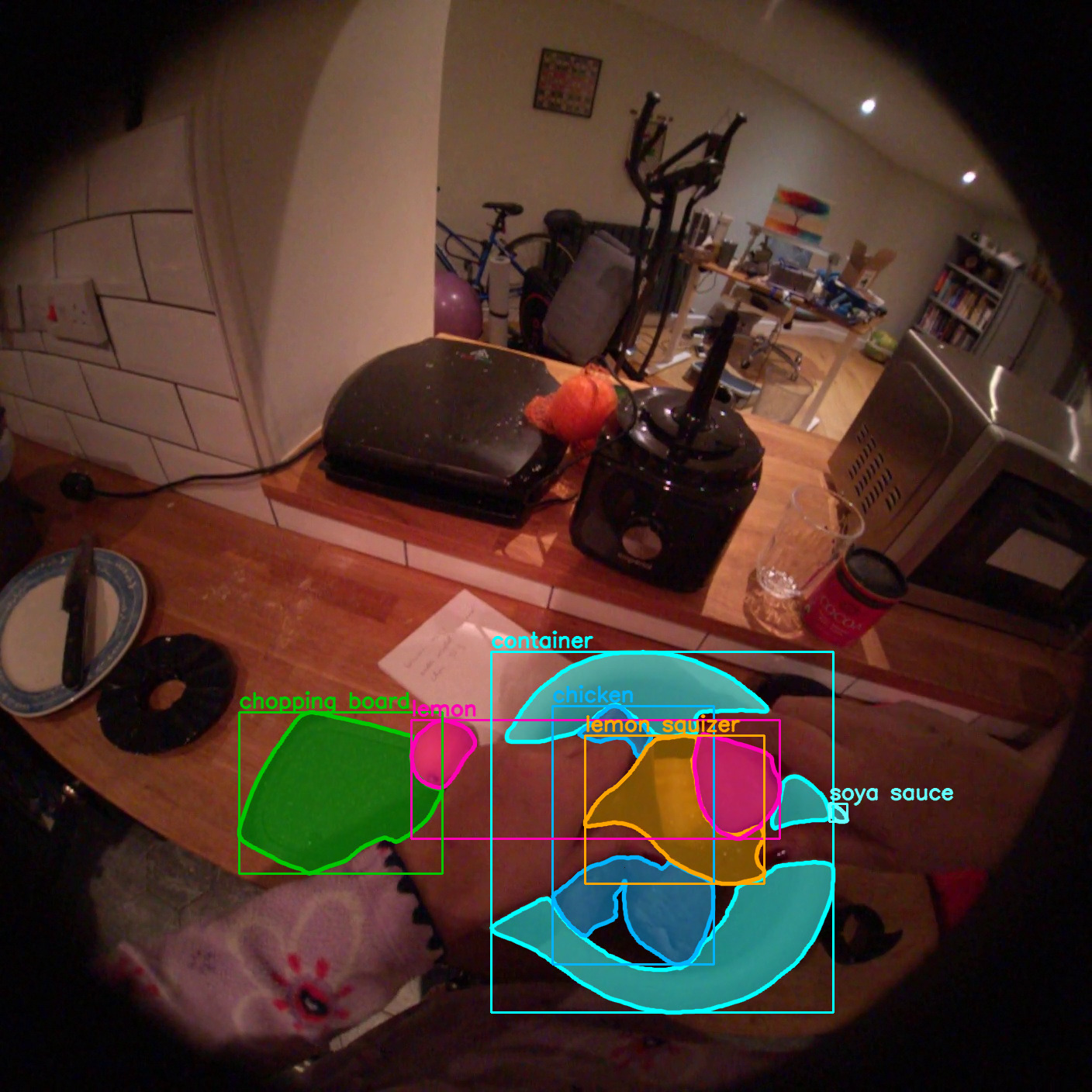}{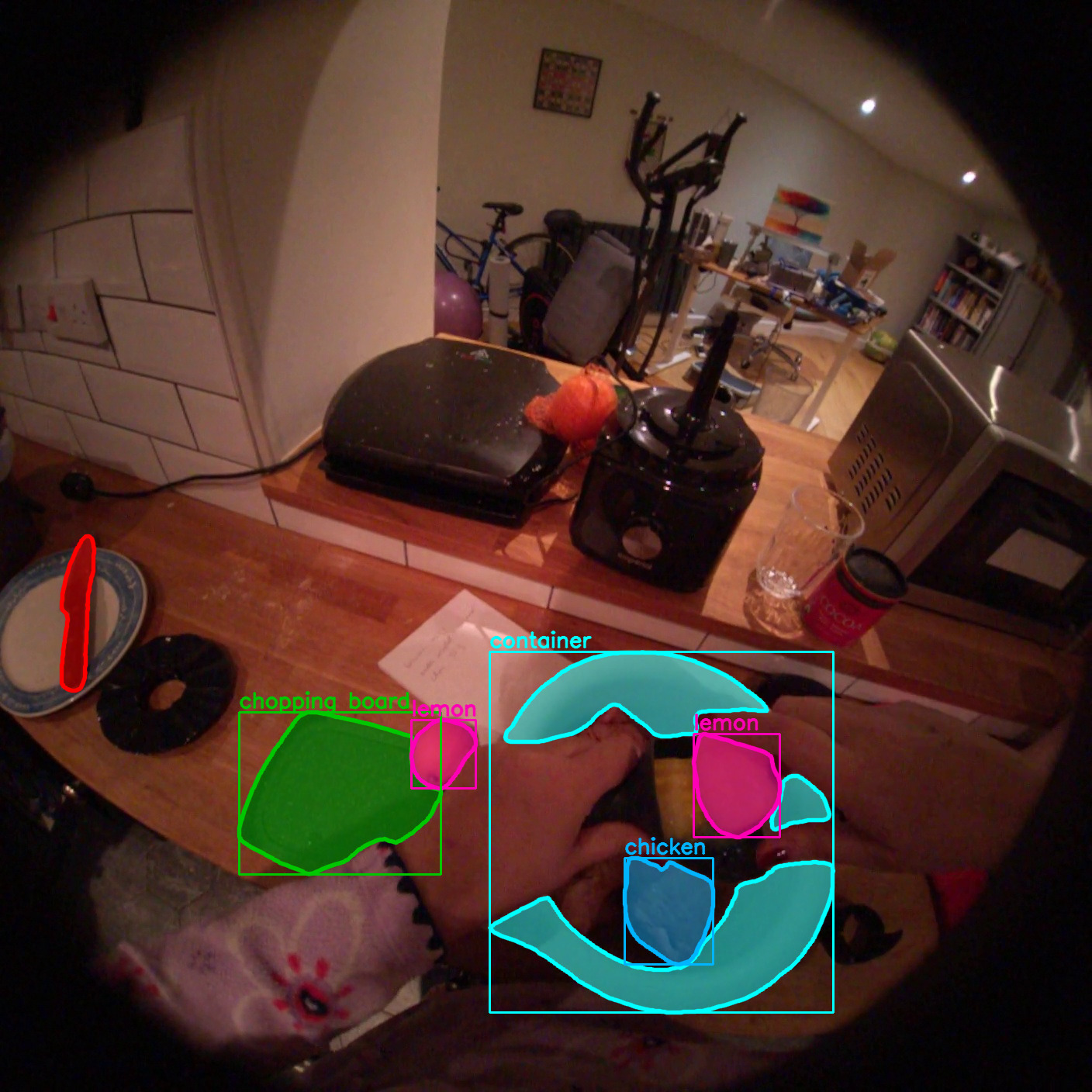}{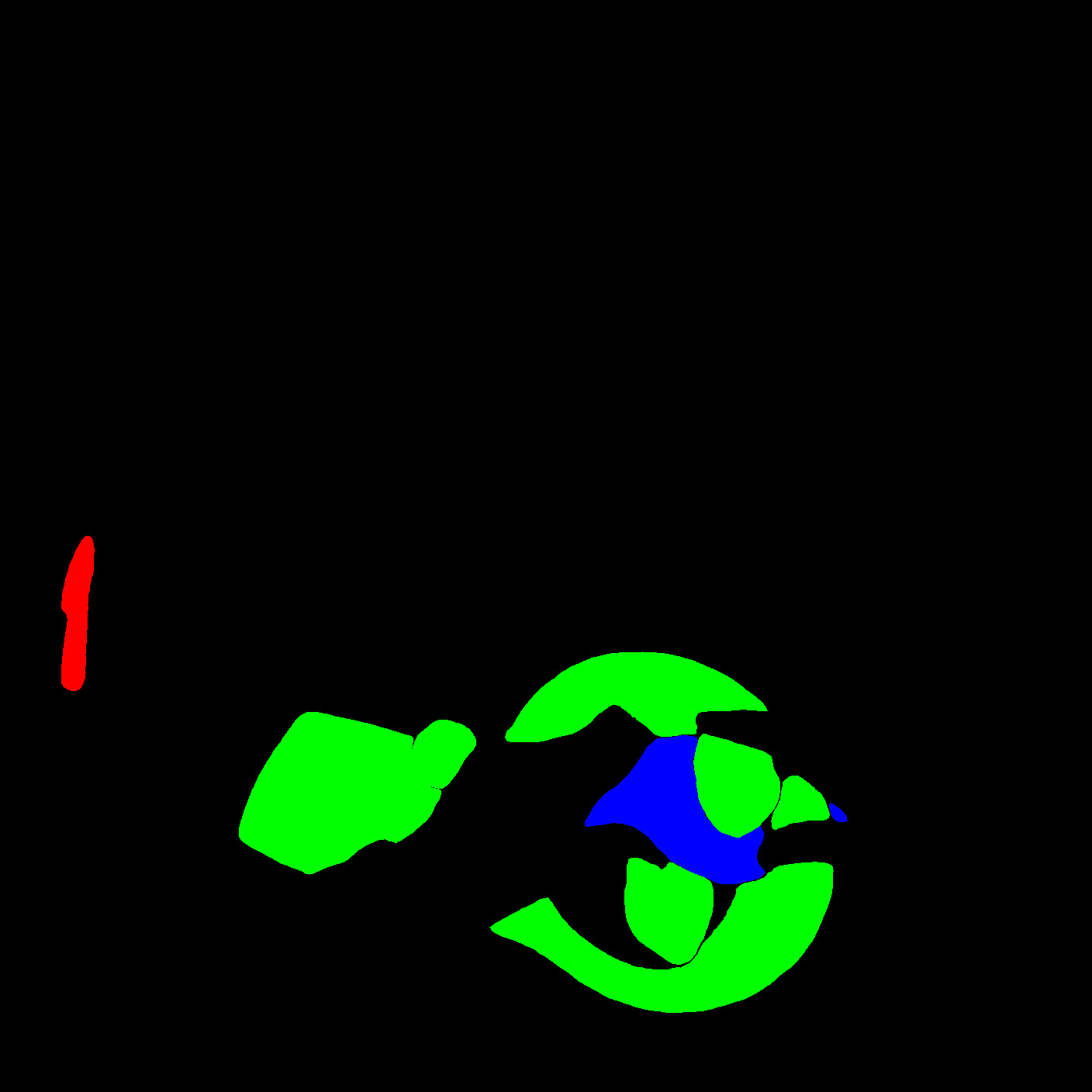}{Mix all ingredients except for the chicken. Pour into a large container and add the chicken thighs.}
  \rowthree{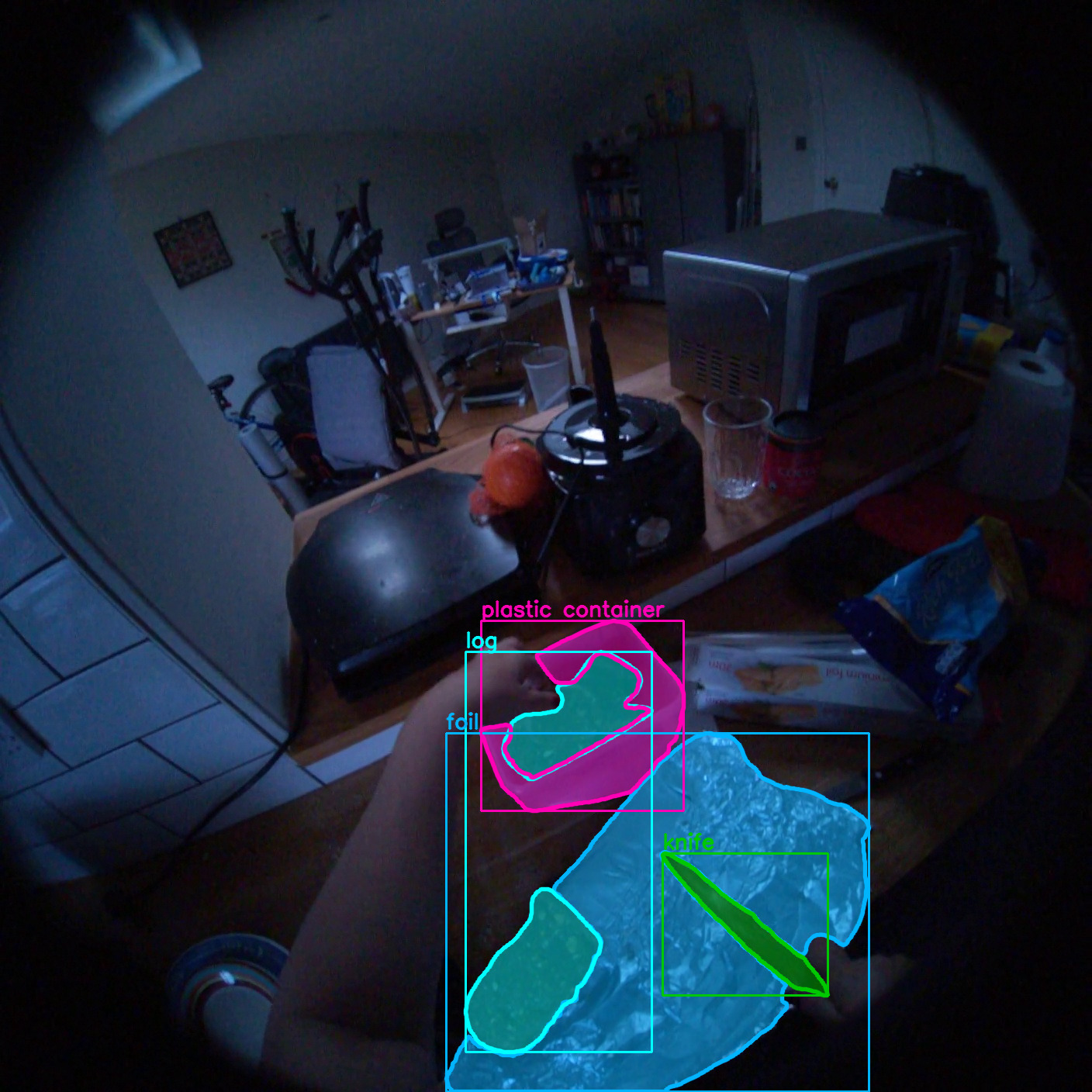}{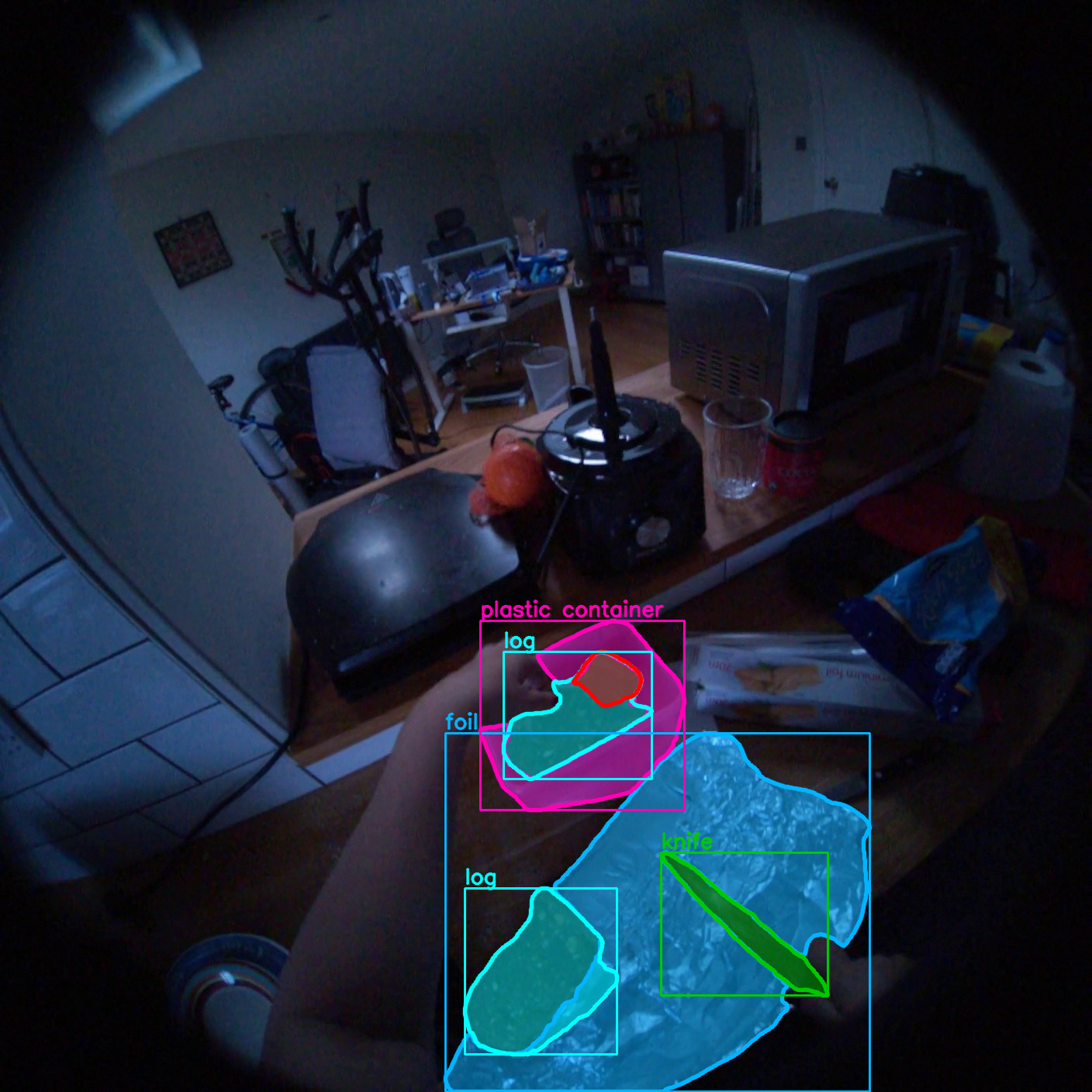}{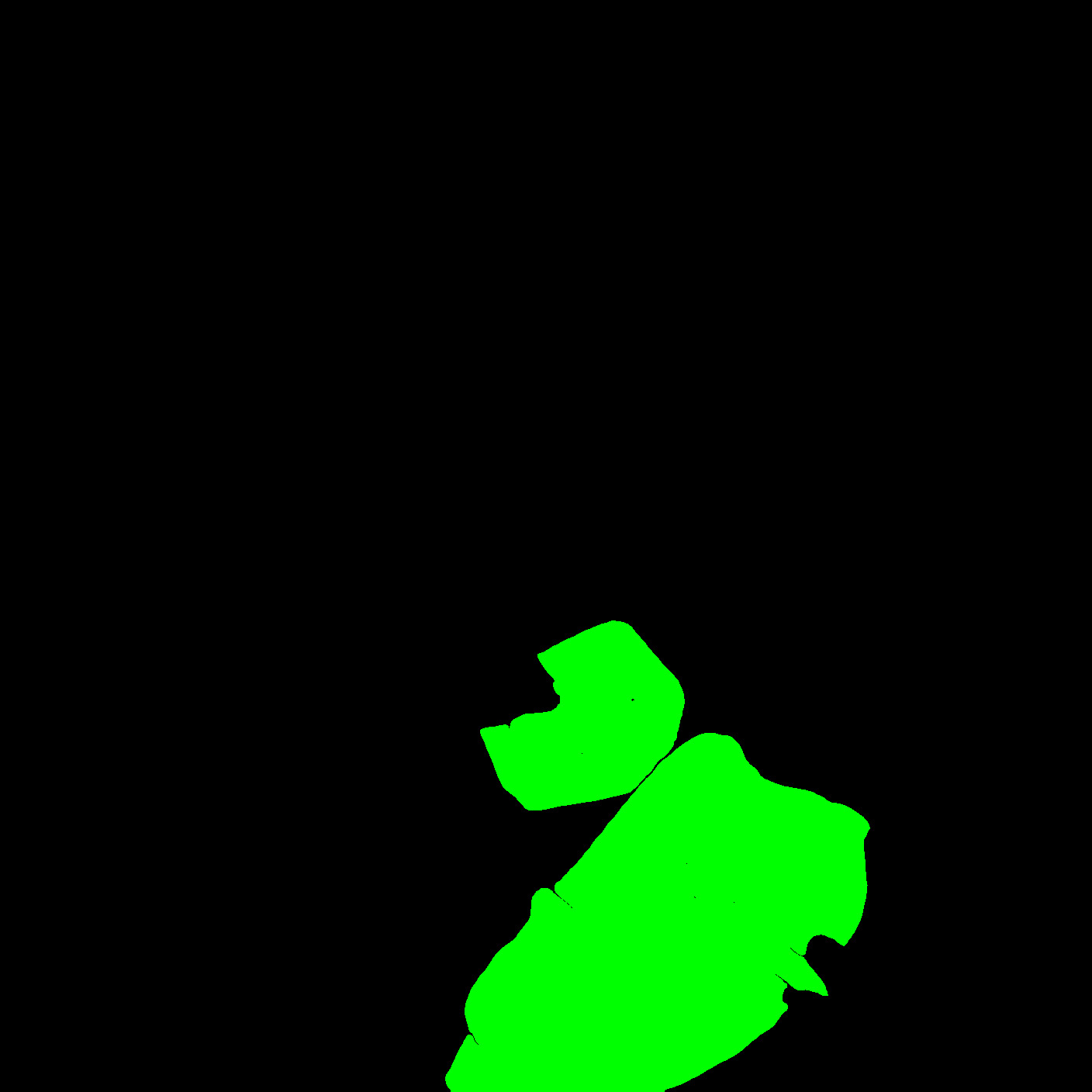}{After roughly 2 hours, divide into chunks of your desired thickness.}
  \rowthree{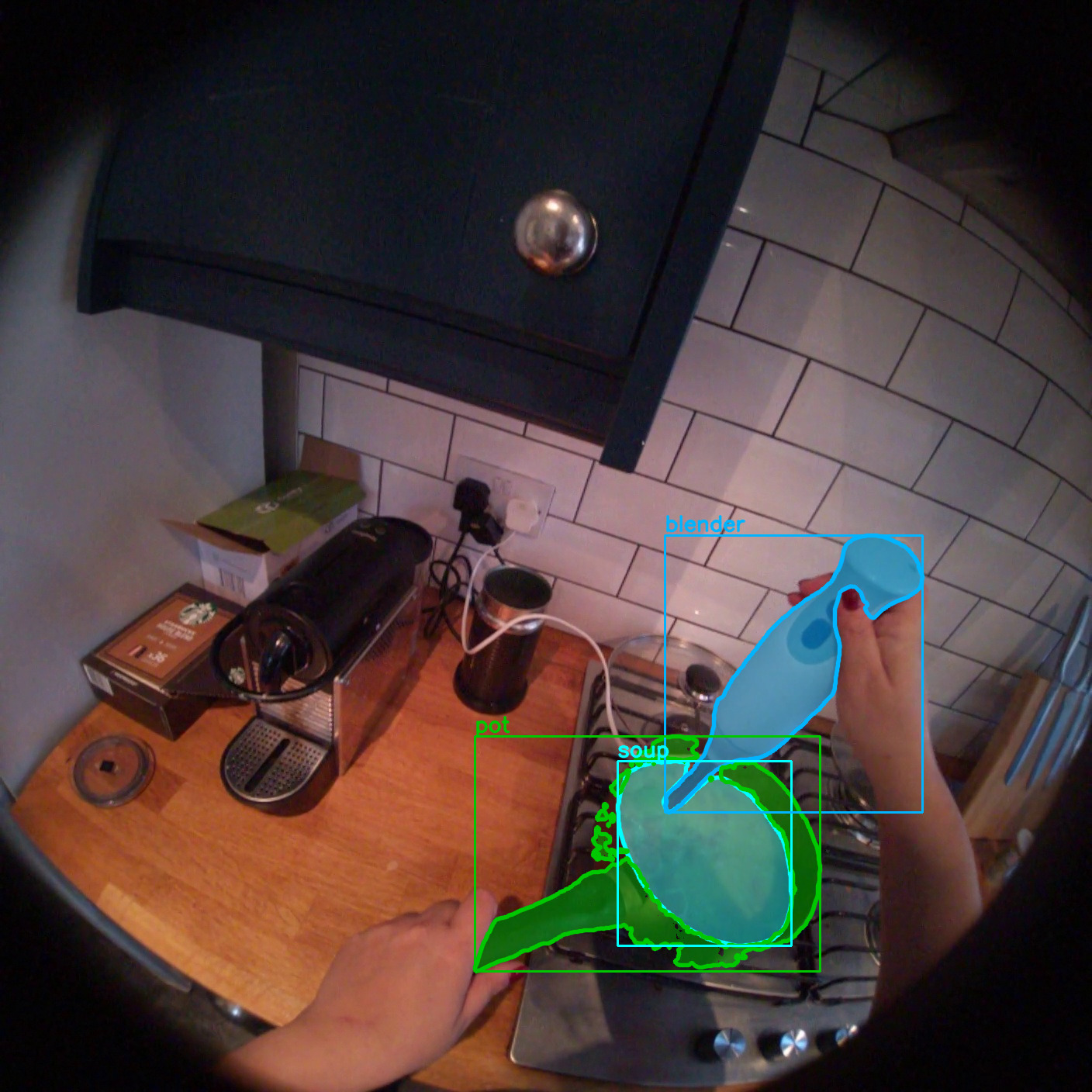}{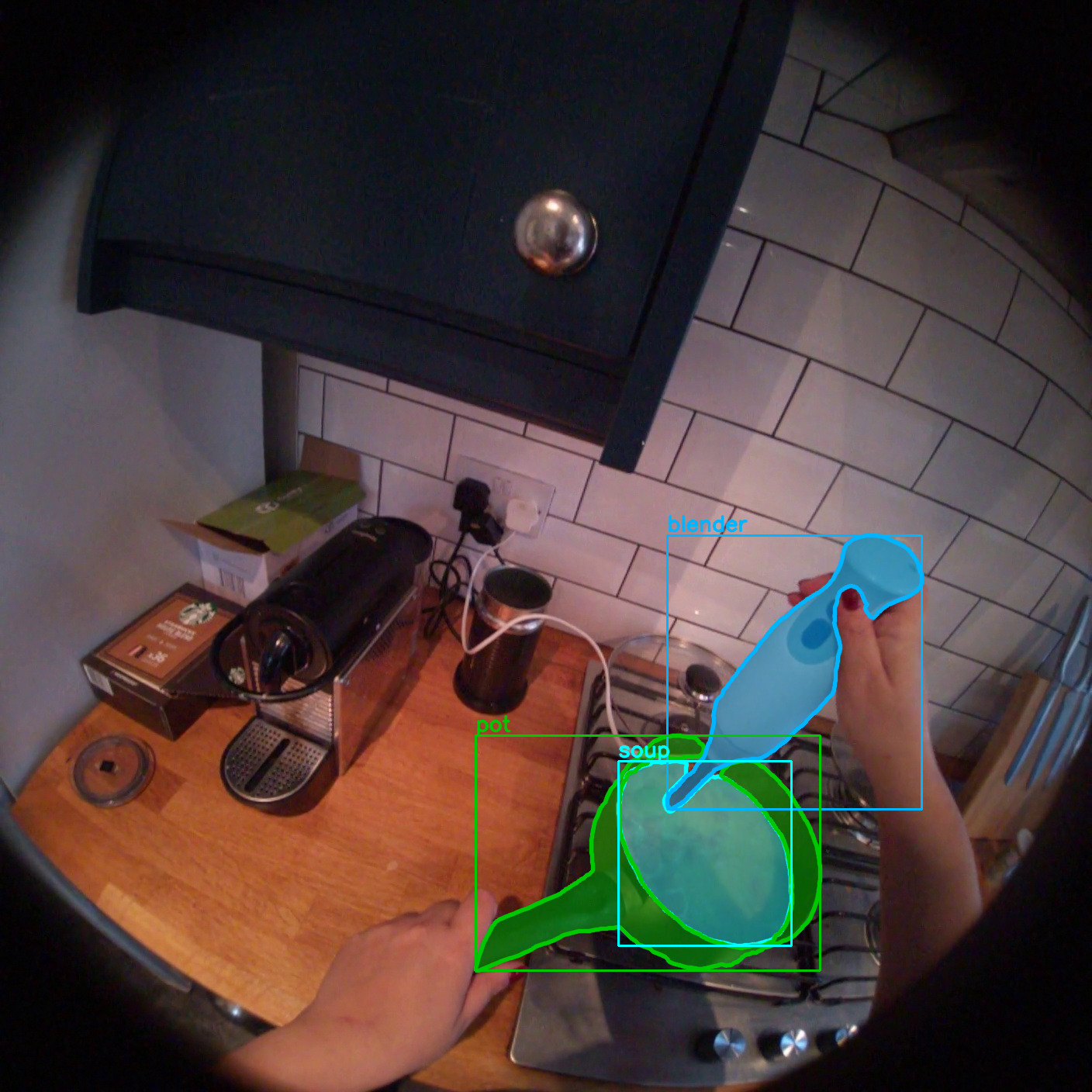}{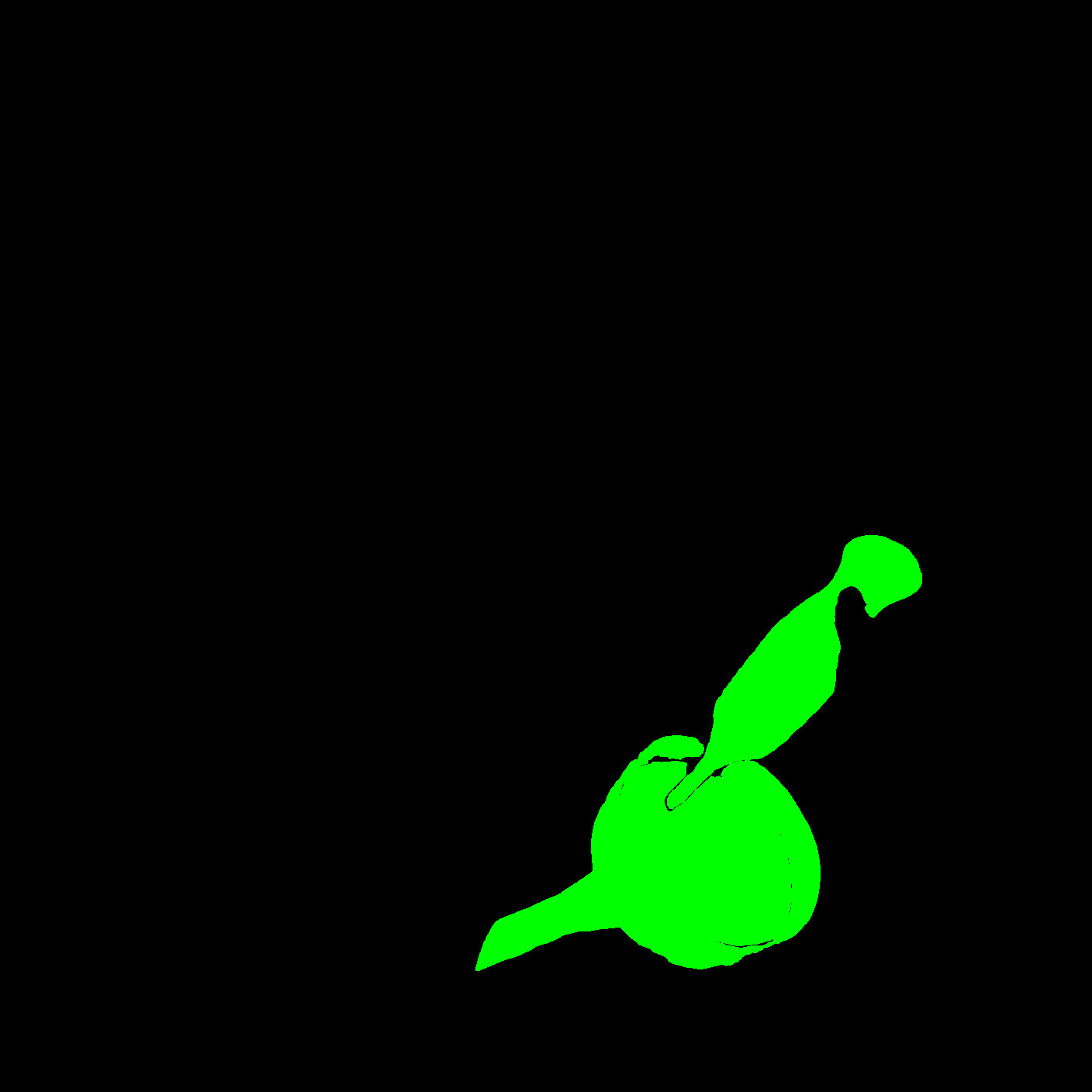}{Puree the soup in batches in a blender until smooth. (Use caution when pureeing hot liquids.) Stir in spice mix and fresh coriander.}
  \caption{{\textbf{Qualitative results with \qwen$\rightarrow$SAM3+Prop.+ Tax.\,+\,Grade\,+\,$\tau_G$.} Left: ground-truth masks. Center: predicted masks, with matched predictions shown in the same colors as their corresponding ground-truth masks and unmatched predictions shown in red. Right: matching results: \textcolor{green!60!black}{green} = True Positives, \textcolor{red}{red} = False Positives, \textcolor{blue}{blue} = False Negatives.}}
  \label{fig:qualitative_our_prompt}
\end{figure*}

\paragraph{\qwen$\rightarrow$SAM3+Prop.+Tax.\,+\,Grade\,+\,$\tau_G$. (\cref{fig:qualitative_our_prompt}):} Incorporating taxonomic definitions and relevance grading makes the object-selection stage more selective, while grade-based thresholding filters out low-scoring predictions before segmentation. This results in cleaner predictions by suppressing unrelated background objects while preserving key task entities. Nonetheless, some relevant objects are still missed, and false positives persist, as observed in Rows 1 and 2.

\begin{figure*}[t]
  \rowthree{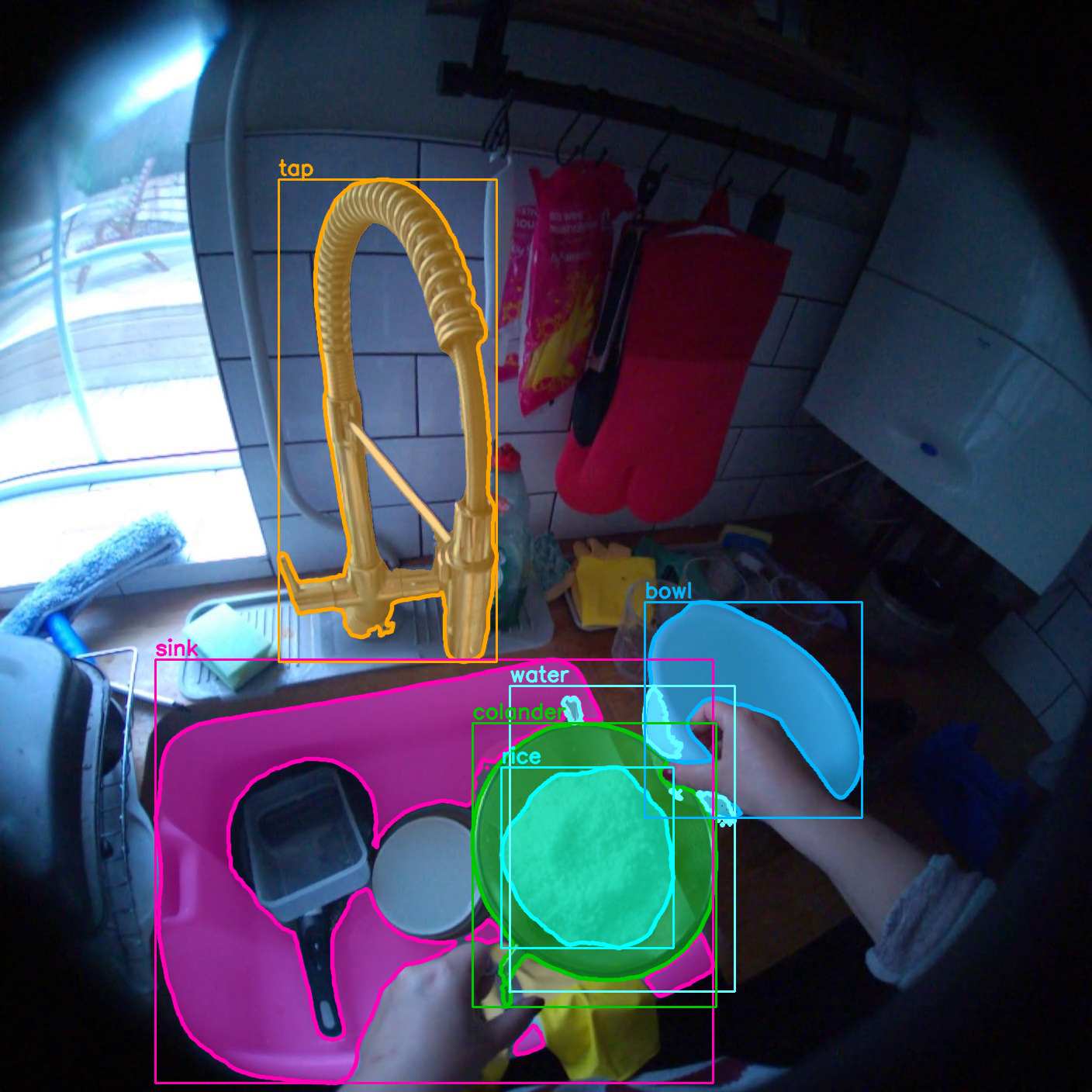}{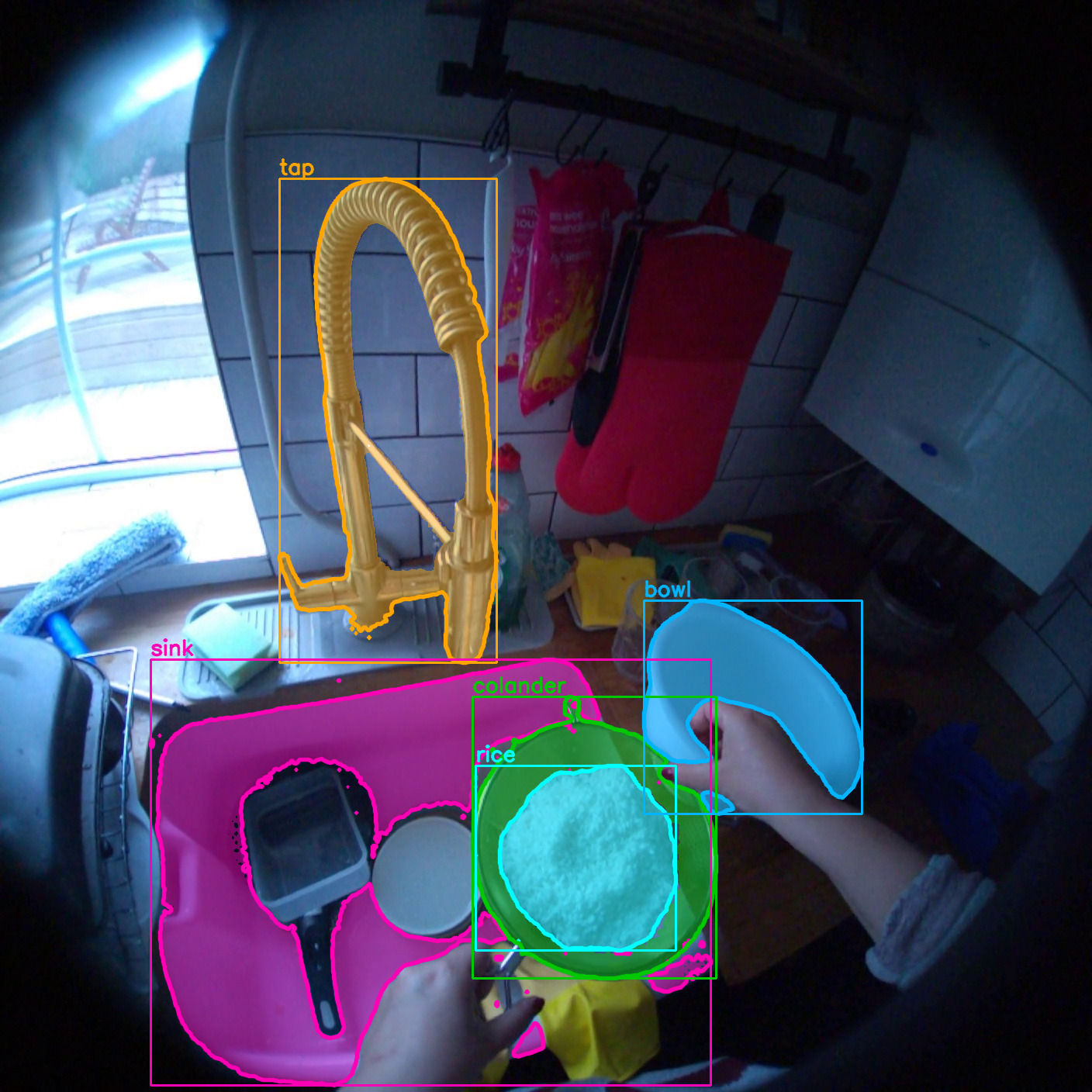}{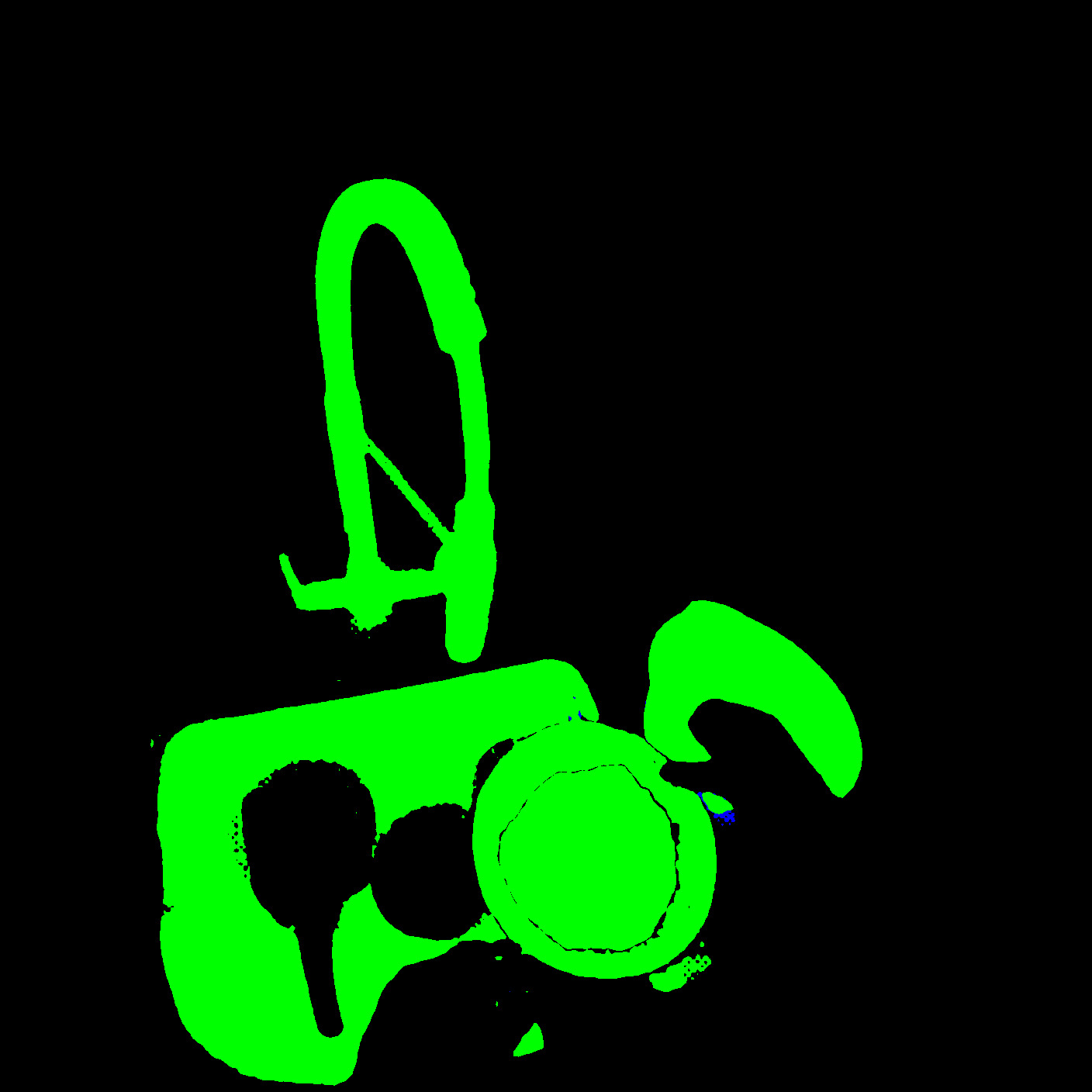}{The rice: start by soaking the rice in some room temperature tap water, with some salt, for at least 2 hours. Once soaking period is over, rinse the rice well until water runs clear to get rid of any excess starchiness.}
  \rowthree{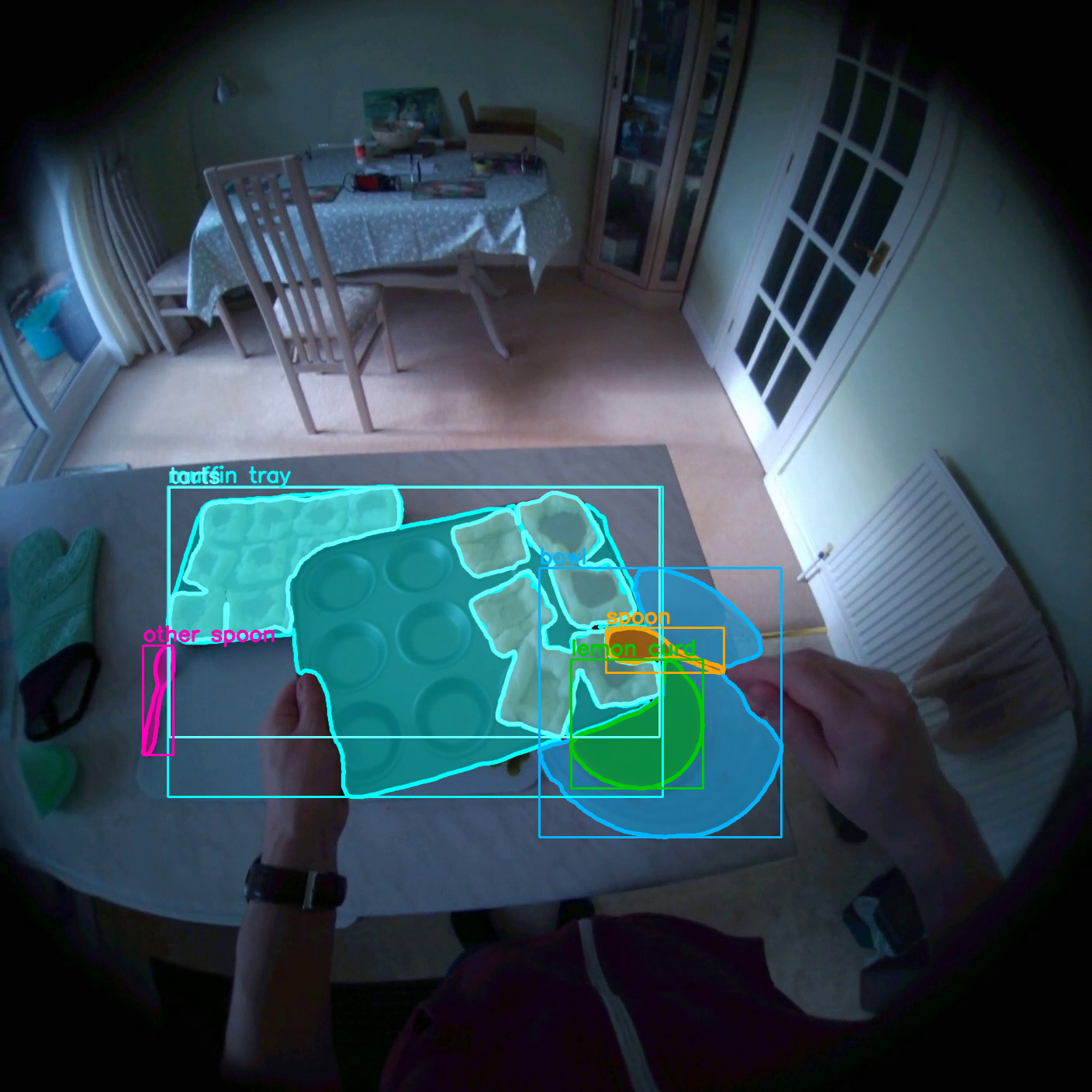}{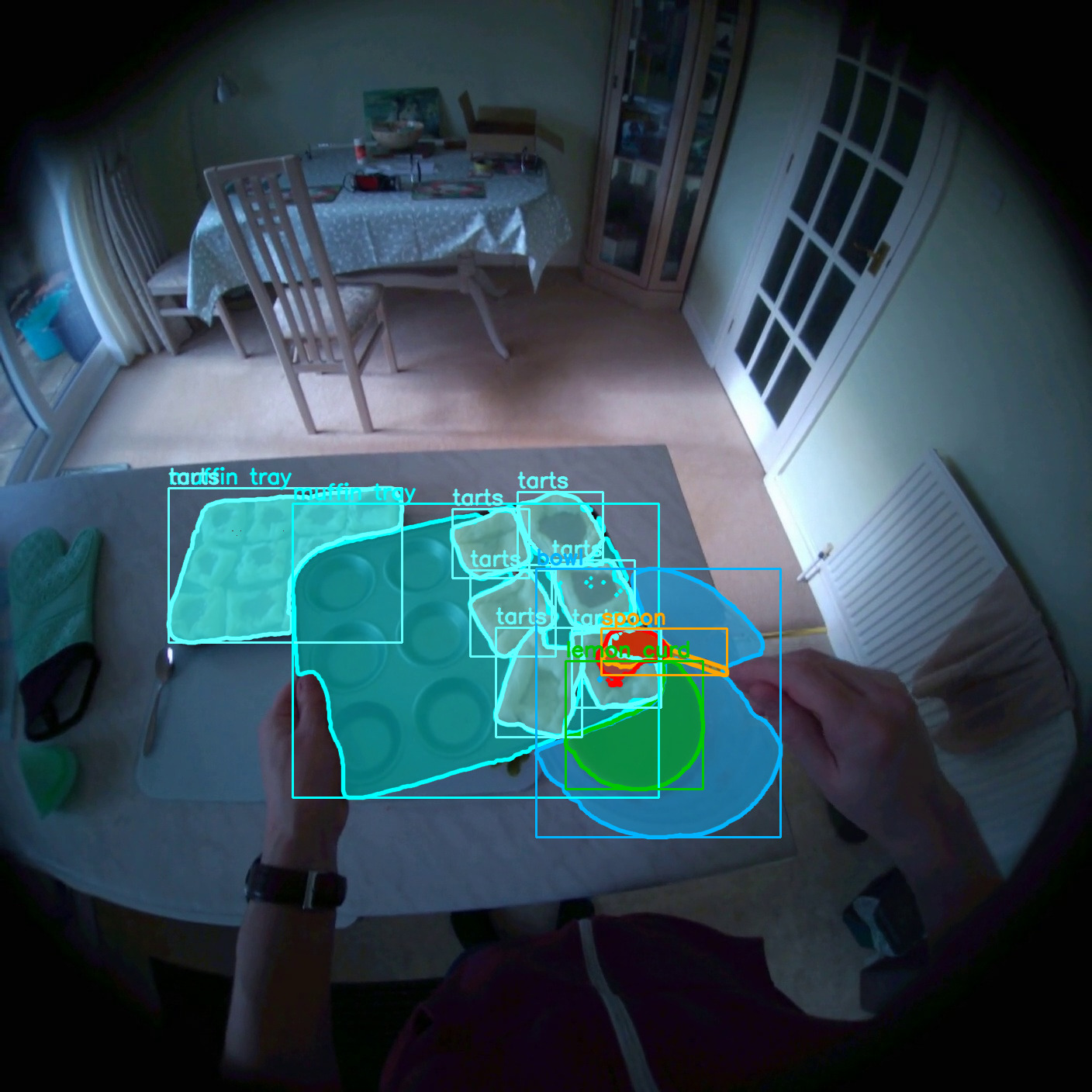}{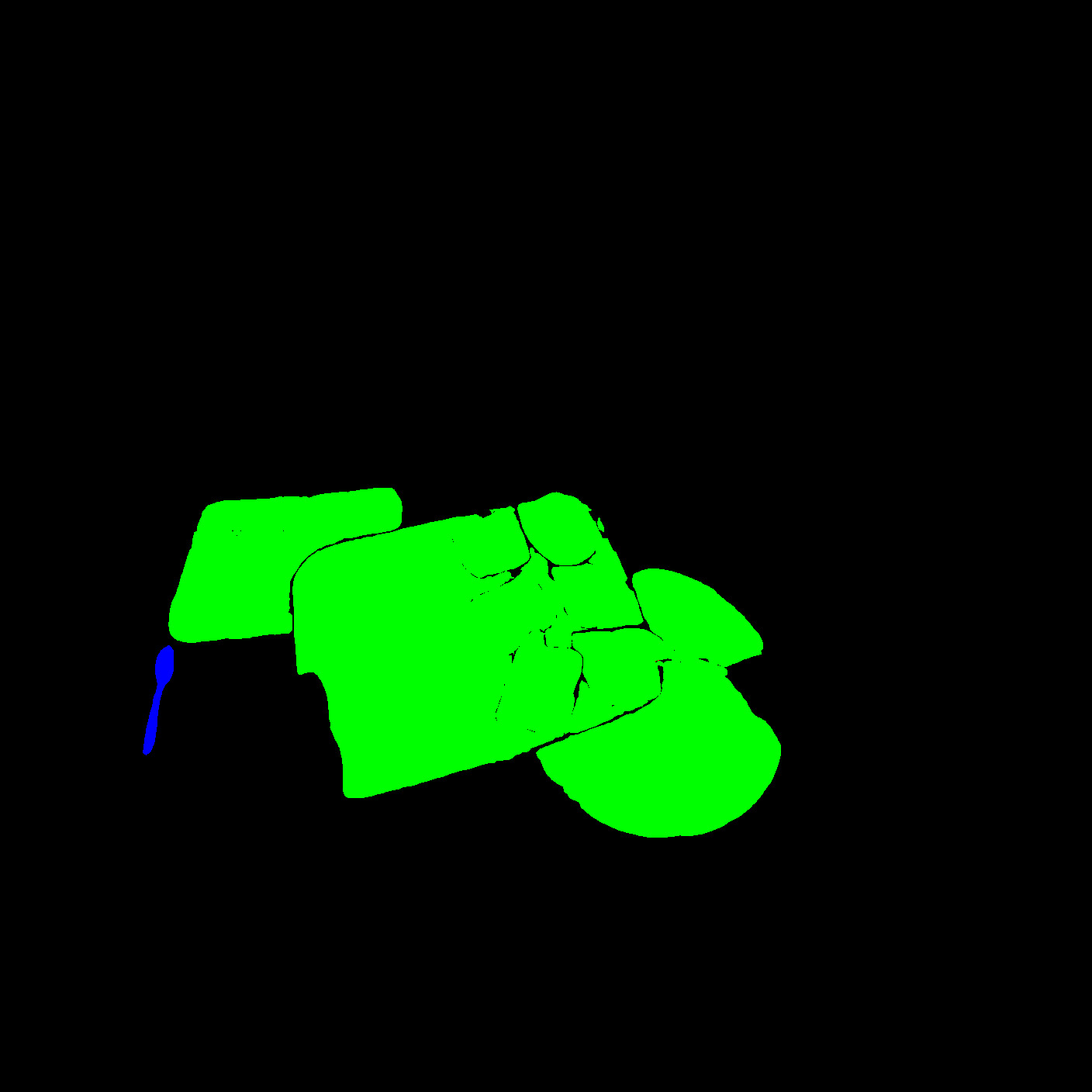}{Layer the cooled raspberry lemon curd onto the top of the tart. Serve immediately. Store any leftovers in the refrigerator.}
  \rowthree{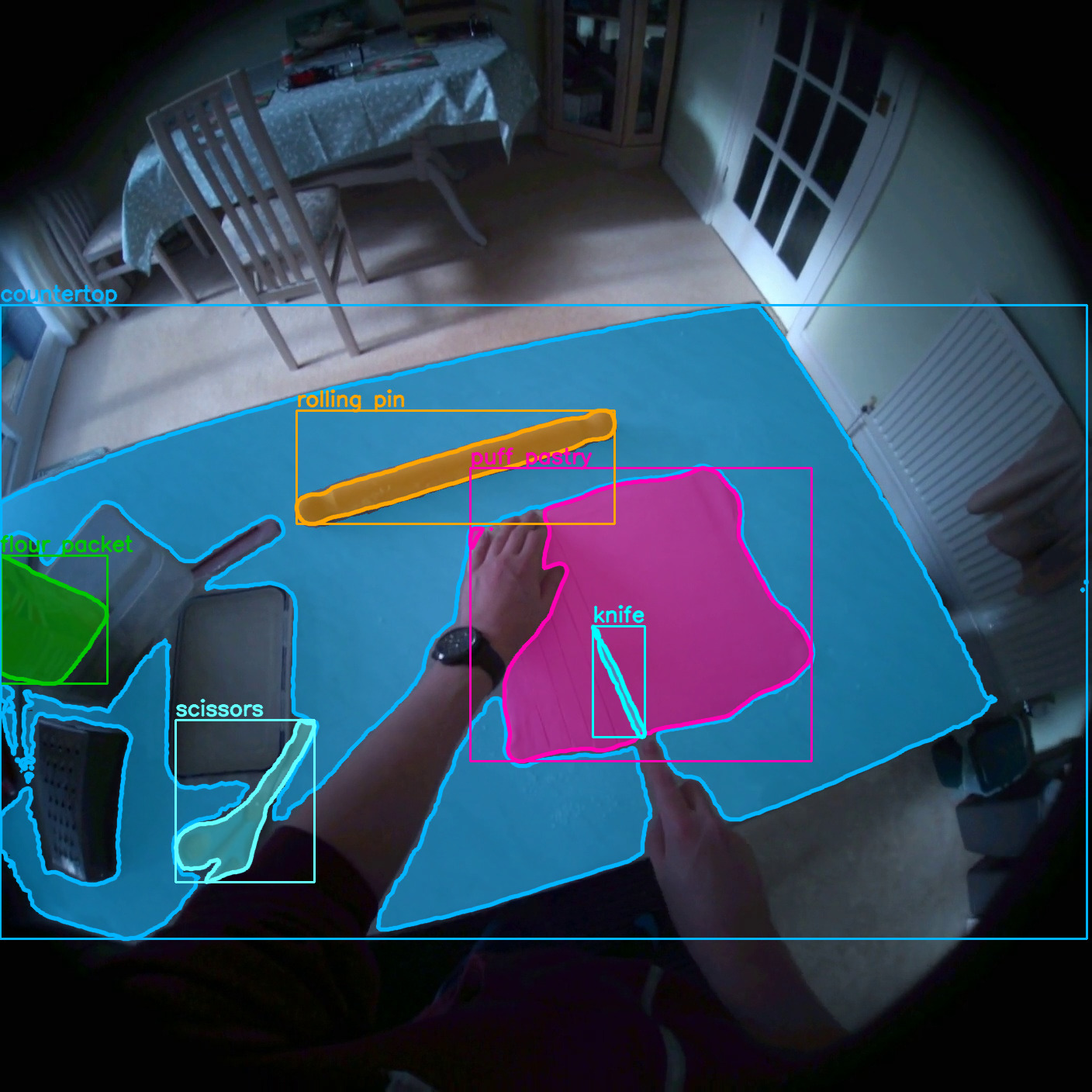}{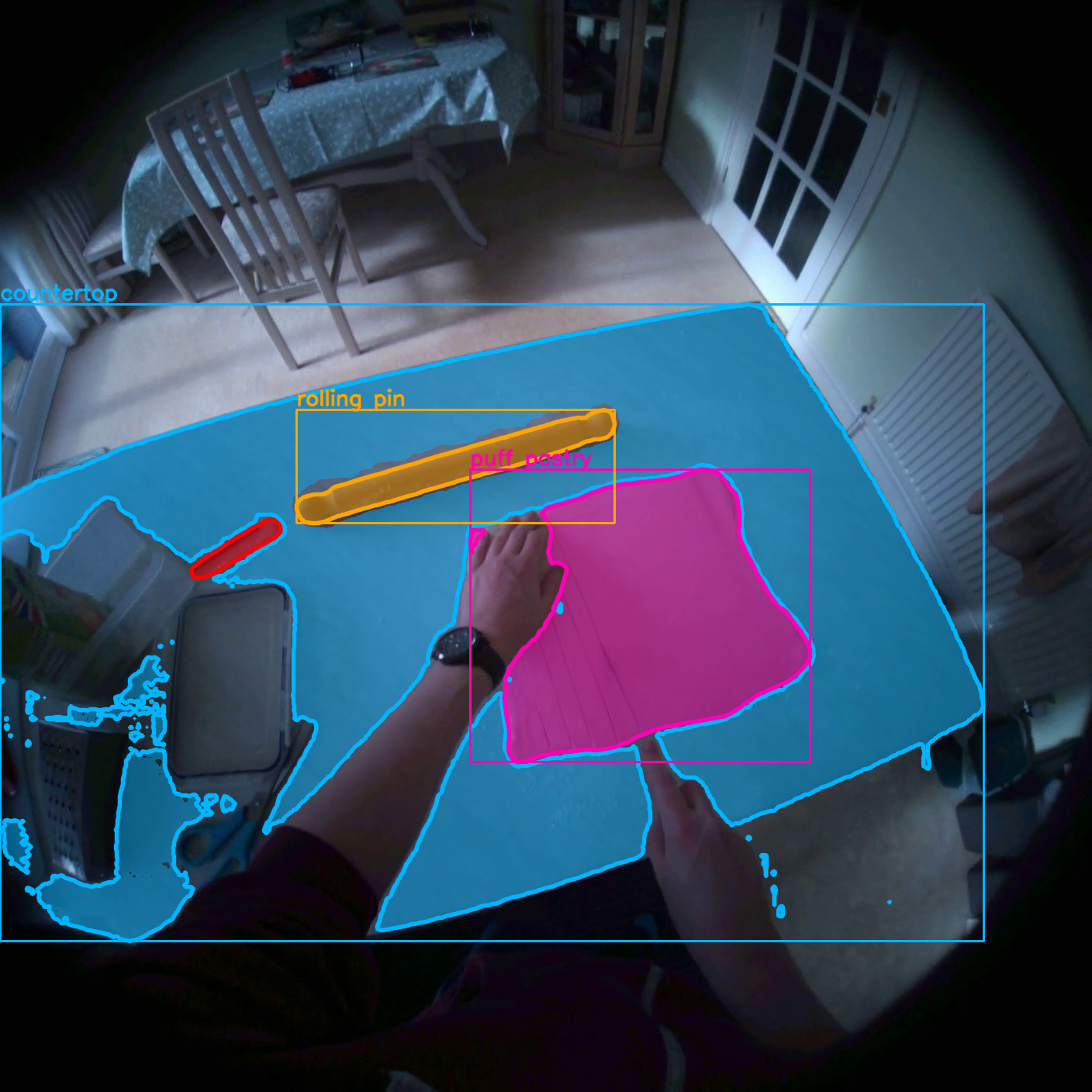}{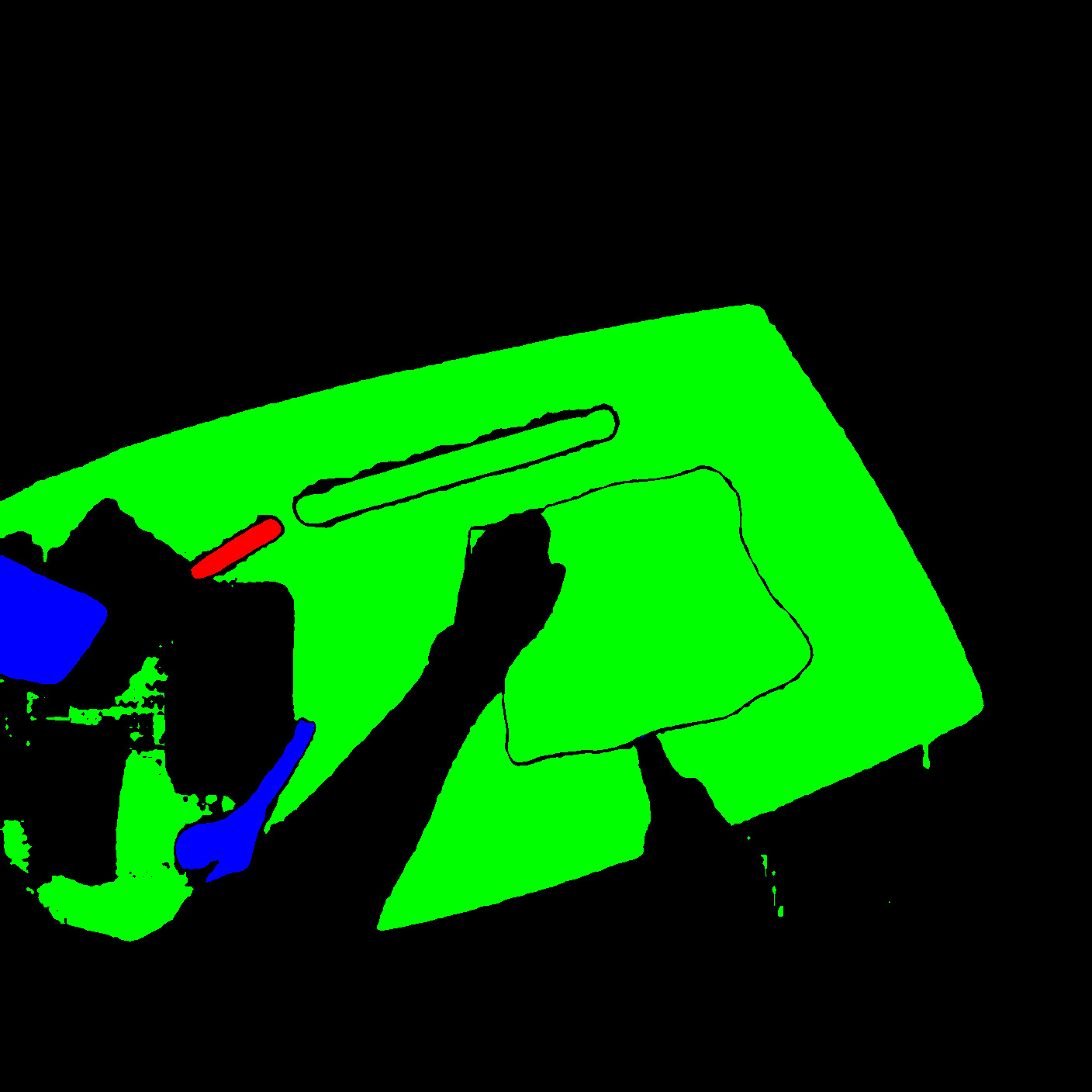}{On a lightly floured surface, roll out to the thickness of a 1 pound coin. Cut into 1cm strips, then twist the strips 3-4 times.}
  \rowthree{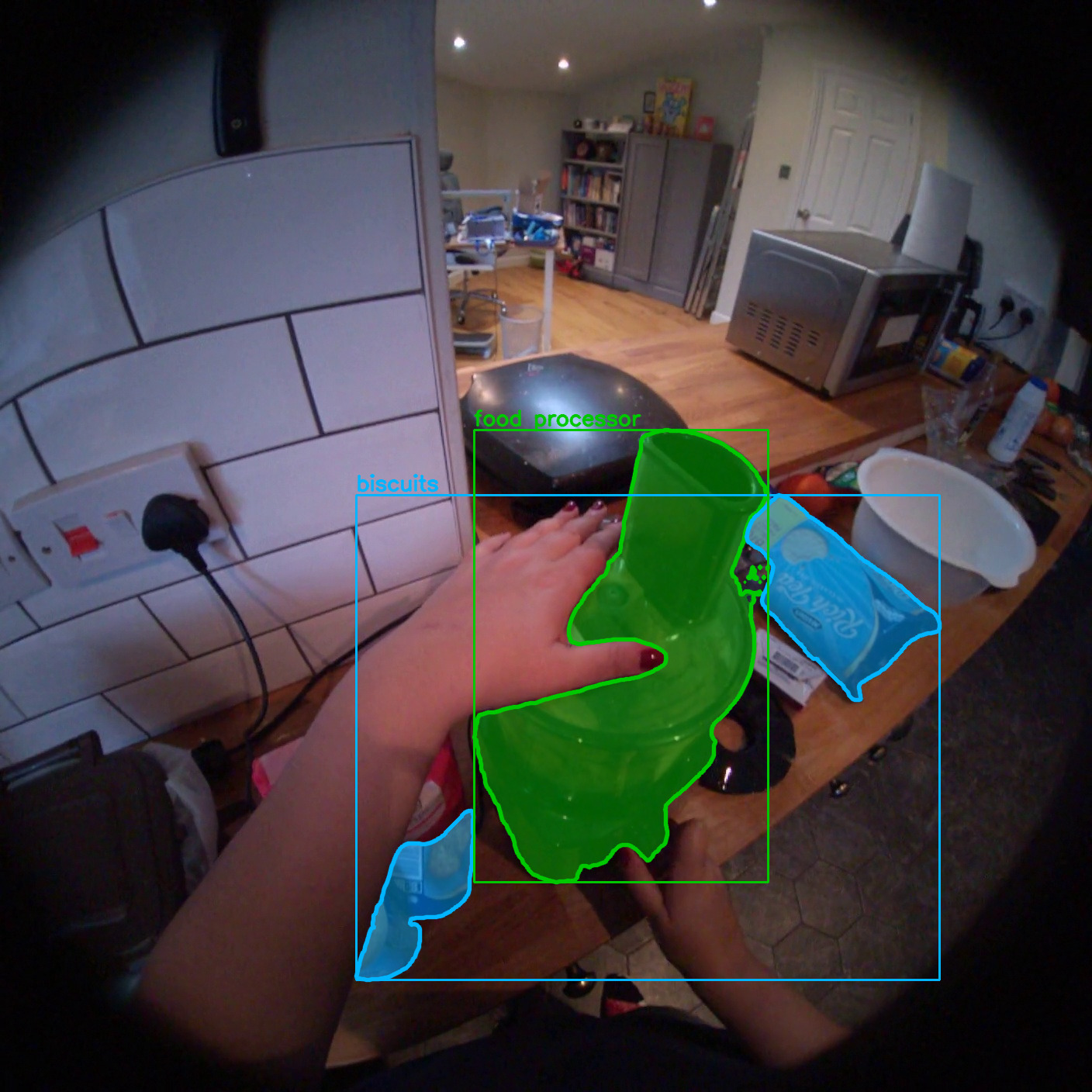}{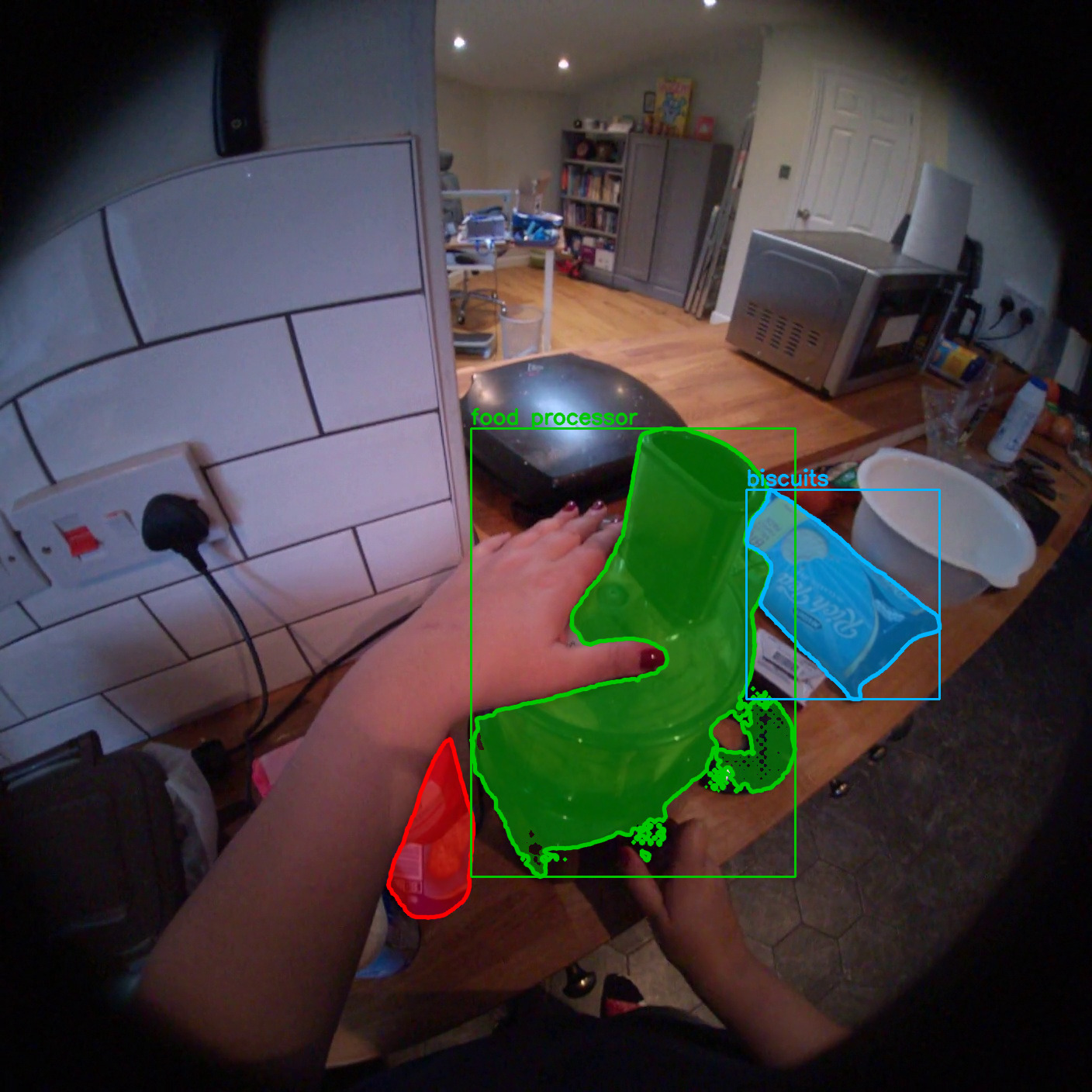}{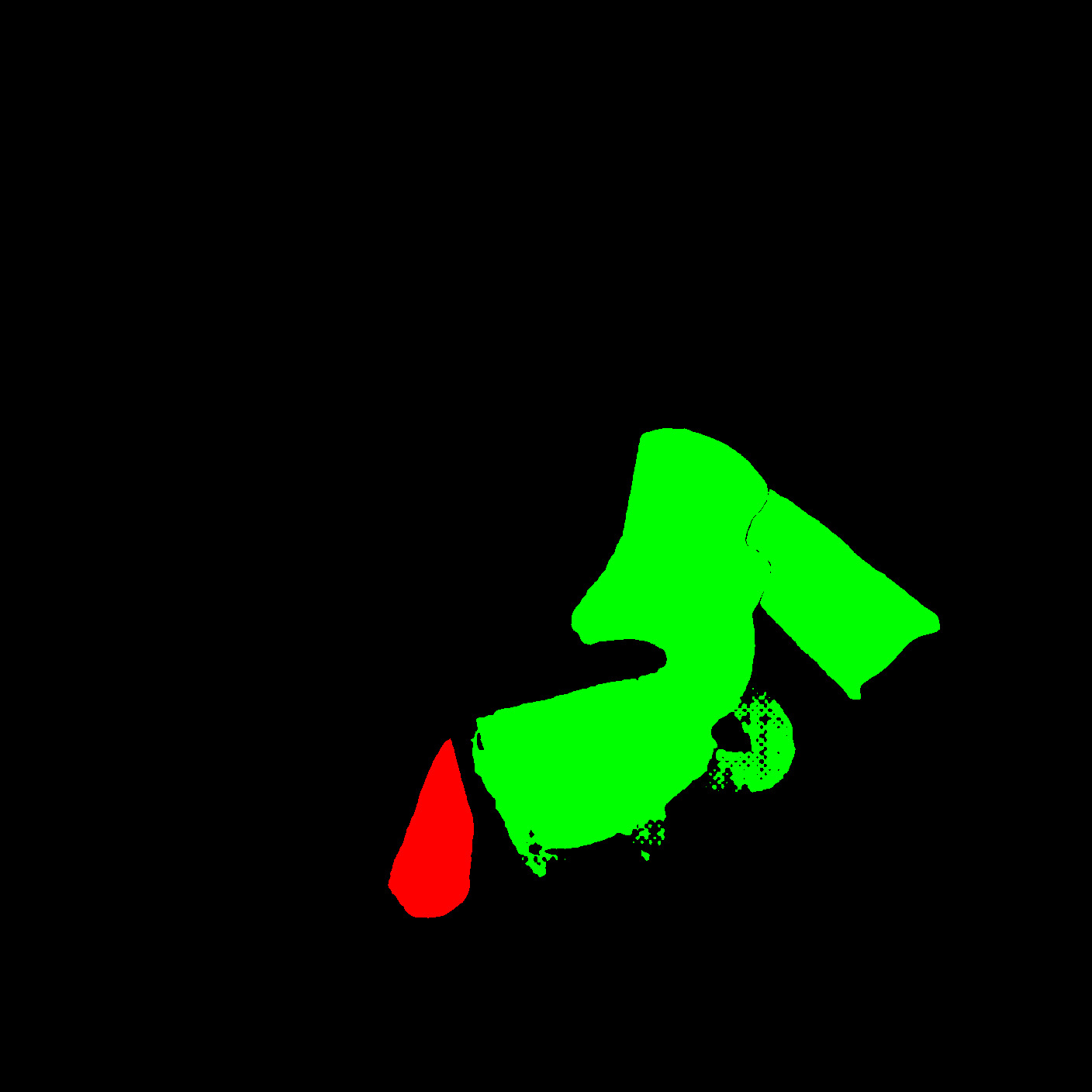}{Crumble up the biscuit and combine with the mixture.}
  \caption{{\textbf{Qualitative results with \qwen\ + LoRA (boxes) $\rightarrow$ SAM2.} Left: ground-truth masks. Center: predicted masks, with matched predictions shown in the same colors as their corresponding ground-truth masks and unmatched predictions shown in red. Right: matching results: \textcolor{green!60!black}{green} = True Positives, \textcolor{red}{red} = False Positives, \textcolor{blue}{blue} = False Negatives.}}
  \label{fig:qualitative_lora}
\end{figure*}

\paragraph{\qwen\ + LoRA (boxes) $\rightarrow$ SAM2. (\cref{fig:qualitative_lora}):} Fine-tuning the object-identification module with LoRA further aligns the predictions with the TAVOS annotations. Consistent with our quantitative findings, most remaining missed detections correspond to the \textit{Candidate} tier (such as the spoon in Row 2 and the scissors in Row 3) confirming that visually plausible but non-interacted objects remain challenging to infer purely from visual context.

\clearpage

\addcontentsline{toc}{section}{References}
{\small\putbib[main]}
\end{bibunit}

\end{document}